\documentclass[twoside,11pt]{article}

\usepackage{amsmath,amssymb,amsthm}
\let\amsproof\proof
\let\endamsproof\endproof
\usepackage[preprint]{jmlr2e}
\let\proof\amsproof
\let\endproof\endamsproof
\usepackage{xcolor}

\usepackage[T1]{fontenc}

\usepackage{amsmath,amssymb,amsthm,mathtools,mathrsfs}
\usepackage{booktabs,array,tabularx,multirow}
\usepackage{graphicx,tikz}
\usetikzlibrary{arrows.meta,positioning,fit,calc}
\usepackage[expansion=false]{microtype}
\usepackage{enumitem}
\usepackage{xurl}
\usepackage{hyperref}
\hypersetup{colorlinks=true,linkcolor=blue!45!black,citecolor=blue!45!black,urlcolor=blue!45!black}
\numberwithin{theorem}{section}
\makeatletter
\let\c@example\c@theorem

\let\p@example\p@theorem
\makeatother
\theoremstyle{definition}

\newcommand{\E}{\mathbb E}
\newcommand{\Prb}{\mathbb P}
\newcommand{\R}{\mathbb R}

\newcommand{\ind}{\mathbf 1}
\newcommand{\one}{\mathbf 1}
\newcommand{\ip}[2]{\langle #1,#2\rangle}

\newcommand{\calK}{\mathcal K}
\newcommand{\calX}{\mathcal X}
\newcommand{\calI}{\mathcal I}
\newcommand{\calF}{\mathcal F}
\newcommand{\calM}{\mathcal M}

\newcommand{\reg}{\operatorname{Reg}}

\newcommand{\supp}{\operatorname{supp}}

\newcommand{\softO}{\widetilde O}
\newcommand{\argmin}{\mathop{\rm arg\,min}}
\newcommand{\argmax}{\mathop{\rm arg\,max}}
\newcommand{\eps}{\varepsilon}
\newcommand{\dd}{\,\mathrm d}

\setlist[itemize]{leftmargin=*,topsep=3pt,itemsep=3pt}
\setlist[enumerate]{leftmargin=*,topsep=3pt,itemsep=3pt}
\newcolumntype{Y}{>{\raggedright\arraybackslash}X}
\allowdisplaybreaks[1]

\hypersetup{pdftitle={Approximation Regret for Combinatorial Bandits via Feasible Linearizations},pdfauthor={Christopher John Quinn and Vaneet Aggarwal},bookmarksnumbered=true}

\firstpageno{1}
\begin{document}

\title{Approximation Regret for Combinatorial Bandits\\ via Feasible Linearizations}

\author{\name Christopher John Quinn \email cjquinn@iastate.edu \\
       \addr Iowa State University\\
       Ames, IA 50011, USA
       \AND
       \name Vaneet Aggarwal \email vaneet@purdue.edu \\
       \addr Purdue University\\
       West Lafayette, IN 47907, USA}

\maketitle
\thispagestyle{plain}

\begin{abstract}%
We study combinatorial bandits in which a learner repeatedly plays a feasible combination of items, such as an independent set of a matroid, and observes one noisy value of it. Rewards are submodular or otherwise nonlinear and may change adversarially, so the learner competes with a fraction $\alpha$ of the best fixed combination. Offline approximation algorithms follow quantities such as marginal gains, which under a constraint can involve infeasible combinations that the learner never observes. We call an approximation guarantee a feasible linearization when it bounds the algorithm's shortfall from $\alpha$ times any fixed combination by a linear function whose coefficients are fixed linear combinations of values of feasible combinations. For a finite set of actions and rewards that may be zero, these are exactly the quantities that one feasible play can estimate without bias under every unbiased observation in $[0,1]$. With bounded sampling coefficients, one algorithm that does not know the horizon $T$ has expected $\alpha$-regret $O(T^{2/3})$. Because its exploratory plays earn reward, the same run has regret bounded independently of $T$ at each fixed smaller factor. We build feasible linearizations for cardinality, matroid, knapsack and downward-closed constraints, $k$-submodular assignments, low-degree polynomials and reserve prices. For monotone rewards on a rank-$r$ matroid they give regret $O((nr^2)^{1/3}T^{2/3})$ at $1-1/e$ with noisy observations. They reach the factor $0.4013$ for non-monotone rewards on matroids with independent sets only. For personalized reserve prices with a fixed number of bidders they give regret of order $\log T$ at one half, which is optimal under Bernoulli revenue feedback.
\end{abstract}


\section{Introduction}
\label{sec:introduction}

Many decisions are combinatorial and are made repeatedly, with feedback only on the combination that was chosen. An advertiser selects a few placements within a budget, a platform fills a page with items from several categories under a limit for each category, and a scheduler assigns one of several machines to each accepted job. After each round the decision maker sees one noisy value of the combination it played and nothing about the other combinations. This is a combinatorial bandit problem with full-bandit feedback. In linear combinatorial bandits \citep{cesabianchi2012combinatorial,audibert2014regret} the value of a combination is the sum of the values of its items. Here the values are nonlinear. A typical value function is submodular, which means that an item never adds more to a larger set than to a smaller one. Maximizing even a known submodular function is NP-hard under a cardinality constraint, as the maximum coverage problem shows. An efficient learner whose regret against the best fixed combination is small enough would also give an efficient offline algorithm, by running it on one repeated reward. Following \citet{kakade2009playing}, we therefore compare the learner with a fraction $\alpha$ of the best fixed combination, where $\alpha$ is the factor of an offline approximation algorithm.

On round $t$ the learner plays a feasible action $S_t$ and observes one random value in $[0,1]$ whose conditional mean is $f_t(S_t)$. An adversary chooses the rewards $f_1,\ldots,f_T$ before play. For a factor $0<\alpha\le1$, the expected $\alpha$-regret is
\[
 \reg_\alpha(T)=\alpha\max_O\sum_{t=1}^T f_t(O)-\E\sum_{t=1}^T f_t(S_t),
\]
where the maximum is over fixed feasible actions $O$. If the regret is at most $o(T)$, the learner's expected average reward per round is at least $\alpha$ times the average reward of the best fixed action, minus a term that vanishes as $T$ grows. Two difficulties separate this problem from its offline version. First, each round yields one observation, which must serve both to earn reward and to learn about the rewards. Second, the proofs of approximation algorithms use quantities that no feasible play may reveal. A common example is the derivative of the multilinear extension, which is the average gain from adding an item to a random set. Under a matroid constraint, for instance at most a fixed number of items from each category, this random set can be infeasible, and no play can then observe its value. We ask which approximation proofs can be learned at their own factor from one feasible observation per round, and at what cost.

\paragraph{Limitations of existing frameworks.}
Three general methods turn offline approximation algorithms into bandit learners. They differ in the reward model they allow, in the actions they play or query, and in how their regret grows with the number of decisions. For general non-monotone submodular rewards on a matroid, we seek a guarantee against an oblivious adversary that uses only noisy observations of independent sets.
\begin{itemize}
\item \citet{nie2023framework} assume stochastic rewards with noisy observations. Their learner answers each value query of an offline algorithm that is robust to small errors by averaging repeated plays of the queried set, and then commits to the resulting solution. Against an adversary, an average over a prefix of rounds need not predict the reward of any fixed action on the remaining rounds, so this explore-then-commit approach gives no adversarial guarantee. \citet{fourati2024federated} extend the method to offline algorithms whose number of queries grows like $\eps^{-a}$, up to logarithms, with the required accuracy $\eps$. With the other parameters fixed, the exponent of $T$ in their single-agent bound is then $(a+2)/(a+3)$, which equals $2/3$ only when $a=0$. For instance, $a=2$ gives the exponent $4/5$ at the factor $1/e$ for non-monotone submodular rewards under a cardinality constraint.
\item \citet{niazadeh2023greedy} allow adversarial rewards and formulate the bandit problem with the exact value $f_t(S_t)$ of the played action. Their analysis does not treat noisy or biased observations, although their unbiased estimator of a local payoff remains unbiased under unbiased noise. Their method applies to greedy algorithms whose analysis splits into local decisions, and it learns each local decision with its own exploration. The regret therefore grows linearly with the number of local decisions, which gives $nT^{2/3}$ at the factor $1/2$ for non-monotone submodular rewards on $n$ items without constraints. Their regret is of order $T^{4/5}$ for revenue under personalized reserve prices and for non-monotone rewards with diminishing returns on a continuous box. Their applications do not include matroid or knapsack constraints.
\item \citet{pedramfar2024linearizable} allow adversarial rewards and noisy observations, but for actions in a convex set. Applying their framework to sets through the multilinear extension requires playing a random set drawn from a point of the convex set, and the linear term can involve derivatives of the extension. Both the random set and the sets in these derivatives can be infeasible, even at feasible fractional points. Example~\ref{ex:circuit} shows that on a matroid this derivative can even be impossible to estimate from feasible plays.
\end{itemize}
Results for specific problems share these limits. The adversarial bounds of \citet{nikolaou2026} for cardinality constraints and of \citet{wan2026exchange} for matroid constraints are for monotone submodular rewards and assume exact values. The stochastic bound of \citet{aggarwal2026poisson} for non-monotone submodular rewards on matroids explores with sets that may be one deletion away from independent.

\paragraph{Our approach.}
Approximation algorithms are usually randomized, and their analyses often compare the random output with every fixed solution $O$ through a linear expression. We describe such an algorithm by a vector $x$ of parameters, for instance the probabilities of selecting each item, taken from a convex set $\calK\subseteq[0,1]^d$. The vector $x$ is internal to the learner. The play is a random feasible action $A(x)$ whose distribution depends on $x$, so the learner plays a feasible action even when its internal parameter is fractional. Each comparator $O$ is represented by a fixed point $u(O)\in\calK$, usually its indicator vector.

A feasible linearization makes two requirements. The first is an approximation guarantee in linear form, which is the upper-linearizable condition of \citet{pedramfar2024linearizable} stated for the random action $A(x)$. The amount by which the expected reward of the play $A(x)$ falls short of $\alpha f(O)$ is at most the inner product of $u(O)-x$ with a vector $v_f(x)$, which we call the field. The field plays the role of a gradient. If the learner knew it on every round, an online linear optimization method over $x$, such as mirror descent (Section~\ref{subsec:oco}), would make the average shortfall vanish against every comparator. The second requirement makes the field estimable from feasible plays. Each coordinate $j$ of the field is the expectation of $a_jf(P_j)$, where $P_j$ is a feasible action, called a probe, $a_j$ is a bounded coefficient, and the random pair $(a_j,P_j)$ can be drawn without knowing $f$. Playing $P_j$ and multiplying the observed value by $a_j$ then gives an unbiased estimate of $v_{f,j}(x)$. In symbols, every reward $f$ in the class must satisfy
\begin{equation}
 \alpha f(O)-\E f(A(x))\le\ip{u(O)-x}{v_f(x)},\qquad
 v_{f,j}(x)=\E[a_j f(P_j)] ,
 \label{eq:intro-condition}
\end{equation}
for every comparator $O$ and every $x\in\calK$. The word ``linearization'' refers to the first part of~\eqref{eq:intro-condition}, following \citet{pedramfar2024linearizable}, and the word ``feasible'' to the second. Reward-independent exploration draws with signed multipliers also appear in the local estimates of \citet{niazadeh2023greedy}. We isolate this sampling condition for an arbitrary linear term, characterize it for a proposed coefficient, and use it directly in the regret bound. The coefficients $a_j$ may be negative. The classical bandit with $n$ arms is the simplest instance. There $x$ is a probability vector over the arms, $A(x)$ is an arm drawn from $x$, the representative of arm $o$ is the unit vector $\mathbf e_o$, and the probe of coordinate $j$ is arm $j$ with coefficient one. Then~\eqref{eq:intro-condition} holds with $\alpha=1$ and equality (Example~\ref{ex:single}).

Assume that every point of $\calK$ has coordinate sum at most $m$ and that $|a_j|\le C$, and put $A_{\rm c}=C^2dm^2$. Theorem~\ref{thm:main} gives one algorithm, which needs neither the horizon nor the target factor in advance, with expected regret, for every horizon $T$ on the same run,
\begin{equation}
 \reg_\alpha(T)\le7A_{\rm c}^{1/3}T^{2/3}+O(CmC_T) ,
 \label{eq:intro-rate}
\end{equation}
where $C_T$ bounds the total bias of the observations and is zero for unbiased noise. At every smaller factor $\beta=(1-g)\alpha$, Corollary~\ref{cor:slack} bounds the regret of the same run by a constant times $\min\{A_{\rm c}^{1/3}T^{2/3},\,A_{\rm c}/g^2\}$, plus the bias term. The second term does not grow with $T$. Applying the framework to a problem thus reduces to constructing the objects in~\eqref{eq:intro-condition} and computing $(C,d,m)$. Tables~\ref{tab:overview} and~\ref{tab:overview-2} list the guarantees obtained in this way.

\paragraph{Exploration paid by its own reward.}
A learner that knows only~\eqref{eq:intro-condition} must sometimes play a probe instead of the action $A(x)$, and its estimate divides the observed value by the probability of the probe. The usual analysis charges each probe round its full regret and pays separately for the second moment of this estimate, which enters the regret of the online update through the squared size of the gains. Balancing the two costs gives $T^{2/3}$ for a known horizon and a known target factor, and an unknown horizon is usually handled by restarting. We use instead that a probe is a feasible action, so its reward enters the learner's objective. Since an observation $Y\in[0,1]$ satisfies $Y^2\le Y$, the term of the regret that grows with the squared estimate is at most the probe probability times the mean observation of the probe, which is the reward that the probe earns. To keep this bound valid where some probe probabilities are small, we choose the update rule and the probability of probing each coordinate together. The update is mirror descent with the square-root regularizer $-2\sum_j\sqrt{x_j+m/d}$, which moves coordinates with small $x_j$ only slightly. Coordinate $j$ is probed with probability proportional to $(x_j+m/d)^{3/4}$, plus a uniform part. The exploration probability then depends only on the reward observed so far, and this is why one run gives both bounds of the previous paragraph. When one play estimates many coordinates, for instance through the occurrence counts of items in a random sequence, the coefficients can grow without a uniform bound, as happens for items that occur rarely. We make draws with large coefficients more likely and divide their coefficients by the same factor. This keeps the mean and bounds, on every draw, the weighted squared size of the estimate that enters the regret of the update (Theorem~\ref{thm:vector}). Drawing these reweighted estimates from feasible plays needs a structure specific to each linearization, such as fixing at most two positions of a sequence under a cardinality constraint (Lemma~\ref{lem:card-estimator}).

\paragraph{Linearizations whose probes are feasible.}
Feasibility also decides which linearizations can be used. For a reward class that contains zero, Proposition~\ref{prop:observability} shows that a coordinate can be estimated from one feasible observation, under every bounded and conditionally unbiased observation law, exactly when it is a fixed linear combination of values of feasible actions. Derivatives of the multilinear extension can fail this test. Example~\ref{ex:circuit} gives two monotone submodular rewards that agree on every independent set of a matroid but have different derivatives at the same feasible point. The main technical work is therefore to build linearizations whose linear terms use feasible actions only, without losing the approximation factor. On matroids we follow a process that exchanges elements of a base, and we estimate marginal values on subsets of exchanged bases (Lemma~\ref{lem:matroid-comparison}). Delaying the insertion of the elements of a random base gives the larger factor $\alpha_*\approx0.4013$ for general rewards, once two further linearizations with independent probes pay for the delay (Lemma~\ref{lem:delayed}). For label assignments on a matroid, the removed element is drawn from the support alone, so that the unobserved labels can be averaged before the linearization is made (Theorem~\ref{thm:assign-matroid}). For quadratic and cubic rewards, moments indexed by independent sets serve as the learner's parameters, even when an interaction is supported on a circuit (Theorem~\ref{thm:polynomial}). For reserve prices, fixing the reserve of one bidder across two auctions raises the linearization factor above one half. This strict gap is what gives regret logarithmic in $T$ for continuous reserves (Lemma~\ref{lem:reserve-comparison} and Theorem~\ref{thm:reserves}).

\paragraph{Contributions.}
The contributions follow the grouping of Tables~\ref{tab:overview} and~\ref{tab:overview-2}.
\begin{enumerate}
\item \textbf{Framework (Section~\ref{sec:framework}).} Definition~\ref{def:comparison} states the condition, and Proposition~\ref{prop:observability} characterizes the coordinates that one feasible observation can estimate. Theorem~\ref{thm:main} gives the rate~\eqref{eq:intro-rate} for every problem that satisfies the condition. Corollary~\ref{cor:slack} gives regret independent of $T$ at each fixed smaller factor, \eqref{eq:stochastic-mean} gives sample bounds in expectation for a fixed mean reward, and Theorem~\ref{thm:vector} covers joint estimates. All bounds carry the additive terms $\Lambda C_T+E_T$ for observation bias and linearization error.
\item \textbf{Submodular rewards on sets (Section~\ref{sec:sets} and Table~\ref{tab:overview}).}
\begin{itemize}
\item No constraint: factor $1/2$ with regret $n^{2/3}T^{2/3}$, improving $nT^{2/3}$ of \citet{niazadeh2023greedy} (Theorem~\ref{thm:unconstrained}).
\item Cardinality: factors $1-1/e$ and $1/e$, with the smaller of a $T^{2/3}$ bound and a bound independent of $T$ (Theorem~\ref{thm:cardinality}, part~2). For monotone rewards and $2\le r<n$ this bound is never larger in order than the bound of \citet{nikolaou2026}, which assumes exact observations, and it allows noisy ones. For general rewards at $1/e$, one switch to the delayed exchanges below gives $\min\{(nr)^{1/3}T^{2/3},nr^2\}$ (Corollary~\ref{cor:card-switch}).
\item Matroids: factor $1-1/e$ for monotone rewards with the explicit bound $O((nr^2)^{1/3}T^{2/3})$ under noisy observations, where \citet{wan2026exchange} assume exact values, and factors $1/e$ and $\alpha_*\approx0.4013$ for general rewards (Theorems~\ref{thm:matroid} and~\ref{thm:delayed}). At $1/e$ the delayed process also gives a bound independent of $T$, because $1/e<\alpha_*$, and a coarser precision keeps both rates with $O(rt^{1/3})$ exchanges on round $t$ (Theorem~\ref{thm:delayed}, parts~2 and~3).
\item Downward-closed families, in which every subset of a feasible set is feasible, and knapsacks: factors $\zeta/2$, $(1-1/e)/2$ and $1/e$ for general rewards (Corollary~\ref{cor:downward} and Theorem~\ref{thm:knapsack}). The knapsack factors are strictly below the linearization factors, so the knapsack bounds also have a version independent of $T$.

\end{itemize}
\item \textbf{$k$-submodular assignments (Section~\ref{sec:assignments} and Table~\ref{tab:overview-2}).} These rewards extend submodularity to assignments of one of $k$ labels to each element.
\begin{itemize}
\item No constraint: factors $b_k$ and $k/(2k-1)$, which give adversarial counterparts of the stochastic results of \citet{nie2024ksub} (Theorem~\ref{thm:assign-unconstrained}).
\item Matroid constraint on the support: factors at least $\sqrt2-1$ for general and $1/2$ for monotone rewards (Theorem~\ref{thm:assign-matroid}). The gains over these values grow with the density of the constraint, and for monotone rewards they also decrease with the number of labels. At the factors $1/2$ and $1/3$ of \citet{nie2024ksub} the same run also has a bound independent of $T$ (Theorem~\ref{thm:assign-matroid}, part~2).
\item Downward-closed constraint on the support: factors $\zeta b_k$ for general and $\zeta k/(2k-1)$ for monotone rewards, with regret $O((nkr)^{1/3}T^{2/3})$ (Corollary~\ref{cor:assign-dense}).
\end{itemize}
\item \textbf{Low-degree rewards on matroids (Section~\ref{sec:polynomial}).} Factors $1/2$ for quadratic and at least $8/17$ for cubic rewards (Theorem~\ref{thm:polynomial}), and at least $2\sqrt3-3$ for degree $m$ when every circuit has more than $m$ elements or the possible monomial supports are known independent sets (Corollary~\ref{cor:interpolated}). These are the factors of \citet{aggarwallu2026diagonal,aggarwaldu2026}, reached with feasible plays.
\item \textbf{Reserve prices and boxes on finite grids (Section~\ref{sec:applications} and Table~\ref{tab:overview-2}).} For personalized reserve prices, a new linearization raises the factor on a grid from $1/2$ to $(b+1)/(2b+1)$ for $b$ bidders (Lemma~\ref{lem:reserve-comparison}). Against continuous reserves this gives regret $O(b^{3/4}T^{3/4})$ at this factor. At the factor $1/2$ it gives regret $O(b^6\log(1+T/b^6))$ without knowledge of the horizon, and for fixed $b$ this dependence on $T$ matches a lower bound under Bernoulli observations of the revenue (Theorem~\ref{thm:reserves} and Proposition~\ref{prop:auction-lower}). For boxes with diminishing returns and Lipschitz rewards, the factor $1/2$ with regret $O(T^{3/4})$ improves the rate $T^{4/5}$ of \citet{niazadeh2023greedy} (Theorem~\ref{thm:dr-box}).
\end{enumerate}

\paragraph{Organization.}
Section~\ref{sec:related} reviews related work. Section~\ref{sec:setup} states the problem and recalls submodular functions, matroids and online linear optimization, so a reader new to these topics can start there. Section~\ref{sec:framework} defines feasible linearizations, states the main regret bounds and derives the guarantee at smaller factors. Sections~\ref{sec:sets}--\ref{sec:applications} build feasible linearizations for sets, assignments, low-degree rewards and grids. Each of these sections opens with the idea of its construction, and longer proofs are in the appendices, in the order of the main text.

\begin{table}[p]
\centering
\caption{Guarantees for submodular rewards on sets (Section~\ref{sec:sets}), in expected approximation regret with one observation per round. ``Gen.'' means nonnegative rewards that need not be monotone, and ``Mon.'' means monotone rewards. Our bounds hold for adversarial rewards with noisy observations and are shown for zero bias ($C_T=0$), up to constants. Prior bounds are labelled by their reward model, ``adv.'' for adversarial and ``stoch.'' for stochastic, and by their observations, ``exact'' for the reward itself and ``noisy'' for a bounded unbiased observation. A dagger marks prior bounds whose exploration plays sets outside the feasible family. A dash means that no directly comparable bound is listed. Here $n$ is the number of items, $r$ the budget or rank, $\zeta$ a lower bound on the inclusion probabilities of a random feasible set (Section~\ref{subsec:downward}), and $J_5,J_{13}$ are the sizes of the two knapsack covers of Lemma~\ref{lem:knapsack-cover}. A minimum of two bounds means that the factor shown is strictly below the factor of a linearization. The cited result then states, through Corollary~\ref{cor:slack}, a second bound that does not depend on $T$. The constants hidden in the knapsack rows are very large (Section~\ref{subsec:knapsack}).}
\label{tab:overview}
\footnotesize
\setlength{\tabcolsep}{3.5pt}
\renewcommand{\arraystretch}{1.25}
\begin{tabularx}{\linewidth}{@{}>{\raggedright\arraybackslash}p{1.6cm} l l >{\raggedright\arraybackslash}X l l@{}}
\toprule
Constraint & Rewards & Factor & Prior bound & This paper & Result\\
\midrule
None & Gen. & $1/2$ & $nT^{2/3}$, adv., exact \citep{niazadeh2023greedy}\newline $\softO(nT^{2/3})$, stoch. \citep{fourati2024federated} & $n^{2/3}T^{2/3}$ & Thm.~\ref{thm:unconstrained}\\
\addlinespace
Cardinality & Mon. & $1-\frac1e$ & $r\sqrt{nT\log\frac nr}$, adv., exact, $f(\varnothing)=0$, $2\le r<n$ \citep{nikolaou2026}\newline $\softO((nr^2)^{1/3}T^{2/3})$, stoch. \citep{fourati2024federated} & $\min\{(r(n-r))^{1/3}T^{2/3},(n-r)r^3\}$ & Thm.~\ref{thm:cardinality}\\
 & Gen. & $\frac1e$ & $\softO((nr^2)^{1/5}T^{4/5})$, stoch. \citep{fourati2024federated} & $\min\{(nr)^{1/3}T^{2/3},nr^2\}$ & Cor.~\ref{cor:card-switch}\\
\addlinespace
Matroid & Mon. & $1-\frac1e$ & $\softO((nr^2)^{1/3}T^{2/3})$, adv., exact, $f(\varnothing)=0$ \citep{wan2026exchange}\newline $\softO((nr^4)^{1/5}T^{4/5})^\dagger$, stoch. \citep{aggarwal2026poisson} & $(nr^2)^{1/3}T^{2/3}$ & Thm.~\ref{thm:matroid}\\
 & Gen. & $\frac1e$ & $\softO((nr^4)^{1/5}T^{4/5})^\dagger$, stoch. \citep{aggarwal2026poisson} & $\min\{(nr^2)^{1/3}T^{2/3},nr^2\}$ & Thm.~\ref{thm:delayed}\\
 & Gen. & $\alpha_*\approx0.4013$ & -- & $(nr^2)^{1/3}T^{2/3}$ & Thm.~\ref{thm:delayed}\\
\addlinespace
Downward closed & Gen. & $\zeta/2$ & -- & $r^{2/3}T^{2/3}$ & Cor.~\ref{cor:downward}\\
\addlinespace
Knapsack & Gen. & $\frac{1-1/e}2$ & -- & $\min\{(J_5nr^2)^{1/3}T^{2/3},J_5nr^2\}$ & Thm.~\ref{thm:knapsack}\\
 & Gen. & $\frac1e$ & -- & $\min\{(J_{13}nr^2)^{1/3}T^{2/3},J_{13}nr^2\}$ & Thm.~\ref{thm:knapsack}\\
\bottomrule
\end{tabularx}
\end{table}

\begin{table}[p]
\centering
\caption{Guarantees for $k$-submodular assignments (Section~\ref{sec:assignments}), low-degree rewards on matroids (Section~\ref{sec:polynomial}) and grid problems with continuous comparators (Section~\ref{sec:applications}), with the conventions of Table~\ref{tab:overview}. A dagger marks prior bounds that use an extra noisy value query at a point of the cube. Here $k$ is the number of labels, $b_k$ the factor of Theorem~\ref{thm:assign-unconstrained}, $\zeta$ a number with $\zeta\one$ in the independence polytope for the matroid rows and the inclusion lower bound in~\eqref{eq:support-law} for random supports, $N$ and $L$ the dimension and mass of the moment domain, $h$ the largest size at which every set is independent, $W$ the smaller available coefficient bound in Corollary~\ref{cor:interpolated}, $b$ the number of bidders, and $\bar\Lambda=\max\{1,\Lambda\}$ for the coordinatewise Lipschitz constant $\Lambda$ of the box rewards. The bound $b^6\log(1+T/b^6)$ needs no knowledge of $T$, and for fixed $b$ it matches the lower bound of Proposition~\ref{prop:auction-lower} in its dependence on $T$.}
\label{tab:overview-2}
\footnotesize
\setlength{\tabcolsep}{3.5pt}
\renewcommand{\arraystretch}{1.25}
\begin{tabularx}{\linewidth}{@{}>{\raggedright\arraybackslash}p{1.6cm} >{\raggedright\arraybackslash}p{1.7cm} l >{\raggedright\arraybackslash}X l l@{}}
\toprule
Constraint & Rewards & Factor & Prior bound & This paper & Result\\
\midrule
None & Mon. & $\frac k{2k-1}$ & $\softO(nk^{1/3}T^{2/3})$, stoch. \citep{nie2024ksub} & $(n^2k)^{1/3}T^{2/3}$ & Thm.~\ref{thm:assign-unconstrained}\\
 & Gen. & $b_k$ & $\softO(nk^{1/3}T^{2/3})$ at $\frac12$, stoch. \citep{nie2024ksub} & $(n^2k)^{1/3}T^{2/3}$ & Thm.~\ref{thm:assign-unconstrained}\\
\addlinespace
Matroid & Mon. & $\frac1{2-\zeta/k}$ & $\softO((nk)^{1/3}rT^{2/3})$ at $\frac12$, stoch. \citep{nie2024ksub} & $(nkr^2)^{1/3}T^{2/3}$ & Thm.~\ref{thm:assign-matroid}\\
 & Mon. & $\frac12$ & $\softO((nk)^{1/3}rT^{2/3})$, stoch. \citep{nie2024ksub} & $\min\{(nkr^2)^{1/3}T^{2/3},\frac{nk^3r^2}{\zeta^2}\}$ & Thm.~\ref{thm:assign-matroid}\\
 & Gen. & $\ge\sqrt2-1$ & $\softO((nk)^{1/3}rT^{2/3})$ at $\frac13$, stoch. \citep{nie2024ksub} & $(nkr^2)^{1/3}T^{2/3}$ & Thm.~\ref{thm:assign-matroid}\\
 & Gen. & $\frac13$ & $\softO((nk)^{1/3}rT^{2/3})$, stoch. \citep{nie2024ksub} & $\min\{(nkr^2)^{1/3}T^{2/3},nkr^2\}$ & Thm.~\ref{thm:assign-matroid}\\
\addlinespace
Downward closed & Gen. & $\zeta b_k$ & -- & $(nkr)^{1/3}T^{2/3}$ & Cor.~\ref{cor:assign-dense}\\
\midrule
Matroid & degree $\le2$ & $\frac12$ & $O(T^{3/4})^\dagger$, adv., noisy \citep{aggarwallu2026diagonal} & $(NL^2)^{1/3}T^{2/3}$ & Thm.~\ref{thm:polynomial}\\
 & degree $\le3$ & $\ge\frac8{17}$ & $O(T^{3/4})^\dagger$, adv., noisy \citep{aggarwallu2026diagonal} & $(NL^2)^{1/3}T^{2/3}$ & Thm.~\ref{thm:polynomial}\\
 & degree $\le m$, $h\ge m$ or known supports & $\ge2\sqrt3-3$ & $O(T^{3/4})^\dagger$, adv., noisy \citep{aggarwaldu2026} & $(W^2nr^2)^{1/3}T^{2/3}$ & Cor.~\ref{cor:interpolated}\\
\midrule
Reserve prices & revenue & $\frac{b+1}{2b+1}$ & -- & $b^{3/4}T^{3/4}$ & Thm.~\ref{thm:reserves}\\
 & revenue & $\frac12$ & $\sqrt{bT\log T}$, adv., exact, main Thm.~3 \citep{nguyen2020}\newline $\softO(b^{3/5}T^{4/5})$, adv., exact \citep{niazadeh2023greedy} & $b^6\log(1+T/b^6)$ & Thm.~\ref{thm:reserves}\\
\addlinespace
Box & Lipschitz, weak DR & $\frac12$ & $\softO(n\bar\Lambda^{2/5}T^{4/5})$, adv., exact \citep{niazadeh2023greedy} & $n\bar\Lambda^{1/4}T^{3/4}$ & Thm.~\ref{thm:dr-box}\\
\bottomrule
\end{tabularx}
\end{table}

\section{Related work}
\label{sec:related}

\paragraph{Combinatorial bandits and approximation regret.}
In linear combinatorial bandits the actions are binary vectors and the loss is linear in the action \citep{cesabianchi2012combinatorial,audibert2014regret}. With linear rewards the best fixed action solves one linear optimization problem over the feasible family, and the feedback models range from full information through semi-bandit to bandit feedback. \citet{kakade2009playing} introduced approximation regret for linear problems whose offline versions only admit approximation algorithms, and they converted such algorithms into online learners. Our rewards are nonlinear, and the learner observes only the value of the played combination, so neither the coordinates of a loss vector nor values at infeasible points are available.

\paragraph{General reductions from offline algorithms.}
For stochastic rewards with noisy observations, \citet[Theorem~5.1]{nie2023framework} obtain $O((\delta^2N\log T)^{1/3}T^{2/3})$ regret in their stated horizon range. Here $N$ bounds the number of value queries and $\delta$ measures sensitivity to errors in their answers. \citet{fourati2024federated} extend this reduction to several cooperating agents and to offline algorithms whose number of queries depends on the requested precision. For one agent their bounds include $\softO(nT^{2/3})$ at $1/2$ for non-monotone submodular rewards without constraints. Under a cardinality constraint they give $\softO((nr^2)^{1/3}T^{2/3})$ at $1-1/e$ for monotone rewards and $\softO((nr^2)^{1/5}T^{4/5})$ at $1/e$ for non-monotone rewards. They also give bounds at $1-1/e$, $1/2$ and $(1-1/e)/2$ for monotone rewards under a knapsack constraint. In our setting a coordinate of the linearization is estimated on its own round, so the reward sequence need not share a fixed mean. For adversarial rewards, \citet{niazadeh2023greedy} use Blackwell approachability to learn the local choices of a greedy algorithm, and the learner observes the exact value of each play. Their estimates of local payoffs already use exploration draws chosen independently of the reward, with signed multipliers. Proposition~\ref{prop:local} estimates their local linearizations one coordinate per round when a response inequality holds at every prefix, and it allows noisy and biased observations. The upper-linearizable framework of \citet{pedramfar2024linearizable} allows the linear term to differ from the gradient. We use the random-action formulation of \citet[Theorem~4.3]{pedramfar2026journal} and adapt their auxiliary online learner \citep[Proposition~4.5]{pedramfar2026journal} to control the hindsight comparator in the bounded joint estimate.

\paragraph{Submodular bandits on sets.}
\citet{streeter2008} study online greedy schedules for monotone submodular functions. \citet{wan2023} give $T^{2/3}$ regret at $1-1/e$ for partition matroids and sequential selection, and \citet{pasteris2024} give a square-root rate for the sum-max subclass. \citet[Theorem~5]{nikolaou2026} give the square-root guarantee in Table~\ref{tab:overview} for normalized monotone rewards, a cardinality budget and exact values. We use their occurrence counts and change the sampling probabilities to control the cost of repeated items. For monotone rewards and general matroids, \citet{wan2026exchange} introduce a balanced exchange rule that permits one feasible query with an exact value, and they report $\softO(n^{1/3}r^{2/3}T^{2/3})$ at $1-1/e$. We combine that rule with the deletion process of \citet{kulik2026spiteful}. The resulting linearization retains a comparator-dependent portion of the reward on supersets, related to the partial monotonicity of \citet{mualem2022partial}. \citet[Corollary~6.6]{aggarwal2026poisson} gives a stochastic bound at $1/e$ for non-monotone rewards using exploration actions that may be one deletion away from independence. Our delayed insertion rule uses independent sets for every observation. In the stochastic unconstrained setting, \citet{zhou2025usmbandit} give problem-dependent guarantees at one half.

\paragraph{Assignments.}
\citet{iwata2016} and \citet{oshima2021} analyze how to choose labels in offline $k$-submodular maximization, and \citet{soma2019} studies online label choices with value-oracle access. \citet{nie2024ksub} apply the reduction of \citet{nie2023framework} to $k$-submodular bandits with stochastic rewards. The categorical extension of \citet{huang2023} and the linearization of \citet{aggarwal2026geometry} give the unrestricted factors used in Section~\ref{sec:assignments}. The online protocol of \citet[Section~4]{aggarwal2026geometry} allows queries after play, and we estimate the same linearization from the reward of the played assignment. The offline matroid algorithm of \citet{wang2026analytic} attains $0.48$ using gradient-dependent allocations. In our online algorithm all labels of an element share a distribution over the element to be removed, so one exchange can estimate a label linearization from a feasible assignment.

\paragraph{Continuous extensions and low-degree rewards.}
\citet{aggarwallu2026feasible} obtain a factor near $0.4013$ with feasible gradients for continuous non-monotone objectives. Their Corollary~5.9 also gives $T^{4/5}$ regret with one played continuous value under their regularity assumptions. A point of a matroid polytope can generate dependent sets when its coordinates are sampled independently. Access to a continuous extension therefore does not by itself give an algorithm whose plays are independent sets. \citet{aggarwaldu2026,aggarwallu2026diagonal} give stronger factors with queries on the cube. Section~\ref{sec:polynomial} uses their inequalities with feasible estimates of coefficients or derivatives and randomized swap rounding \citep{chekuri2010dependent}.

\paragraph{Reserve prices and boxes.}
For a single item, \citet[Theorem~3 of the main paper]{nguyen2020} reports $O(\sqrt{bT\log T})$ one-half regret with $b$ bidders and exact revenue. Theorem~4 in the supplementary material of the same paper states a bound with a different dependence on $b$. \citet[Corollaries~2 and~4]{niazadeh2023greedy} give $\softO(b^{3/5}T^{4/5})$ for continuous reserves and $T^{4/5}$ dependence for continuous boxes, using the offline box analysis of \citet{niazadeh2020continuous}. Their reserve linearization mixes the zero vector with independent reserves, and Lemma~\ref{lem:reserve-comparison} refines it by fixing the reserve of one bidder in both parts of the mixture. Treating all price vectors of a geometric grid as arms gives polylogarithmic regret for fixed $b$ at a smaller factor, at the cost of up to $O((1+\log T)^b)$ arms. Theorem~\ref{thm:reserves} keeps one logarithm in $T$ with polynomial dependence on $b$.

\paragraph{Analysis tools, smaller factors and other benchmarks.}
Our analysis uses square-root regularization \citep{zimmert2021tsallis} and second-order bounds for importance-weighted estimates \citep{cesabianchi2007second}. It relies on observations in $[0,1]$, whose second moment is at most their mean. Under additive noise with a fixed positive variance this bound fails for actions with reward near zero, and the cancellation in Theorem~\ref{thm:main} would need a different argument. Regret at a factor below the best achievable one can be much smaller. For $K$ explicit arms, \citet[Theorem~3.1]{auer2002} imply a bound of order $K\log K/(1-\beta)$ at every factor $\beta<1$ under bounded rewards. A combinatorial problem has exponentially many actions, even under a single partition constraint, so a bound that grows with the number of actions is not useful there. The constants in our bounds depend instead on the dimension, mass and coefficient bound of a linearization. Finally, the robust greedy benchmark of \citet{tajdini2024} is not a fixed fraction of the best action, so their guarantees are not directly comparable with ours.

\section{Problem setup and background}
\label{sec:setup}

This section states the online problem, recalls the combinatorial notions that the later sections use, and recalls the online-learning tools on which the algorithm of Section~\ref{sec:framework} is built.

\subsection{The online problem and approximation regret}
\label{subsec:setting}

Let $\calX$ be a finite family of feasible actions, such as the sets or assignments allowed by a constraint. An oblivious adversary fixes reward functions $f_1,\ldots,f_T$ before play, without seeing the learner's random choices. The rewards may be defined on a larger domain than $\calX$, and they satisfy $0\le f_t(S)\le1$ for every $S\in\calX$. On round $t$ the learner plays $S_t\in\calX$ and receives one observation $Y_t\in[0,1]$. It observes nothing about the other actions. Write $\mathscr G_t$ for the information available just before $Y_t$ is revealed. It contains the earlier rounds and all random choices of the learner on round $t$, including the played action $S_t$, the branch of the algorithm and any sampling coefficient. Conditioning on the reward is for the analysis only, and the learner observes only $Y_t$. If the adversary chooses $f_t$ from the past, $\mathscr G_t$ also contains this choice, which need not be revealed to the learner. The observation satisfies
\begin{equation}
 \bigl|\E[Y_t\mid\mathscr G_t]-f_t(S_t)\bigr|\le b_t,
 \qquad C_T=\sum_{t=1}^Tb_t ,
 \label{eq:noise}
\end{equation}
where each $b_t\ge0$ is a deterministic bound valid for every action. With $b_t=0$ the observation is any conditionally unbiased noisy value in $[0,1]$. A Bernoulli variable with mean $f_t(S_t)$ is an example. Exact values are the special case $Y_t=f_t(S_t)$. A positive $b_t$ allows a systematic error, for instance from corrupted observations, and $C_T$ is its total size.

Even for a known reward, finding the best feasible action is NP-hard for most of the problems below. We therefore measure the learner against a fraction of the best fixed action. For a factor $\alpha\in(0,1]$, the expected $\alpha$-regret is
\begin{equation}
 \reg_\alpha(T)=\alpha\max_{O\in\calX}\sum_{t=1}^Tf_t(O)
       -\E\sum_{t=1}^Tf_t(S_t).
 \label{eq:regret}
\end{equation}
The expectation is over the learner's random choices and the observation noise, and the fixed action $O$ is called a comparator. For a nonempty subset $\mathcal O$ of the feasible actions we write $M_T(\mathcal O)=\max_{O\in\mathcal O}\sum_{t=1}^Tf_t(O)$ and $\reg_\alpha(T;\mathcal O)=\alpha M_T(\mathcal O)-\E\sum_{t=1}^Tf_t(S_t)$, and we omit $\mathcal O$ when it equals $\calX$. Since the rewards are nonnegative, $\reg_\beta(T)\le\reg_\alpha(T)$ whenever $\beta\le\alpha$. Every bound below may be replaced by the trivial bound $\reg_\alpha(T)\le T$. Section~\ref{sec:applications} also treats two problems with continuous actions, where the maximum in~\eqref{eq:regret} becomes a supremum.

\subsection{Submodular functions and the multilinear extension}
\label{subsec:set-functions}

Most actions in this paper are subsets of a ground set $V$ with $n$ elements. For a set $S\subseteq V$ and an element $i$ write $S+i=S\cup\{i\}$ and $S-i=S\setminus\{i\}$. The marginal value of $i$ at $S$ is $f(S+i)-f(S)$. A set function $f:2^V\to\R_{\ge0}$ is submodular if the marginal value of an element never increases when the set to which it is added grows, that is,
\begin{equation}
 f(S+i)-f(S)\ge f(S'+i)-f(S')\qquad\text{whenever }S\subseteq S'\text{ and }i\notin S' .
 \label{eq:submodular}
\end{equation}
It is monotone if $f(S)\le f(S')$ for $S\subseteq S'$. A coverage function is a standard example of both properties. Each item covers a subset of a universe, and $f(S)$ is the size of the union of the subsets covered by $S$. A submodular function that is not monotone arises when every item also has a cost. For example, $f(S)$ may be the coverage of $S$ minus the total cost of its items, shifted by a constant so that it stays nonnegative. We say that rewards are general when they are nonnegative and submodular but need not be monotone.

Many approximation algorithms for set functions work with a continuous extension. For $z\in[0,1]^V$ let $R_z$ be the random set that contains each element $i$ independently with probability $z_i$. The multilinear extension of $f$ is
\begin{equation}
 F(z)=\E f(R_z) .
 \label{eq:multilinear}
\end{equation}
It agrees with $f$ at indicator vectors, since $F(\one_S)=f(S)$. The function $F$ is affine in each coordinate when the other coordinates are fixed. Its derivative in coordinate $i$ is therefore the difference between the values at $z_i=1$ and $z_i=0$, which gives
\begin{equation}
 \partial_iF(z)=\E\bigl[f(R+i)-f(R)\bigr] ,
 \label{eq:multilinear-derivative}
\end{equation}
where $R$ is drawn as $R_z$ with element $i$ left out. The derivative is thus an average marginal value over random sets.

Several proofs compare the reward of a random set with the reward of a fixed set $O$. When the random set contains the elements of $O$ often and other elements rarely, the following inequality applies, even when the membership events are dependent.

\begin{lemma}[{\citet[Lemma~2.3]{kulik2026spiteful}}]
\label{lem:random-set}
Let $f$ be nonnegative and submodular, and let $O$ be a set. If a random set $R$ contains each element of $O$ with probability at least $p$ and each element outside $O$ with probability at most $q$, then $\E f(R)\ge(p-q)f(O)$. The membership events may be dependent.
\end{lemma}

\subsection{Cardinality, matroid and knapsack constraints}
\label{subsec:constraints}

A family $\calI$ of subsets of $V$ is downward closed if every subset of a member of $\calI$ is again a member. The feasible families and support constraints in Sections~\ref{sec:sets}--\ref{sec:polynomial} are downward closed. The simplest is a cardinality constraint, under which $\calI$ consists of all sets with at most $r$ elements.

A matroid $\calM=(V,\calI)$ is a nonempty downward-closed family $\calI$ with the following augmentation property. If $A,B\in\calI$ and $|A|<|B|$, then some element $e\in B\setminus A$ satisfies $A+e\in\calI$. The members of $\calI$ are called independent sets, and the other subsets of $V$ are dependent. The augmentation property implies that all maximal independent sets have the same size. These sets are the bases, and their common size $r$ is the rank of the matroid. Two standard examples are the uniform matroid, which is the cardinality constraint above, and the partition matroid. In a partition matroid the ground set is split into groups, and a set is independent if it contains at most a given number of elements of each group. A circuit is a minimal dependent set. Every proper subset of a circuit $D$ is independent, so an independent set contains at most $|D|-1$ elements of $D$. A loop is an element that forms a circuit by itself. It belongs to no independent set, and we delete loops throughout. If $A$ is a base, $i\in A$ and $j\notin A$, the set $A-i+j$ is a base exactly when it is independent. We call such a replacement an exchange.

Two polytopes describe a matroid by its indicator vectors. The independence polytope is the convex hull of $\{\one_S:S\in\calI\}$, and the base polytope is the convex hull of the indicators of the bases. Every point of the independence polytope has coordinate sum at most $r$, and every point of the base polytope has coordinate sum exactly $r$. A point of these polytopes can be rounded to a random independent set, or to a random base, whose inclusion probabilities equal its coordinates \citep{chekuri2010dependent}. Independent inclusion with marginals $z$, as in the sample $R_z$ of~\eqref{eq:multilinear}, can produce a set outside the matroid. Rounding preserves the marginals and always returns an independent set.

A knapsack constraint gives each element $e$ a cost $c_e>0$ and admits the sets whose total cost is at most a budget. It is downward closed but in general not a matroid. Section~\ref{sec:sets} also treats intersections of several matroids and other downward-closed families through random supports.

\subsection{Online linear optimization with estimated gains}
\label{subsec:oco}

The algorithm of Section~\ref{sec:framework} reduces the combinatorial problem to an online problem over a convex set. We recall the two standard ingredients of that online problem, following \citet{hazan2016introduction} and \citet{lattimore2020bandit}.

In online linear optimization, a learner chooses on each round $t$ a point $x_t$ of a compact convex set $\calK\subseteq\R^d$, and then a gain vector $g_t\in\R^d$ is revealed. The regret against a fixed point $u\in\calK$ is
\begin{equation}
 \sum_{t=1}^T\ip{u-x_t}{g_t} .
 \label{eq:olo-regret}
\end{equation}
Section~\ref{sec:framework} bounds the approximation regret of the combinatorial learner by a sum of this form, so a learner with small regret for linear gains can be used.

Mirror descent chooses the next point by trading progress along the gain against the distance from the current point. The distance is measured by the Bregman divergence of a differentiable convex function $\Psi$, called the regularizer:
\begin{equation}
 D_\Psi(y,x)=\Psi(y)-\Psi(x)-\ip{\nabla\Psi(x)}{y-x},\qquad
 x_{t+1}\in\argmin_{y\in\calK}\bigl\{D_\Psi(y,x_t)-\eta_t\ip{g_t}{y}\bigr\} ,
 \label{eq:mirror-descent}
\end{equation}
where $\eta_t>0$ is the step size. The divergence is nonnegative because $\Psi$ is convex. For $\Psi(x)=\|x\|_2^2/2$ it equals $\|y-x\|_2^2/2$, and the update is a gradient step followed by a Euclidean projection onto $\calK$. In this Euclidean case, with a constant step size $\eta$ and a set of diameter $D$, the standard analysis gives
\begin{equation}
 \sum_{t=1}^T\ip{u-x_t}{g_t}\le\frac{D^2}{2\eta}+\frac\eta2\sum_{t=1}^T\|g_t\|_2^2 .
 \label{eq:olo-euclid}
\end{equation}
The first term pays for the distance from the starting point to $u$, and the second pays for the size of the gains. Other regularizers change the weights in the second term. The order-$1/2$ Tsallis regularizer $\Psi(x)=-2\sum_j\sqrt{x_j}$ of \citet{zimmert2021tsallis} weights the square of coordinate $j$ by $x_j^{3/2}$, which is small when $x_j$ is small (Lemma~\ref{lem:mirror} in Appendix~\ref{app:main}).

In a bandit problem the gain vector is never observed directly. Suppose that a coordinate of $g_t$ is the mean of a coefficient $a$ times the value of a feasible action $P$, and that the learner plays $P$ with probability $\gamma$ and otherwise plays its own action. Using $aY/\gamma$ on the probe round and zero otherwise gives an estimate whose mean is the coordinate, because the probability $\gamma$ cancels. The price is a larger second moment, of order $1/\gamma$, which enters the second term of~\eqref{eq:olo-euclid}. Relative to always playing the action, the expected loss from probing with probability $\gamma$ is at most $\gamma$ per round, since both rewards lie in $[0,1]$. Balancing the term $\eta T/\gamma$, the exploration cost $\gamma T$ and the term $1/\eta$ gives regret of order $T^{2/3}$, which is the rate of~\eqref{eq:intro-rate}. Section~\ref{sec:framework} shows that the reward earned on probe rounds pays for the second term of the mirror-descent bound.

\section{The framework: feasible linearizations}
\label{sec:framework}

As in the introduction, the learner keeps the parameter $x$ of a randomized approximation algorithm in a convex set, updates it by online convex optimization, and on each round plays a feasible action drawn from a distribution determined by $x$. This section states the condition on the algorithm's analysis that makes this possible and gives the algorithm and its regret bound. It then extends the algorithm to estimates of many coordinates from one play. Tools for building feasible linearizations from existing analyses are introduced in the later sections where they are first used.

\subsection{Feasible linearizations and estimable coordinates}
\label{subsec:comparison}

Many approximation algorithms are analyzed by bounding the shortfall of a randomized action, relative to $\alpha$ times an arbitrary fixed solution, by a linear expression in that solution. \citet{pedramfar2024linearizable} call functions that admit such a bound upper-linearizable. A feasible linearization is such a bound, stated for a random action, whose linear term can be estimated from the value of a single feasible action. For an integer $d\ge1$ and a vector $x\in\R^d$ we write $\|x\|_1=\sum_j|x_j|$.

\begin{definition}[Feasible linearization]
\label{def:comparison}
Fix a class of rewards, a nonempty family $\mathcal O\subseteq\calX$ of comparators, equal to $\calX$ unless stated otherwise, $\alpha\in(0,1]$, $C\ge1$ and integers $1\le m\le d$. A feasible linearization with factor $\alpha$ and parameters $(C,d,m)$ consists of the following objects.
\begin{enumerate}[label=(F\arabic*)]
\item A compact convex set $\calK\subseteq[0,1]^d$ with $\|x\|_1\le m$ for every $x\in\calK$.

\item For each $x\in\calK$, a probability distribution of an action $A(x)\in\calX$ that does not depend on the reward. We call $A(x)$ the action at $x$, since it is what the randomized algorithm outputs, and we write $H_f(x)=\E f(A(x))$ for its expected reward.

\item For each $O\in\mathcal O$, a point $u(O)\in\calK$, called the representative of $O$.
\item For each reward $f$ and $x\in\calK$, a vector $v_f(x)\in\R^d$, called the field, such that every $O\in\mathcal O$ satisfies
\begin{equation}
 \alpha f(O)-H_f(x)\le\ip{u(O)-x}{v_f(x)} .
 \label{eq:comparison}
\end{equation}
\item For each $x\in\calK$ and each coordinate $j\in[d]$, a joint distribution of a scalar $a_j$ and an action $P_j\in\calX$ that does not depend on the reward, with $|a_j|\le C$ and
\begin{equation}
 v_{f,j}(x)=\E[a_jf(P_j)]\quad\text{for every reward }f .
 \label{eq:representation}
\end{equation}
\end{enumerate}
\end{definition}

The point $x$ in item (F1) is the parameter of the randomized algorithm, and item (F2) turns it into a feasible action. The representative $u(O)$ in item (F3) places every comparator in the same domain, usually as its indicator vector. Item (F4) is the approximation guarantee in linear form. If the right side of~\eqref{eq:comparison} were nonpositive for every comparator, the action $A(x)$ would already be an $\alpha$-approximation. The field $v_f(x)$ measures how far the current parameter is from this situation. Item (F5) says that each coordinate of the field is the expectation of a bounded coefficient, possibly negative, times the value of a feasible action. We call $P_j$ a probe. The action $A(x)$ and the probes must both be feasible, and the sampling laws are shared by the entire reward class.

The classical bandit with $n$ arms shows the objects in the simplest case.

\begin{example}[One arm per round]
\label{ex:single}
Let $\calX=\{\{1\},\ldots,\{n\}\}$, so that the learner chooses one of $n$ arms, and write $f(j)$ for $f(\{j\})$. Take $\calK$ to be the probability simplex in $\R^n$, let $A(x)$ be an arm drawn from $x$, and represent arm $o$ by the unit vector $u(\{o\})=\mathbf e_o$. With the field $v_{f,j}(x)=f(j)$ we have $H_f(x)=\sum_jx_jf(j)=\ip{x}{v_f(x)}$. Hence
\[
 f(o)-H_f(x)=\ip{\mathbf e_o-x}{v_f(x)} ,
\]
which is~\eqref{eq:comparison} with $\alpha=1$ and equality. The probe for coordinate $j$ is the arm $P_j=\{j\}$ with coefficient $a_j=1$, so the parameters are $(C,d,m)=(1,n,1)$.
\end{example}

The same construction applies to any finite family, with one coordinate for every feasible action, but its dimension $|\calX|$ can grow exponentially with the size of the ground set. Sections~\ref{sec:sets}--\ref{sec:applications} give explicit bounds on the dimension, the mass and the coefficient bound of each linearization, and they specify how to sample the action and the probes. For matroid covers and interpolation these bounds also depend on the cover size $J$ and on the interpolation bound $W$, respectively.

The parameter $x$ may hold the inclusion probabilities of items, a point of a matroid polytope, or the label probabilities of each element, and the field is typically a combination of marginal values. Coefficients of both signs are allowed. A difference $f(P)-f(P')$ of two feasible values, for instance, is estimated by playing $P$ or $P'$ with probability $1/2$ each and using the coefficient $2$ or $-2$, respectively. Items (F1)--(F4) are thus the random-action form of the upper-linearizable condition of \citet{pedramfar2024linearizable}. The requirement~\eqref{eq:representation} restricts its linear term to what one observation of a feasible action can reveal. Our bounds count observations and assume that the samplers and the convex updates can be computed, which depends on how the feasible family is represented.

The next proposition tells, for a finite feasible family, whether a single coordinate of a proposed field can be represented as in~\eqref{eq:representation}, and what the smallest coefficient bound is. Fix $x$ and a coordinate, and regard the coordinate as a scalar function $L(f)$ of the reward $f$ in a class $\calF$.

\begin{proposition}[Estimable coordinates]
\label{prop:observability}
Let $\calX$ be finite, let $\calF$ contain the zero function, and let $L(0)=0$. Consider estimates that play one feasible action, chosen without knowledge of the reward, and use its single observation. There is one such estimate that is unbiased for every $f\in\calF$ and every observation law with values in $[0,1]$ and conditional mean $f(P)$ if and only if there are coefficients $c_S$ independent of $f$ with
\[
 L(f)=\sum_{S\in\calX}c_Sf(S)\qquad(f\in\calF).
\]
Among representations $L(f)=\E[af(P)]$ with a multiplier $|a|\le C$, the smallest possible $C$ equals the minimum of $\sum_S|c_S|$ over such coefficient vectors.
\end{proposition}

The proof is in Appendix~\ref{app:observability}. Necessity tests an unbiased estimate on Bernoulli observations, under which every estimate is affine in the reward of the played action. Sufficiency samples each action $S$ with probability proportional to $|c_S|$.

Only the pairing in~\eqref{eq:comparison} needs to be recovered. Adding to a field a vector that is orthogonal to every difference of two points of $\calK$ leaves the pairing unchanged. For instance, on a domain of constant coordinate sum, adding the same constant to every coordinate changes nothing. One may therefore first choose a convenient representative of the field and then test its coordinates. A uniform coordinate error of at most $\varepsilon_t$ increases the right side of~\eqref{eq:comparison} by at most $2m\varepsilon_t$, since $\|u(O)-x\|_1\le2m$.

Many continuous approximation algorithms use the derivatives~\eqref{eq:multilinear-derivative} of the multilinear extension as the field. Each derivative averages marginal values $f(R+i)-f(R)$ over random sets $R$ with independent inclusions. When the feasible family is a matroid, the sets $R$ and $R+i$ can be dependent. The next example shows that the derivative can then carry information that no feasible value reveals.

\begin{example}
\label{ex:circuit}
Let $\calX$ be the independent sets of a matroid that contains a circuit $D$ of size $c\ge2$. Consider the two rewards
\[
 f(S)=\frac{|S\cap D|}c,\qquad g(S)=\frac{\min\{|S\cap D|,c-1\}}c .
\]
Both are nonnegative, monotone and submodular, since their increments in $|S\cap D|$ are nonincreasing. They agree on every independent set, because an independent set contains at most $c-1$ elements of $D$. Their difference is $f(S)-g(S)=\ind\{D\subseteq S\}/c$, whose multilinear extension is $\prod_{j\in D}z_j/c$. Hence, for every $i\in D$,
\[
 \partial_iF(z)-\partial_iG(z)=\frac1c\prod_{j\in D\setminus\{i\}}z_j ,
\]
which equals $1/c$ at the point $z=\one_{D\setminus\{i\}}$. This point is the indicator of an independent set, since every proper subset of a circuit is independent. Every feasible action has the same value under $f$ and $g$, so no feasible play can tell the two derivatives apart. In the language of Proposition~\ref{prop:observability}, applied to the class $\{0,f,g\}$, the coordinate $\partial_iF(z)$ is not a fixed combination of feasible values, because any such combination takes the same value at $f$ and $g$. Adding to the field a vector orthogonal to every difference of two points of $\calK$ does not help either. The fields of $f$ and $g$ at $z$ differ by $\mathbf e_i/c$, because every other coordinate of the difference contains the factor $z_i=0$. For the independent comparator $\{i\}$ the two pairings therefore differ by $\ip{\mathbf e_i-z}{\mathbf e_i}/c=1/c$.
\end{example}

\citet[Lemma~2]{zhang2019responsive} showed that, for some matroids, no rounding rule independent of the reward reproduces every value of the multilinear extension with independent sets. Example~\ref{ex:circuit} concerns derivatives instead of values. Two rewards that agree on every independent set have different derivatives at the same feasible point, so even an unbiased estimate of the derivative from feasible plays is impossible.

\subsection{The algorithm and its regret}
\label{subsec:main-theorem}

Algorithm~1 below keeps a parameter $x_t\in\calK$. On each round it either plays the action $A(x_t)$ or, with a small probability $\gamma_t$, plays a probe. On a probe round the update uses $g_t=aY_t/\gamma_t$, where $a$ is the coefficient of the probe, and on a round without a probe it uses $g_t=0$. Averaged over the two branches and the probe, $g_t$ has mean $v_{f_t}(x_t)$ when the observations are unbiased, and this estimate drives a mirror-descent update of the parameter.

A probe can be drawn in two ways. The coordinate form chooses one coordinate at random and uses its sampler from item (F5) of Definition~\ref{def:comparison}. The joint form applies when one play estimates the whole field at once. It uses a joint distribution of a vector $a$ and a feasible action $P$, chosen before observing the reward, with
\begin{equation}
 v_f(x)=\E[a f(P)],\qquad
 \|a\|_2\le B,\qquad
 \E|\ip{a}{u(O)-x}|\le L\quad(O\in\mathcal O).
 \label{eq:joint-estimate}
\end{equation}
Here $B$ and $L$ are uniform bounds, $D$ bounds the Euclidean diameter of $\calK$, and we take $BD\ge1$. One can always set $L=BD$. A smaller bound on $L$ improves the cost of bias.

Both forms allow a deterministic nonnegative error $e_t$ added to the right side of~\eqref{eq:comparison}. The action and the field can then vary with the round, provided the domain and the representatives stay fixed. Write $E_T=\sum_{t=1}^T e_t$. Exact linearizations have $E_T=0$.

For the coordinate form, the update uses the shifted order-$1/2$ Tsallis regularizer \citep{zimmert2021tsallis}
\begin{equation}
 \Psi(x)=-2\sum_{j=1}^d\sqrt{x_j+\chi},\qquad \chi=\frac md.
 \label{eq:regularizer}
\end{equation}
For $z_j=x_j+\chi$, let
\begin{equation}
 \pi_j(x)=\frac{z_j^{3/4}}{(2m)^{3/4}d^{1/4}},
 \qquad
 p_j(x)=\pi_j(x)+\frac{1-\sum_{i=1}^d\pi_i(x)}d .
 \label{eq:coordinate-law}
\end{equation}
The shift $\chi$ keeps the curvature of $\Psi$ bounded near the boundary of $\calK$, and the law $p$ probes coordinates with large $x_j$ more often. Since $\sum_jz_j\le2m$, H\"older's inequality gives $\sum_jz_j^{3/4}\le d^{1/4}(2m)^{3/4}$. Thus $p$ is a probability vector with $p_j\ge\pi_j\ge1/(2d)$. To draw a probe in this case, choose $J$ from $p(x)$ and sample $(a_J,P_J)$ for that coordinate. Use the vector $a=a_J\mathbf e_J/p_J(x)$ and the action $P=P_J$, where $\mathbf e_J$ is the $J$th unit vector. This gives $\E[a f(P)]=v_f(x)$.

The exponent $3/4$ in~\eqref{eq:coordinate-law} keeps the second-order cost of the update small. On a probe of coordinate $j$ this cost is proportional to $z_j^{3/2}/p_j^2$. If $D_0$ is the largest of these ratios, then $p_j\ge z_j^{3/4}/\sqrt{D_0}$ for every $j$, and summing over $j$ gives $D_0\ge(\sum_jz_j^{3/4})^2$. Equality holds when $p_j$ is proportional to $z_j^{3/4}$. The law~\eqref{eq:coordinate-law} replaces the sum by its upper bound $d^{1/4}(2m)^{3/4}$ and spreads the remaining probability uniformly.

Algorithm~1 updates $x$ by the mirror-descent step~\eqref{eq:mirror-descent} with the Bregman divergence $D_\Psi$. The following choices specify the regularizer, the step size, the complexity term $A_{\rm c}$ and the bias coefficient $\Lambda$ for each sampler.
\begin{equation}
 \begin{array}{lcccc}
  \toprule
  \text{Sampler} & \Psi(x) & \eta_t & A_{\rm c} & \Lambda\\
  \midrule
  \text{Coordinate} & \text{as in \eqref{eq:regularizer}} &
    \gamma_t^2/(4C^2m^{3/2}\sqrt d)& C^2dm^2&3Cm\\
  \text{Joint, \eqref{eq:joint-estimate}} & \|x\|_2^2/2 &
    \gamma_t^2/B^2 & B^2D^2 & L+1\\
  \bottomrule
 \end{array}
 \label{eq:main-parameters}
\end{equation}

\begin{center}
\begin{minipage}{0.94\linewidth}
\hrule\smallskip
\textbf{Algorithm~1. One feasible observation per round}
\smallskip\hrule\smallskip
Choose $x_1\in\calK$ and put $U_0=0$. On round $t$ use
\begin{equation}
 \gamma_t=\min\left\{\frac12,\frac32\left(\frac{A_{\rm c}}{1+U_{t-1}}\right)^{1/3}\right\}.
 \label{eq:reward-schedule}
\end{equation}
\begin{enumerate}[label=(\alph*)]
\item With probability $1-\gamma_t$, play the action $A(x_t)$, observe $Y_t$ and set $g_t=0$.
\item On the complementary event, draw $(a,P)$ using the chosen sampler at $x_t$, play $P$, observe $Y_t$ and set $g_t=aY_t/\gamma_t$.
\item In either case put $U_t=U_{t-1}+Y_t$ and update
\[
 x_{t+1}\in\argmin_{y\in\calK}
 \bigl\{D_\Psi(y,x_t)-\eta_t\ip{g_t}{y}\bigr\}.
\]
\end{enumerate}
\smallskip\hrule
\end{minipage}
\end{center}

A round with zero observation leaves the exploration probability unchanged. When rewards accumulate, the learner can afford to probe less often. The next theorem quantifies this dependence using the true expected reward $R_T=\E\sum_{t=1}^Tf_t(S_t)$.

\begin{theorem}[Regret from a feasible linearization]
\label{thm:main}
Suppose that the reward class satisfies items (F1)--(F4) of Definition~\ref{def:comparison} with factor $\alpha$, up to the allowed errors $e_t$. For the coordinate sampler assume item (F5). For the joint sampler assume a joint law of $(a,P)$ that does not depend on the reward and satisfies~\eqref{eq:joint-estimate}. Run Algorithm~1 with the chosen sampler, and let $A_{\rm c}$ and $\Lambda$ be given by the corresponding row of~\eqref{eq:main-parameters}. Under~\eqref{eq:noise}, one run satisfies the following bounds for every deterministic horizon $T\ge1$. Here and in Corollary~\ref{cor:slack}, regret is measured against the comparator family $\mathcal O$ of the linearization, and $\reg_\kappa(T)$ stands for $\reg_\kappa(T;\mathcal O)$.
\begin{align}
 \reg_\alpha(T)
 &\le 20A_{\rm c}+\frac{20}3 A_{\rm c}^{1/3}(R_T+C_T)^{2/3}
        +\Lambda C_T+E_T,\label{eq:main-reward}\\
 \reg_\alpha(T)
 &\le 7A_{\rm c}^{1/3}T^{2/3}+\Lambda C_T+E_T .
 \label{eq:main-endpoint}
\end{align}
If instead $\gamma_t=\gamma\in(0,1/2]$ throughout, then
\begin{align}
 \reg_\beta(T)&\le\frac{5A_{\rm c}}{\gamma^2}+\Lambda C_T+E_T
       &&(0<\beta\le(1-\gamma)\alpha),\label{eq:main-strict}\\
 \reg_\alpha(T)&\le\gamma T+\frac{5A_{\rm c}}{\gamma^2}+\Lambda C_T+E_T .
 \label{eq:main-endpoint-gamma}
\end{align}
\end{theorem}

The proof is in Appendix~\ref{app:main}. For the coordinate sampler, the table~\eqref{eq:main-parameters} gives $A_{\rm c}=C^2dm^2$ and $\Lambda=3Cm$. The bound~\eqref{eq:main-endpoint} then reads
\begin{equation}
 \reg_\alpha(T)\le7(C^2dm^2)^{1/3}T^{2/3}+3CmC_T+E_T .
 \label{eq:main-checklist}
\end{equation}
To apply the theorem to a new problem, it therefore suffices to exhibit the objects (F1)--(F5) of Definition~\ref{def:comparison} and to read off $(C,d,m)$. In Example~\ref{ex:single} this gives $\reg_1(T)\le7n^{1/3}T^{2/3}+3C_T$. Sections~\ref{sec:sets}--\ref{sec:applications} carry out these steps for each problem in Tables~\ref{tab:overview} and~\ref{tab:overview-2}.

The proof rests on a cancellation between the cost of a probe and its reward. Let $\E_t$ condition on the past and on the current reward, before the learner's draw on round $t$. Let $H_t$ and $Q_t$ be the expected rewards of the action and of the probe, and let $H_t^Y$ and $Q_t^Y$ be the corresponding expected observations. The play has expected reward $r_t=(1-\gamma_t)H_t+\gamma_tQ_t$. Put $\mu_t=\E_tg_t$ and $s_t=\gamma_t/(1-\gamma_t)$, and fix a comparator $O$ with $u=u(O)$. The gap to the comparator splits as
\[
 \alpha f_t(O)-r_t=\bigl(\alpha f_t(O)-H_t\bigr)+\gamma_t\bigl(H_t-Q_t\bigr) .
\]
The linearization bounds the first part by $\ip{u-x_t}{v_{f_t}(x_t)}+e_t$, and the field differs from $\mu_t$ only through the observation bias. The second part is the loss from probing. The observations have mean $\E_tY_t=(1-\gamma_t)H_t^Y+\gamma_tQ_t^Y$, so $\E_tY_t-Q_t^Y=(1-\gamma_t)(H_t^Y-Q_t^Y)$. Multiplying by $s_t$ gives $\gamma_t(H_t^Y-Q_t^Y)=s_t\E_tY_t-s_tQ_t^Y$. Up to bias terms, the two parts are therefore at most
\begin{equation}
 \ip{u-x_t}{\mu_t}+e_t\qquad\text{and}\qquad s_t\E_tY_t-s_tQ_t^Y .
 \label{eq:cancel-parts}
\end{equation}
The update controls the sum of the pairings. Appendix~\ref{app:main} shows that
\begin{equation}
 \E\sum_{t=1}^T\ip{u-x_t}{\mu_t}\le\frac{24}5A_{\rm c}\,\E[\gamma_T^{-2}]+\E\sum_{t=1}^T\gamma_tQ_t^Y .
 \label{eq:cancel-update}
\end{equation}
The last sum is the second-order cost of the update. On a probe the estimate is $aY_t/\gamma_t$, so this cost is proportional to $Y_t^2/\gamma_t^2\le Y_t/\gamma_t^2$, and a probe occurs with probability $\gamma_t$. Since $s_t\ge\gamma_t$ and $Q_t^Y\ge0$, the term $-s_tQ_t^Y$ in~\eqref{eq:cancel-parts} absorbs $\gamma_tQ_t^Y$ in~\eqref{eq:cancel-update}. Summing over the rounds leaves
\[
 \reg_\alpha(T)\le\frac{24}5A_{\rm c}\,\E[\gamma_T^{-2}]+\E\sum_{t=1}^Ts_tY_t+\Lambda C_T+E_T .
\]
Under~\eqref{eq:reward-schedule}, $s_t\le3A_{\rm c}^{1/3}(1+U_{t-1})^{-1/3}$. Comparing $\sum_ts_tY_t$ with $\int_0^{U_T}v^{-1/3}\dd v$ bounds it by $\frac92A_{\rm c}^{1/3}U_T^{2/3}$. The first term is at most a constant times $A_{\rm c}+A_{\rm c}^{1/3}U_T^{2/3}$. Jensen's inequality and $\E U_T\le R_T+C_T$ then give~\eqref{eq:main-reward}, and the bound $U_T\le T$ gives~\eqref{eq:main-endpoint}.

The proof also applies when the adversary chooses $f_t$ from the past, before the learner's random draw on round $t$. In that case the coordinate guarantee holds against the benchmark $\max_O\E\sum_tf_t(O)$, and the guarantee for the joint sampler of~\eqref{eq:joint-estimate} against $\E\max_O\sum_tf_t(O)$. Appendix~\ref{app:main-proof} uses a second Euclidean update to control the maximum inside the expectation for the joint sampler of~\eqref{eq:joint-estimate}. The reweighted sampler of Theorem~\ref{thm:vector} gives the guarantee for a comparator fixed before play. For an oblivious adversary both equal the comparator in~\eqref{eq:regret}.

A useful extension is to replace $\alpha f_t(O)$ throughout the linearization by any prescribed benchmark $B_t(O)\in[0,1]$ fixed before the current draw. In Theorem~\ref{thm:main} use the sum of these benchmarks for the comparator term at the endpoint, and the sum of $(\beta/\alpha)B_t(O)$ for a smaller target. The proof uses only the linearization and the bounds $0\le B_t(O)\le1$. This permits a single benchmark to account for more than one property of a reward.

The reward-dependent bound~\eqref{eq:main-reward} also gives guarantees at every factor $\beta<\alpha$ from the same run. The definition~\eqref{eq:regret} gives $\reg_\beta(T)=\frac\beta\alpha\reg_\alpha(T)-(1-\frac\beta\alpha)R_T$. Lowering the target thus subtracts a multiple of the learner's reward, and this subtraction outweighs the growth of~\eqref{eq:main-reward} in $R_T$.

\begin{corollary}[Smaller factors]
\label{cor:slack}
Under the hypotheses of Theorem~\ref{thm:main}, use~\eqref{eq:reward-schedule}. For every $0<\beta<\alpha$ put $g=1-\beta/\alpha$. Simultaneously for all such $\beta$ and all $T$,
\begin{equation}
 \reg_\beta(T)\le\frac\beta\alpha\min\left\{
      7A_{\rm c}^{1/3}T^{2/3},\
      \frac{44A_{\rm c}}{g^2}\right\}+\Lambda C_T+E_T .
 \label{eq:slack-min}
\end{equation}
If the target factor is given in advance, the constant choice $\gamma=\min\{1/2,g\}$ also gives
\begin{equation}
 \reg_\beta(T)\le20A_{\rm c}/g^2+\Lambda C_T+E_T .
 \label{eq:slack-uniform}
\end{equation}
\end{corollary}

\begin{proof}
We first write $\reg_\beta(T)$ in terms of $\reg_\alpha(T)$, using the notation $A=A_{\rm c}$, $M_T=M_T(\mathcal O)$ and $R_T=\E\sum_tf_t(S_t)$, and $q=\beta/\alpha=1-g$. The definition~\eqref{eq:regret} gives $\reg_\kappa(T)=\kappa M_T-R_T$ for every factor $\kappa$. Using $q\alpha=\beta$ and $q+g=1$,
\begin{equation}
 q\,\reg_\alpha(T)-gR_T=q\alpha M_T-qR_T-gR_T=\beta M_T-R_T=\reg_\beta(T) .
 \label{eq:slack-identity}
\end{equation}

\emph{First term of~\eqref{eq:slack-min}.} The reward $R_T$ is nonnegative, so~\eqref{eq:slack-identity} gives $\reg_\beta(T)\le q\,\reg_\alpha(T)$. Inserting~\eqref{eq:main-endpoint} and using $q\le1$ in front of the bias and error terms gives
\[
 \reg_\beta(T)\le7qA^{1/3}T^{2/3}+\Lambda C_T+E_T .
\]

\emph{Second term of~\eqref{eq:slack-min}.} Here we keep the term $-gR_T$ in~\eqref{eq:slack-identity}, because it cancels the growth of~\eqref{eq:main-reward} in $R_T$. Put $y=R_T+C_T$, so that $-gR_T=-gy+gC_T$. Inserting~\eqref{eq:main-reward} into~\eqref{eq:slack-identity} gives
\begin{equation}
 \reg_\beta(T)\le20qA+\frac{20}3qA^{1/3}y^{2/3}-gy+(q\Lambda+g)C_T+qE_T .
 \label{eq:slack-step}
\end{equation}
In the bias term, $\Lambda\ge1$ and $q+g=1$ give $q\Lambda+g\le q\Lambda+g\Lambda=\Lambda$, and in the error term $qE_T\le E_T$.

It remains to bound the middle terms of~\eqref{eq:slack-step} uniformly in $y\ge0$. Put $c=\frac{20}3qA^{1/3}$ and $h(y)=cy^{2/3}-gy$. The function $h$ is continuous on $[0,\infty)$, it equals zero at $y=0$, and it tends to $-\infty$ as $y\to\infty$. For $y>0$ its derivative is
\[
 h'(y)=\frac23cy^{-1/3}-g ,
\]
which is positive for small $y$, negative for large $y$, and vanishes only at $y_*=(2c/(3g))^3$. Hence $h$ attains its maximum at $y_*$, where
\[
 h(y_*)=c\Bigl(\frac{2c}{3g}\Bigr)^2-g\Bigl(\frac{2c}{3g}\Bigr)^3=\frac{4c^3}{9g^2}-\frac{8c^3}{27g^2}=\frac{4c^3}{27g^2} .
\]
Since $c=\frac{20}3qA^{1/3}$ gives $c^3=\frac{8000}{27}q^3A$, we have $h(y_*)=\frac{32000}{729}\cdot\frac{q^3A}{g^2}$, and the first three terms of~\eqref{eq:slack-step} are at most
\[
 20qA+\frac{32000}{729}\cdot\frac{q^3A}{g^2}=\frac{qA}{g^2}\Bigl(20g^2+\frac{32000}{729}q^2\Bigr) .
\]
The number $32000/729$ is about $43.9$, so the bracket is at most $44(g^2+q^2)$. Since $g$ and $q$ are nonnegative with $g+q=1$, we have $g^2+q^2\le(g+q)^2=1$. The first three terms are therefore at most $44qA/g^2$, which proves the second term of~\eqref{eq:slack-min}.

\emph{The constant schedule.} Suppose finally that $\gamma_t=\gamma=\min\{1/2,g\}$. Then $\gamma\le g$, so $\beta=(1-g)\alpha\le(1-\gamma)\alpha$ and~\eqref{eq:main-strict} applies, while $\gamma\ge g/2$ because either $\gamma=g$ or $\gamma=1/2\ge g/2$. Hence $5A/\gamma^2\le20A/g^2$, and~\eqref{eq:main-strict} gives~\eqref{eq:slack-uniform}.
\end{proof}

Corollary~\ref{cor:slack} applies to every linearization in this paper whose factor strictly exceeds the target. For a fixed linearization the regret at the target is then at most $44(\beta/\alpha)A_{\rm c}/g^2+\Lambda C_T+E_T$, which does not depend on $T$ when the bias and the errors have bounded sums. For instance, the classical cardinality factors lie below the linearization factors for a finite budget (Theorem~\ref{thm:cardinality}, part~2), and the factor $1/e$ on matroids lies below $\alpha_*$ (Theorem~\ref{thm:delayed}). Likewise, the two knapsack targets lie below the factors of their covers (Theorem~\ref{thm:knapsack}), and the factor $1/2$ for reserve prices lies below $(b+1)/(2b+1)$ (Theorem~\ref{thm:reserves}). For a finite family, the bound of \citet[Theorem~3.1]{auer2002} for adversarial bandits also gives regret independent of $T$ at every factor below one, by treating each action as an arm, but it grows with the number of actions. In~\eqref{eq:slack-min} the term $A_{\rm c}$ takes the place of the number of actions.

The same run also gives sample bounds for stationary rewards. Let $f_t=\mu$ for all $t$, with $b_t=e_t=0$, and put $M=\max_{O\in\mathcal O}\mu(O)$. After $T$ rounds of Algorithm~1, return $\widehat S=S_J$ for an index $J$ drawn uniformly from $[T]$ independently of the run. Averaging over the index gives $\E\mu(\widehat S)=T^{-1}\sum_t\E\mu(S_t)$. For every factor $\kappa$ the comparator term of the regret is $\kappa TM$, so
\begin{equation}
 \E\mu(\widehat S)=\kappa M-\frac{\reg_\kappa(T)}T .
 \label{eq:stochastic-mean}
\end{equation}
At $\kappa=\alpha$, the bound~\eqref{eq:main-endpoint} makes the subtracted term at most $7(A_{\rm c}/T)^{1/3}$. Hence $\E\mu(\widehat S)\ge\alpha M-\eps$ once $T\ge343A_{\rm c}/\eps^3$. At a factor $\beta<\alpha$, the second term of~\eqref{eq:slack-min} with $g=(\alpha-\beta)/\alpha$ makes the subtracted term at most $44A_{\rm c}\beta\alpha/((\alpha-\beta)^2T)$. Hence $\E\mu(\widehat S)\ge\beta M-\eps$ once $T\ge44A_{\rm c}\beta\alpha/((\alpha-\beta)^2\eps)$.

\subsection{Many coordinates from one play}
\label{subsec:joint}

The same analysis extends to joint estimates with unbounded coefficients. A rare sequence of sampled items, for example, may receive a large coefficient because its contribution is divided by its sampling probability. We can give such sequences more probability before making the observation. The relevant measure of their size depends on the curvature of the update.

Assume $\calK$ contains a point with all coordinates positive, after deleting coordinates that vanish identically. At each positive $x\in\calK$ let a reference law $\mathbb Q_x$ on random draws specify a feasible action $P$ and a vector $a$. Both are chosen without the current reward. Suppose that $v_f(x)=\E_{\mathbb Q_x}[a f(P)]$ and that for some $\tau,V>0$ and $L\ge0$,
\begin{equation}
 \begin{aligned}
 W_x(a)&=\sum_{j=1}^d(x_j^{3/2}+\tau x_j)a_j^2,\qquad
 U(x)=\E_{\mathbb Q_x}W_x(a)\le V,\qquad \tau V\ge1,\\
 \E_{\mathbb Q_x}|\ip{a}{u(O)-x}|&\le L \qquad(O\in\mathcal O).
 \end{aligned}
 \label{eq:vector-moment}
\end{equation}
We assume access to $U(x)$ and to the following law on the same draws. When $U(x)>0$ let
\begin{equation}
 \dd\mathbb Q'_x=\frac{1+W_x(a)/U(x)}{2}\dd\mathbb Q_x,\qquad
 a'=\frac{2a}{1+W_x(a)/U(x)}.
 \label{eq:vector-tilt}
\end{equation}
If $U(x)=0$, take $\mathbb Q'_x=\mathbb Q_x$ and $a'=0$, since positivity of $x$ then forces $a=0$ almost surely. The law is a mixture of the reference law and a law proportional to $W_x(a)$. Its implementation depends on the application.

Use the unshifted square-root regularizer with minimum zero, let $\mathcal R$ bound its range, and choose $A_{\rm c}\ge\max\{1,\mathcal R V\}$. Use the probabilities of Algorithm~1 for the action and the probe, probing according to~\eqref{eq:vector-tilt} with $g_t=a'Y_t/\gamma_t$. On rounds without a probe keep $g_t=0$. Compute the decision by the cumulative update
\begin{equation}
 \begin{aligned}
 R(x)&=2\left(\max_{y\in\calK}\sum_j\sqrt{y_j}-\sum_j\sqrt{x_j}\right),\qquad
 \eta_t=\frac{\gamma_t^2}{2V},\\
 x_t&\in\argmax_{x\in\calK}
 \left\{\left\langle x,\sum_{s<t}g_s\right\rangle-\frac{R(x)}{\eta_t}\right\}.
 \end{aligned}
 \label{eq:vector-ftrl}
\end{equation}
This update uses the range of $R$, which stays bounded even when a coordinate approaches zero and the corresponding gradient diverges.

\begin{theorem}[Joint estimates]
\label{thm:vector}
Assume~\eqref{eq:comparison} with errors $e_t$ and~\eqref{eq:vector-moment} at all positive decisions. The rule~\eqref{eq:vector-tilt}--\eqref{eq:vector-ftrl} keeps the decisions positive. It satisfies Theorem~\ref{thm:main} and Corollary~\ref{cor:slack} with the stated $A_{\rm c}$ and $\Lambda=L+1$, for a comparator fixed before play. The same bounds apply with any benchmark $B_t(O)\in[0,1]$ as described after Theorem~\ref{thm:main}.
\end{theorem}

For every draw we have $a'\dd\mathbb Q'_x=a\dd\mathbb Q_x$ and
\[
 W_x(a')=\frac{4W_x(a)}{(1+W_x(a)/U(x))^2}\le U(x)\qquad(U(x)>0),
\]
by $(1+v)^2\ge4v$ for $v\ge0$. Thus one weighted second moment under the reference law bounds the weighted quadratic form $W_x(a')$ on every draw under the new law, before the division by the exploration probability, and the mean is unchanged. The proof of Theorem~\ref{thm:vector} uses the probe law only through three properties: the mean $v_f(x)$, the directional bound $L$, and the bound $W_x(a')\le V$ on every draw. A mixture of laws of the form~\eqref{eq:vector-tilt}, each computed after a first random choice with its own normalizer in place of $U(x)$, has these properties whenever every component does, and it can replace~\eqref{eq:vector-tilt}. The terms $x_j^{3/2}$ control the second-order cost, and $\tau x_j$ keeps the size of each update small. Appendix~\ref{app:vector} proves both statements and the regret bound.

\section{Submodular rewards on sets}
\label{sec:sets}

This section applies the framework to general and monotone submodular rewards under the constraints of Section~\ref{subsec:constraints}. The constraints differ in how freely an item can be added to a play, and this decides how the field is estimated. Without a constraint, any item can be added to a play, and one product sample estimates all coordinates of the field (Section~\ref{subsec:unconstrained}). Under a cardinality budget, the same holds before the budget is used up, and the field is estimated from item counts in a random sequence (Section~\ref{subsec:cardinality}). Under a matroid constraint, adding an item may require removing another, and the linearization follows an exchange process that moves between bases (Section~\ref{subsec:matroid}). Delaying some insertions of this process raises the factor for general rewards (Section~\ref{subsec:delayed}). General downward-closed families are reduced to the unconstrained case by a random feasible support (Section~\ref{subsec:downward}), and knapsacks are reduced to matroids by covers (Section~\ref{subsec:knapsack}). Table~\ref{tab:sets-roadmap} lists the objects of Definition~\ref{def:comparison} used for each constraint. The regret bounds then follow from Theorem~\ref{thm:main}, or from Theorem~\ref{thm:vector} when one play estimates all coordinates.

\begin{table}[t]
\centering
\caption{The feasible linearizations of Section~\ref{sec:sets}. The parameter is the point $x\in\calK$ of item (F1), and the action $A(x)$ is that of item (F2). The probe column gives, by its equation number, the sampler of Section~\ref{sec:framework} that each linearization uses: one coordinate per probe~\eqref{eq:coordinate-law}, a bounded joint estimate~\eqref{eq:joint-estimate}, or a reweighted joint estimate~\eqref{eq:vector-tilt}. The factor column gives the factor of the linearization.}
\label{tab:sets-roadmap}
\footnotesize
\setlength{\tabcolsep}{3.5pt}
\renewcommand{\arraystretch}{1.25}
\begin{tabularx}{\linewidth}{@{}l >{\raggedright\arraybackslash}X >{\raggedright\arraybackslash}X >{\raggedright\arraybackslash}X l l@{}}
\toprule
Constraint & Parameter & Action $A(x)$ & Probe & Factor & Result\\
\midrule
None & $x\in[0,1]^n$, $p_i=\frac14+\frac{x_i}2$ & independent sample with probabilities $p$ & \eqref{eq:joint-estimate}: reweighted independent sample & $\frac12$ & Thm.~\ref{thm:unconstrained}\\
Cardinality & item distribution, $p_j\le1/r$ & distinct items of $r$ draws & \eqref{eq:vector-tilt}: distinct items of at most $r$ draws & $a_r$, $a_r^+$ & Thm.~\ref{thm:cardinality}\\
Matroid & point of the base polytope & base after an exchange process & \eqref{eq:coordinate-law}: $R$ or $R+j$ inside an exchanged base & $\frac1e$, $1-\frac1e$ & Thm.~\ref{thm:matroid}\\
Matroid & point of the base polytope & mixture of $B_1$, $T_X$ and $A_L$ in~\eqref{eq:delayed-mixture} & \eqref{eq:coordinate-law}: subsets of exchanged bases & $\alpha_*$ & Thm.~\ref{thm:delayed}\\
Downward closed & $x\in\calK_r$ & independent sample inside a random support $R$ & \eqref{eq:joint-estimate}: unconstrained probe inside $R$ & $\frac\zeta2$ & Cor.~\ref{cor:downward}\\
Matroid cover, knapsack & one block per covering matroid & action in one covering matroid & \eqref{eq:coordinate-law}: probe in one covering matroid & $\xi\alpha_*$, $\xi(1-\frac1e)$ & Thm.~\ref{thm:knapsack}\\
\bottomrule
\end{tabularx}
\end{table}

Throughout this section $n=|V|$, and $1\le r\le n$ is a cardinality budget or a matroid rank. Rewards are nonnegative and submodular on all subsets and bounded by one on feasible sets.

The cardinality and matroid linearizations retain part of the reward of a comparator $O$ even when the algorithm adds unwanted items to it. To state this, write
\begin{equation}
 L_f(O)=\min_{O\subseteq S\subseteq V} f(S).
 \label{eq:set-floor}
\end{equation}
The minimum runs over all supersets in the ground set, feasible or not, and the learner never evaluates it. Thus $0\le L_f(O)\le f(O)$, with equality on the right for monotone rewards. A uniform lower bound $L_f(O)\ge\lambda f(O)$ for all $O$, with $\lambda\in[0,1]$, is the partial monotonicity condition of \citet{mualem2022partial}. Our bounds use the actual value $L_{f_t}(O)$ for each round and comparator, and the learner need not know a common $\lambda$.

\subsection{No constraint: one product sample for all coordinates}
\label{subsec:unconstrained}

We start without a constraint, so that every subset of $V$ is feasible. For general rewards the randomized double-greedy linearization gives the factor $1/2$ \citep{buchbinder2015tight,roughgarden2018}, and the bandit reduction of \citet[Corollary~3]{niazadeh2023greedy} attains $O(nT^{2/3})$ regret at this factor. We write the linearization in continuous form, so that one product sample estimates the marginal values of all items at once. This lowers the dimension cost from $n$ to $n^{2/3}$.

For a finite ground set $E$ and a parameter $x\in[0,1]^E$, the algorithm includes item $i$ with probability $p_i$, where $p=\one/4+x/2$. The paths $s\mapsto sp$ and $s\mapsto\one-s(\one-p)$, for $s\in[0,1]$, run from the empty set and from the full set to the same product distribution $p$. Define the field
\begin{equation}
 v_i(x)=\frac12\int_0^1
 \bigl[(1-p_i)\partial_iF(sp)+p_i\partial_iF(\one-s(\one-p))\bigr]\dd s .
 \label{eq:half-field}
\end{equation}
The action at $x$ plays the random set that contains each item $i$ independently with probability $p_i$. Its expected reward is $F(p)$. The next lemma states the linearization and the joint estimate of the field.

\begin{lemma}[Unconstrained linearization]
\label{lem:half-joint}
For every $x\in[0,1]^E$ and every $O\subseteq E$,
\begin{equation}
 \tfrac12 f(O)+\tfrac14f(\varnothing)+\tfrac14f(E)\le F(p)+\ip{\one_O-x}{v(x)} .
 \label{eq:half-residual}
\end{equation}
There are a random set $S\subseteq E$ and a random vector $b'\in\R^E$, with a joint law that does not depend on $f$, such that $\E[b'f(S)]=v(x)$, $\|b'\|_2\le\sqrt{12|E|}$ and $\E|b'_i|\le1$ for every $i$.
\end{lemma}

Appendix~\ref{app:unconstrained} proves the lemma. The linearization follows the double-greedy argument along the two paths, and the estimate reweights a product sample so that items with inclusion probabilities near zero or one do not inflate its norm.

The left side of~\eqref{eq:half-residual} with $E=V$ defines the benchmark
\[
 B^{\rm free}_f(O)=\tfrac12 f(O)+\tfrac14f(\varnothing)+\tfrac14f(V) ,
\]
which lies in $[0,1]$ because its coefficients add up to one. It is at least $\frac12f(O)$, and the next theorem bounds the regret against it.

\begin{theorem}[No constraint]
\label{thm:unconstrained}
For nonnegative submodular rewards without constraints, Algorithm~1 with the joint sampler of Lemma~\ref{lem:half-joint} on $\calK=[0,1]^n$ satisfies
\[
 \max_{O\subseteq V}\sum_{t=1}^TB^{\rm free}_{f_t}(O)-\E\sum_{t=1}^Tf_t(S_t)\le17n^{2/3}T^{2/3}+(n+1)C_T .
\]
In particular, $\reg_{1/2}(T)\le17n^{2/3}T^{2/3}+(n+1)C_T$.
\end{theorem}

The proof in Appendix~\ref{app:unconstrained} computes the parameters $B=\sqrt{12n}$, $D=\sqrt n$ and $L=n$ in~\eqref{eq:joint-estimate}.

\subsection{Cardinality constraints: counts in random sequences}
\label{subsec:cardinality}

We now impose the cardinality constraint $|S|\le r$. The action plays the distinct items of $r$ independent draws from a distribution $p$ over the items, so it never uses more than $r$ items. A sequence of fewer than $r$ draws leaves room for one more item, so the gain of adding an item to such a sequence can be estimated by a fair choice between the two feasible sets, with coefficients $2$ and $-2$. Following \citet{nikolaou2026}, the linear term of the linearization is estimated from the number of times each item occurs in a random sequence of at most $r$ draws. We reweight these sequences towards those with large counts. This bounds the weighted quadratic form of every draw, as Theorem~\ref{thm:vector} requires.

Let $2\le r\le n$. Add $r$ dummy items whose presence leaves the reward unchanged, and put $N=n+r$. Pad each comparator by dummies to size $r$ and delete dummies before play. If all rewards are monotone, use $N=n$ and extend every comparator to size $r$ by a fixed choice of real items. This can only increase its reward. In that case $r=n$ is solved by playing $V$, so assume $r<N$. Define
\begin{equation}
 \mathcal P_r=\Bigl\{p\in[0,1/r]^N:\sum_jp_j=1\Bigr\},\quad
 \rho=1-\frac1r,\quad a_r=\rho^{r-1},\quad a_r^+=1-\rho^r .
 \label{eq:card-factors}
\end{equation}
For $p\in\mathcal P_r$, write $B_m$ for the set of distinct items in $m$ independent draws from $p$, with $B_0=\varnothing$. Write $F_m(p)=\E f(B_m)$ and differentiate its homogeneous polynomial extension to $\R^N$, given by summing $f(\{j_1,\ldots,j_m\})\prod_{i=1}^mp_{j_i}$ over ordered sequences. The potential and the comparator value are
\begin{equation}
 \begin{aligned}
 G_f(p)&=\sum_{m=1}^r\frac{\rho^{r-m}}m F_m(p),\\
 B_f(O)&=a_rf(O)+(a_r^+-a_r)L_f(O)+\rho^r f(\varnothing).
 \end{aligned}
 \label{eq:card-potential}
\end{equation}
Since $a_r\le a_r^+$ and $a_r^++\rho^r=1$, every $B_f(O)$ lies in $[0,1]$.

The following linearization adapts the potential argument of \citet{nikolaou2026}. The cap on $p$ controls the damage from items outside $O$.

\begin{lemma}[Cardinality linearization]
\label{lem:card-comparison}
For every $p\in\mathcal P_r$ and comparator $O$ of size $r$, put $u_O=\one_O/r$. Then
\begin{equation}
 B_f(O)-F_r(p)\le\ip{u_O-p}{\nabla G_f(p)}.
 \label{eq:card-comparison}
\end{equation}
\end{lemma}

The proof in Appendix~\ref{app:cardinality} bounds $\E f(B_{m-1}\cup O)$ by applying Lemma~\ref{lem:random-set} to $S\mapsto f(S\cup O)-L_f(O)$. This keeps both terms involving $O$ in~\eqref{eq:card-potential}.

For a probe, start with a reference law $P$ on ordered sequences. Draw a length $m$ from $[r]$ with probability $q_m=m^{-1/2}/\sum_{\ell=1}^r\ell^{-1/2}$, then draw its entries independently from a positive $p\in\mathcal P_r$. If item $j$ occurs $C_j$ times, let
\begin{equation}
 a_j=\frac{\rho^{r-m}C_j}{mq_mp_j},\qquad
 W(a)=\sum_j(p_j^{3/2}+p_j/\sqrt N)a_j^2,\qquad U(p)=\E_P W(a).
 \label{eq:card-estimator}
\end{equation}
This is the weighting of Theorem~\ref{thm:vector} with $\tau=1/\sqrt N$. The term $p_j^{3/2}$ controls the second-order cost of the update. The term $p_j/\sqrt N$ controls the effect of a very rare item on a single update. Applying~\eqref{eq:vector-tilt} to the sequence law gives
\begin{equation}
 P'=P\,\frac{1+W(a)/U(p)}{2},\qquad a'=\frac{2a}{1+W(a)/U(p)}.
 \label{eq:count-tilt}
\end{equation}

Lemma~\ref{lem:card-estimator} in Appendix~\ref{app:cardinality} shows three properties of this law. It can be sampled by fixing at most two positions of a sequence and drawing the other positions independently. It keeps the mean, so that $\E_{P'}[a'f(B_m)]=\nabla G_f(p)$. It bounds the weighted quadratic form of every draw by $W(a')\le U(p)\le16r\sqrt N$.

Put $A=r(N-r)$, and use the exploration schedule~\eqref{eq:reward-schedule} with $A_{\rm c}=32A$. With probability $1-\gamma_t$ the learner plays $B_r$ and sets $g_t=0$, and otherwise it plays a probe drawn from~\eqref{eq:count-tilt} and sets $g_t=a'Y_t/\gamma_t$. The cumulative update~\eqref{eq:vector-ftrl} uses the unshifted square-root regularizer
\begin{equation}
 \begin{aligned}
 R(p)&=2\Bigl(\sqrt N-\sum_j\sqrt{p_j}\Bigr),\qquad
 \eta_t=\frac{\gamma_t^2}{32r\sqrt N},\\
 p_t&=\argmax_{p\in\mathcal P_r}
       \left\{\Bigl\langle p,\sum_{s<t}g_s\Bigr\rangle-\frac{R(p)}{\eta_t}\right\}.
 \end{aligned}
 \label{eq:count-ftrl}
\end{equation}
The first decision is uniform, and the square-root term keeps every later decision positive. The improvement in the dimension factor comes from the range $2(\sqrt N-\sqrt r)$ of $R$.
Appendix~\ref{app:cardinality} shows that this update reduces to a scalar bisection.

The coefficient of $f(O)$ in the benchmark~\eqref{eq:card-potential} is $a_r$ for general rewards and $a_r^+$ for monotone rewards. These are the factors of the linearization for a finite budget $r$. Both exceed the classical factors $1/e$ and $1-1/e$, which are their limits as $r\to\infty$. The theorem below states a bound at the benchmark with slack $g$ in its first part. Its second part uses this slack to reach the classical factors with a bound that does not grow with $T$.

\begin{theorem}[Cardinality constraints]
\label{thm:cardinality}
Let $M_T=\max_{|O|\le r}\sum_{t=1}^TB_{f_t}(O)$, where the sets $O$ in this maximum are unpadded, and put $A=r(N-r)$.
\begin{enumerate}
\item For every $T$ and $0\le g<1$, with $A/g^2=+\infty$ at $g=0$, the same run of~\eqref{eq:count-ftrl} satisfies
\begin{equation}
 (1-g)M_T-\E\sum_{t=1}^T f_t(S_t)
 \le O\!\left(\min\left\{A^{1/3}T^{2/3},\,A/g^2\right\}+rC_T\right).
 \label{eq:card-endpoint}
\end{equation}
In particular, the endpoint rate holds at $a_r$ for general rewards and at $a_r^+$ for monotone rewards.
\item For $2\le r\le n$, the padded and the monotone algorithms respectively satisfy
\begin{align*}
 \reg_{1/e}(T)&\le O\!\left(\min\{(nr)^{1/3}T^{2/3},\,nr^3\}+rC_T\right),\\
 \reg_{1-1/e}(T)&\le O\!\left(\min\{(r(n-r))^{1/3}T^{2/3},\,(n-r)r^3\}+rC_T\right).
\end{align*}
\end{enumerate}
\end{theorem}

Both parts are proved in Appendix~\ref{app:cardinality}. Part~1 follows by checking the parameters of Theorem~\ref{thm:vector}. Its left side is a regret with slack $g$. When $g>0$, the target is a $(1-g)$ fraction of the benchmark, and the bound $A/g^2$ does not depend on $T$. This is the mechanism of Corollary~\ref{cor:slack}. Part~2 follows from part~1, because the finite-budget factors exceed the classical factors by a relative gap of order $1/r$, namely $a_r-1/e\ge1/(2er)$ and $a_r^+-(1-1/e)\ge1/(4er)$.

The two terms in part~2 cross when $T$ is of order $r^4(N-r)$. Both hold for the same run, with the same exploration probabilities. For $2\le r<n$, \citet[Theorem~5]{nikolaou2026} give $O(r\sqrt{nT\log(n/r)})$ for normalized monotone rewards with exact observations. The bound of part~2 at $1-1/e$ is never larger, up to a constant, and it allows noisy observations. To see this, note that the smaller of two positive numbers is at most their weighted geometric mean with weights $3/4$ and $1/4$. For the two terms of part~2 this mean is a constant times $r\sqrt{(n-r)T}$, and $n-r\le n\log(n/r)$. The ratio $(n-r)/(n\log(n/r))$ tends to zero as $n/r$ grows. When $r/n\ge1-1/e$, a uniform $r$-set already suffices at $1-1/e$, by Lemma~\ref{lem:random-set} with comparator $V$. The larger benchmark of part~1 remains available in this range.

\subsection{Matroid constraints: exchange processes}
\label{subsec:matroid}

The continuous greedy algorithm for matroids \citep{calinescu2011maximizing} raises a fractional point over a time interval and evaluates derivatives of the multilinear extension at that point. Those derivatives average values of random sets that may be dependent. We replace the fractional point by a random base that changes over time through exchanges. In each exchange an element leaves the base and an element $j$ enters, and the exchanges are chosen so that $j$ enters at a rate proportional to $x_j$. The marginal value of inserting $j$ is then measured on a subset of the current base, and the set after the insertion is again independent. Every marginal sampled by the learner therefore compares two independent sets, and one play observes either of them. Values of dependent unions enter only the proof. The construction has three ingredients: a law of exchanges, a random process that uses it, and the field that the process produces.

Let $\calM=(V,\calI)$ be a matroid of rank $r$, with the notions of Section~\ref{subsec:constraints}. The linearization is stated for bases, and padding with dummy elements makes every independent set part of a base. Delete loops and let $n$ count the remaining elements. Add $r$ dummy elements, and call a set of real and dummy elements independent if its real part is independent in $\calM$ and it has at most $r$ elements in total. The resulting padded matroid on $N=n+r$ elements has rank $r$ and an all-dummy base. The base polytope $P$ is the convex hull of the incidence vectors of padded bases, so each point has coordinate sum $r$. For each original independent set $O$ we fix a padded base $\widehat O$ by adding the first $r-|O|$ dummies in a fixed order. The reward of a padded set is the reward of its real part, so $f(\widehat O)=f(O)$ and $L_f(\widehat O)=L_f(O)$. The representative of $O$ is $u(O)=\one_{\widehat O}\in P$. The vector $\one_O$ would have mass $|O|$, which is less than $r$ when $O$ is not a base, so it does not lie in $P$.

We use the following exchange law. A pair $(i,j)$ is admissible at a base $A$ if $i\in A$ and $A-i+j$ is a base.
\begin{lemma}[{\citet[Theorems~4.2--4.3]{wan2026exchange}}]
\label{lem:balanced}
For a base $A$ and $x\in P$ there is a nonnegative matrix $Q_A^x(i,j)$, indexed by $i\in A$ and ground elements $j$, whose row sums are one and whose column sums are $x_j$, supported on admissible pairs. It can be computed by solving a transportation problem after at most $rN$ independence tests.
\end{lemma}

To estimate any requested coordinate $j$, define a law $\pi_A^x(i\mid j)$ on admissible rows by normalizing column $j$ of $Q_A^x$ if $x_j>0$. When $x_j=0$, put mass one on any admissible row. Such a row exists because every nonloop lies in a base. Indeed, applying Lemma~\ref{lem:balanced} to the indicator of a base containing $j$ gives a column of sum one supported on admissible rows. In both cases
\begin{equation}
 Q_A^x(i,j)=x_j\pi_A^x(i\mid j).
 \label{eq:matroid-column}
\end{equation}
If $j\in A$, row $j$ is the only admissible choice since $A-i+j$ has $r-1$ members when $i\ne j$. In particular $Q_A^x(j,j)=x_j$.

The action combines these exchanges with the deletion rule of \citet{kulik2026spiteful}. Fix $\eps\in(0,1)$ and start at the all-dummy base at time $\eps$, and write $A_s$ for the base at time $s\in[\eps,1]$. Exchanges happen at the events of a Poisson process of rate $r/s$, so that near time $s$ about $r/s$ exchanges occur per unit of time. At each event, given $A_s=A$, draw $(i,j)$ with probability $Q_A^x(i,j)/r$. If $i\ne j$, exchange $i$ for $j$. If $i=j$ is a real element, remove it with probability $s$ and insert an unused dummy, which exists whenever the base contains a real element. A diagonal event at a dummy changes nothing. The action is $A_1$ after deleting the dummies, and simulating the process uses no reward values.

For an admissible pair $(i,j)$ define the insertion marginal and its multiplier by
\begin{equation}
 I_{ij}(s,A)=\E_R[f(R+j)-f(R)],\qquad
 c_j(s,A)=\begin{cases}1,&j\notin A,\\1-s,&j\in A,\end{cases}
 \label{eq:insertion}
\end{equation}
where $R$ independently retains each member of $A-i$ with probability $s$. Both $R$ and $R+j$ are independent sets. For fixed $s,A,x$ and for the whole process, respectively, put
\begin{equation}
 v_j(s,A,x)=c_j(s,A)\sum_{i\in A}\pi_A^x(i\mid j)I_{ij}(s,A),
 \qquad V_f(x)=\int_\eps^1 e^{s-1}\E v(s,A_s,x)\dd s .
 \label{eq:matroid-loss}
\end{equation}
All sums of insertion marginals use only admissible pairs.

The linearization retains the initial value and the lower bound on supersets from~\eqref{eq:set-floor}. Write $a_\eps=(1-\eps)e^{\eps-1}$ and $a_\eps^+=1-e^{\eps-1}$.

\begin{lemma}[Exchange linearization]
\label{lem:matroid-comparison}
For every $x\in P$ and padded base $O$,
\begin{equation}
 \begin{aligned}
 &a_\eps f(O)+(a_\eps^+-a_\eps)L_f(O)+e^{\eps-1}f(\varnothing)\\
 &\hspace{32mm}\le \E f(A_1)+\ip{\one_O-x}{V_f(x)} .
 \end{aligned}
 \label{eq:matroid-comparison}
\end{equation}
Here $L_f(O)$ ignores the dummy elements.
\end{lemma}

Appendix~\ref{app:matroid} proves the lemma. For the potential $\Phi(s)=\E F(s\one_{A_s})$, the row sums in Lemma~\ref{lem:balanced} cancel the derivative due to thinning the base, leaving $\Phi'(s)=\E\ip{x}{v(s,A_s,x)}$. The diagonal deletions ensure that every real element is present after thinning with probability at most $1-e^{-(s-\eps)}$. These two properties give the coefficient of $f(O)$ in~\eqref{eq:matroid-comparison}.

To sample coordinate $j$ of $V_f(x)$, draw an independent time $s$ with density $e^{s-1}/a_\eps^+$, simulate the process up to that time and choose $i$ from $\pi_{A_s}^x(\cdot\mid j)$. Draw $R$ as in~\eqref{eq:insertion}. Play $R+j$ or $R$ with equal probability, using coefficient $2a_\eps^+c_j(s,A_s)$ or its negative, respectively. Conditional on $s,A_s,i$, the expected signed reward equals $a_\eps^+c_j(s,A_s)I_{ij}(s,A_s)$. Averaging over the row and time gives $V_{f,j}(x)$ even when $x_j=0$.

Taking the limiting coefficients in~\eqref{eq:matroid-comparison} defines the following benchmark, for each comparator $O$,
\begin{equation}
 B^{\rm mat}_f(O)=e^{-1} f(O)+(1-2/e)L_f(O)+e^{-1} f(\varnothing).
 \label{eq:matroid-payoff}
\end{equation}
The benchmark is at least $f(O)/e$ for every reward, and at least $(1-1/e)f(O)$ for monotone rewards, since then $L_f=f$. The next theorem bounds the regret against it.

\begin{theorem}[Matroid constraints]
\label{thm:matroid}
For a rank-$r$ matroid, use Algorithm~1 with the coordinate sampler above and $\eps_t=(t+1)^{-2}$. Then
\[
 \max_{O\in\calI}\sum_{t=1}^TB^{\rm mat}_{f_t}(O)-\E\sum_{t=1}^Tf_t(S_t)
 \le7(4Nr^2)^{1/3}T^{2/3}+6rC_T+1 .
\]
Every play is independent and at most $2r\log(t+1)$ exchanges are simulated in expectation on round $t$. The same bound holds for $\reg_{1/e}(T)$ in general and $\reg_{1-1/e}(T)$ under monotonicity.
\end{theorem}

The proof is in Appendix~\ref{app:matroid}.

When $L_f(O)\ge\lambda f(O)$, the factor is at least $(1-\lambda)/e+\lambda(1-1/e)$. This is the interpolation studied offline by \citet{mualem2022partial} for measured continuous greedy. The benchmark~\eqref{eq:matroid-payoff} also allows the retained fraction to vary with $t$ and $O$. For monotone rewards the bound is explicit, of order $(nr^2)^{1/3}T^{2/3}$, and it allows noisy observations, whereas the bound of \citet{wan2026exchange} assumes exact values.

\subsection{General rewards on matroids: delayed exchanges}
\label{subsec:delayed}

For general rewards the factor $1/e$ of Theorem~\ref{thm:matroid} can be raised. In the exchange analysis above, the loss for a non-monotone reward is controlled by the probability that an element outside the comparator is present. We reduce this probability by delaying the insertion of the elements of a random base $X$. The delay costs a term in $f(O\cap X)$, which two further linearizations on $X$ pay for using only independent sets. This adapts the continuous argument of \citet{aggarwallu2026feasible}, whose gradients at feasible points may involve values on dependent sets, as in Example~\ref{ex:circuit}.

Use the padded matroid, the base polytope $P$ and the dimension $N$
defined above. For a delay time $s\in[0.39,0.44]$
define
\begin{equation}
 \begin{gathered}
 \mu=e^{s-1}-e^{-1},\qquad \ell=\mu/3,\qquad b=2\mu/3,\qquad
 \theta=(2-s)e^{s-1}-e^{-1},\\
 M_0=1-e^{-1}+\ell,\qquad
 Z_0=1+3\mu/2,\qquad
 \alpha(s)=\theta/Z_0 .
 \end{gathered}
 \label{eq:delayed-constants}
\end{equation}

At $x\in P$ start a discrete chain at the all-dummy base $A_0$. At
each of $L$ steps draw $(i,j)$ with probability $Q_A^x(i,j)/r$ from
the current base $A$ and move to $A-i+j$. Let $X=A_J$, where $J$
is uniform on $\{0,\ldots,L-1\}$ independently of the chain. For a
padded comparator $O$ the calculation uses the three quantities
\[
 I=\E f(O\cap X),\qquad U=\E f(O\cup X),\qquad C_X=\E f(X).
\]
The union in $U$ can be dependent, but it appears only in the analysis.

Conditional on $X$, and with fresh randomness, obtain $T_X$ by retaining each real member $j$ of
$X$ independently with probability $1/(2-x_j)$. Also run the exchange
process of Lemma~\ref{lem:matroid-comparison} from its all-dummy base at time
$\eps$, again with fresh randomness. Before time $s$, when a proposed insertion is a real element of
$X$, remove the marked row element and fill its place with the first available
dummy. One exists after the removal, since at most $r-1$ positions are
occupied. This rule is applied before the diagonal rule. All other events follow the original law. Denote this base
at time $t$ by $B_t$.

The action chooses among $B_1,T_X,A_L$ with probabilities proportional
to
\begin{equation}
 1,\qquad\tfrac32\mu,\qquad \ell r/L,
 \qquad\text{with sum}\quad Z=Z_0+\ell r/L .
 \label{eq:delayed-mixture}
\end{equation}
The next lemma states the linearization for this mixture. Like Lemma~\ref{lem:matroid-comparison}, it retains part of the reward on supersets of $O$.

\begin{lemma}[Delayed exchange linearization]
\label{lem:delayed}
Suppose $0<\eps<s$ and the integer $L\ge1$ satisfies
$\eps+2r/L<\theta$. The mixture~\eqref{eq:delayed-mixture} has a field
$v_f$ with representation~\eqref{eq:representation} and parameters
$(2,N,r)$ on $P$. For every padded base $O$, with $u=\one_O$,
\begin{equation}
 \begin{aligned}
 Z\bigl(H_f(x)+\ip{u-x}{v_f(x)}\bigr)
 &\ge (\theta-\eps-2r/L)f(O)\\
 &\quad +(M_0-\theta)L_f(O)+e^{s-1}f(\varnothing).
 \end{aligned}
 \label{eq:delayed-retained}
\end{equation}
The coefficient $M_0-\theta$ is nonnegative, and $\theta/Z_0-(\theta-\eps-2r/L)/Z\le\eps+3r/L$.
\end{lemma}

The proof is in Appendix~\ref{app:delayed}.

The proof combines three bounds. The drift of the discrete chain bounds $I+U$, and deletions from $X$ bound $I+C_X$. Multiplying these bounds by $\ell$ and $b=2\ell$ cancels $C_X$ and leaves $\mu I+\ell U$. The delayed process is compared with $O\setminus X$ before time $s$ and with $O$ afterwards, which costs $\mu I$, and this cost cancels against the first two bounds. The delay ensures that every element outside $O$ is omitted from the remaining random sets with total mass at least $\theta-\eps-2r/L$, and Lemma~\ref{lem:random-set} turns this into the coefficient of $f(O)$. The appendix also gives the sampling law for every coordinate of the field.

We choose the delay that maximizes $\alpha(s)$ on the stated interval. Define $s_*$ by
\begin{equation}
 (e-3/2)(1-s_*)+\tfrac32(1-e^{s_*})=0,\qquad
 \alpha_*=\alpha(s_*).
 \label{eq:delay-opt}
\end{equation}
The left side is strictly decreasing, with opposite signs at $0.39$
and $0.44$, and has the sign of $\alpha'(s)$ when evaluated at
a variable delay $s$. Indeed, differentiating
$((2-s)e^s-1)/(e+\frac32(e^s-1))$ gives this expression multiplied by
$e^s/(e+\frac32(e^s-1))^2$, so $s_*$ is the unique maximizer, and numerically
\[
 s_*=0.3980404496\ldots,\qquad
 \alpha_*=0.40130636687\ldots .
\]
For example, the root lies between $0.39804044969083$ and
$0.39804044969085$. These bounds and the displayed decimals follow by
substitution, bounding $e^z$ on $[0,1]$ by its degree-$16$ Taylor
polynomial from below and adding $18/(17\cdot17!)$ from above.
For comparison, $s=199/500$ gives
$\alpha(s)=0.40130636651\ldots$.

At $s=s_*$ the nonnegative terms on the right of~\eqref{eq:delayed-retained} define the benchmark
\begin{equation}
 B^{\rm del}_f(O)=\frac{\theta f(O)+(M_0-\theta)L_f(O)+e^{s_*-1}f(\varnothing)}{Z_0} .
 \label{eq:delayed-benchmark}
\end{equation}
Its coefficients are nonnegative and add up to $M_0+e^{s_*-1}=1+\frac43\mu\le Z_0$, so $B^{\rm del}_f(O)\in[0,1]$. It is at least $\alpha_*f(O)$, and it is larger when supersets of $O$ keep value or when $f(\varnothing)>0$. The error terms $\eps$ and $r/L$ in Lemma~\ref{lem:delayed} can be made summable over the rounds while the domain and the representatives stay fixed. This gives the first two parts of the next theorem. Its third part uses a coarser precision, which lowers the cost of each round.

\begin{theorem}[Delayed exchanges]
\label{thm:delayed}
On every rank-$r$ matroid, for nonnegative submodular rewards and feedback satisfying~\eqref{eq:noise}, the following hold, and every play is an independent set. Parts~1 and~2 hold for the same run of one algorithm.
\begin{enumerate}
\item Against the benchmark~\eqref{eq:delayed-benchmark},
\[
 \max_{O\in\calI}\sum_{t=1}^TB^{\rm del}_{f_t}(O)-\E\sum_{t=1}^Tf_t(S_t)\le7(4Nr^2)^{1/3}T^{2/3}+6rC_T+\tfrac12 .
\]
The same bound holds for $\reg_{\alpha_*}(T)$.
\item Simultaneously for all $0<\beta<\alpha_*$ and all $T$,
\begin{equation}
 \reg_\beta(T)\le\min\Bigl\{7(4Nr^2)^{1/3}T^{2/3},\ \frac{176Nr^2}{g^2}\Bigr\}+6rC_T+\tfrac12,\qquad g=1-\frac\beta{\alpha_*} .
 \label{eq:delayed-slack}
\end{equation}
In particular, $\reg_{1/e}(T)\le\min\{7(8nr^2)^{1/3}T^{2/3},\,5.2\cdot10^4\,nr^2\}+6rC_T+\frac12$.
\item A second algorithm uses the precision $\delta_t=t^{-1/3}/4$ and at most $\lceil24rt^{1/3}\rceil$ discrete exchanges on round $t$. It needs neither $T$ nor $\beta$, and for all $0<\beta<\alpha_*$ and all $T$,
\[
 \begin{aligned}
 \reg_{\alpha_*}(T)&\le\bigl(7(4Nr^2)^{1/3}+\tfrac38\bigr)T^{2/3}+6rC_T,\\
 \reg_\beta(T)&\le\min\Bigl\{\bigl(7(4Nr^2)^{1/3}+\tfrac38\bigr)T^{2/3},\ \frac{704Nr^2+1/(32\alpha_*^2)}{g^2}\Bigr\}+6rC_T .
 \end{aligned}
\]
\end{enumerate}
\end{theorem}

All three parts are proved in Appendix~\ref{app:delayed}. In parts~1 and~2 the algorithm uses Lemma~\ref{lem:delayed} on round $t$ with the precision $\delta_t=1/(4t(1+\log t)^2)$, which sets $\eps$ and $L$ so that the linearization error on round $t$ is at most $\delta_t$. These errors add up to at most $1/2$, but $L$ grows like $rt(\log t)^2$. Part~2 shows that the same run is also good at every factor below $\alpha_*$, and in particular at the factor $1/e$ of Theorem~\ref{thm:matroid}. It follows from Corollary~\ref{cor:slack} with the parameters of part~1. In part~3 the errors add up to $\frac38T^{2/3}$. The loss from the precision is multiplicative, of the form $\delta_tf_t(O)$, so for a target $\beta<\alpha_*$ half of the gap $\alpha_*-\beta$ absorbs it on all but finitely many rounds. The remaining errors have a sum independent of $T$, and part~3 keeps both rates at a per-round cost of order $rt^{1/3}$.

A uniform matroid of rank $r$ has the subsets of size at most $r$ as its independent sets. Part~2 therefore improves the general cardinality bound of Theorem~\ref{thm:cardinality} at the factor $1/e$ once $T$ is large. A single switch between the two algorithms keeps the better rate for every horizon.

\begin{corollary}[Cardinality constraints at $1/e$]
\label{cor:card-switch}
For $2\le r\le n$ and nonnegative submodular rewards under $|S|\le r$, there is an algorithm that needs neither $T$ nor $C_T$ and satisfies, for every $T$,
\[
 \reg_{1/e}(T)=O\!\left(\min\bigl\{(nr)^{1/3}T^{2/3},\,nr^2\bigr\}+rC_T\right).
\]
\end{corollary}

The algorithm runs the padded algorithm of Theorem~\ref{thm:cardinality} for the first $T_{\rm c}=\lceil nr^{5/2}\rceil$ rounds and then starts the algorithm of Theorem~\ref{thm:delayed}, part~2, on the uniform matroid. At $T=T_{\rm c}$ the two terms of the minimum are of the same order. The proof is in Appendix~\ref{app:card-switch}.

\subsection{Downward-closed families: random feasible supports}
\label{subsec:downward}

Downward closure alone supplies no exchange rule. Many linearizations for set functions, however, hold on the whole cube $[0,1]^n$, with every subset of $[n]$ allowed as an action and as a probe. A random feasible support turns them into feasible linearizations at a known cost in the factor. Let $\calI\subseteq2^{[n]}$ be a nonempty downward-closed family in which every set has at most $r$ elements, with $1\le r\le n$, and let $\mu$ be a distribution on $\calI$ that can be sampled without the reward and satisfies
\begin{equation}
 \Prb_{R\sim\mu}(i\in R)\ge\zeta>0\qquad(i\in[n]).
 \label{eq:support-law}
\end{equation}
For a matroid whose independence polytope contains $\zeta\one$, such a law is obtained by decomposing $\zeta\one$ into independent sets. The uniform distribution on $r$-subsets gives $\zeta=r/n$ for a cardinality budget. 

Restricting every action to a random feasible support keeps the linearization and multiplies its factor by $\zeta$.

\begin{proposition}[Random feasible supports]
\label{prop:restriction}
Suppose a single feasible linearization applies to all nonnegative submodular functions on $2^{[n]}$ bounded by one. It uses $\calK=[0,1]^n$ with factor $\alpha$, representatives $u(O)=\one_O$ and coefficient bound $C$. Let $\calI$ and $\mu$ satisfy~\eqref{eq:support-law}. Then for nonnegative submodular rewards bounded by one on $\calI$, the following is a feasible linearization for $\calI$ with factor $\zeta\alpha$ and parameters $(C,n,r)$. Its domain is $\calK_r=\{x\in[0,1]^n:\sum_ix_i\le r\}$, its action is $A(x)\cap R$, and the probe for a coordinate $j$ is $P_j\cap R$ with the coefficient $a_j$ of the unconstrained linearization. In each case $R\sim\mu$ is drawn independently.
\end{proposition}

The proof is in Appendix~\ref{app:restriction}. It applies the cube linearization to the averaged reward $S\mapsto\E_Rf(S\cap R)$, and Lemma~\ref{lem:random-set} compares the averaged comparator value with $f(O)$.

We apply Proposition~\ref{prop:restriction} to the unconstrained linearization of Lemma~\ref{lem:half-joint}. The learner keeps $x\in\calK_r=\{x\in[0,1]^n:\sum_ix_i\le r\}$. The action draws $R\sim\mu$ and plays the random subset of $R$ that contains each $i\in R$ independently with probability $1/4+x_i/2$. A probe draws $R\sim\mu$ and plays the joint probe of Lemma~\ref{lem:half-joint} on the ground set $E=R$ at the restriction of $x$ to $R$. Since the probe only involves the items of $R$, the dimension cost depends on $r$ and not on $n$.

\begin{corollary}[Downward-closed families]
\label{cor:downward}
For nonnegative submodular rewards bounded by one on $\calI$, the algorithm above satisfies
\[
 \reg_{\zeta/2}(T)\le21r^{2/3}T^{2/3}+(r+1)C_T .
\]
\end{corollary}

The proof is in Appendix~\ref{app:restriction}. For a matroid whose independence polytope contains $\zeta\one$, the factor $\zeta/2$ exceeds the factor $\alpha_*$ of Theorem~\ref{thm:delayed} exactly when $\zeta>2\alpha_*=0.80261\ldots$. The corollary is most useful for families without exchange structure, such as intersections of several matroids, whenever a support law with $\zeta>0$ is available.

\subsection{Knapsacks: covers by matroids}
\label{subsec:knapsack}

Some approximation proofs first fix part of the solution and then solve a residual problem, or they choose one of several feasible families. The following proposition combines the corresponding linearizations into one. It allows the comparator to use a fixed distribution over the components, while the learner chooses its own distribution. Consider $J$ systems of actions and probes as in Definition~\ref{def:comparison}, with domains $\calK_1,\ldots,\calK_J\subseteq[0,1]^d$ of mass at most $m$, actions with rewards $H_j(x_j)$, fields $v_j(x_j)$ and coefficient bound $C$. Zero padding allows different dimensions. For each $O\in\calX$ let $\pi(O)$ be a fixed distribution on $[J]$, with points $u_j(O)\in\calK_j$ on its support, such that for every reward $f$ and every tuple $(x_1,\ldots,x_J)\in\calK_1\times\cdots\times\calK_J$
\begin{equation}
 \sum_{j:\pi_j(O)>0}\pi_j(O)\Bigl[H_j(x_j)+\ip{u_j(O)-x_j}{v_j(x_j)}\Bigr]\ge\alpha f(O) .
 \label{eq:union-premise}
\end{equation}
The distribution $\pi(O)$ and the points $u_j(O)$ stay fixed across rewards and rounds, and they never enter the learner's action. The aggregate inequality suffices even if no single component achieves the desired factor on all comparators.

\begin{proposition}[Combining conditional linearizations]
\label{prop:union}
Under~\eqref{eq:union-premise} there is a feasible linearization with factor $\alpha$ and parameters $(2C,J(d+m),2m)$. Consequently $\reg_\alpha(T)\le7(16JC^2(d+m)m^2)^{1/3}T^{2/3}+12CmC_T$. With a lower bound $\alpha f(O)-e_t$ in~\eqref{eq:union-premise}, the combined linearization has the same error $e_t$ and regret increases by at most $E_T$, provided the component domains, representatives and distributions $\pi(O)$ stay fixed.
\end{proposition}

The proof is in Appendix~\ref{app:union}. The total mass of the combined domain does not grow with $J$, so the dimension enters only through $J(d+m)$.

Some feasible families can be covered by a few matroids, in the sense that every feasible set has a large subset that is independent in one of them. Proposition~\ref{prop:union} then combines the matroid linearizations of Sections~\ref{subsec:matroid} and~\ref{subsec:delayed} into a linearization for the family. Let $\calI$ be the feasible family on $V$. A collection of $J$ matroids on $V$ of ranks at most $r$ covers $\calI$ with retention $\xi\in(0,1]$ if two conditions hold. Every independent set of every matroid is feasible. Every $O\in\calI$ has a fixed distribution over pairs $(k,S)$ such that $S\subseteq O$ is independent in matroid $k$ and each element of $O$ belongs to $S$ with probability at least $\xi$. The distribution is used only in the analysis.

For a knapsack let each element $e$ have cost $c_e>0$ and let $B_0$ be the budget. Elements costing more than $B_0$ are never feasible, so we discard them. Let $n\ge1$ count the remaining elements, let $r$ be the largest affordable cardinality, and let $q$ be the number of distinct costs. Two covers are available, and they trade the number $J$ of matroids against the retention.

The first cover is exact, with $\xi=1$, and uses partition matroids. Sort the distinct costs as $c^{(1)}<\cdots<c^{(q)}$ and let $V_a$ be the items of cost $c^{(a)}$. For each vector of counts $(z_1,\ldots,z_{q-1})$ with $0\le z_a\le\min\{r,|V_a|\}$ and $\sum_{a<q}z_ac^{(a)}\le B_0$, let $z_q$ be the largest number of items of $V_q$ that fit in the remaining budget. The partition matroid that allows $z_a$ items in each $V_a$ contains only affordable sets, and an affordable $O$ is independent in the matroid whose first $q-1$ counts equal its own. Hence
\begin{equation}
 J_{\rm exact}\le(r+1)^{q-1},
 \label{eq:exact-cover}
\end{equation}
and part~1 of the next theorem then holds at the factors $\alpha_*$ for general rewards and $1-1/e$ for monotone rewards with $J=J_{\rm exact}$. This cover is small when $q$ is small.

The second cover trades retention for a number of matroids that is polynomial in $q$ and $r$ for fixed retention. Its transversal matroids match items to slots with price ceilings. Lemma~\ref{lem:knapsack-cover} in Appendix~\ref{app:knapsack-cover} constructs, for every integer $l\ge2$, such a cover with retention $\xi_l=1-1/l$. For the parameters chosen there, the cover sizes satisfy
\begin{equation}
 J_5=O\bigl((q+1)^4r^{6.35}\bigr),\qquad J_{13}=O\bigl((q+1)^{12}r^{17.49}\bigr).
 \label{eq:knapsack-sizes}
\end{equation}
Since $\xi_5\alpha_*>0.321>(1-1/e)/2$ and $\xi_{13}\alpha_*>0.3704>1/e$, both classical benchmarks lie strictly below the corresponding linearization factors. Part~2 of the next theorem uses this slack.

\begin{theorem}[Matroid covers and knapsacks]
\label{thm:knapsack}
Suppose $J$ matroids cover $\calI$ with retention $\xi$ and admit independence tests, and consider nonnegative submodular rewards bounded by one on $\calI$. Every play of the algorithms below is independent in one of the covering matroids.
\begin{enumerate}
\item There is an algorithm with
\[
 \reg_{\xi\alpha_*}(T)\le7\bigl(64J(n+2r)r^2\bigr)^{1/3}T^{2/3}+24rC_T+1 .
\]
For monotone rewards the same bound holds for $\reg_{\xi(1-1/e)}(T)$.
\item For a knapsack with $n$ affordable items, largest affordable cardinality $r$ and $q$ distinct costs, use the covers~\eqref{eq:knapsack-sizes}. With the cover for $l=5$, the algorithm of part~1 satisfies, for every $T$,
\[
 \reg_{(1-1/e)/2}(T)\le\min\Bigl\{7\bigl(64J_5(n+2r)r^2\bigr)^{1/3}T^{2/3},\ 1.3\cdot10^7J_5(n+2r)r^2\Bigr\}+24rC_T+1 .
\]
With the cover for $l=13$ it satisfies the same bound for $\reg_{1/e}(T)$, with $J_{13}$ in place of $J_5$ and $7.9\cdot10^7$ in place of $1.3\cdot10^7$.
\end{enumerate}
\end{theorem}

Both parts are proved in Appendix~\ref{app:knapsack-proofs}. Part~1 applies Lemma~\ref{lem:delayed}, or Lemma~\ref{lem:matroid-comparison} for monotone rewards, in each covering matroid. The retention enters only after these linearizations are averaged.

The constants in part~2 are large. For the parameters of Lemma~\ref{lem:knapsack-cover}, the bound of that lemma multiplies $4^{\lceil\log_\lambda r\rceil}$ by about $3.52\cdot10^{19}$ for $l=5$ and $6.65\cdot10^{41}$ for $l=13$. Removing the ceiling to obtain~\eqref{eq:knapsack-sizes} costs a factor of at most four. The lemma is therefore an existence result for covers of polynomial size. For a given instance one can compare the bounds of the exact cover~\eqref{eq:exact-cover} and of the transversal cover at the chosen target, and use the smaller one. For monotone rewards under a knapsack, \citet{streeter2008} and \citet{fourati2024federated} give earlier bounds.

\section{\texorpdfstring{$k$-submodular assignments}{k-submodular assignments}}
\label{sec:assignments}

This section treats actions that assign one of $k$ labels to some of $n$ elements, for instance one of $k$ machines to each accepted job. Its structure follows Section~\ref{sec:sets}. Without a constraint, we transfer the linearizations of \citet{aggarwal2026geometry} and \citet{iwata2016} and estimate all coordinates from one play (Section~\ref{subsec:assign-unconstrained}). Under a matroid constraint on the set of assigned elements, we analyze an exchange process in which the removed element is sampled from the support alone, so that the same removal serves every label of the inserted element (Section~\ref{subsec:assign-matroid}). A general downward-closed constraint is handled by a random support (Section~\ref{subsec:assign-dense}).

An assignment gives each of $n$ elements a label in $\{0,1,\ldots,k\}$, where $k\ge2$ and label zero means unassigned. We use the following notation for an assignment $S$.
\begin{itemize}
\item $\supp(S)$ is the set of assigned elements, and $S|R$ is the restriction of $S$ to a set $R$ of elements.
\item $S\preceq S'$ means that $S'$ agrees with $S$ on $\supp(S)$, so that $S'$ extends $S$.
\item For an unassigned element $e$ and a label $j\in[k]$, $S+_je$ gives $e$ the label $j$, and $\Delta_{e,j}f(S)=f(S+_je)-f(S)$ is the marginal of this label.
\end{itemize}
A function is $k$-submodular if its marginals are nonincreasing along $\preceq$ whenever the element remains unassigned and
\[
 \Delta_{e,i}f(S)+\Delta_{e,j}f(S)\ge0\qquad(i\ne j)
\]
for every pair of real labels \citep{iwata2016}. The first condition is diminishing returns, as in~\eqref{eq:submodular}. The second condition, called pairwise monotonicity, says that the gains from two different labels of the same element have a nonnegative sum, so a loss from one label is outweighed by the gain from the other. With a single label the second condition is void, and the definition reduces to submodularity. A function is monotone if all marginals are nonnegative. We assume nonnegativity on all assignments, the bound $f\le1$ on feasible assignments and the observation model~\eqref{eq:noise}. The assignment with empty support is denoted by $\varnothing$.

The categorical extension $F(x)$ is the expected value under independent rows. Element $e$ receives label $j$ with probability $x_{e,j}$ and is unassigned with the remaining probability. Its domain is
\[
 \mathcal D=\Bigl\{x\in[0,1]^{n\times k}:\sum_{j=1}^kx_{e,j}\le1\text{ for every }e\Bigr\}.
\]
We also write $\Delta_k=\{q\in\R_+^k:\sum_jq_j=1\}$ for the label simplex. A row of $\mathcal D$ has mass at most one, and a row of $(\Delta_k)^n$ has mass exactly one. The following properties of the extension are used throughout this section.

\begin{lemma}[{\citet[Lemma~3.3]{huang2023}}]
\label{lem:categorical}
The categorical extension of a $k$-submodular function is affine in each element's row. Its mixed second derivatives across distinct elements are nonpositive. For distinct labels $i,j$ of the same element, $\partial_{e,i}F+\partial_{e,j}F\ge0$. If $f$ is monotone, all first derivatives are nonnegative.
\end{lemma}

\subsection{Assignments without a constraint}
\label{subsec:assign-unconstrained}

For unrestricted assignments we use the factors below from
\citet[Corollary~2]{aggarwal2026geometry}. The linearization retains the value of the empty assignment.
\begin{equation}
 b_2=\frac12,\qquad b_3=b_4=\frac{\sqrt{17}-3}2,\qquad b_k=\frac k{2k-1}\quad(k\ge5).
 \label{eq:assign-factors}
\end{equation}

We use the unrestricted choice $\omega=0$ in the notation of
\citet{aggarwal2026geometry}. The row bounds in Lemmas~3 and~4
of that paper then reduce to $1+1/(c+1)$ for $k\ge3$ and $1$ for
$k=2$, respectively, where $c=1/b_k-1$. Both are at most two.

\begin{lemma}[{\citet[Theorem~1, Lemmas~3--4 and Corollary~2]{aggarwal2026geometry}}]
\label{lem:geometry-field}
Let $c=1/b_k-1$. There are a map $\phi:\mathcal D\to\mathcal D$ and matrices $M_e(x)$ with $\max_j\sum_i|M_{e,j,i}(x)|\le2$, all independent of $f$, such that for all $x,y\in\mathcal D$,
\[
 \begin{aligned}
 F(y)+cf(\varnothing)&\le(1+c)F(\phi(x))+\ip{g_f(x)}{y-x},\\
 g_{f,e,j}(x)&=\sum_{i=1}^kM_{e,j,i}(x)\,\E\bigl[\Delta_{e,i}f(R_e)\bigr].
 \end{aligned}
\]
Here $R_e$ independently assigns labels with probabilities $\phi(x)$ to the elements preceding $e$ in a fixed order, leaving all other elements unassigned. Row $e$ of $\phi(x)$ and the matrix $M_e(x)$ depend only on the row $x_e$, so the same map and matrices work for every order. Only the law of the prefix $R_e$ depends on the order.
\end{lemma}

For monotone rewards we adapt the local analysis of \citet{iwata2016}. At a row $q=x_e$ with $\sum_j q_j\le1$, put $c_0=1-1/k$ and draw a label from
\begin{equation}
 p_j=\frac{q_j}{q_j+c_0}+
 \frac1k\left(1-\sum_{i=1}^k\frac{q_i}{q_i+c_0}\right).
 \label{eq:assign-response}
\end{equation}
For the resulting prefix $S$ before $e$, the field in coordinate $(e,j)$ is $(1-p_j)\E\Delta_{e,j} f(S)/(1+c_0)$. Allowing row sums below one lets the learner and comparator use the same low-mass domain under a support constraint.

The following result converts both linearizations to one observed reward. The two constructions have the same dimension and mass bounds.

\begin{theorem}[Assignments without a constraint]
\label{thm:assign-unconstrained}
Let $b=b_k$ for general $k$-submodular rewards and $b=k/(2k-1)$ for monotone rewards. On $\mathcal D$ there is a feasible linearization with parameters $(4,nk,n)$, label indicators $u(O)$ and
\begin{equation}
 H_f(x)+\ip{u(O)-x}{v_f(x)}
      \ge b f(O)+(1-b)f(\varnothing).
 \label{eq:assign-empty}
\end{equation}
On unrestricted assignments a joint estimate gives
\begin{equation}
 \reg_b(T)\le60(n^2k)^{1/3}T^{2/3}+(20n+1)C_T .
 \label{eq:assign-joint}
\end{equation}
\end{theorem}

Appendix~\ref{app:assign-unconstrained} proves the coordinate representation and the monotone linearization. For the joint estimate in~\eqref{eq:assign-joint} the learner works on the product $(\Delta_k)^n$ of label simplices, on which each parameter row sums to one. An action or probe may still leave elements unassigned. Each comparator is represented by the mean indicator of the assignment that completes it with independent uniform labels. Pairwise monotonicity makes the expected marginal of a uniformly chosen label nonnegative, so the completion has at least the comparator's reward in expectation. A coordinate at a time would give $O(nk^{1/3}T^{2/3}+nC_T)$ at $b$. The improvement in~\eqref{eq:assign-joint} comes from randomizing the order of the elements. Conditional on one element's position in continuous time, the prefix on the other elements is a product sample. One such sample gives the marginals of all rows in expectation. We test~\eqref{eq:assign-empty} on a reward that pays only for one label $i$ of one row. After a shift of each row that leaves the pairing unchanged, the test shows that the coefficients of the marginals are nonnegative and that the action probability of $i$ is at least $b$ times its row probability. This bounds the second moment needed by Theorem~\ref{thm:vector}. Appendix~\ref{app:assign-joint} gives the proof.

\subsection{A matroid constraint on the support}
\label{subsec:assign-matroid}

Let the support matroid have rank $r\ge1$ on $n$ elements after removing loops. Write $P$ for its independence polytope, the convex hull of the indicators of independent sets. Fix $\zeta\in(0,1]$ with $\zeta\one\in P$. One may take $\zeta=1/n$ by averaging singletons, and $\zeta=r/n$ under a cardinality budget. The learner uses
\[
 \calK=\left\{x\in\mathcal D:z\in P,\quad z_e=\sum_{j=1}^k x_{e,j}\right\}.
\]
Its mass is at most $r$, because $z$ lies in $P$. In a given row, at most one label can have probability greater than half the row mass. For general rewards the construction treats that label separately from the remaining labels. This yields the factor $\sqrt2-1$ for every matroid and a larger factor when $\zeta$ is large.

Define $a_*=1-1/\sqrt2$ and the function
\begin{equation}
 R(z)=
 \begin{cases}
 z-2z^2,&0\le z\le a_*,\\
 (3-2\sqrt2)(1-z),&a_*\le z\le1 .
 \end{cases}
 \label{eq:assign-envelope}
\end{equation}
The two pieces agree in value and derivative at $a_*$. The function bounds the extra insertion mass needed when one label dominates the rest. The following theorem uses only feasibility tests on supports and optimization over $\calK$.

\begin{theorem}[Assignments on a matroid]
\label{thm:assign-matroid}
For a rank-$r$ support matroid and $\zeta$ as above, take
\begin{equation}
 c=
 \begin{cases}
 \sqrt{1+R(\zeta)/\zeta},&\text{general rewards},\\
 1-\zeta/k,&\text{monotone rewards},
 \end{cases}
 \qquad
 \alpha=\frac1{1+c}.
 \label{eq:assign-matroid-constants}
\end{equation}
For every $0<\eps<1$ there is a feasible linearization on $\calK$ with the deterministic error $\eps$ and parameters $(2,nk,r)$ satisfying
\begin{equation}
 H_f(x)+\ip{u(O)-x}{v_f(x)}
 \ge\alpha f(O)+(1-\alpha)f(\varnothing)-\eps
 \label{eq:assign-matroid-comparison}
\end{equation}
for every feasible assignment $O$. Algorithm~1 with $\eps_t=(t+1)^{-2}$ has the following two guarantees.
\begin{enumerate}
\item At the factor $\alpha$,
\[
 \reg_\alpha(T)\le7(4nkr^2)^{1/3}T^{2/3}+6rC_T+1 .
\]
\item Simultaneously for all $0<\beta<\alpha$ and all $T$,
\begin{equation}
 \reg_\beta(T)\le\min\Bigl\{7(4nkr^2)^{1/3}T^{2/3},\ \frac{176nkr^2}{g^2}\Bigr\}+6rC_T+1,\qquad g=1-\frac\beta\alpha .
 \label{eq:assign-slack}
\end{equation}
In particular, for monotone rewards with $\zeta>0$,
\[
 \reg_{1/2}(T)\le\min\Bigl\{7(4nkr^2)^{1/3}T^{2/3},\ \frac{704\,nk^3r^2}{\zeta^2}\Bigr\}+6rC_T+1,
\]
and for general rewards $\reg_{1/3}(T)\le\min\{7(4nkr^2)^{1/3}T^{2/3},\,4900\,nkr^2\}+6rC_T+1$.
\end{enumerate}
\end{theorem}

Appendix~\ref{app:assign} proves the linearization and both parts. The proof combines the two categorical potentials of \citet{huang2023} with the balanced exchanges of \citet{wan2026exchange}. The distinction between the preferred label and the others extends the two-label calculation of \citet[Lemma~4]{aggarwal2026geometry}. A common removal distribution lets us average the other labels, including their unobserved derivatives, before making the linearization.

The factor is at least $\sqrt2-1$ for general rewards and at least $1/2$ for monotone rewards, and it grows with $\zeta$. For general rewards, $R(\zeta)/\zeta\le1-\zeta$ when $\zeta\le a_*$, and the same inequality holds for $\zeta\ge a_*$ because $3-2\sqrt2\le a_*$. Thus $c\le\sqrt{2-\zeta}$, and
\[
 \alpha-(\sqrt2-1)
 =\frac{\sqrt2-c}{(1+c)(1+\sqrt2)}
 \ge\frac{\zeta}{2\sqrt2(1+\sqrt2)^2} .
\]
For monotone rewards the gain over $1/2$ is exactly
\[
 \frac1{2-\zeta/k}-\frac12=\frac{\zeta}{2(2k-\zeta)} ,
\]
which is of order $\zeta/k$. The gain for general rewards does not depend on $k$. Both gains stay bounded away from zero when the density $\zeta$ is bounded below and $k$ is fixed. Even at $\zeta\to0$, the factor $\sqrt2-1\approx0.414$ exceeds the factor $1/3$ of the stochastic algorithm of \citet{nie2024ksub} for matroid constraints. The offline $0.48$ guarantee of \citet{wang2026analytic} uses categorical gradients evaluated by independent row sampling, whose supports can be infeasible. Here the two candidate actions for each marginal lie in the same exchanged base, and a fair sign selects the one that is played.

Part~2 turns these gains into bounds independent of $T$ at the factors $1/2$ and $1/3$ studied by \citet{nie2024ksub}. It follows from Corollary~\ref{cor:slack}, and Appendix~\ref{app:assign} gives the details.

\subsection{Downward-closed constraints on the support}
\label{subsec:assign-dense}

A random support suffices for a general downward-closed family. This is useful when the constraint permits high inclusion probabilities and need not have a matroid exchange rule.

\begin{corollary}[Assignments on downward-closed families]
\label{cor:assign-dense}
Suppose that $\calI$ is downward closed, that its sets have size at most $r$ with $1\le r\le n$, and that a distribution on $\calI$ satisfies~\eqref{eq:support-law} with inclusion lower bound $\zeta$. With $b$ as in Theorem~\ref{thm:assign-unconstrained}, one feasible assignment value per round gives
\[
 \reg_{\zeta b}(T)\le60(nkr)^{1/3}T^{2/3}+(20r+1)C_T .
\]
\end{corollary}

The proof is in Appendix~\ref{app:assign-dense}. The learner works on $(\Delta_k)^n$ as for~\eqref{eq:assign-joint}. Each round draws a support $R$ and runs the joint estimate of Theorem~\ref{thm:assign-unconstrained} on the elements of $R$ only. The restriction $S|R$ of an assignment to a random support plays the role of $S\cap R$ in Proposition~\ref{prop:restriction}. Since at most $r$ rows are active, the quantities $V$ and $L$ of Theorem~\ref{thm:vector} scale with $r$ instead of $n$.

\section{Low-degree submodular rewards on matroids}
\label{sec:polynomial}

This section treats rewards whose multilinear extension is a polynomial of low degree. The cut function of a graph, which counts the edges leaving a set, is a submodular example of degree two. Interactions among triples of items give degree three. For such rewards one may try to estimate the derivatives used by a continuous approximation algorithm, but by Example~\ref{ex:circuit} a circuit can make a derivative unobservable. We first give a linearization for quadratic and cubic rewards whose coordinates are coefficients of monomials on independent sets. We then show when a derivative linearization works at higher degrees.

Let $K$ be the independence polytope of a matroid of rank $r\ge1$
on $n$ elements. Delete loops and fix a known $\zeta\in[0,1]$ with
$\zeta\one\in K$. The number $\zeta$ measures how dense the matroid is. For example, $\zeta=r/n$ for a cardinality constraint, and $\zeta=1/n$ is always possible because $K$ contains every unit vector. Each $f$ is nonnegative and submodular on all sets,
with values at most one on independent sets. Suppose its multilinear
extension $F$ has degree at most $m$. Writing $z^B=\prod_{i\in B}z_i$,
we have
\begin{equation}
 F(z)=\sum_{|B|\le m}c_B z^B,\qquad
 c_B=\sum_{D\subseteq B}(-1)^{|B|-|D|}f(D).
 \label{eq:poly-mobius}
\end{equation}
The second equality is Möbius inversion, and when $B$ is independent
every set on its right side is feasible.

\subsection{Quadratic and cubic rewards: moments as parameters}
\label{subsec:poly-moments}

The action of \citet[Theorem~4.4]{aggarwallu2026diagonal} achieves
its guarantee separately for each term of a nonnegative decomposition
of $F$. The decomposition depends on the unknown coefficients.
To use that action with one observation we let the learner keep
moments of subsets. Its objective is then linear in the original
coefficients, and the decomposition is used only in the proof.

Take $m\in\{2,3\}$ and let $\mathcal J$ consist of all nonempty
independent sets of size at most $m$. Put $N=|\mathcal J|$ and
$L=\sum_{j=1}^m\binom rj$. For $y\in[0,1]^{\mathcal J}$, set
$y_\varnothing=1$ and $y_S=0$ for dependent $S$ with $|S|\le m$, and write $x(y)_i=y_{\{i\}}$ for the singleton coordinates. For an integral comparator, $y_S$ indicates whether it contains $S$. For a general point, the inequalities in~\eqref{eq:moment-domain} give a consistent distribution on each collection of at most $m$ coordinates, but not necessarily the moments of one random independent set. The action uses only the singleton coordinates and swap rounding. The domain $\mathcal Y$ consists of the
vectors $y$ satisfying
\begin{equation}
 \begin{aligned}
  x(y)&\in K, \qquad \sum_{S\in\mathcal J}y_S\le L,\\
  \sum_{D\subseteq B}(-1)^{|D|}y_{A\cup D}&\ge0
    &&(A\cap B=\varnothing,\ |A|+|B|\le m).
 \end{aligned}
 \label{eq:moment-domain}
\end{equation}
For an independent comparator $O$ take $u_S(O)=\ind\{S\subseteq O\}$.
The first constraints hold since $x(u(O))=\one_O$ and $O$ has
at most $L$ nonempty subsets of size at most $m$. The last sum is
the indicator that $O$ contains $A$ and avoids $B$.

Define
\begin{equation}
 \alpha_2=\frac12,\qquad
 \alpha_3=\max\left\{\frac8{17},\frac{4\kappa}{(2\kappa+1)^2}\right\},
 \qquad \kappa=\sqrt{3/4-\min\{\zeta,1/2\}} .
 \label{eq:poly-factors}
\end{equation}
If $\frac12\one\in K$, one may take $\zeta=1/2$ in~\eqref{eq:poly-factors}, which gives $\alpha_3=1/2$.
At $y$ apply the following scalar map $\tau$ of
\citet[Theorem~4.4]{aggarwallu2026diagonal} to every coordinate of
$x(y)$, using one common draw for all coordinates. For $m=2$ the map is $t\mapsto\min\{t,1/2\}$. For $m=3$ and $\alpha_3=8/17$, the map is $A$ with probability $8/17$ and $B$ with probability $9/17$, where
\[
 A(t)=\begin{cases}t,&t\le\frac12,\\ \frac t4+\frac38,&\frac12<t\le\frac34,\\ \frac94(1-t),&t>\frac34,\end{cases}\qquad
 B(t)=\begin{cases}t,&t\le\frac14,\\ \frac t3+\frac16,&\frac14<t\le\frac34,\\ \frac{7t-4}3,&t>\frac34.\end{cases}
\]
When the second term in the maximum in~\eqref{eq:poly-factors} is larger, put $s=\min\{\zeta,1/2\}$ and $k_0=4/(2\kappa+1)^2$. In this case use
\[
 \tau(t)=\min\{t/(\kappa+t),(1-k_0s)t+k_0s^2\}.
\]
The resulting vector belongs to $K$. The learner applies randomized
swap rounding \citep{chekuri2010dependent} to obtain an independent
set. This rule uses only the singleton coordinates of $y$ at play
time, although the update also uses the higher moments.

The expected reward $H_f(y)$ of the action satisfies, for each $y\in\mathcal Y$,
\begin{equation}
 H_f(y)\ge\alpha_m\left(c_\varnothing+
                         \sum_{S\in\mathcal J}c_S y_S\right).
 \label{eq:poly-moment-bound}
\end{equation}
This inequality is proved in Appendix~\ref{app:polynomial}. It is the only place where the decomposition of \citet{aggarwallu2026diagonal} enters.

The next theorem allows a known list $\mathcal H\subseteq\mathcal J$ of possible interactions, and the unrestricted case takes $\mathcal H=\mathcal J$. Let $L_{\mathcal H}$ bound the number of members of $\mathcal H$ contained in any independent set. The learner's domain $\mathcal Y_{\mathcal H}$ is obtained by adding the constraint $\sum_{S\in\mathcal H}y_S\le L_{\mathcal H}$ to~\eqref{eq:moment-domain} and projecting onto the coordinates in $\mathcal H$. Every comparator $u(O)$ satisfies the added constraint, and every point of $\mathcal Y_{\mathcal H}$ has mass at most $L_{\mathcal H}$. At a point $z\in\mathcal Y_{\mathcal H}$, the action uses the completion $y$ of $z$ with the smallest Euclidean norm. This completion, and the decomposition used for rounding, are computed from $z$ alone, before the reward is observed.

\begin{theorem}[Quadratic and cubic rewards]
\label{thm:polynomial}
Suppose $m\in\{2,3\}$ and $\varnothing\ne\mathcal H\subseteq\mathcal J$
is supplied before play and contains each $S\in\mathcal J$ whose
coefficient $c_{t,S}$ is nonzero on some round. Put $N_{\mathcal H}=|\mathcal H|$, $s=\max_{S\in\mathcal H}|S|$
and $C=\max\{1,\alpha_m 2^s\}$. Assume that $L_{\mathcal H}$ is an integer
between one and $N_{\mathcal H}$. Then there is a feasible
linearization on $\mathcal Y_{\mathcal H}$ with factor $\alpha_m$, field
$(\alpha_m c_S)_{S\in\mathcal H}$ and parameters
$(C,N_{\mathcal H},L_{\mathcal H})$. Consequently
\[
 \reg_{\alpha_m}(T)\le
 7(C^2N_{\mathcal H}L_{\mathcal H}^2)^{1/3}T^{2/3}
       +3CL_{\mathcal H}C_T .
\]
For $\mathcal H=\mathcal J$ one may take $L_{\mathcal H}=L$ and
$C\le4$. Coefficients on dependent sets may be arbitrary subject
to the stated reward assumptions.
\end{theorem}

The field is constant in $y$, and its coordinate for $S\in\mathcal H$ is $\alpha_mc_S$. By~\eqref{eq:poly-mobius}, $c_S$ is an alternating sum of the values $f(D)$ over the subsets $D$ of $S$, and each such $D$ is independent because $S$ is. The probe for coordinate $S$ therefore draws $D$ uniformly among the $2^{|S|}$ subsets of $S$, plays $D$, and uses the coefficient $\alpha_m2^{|S|}(-1)^{|S|-|D|}$, whose mean product with $f(D)$ is $\alpha_mc_S$. The proof is in Appendix~\ref{app:polynomial}.

The regret depends on the dimension $N_{\mathcal H}$ of the projected domain. The convex update of Algorithm~1 can still be computed over the original $O(n^m)$ linear inequalities together with $x(y)\in K$, by keeping the completion as auxiliary variables. The action needs a decomposition of the point into independent sets for swap rounding, which rounds a point of $K$ to a random independent set \citep{chekuri2010dependent}. For example, if each element occurs in at most $\Delta$
listed monomials, counting incidences gives $N_{\mathcal H}\le n\Delta$
and permits $L_{\mathcal H}=\min\{N_{\mathcal H},L,r\Delta\}$.

For the cubic $z_i(1-z_jz_k)$ the objective in
\eqref{eq:poly-moment-bound} uses only $y_{\{i\}}$ when
$\{i,j,k\}$ is a circuit. The derivative still depends on the
unobservable cubic coefficient, as in Example~\ref{ex:circuit}.
The polynomial guarantee of \citet[Corollary~5.7]{aggarwallu2026diagonal}
has order $T^{3/4}$ and uses a separate noisy value query on the cube
under their gradient and noise bounds.

\subsection{Higher degrees: interpolated derivatives}
\label{subsec:poly-interp}

Example~\ref{ex:circuit} shows that a derivative of the multilinear extension cannot always be recovered from feasible values. The obstruction disappears when the reward is a low-degree polynomial and all small sets are feasible. Say that a set function $f$ has multilinear degree at most $m$ if $f(S)=\sum_{|B|\le m}c_B\ind\{B\subseteq S\}$ for real coefficients $c_B$. Let $\calI$ be nonempty and downward closed, and let $h\in\{0,\ldots,n\}$ be the largest integer such that every set with at most $h$ elements belongs to $\calI$.

\begin{lemma}[Interpolated derivatives]
\label{lem:interpolation}
Let $1\le m\le h$. For every $z\in[0,1]^n$ and every coordinate $i$ there is a joint law of a coefficient $a$ and a set $P\in\calI$ with $|P|\le h$, not depending on $f$, such that $\partial_iF(z)=\E[af(P)]$ for every set function $f$ of multilinear degree at most $m$, and
\[
 |a|\le W=2\left(\frac{4en}h\right)^{m-1}.
\]
\end{lemma}

The proof is in Appendix~\ref{app:interpolation}. It draws a random set as in the definition of the derivative. The expected marginal of $i$ on a uniformly chosen $j$-subset of this set is a polynomial in $j$ of degree at most $m-1$, and Lagrange interpolation from sizes below $h$ evaluates it at the size of the drawn set. The condition $h\ge m$ cannot be weakened if every derivative is to be recovered for every reward of degree at most $m$. If $h=n$, every set is feasible and every derivative is a combination of feasible values. Suppose therefore that $h<m$ and $h<n$. By the definition of $h$, some set $D$ with $h+1$ elements is infeasible, and all its proper subsets are feasible. No feasible set contains $D$, by downward closure. If $|D|\ge2$, the two rewards of Example~\ref{ex:circuit}, built on $D$, have degree at most $|D|\le m$, agree on every feasible set, and have different derivatives at the feasible point $\one_{D\setminus\{i\}}$. If $D=\{i\}$, the zero reward and the reward $\ind\{i\in S\}$ agree on every feasible set and have different derivatives in coordinate $i$.

At higher degrees a linearization on the original $n$ coordinates can
be used if its derivatives admit feasible representations. We use the
following two prior cube linearizations, choosing the one with the
larger factor.

\begin{lemma}[{\citet[Theorem~4.2 and equations~(63)--(66)]{aggarwaldu2026} and \citet[Corollary~4.2 and Lemma~5.1]{aggarwallu2026diagonal}}]
\label{lem:cube-prior}
For the multilinear extension $F$ of any nonnegative submodular
function, let $K\subseteq[0,1]^n$ be compact, convex and down-closed
with $\zeta\one\in K$. Put
\[
 \alpha=\max\left\{2\sqrt3-3,\ \frac{4c}{(2c+1)^2}\right\},
 \qquad c=\max\{1/2,1-\zeta\}.
\]
There is a map $\psi:K\to K$ and, for each $x\in K$ and coordinate $i$,
a random pair $(w,Z)$ with $|w|\le9/4$ and $Z\in[0,1]^n$, whose laws
are independent of $F$, such that $g_i(x)=\E[w\,\partial_i F(Z)]$
satisfies $\alpha F(o)-F(\psi(x))\le\alpha\ip{o-x}{g(x)}$
for every $o,x\in K$.
\end{lemma}

A bound on the degree gives one way to recover the required derivative.
A list of feasible monomials gives another. In the second case the list
must cover the nonconstant polynomial on the entire cube.

\begin{corollary}[Higher-degree rewards]
\label{cor:interpolated}
For nonnegative submodular rewards of multilinear degree at most $m$, with $1\le m\le n$,
use the smaller available value of $W$ from the following conditions.
\begin{enumerate}
 \item If $m\le h\le n$ and every set of size at most $h$ is independent, use
 $W=2(4en/h)^{m-1}$ from Lemma~\ref{lem:interpolation}.
 \item If the support of every nonconstant monomial with a nonzero coefficient is a member of a known nonempty list $\mathcal B$ of nonempty independent sets, use
 $W=\max_i\sum_{B\in\mathcal B:\,i\in B}2^{|B|}$.
\end{enumerate}
For the factor $\alpha$ of Lemma~\ref{lem:cube-prior}, Algorithm~1 on
$K$ with randomized swap rounding of $\psi(x)$ satisfies
\[
 \reg_\alpha(T)\le7(C^2nr^2)^{1/3}T^{2/3}+3CrC_T,\qquad
 C=\max\{1,9\alpha W/4\}.
\]
\end{corollary}

The proof is in Appendix~\ref{app:interpolation}.

For example, the second condition covers a partition matroid allowing one item per group when the known list contains every possible support of an interaction and each such support uses at most one member of each group. This matroid may have two-element circuits. Under the
first condition, $W$ is polynomial in $n$ when $h/n$ is bounded below
and $m=O(\log n)$.

\section{Reserve prices and boxes on finite grids}
\label{sec:applications}

In two problems from market design and continuous optimization, reserve prices for $b$ bidders and points of a box with diminishing returns, the natural actions are vectors of real numbers. We treat both as combinatorial problems whose actions are vectors of values from a finite grid, one value per coordinate, so that the field has one coordinate for each pair of a decision coordinate and a grid value. Bounds against continuous comparators follow by rounding the best continuous action down to the grid, and a uniform grid balances the rounding loss against the estimation cost. For reserve prices, a geometric grid also exploits the gap between the linearization factor and a smaller target. Both applications revisit the bandit reduction of \citet{niazadeh2023greedy}, which rests on greedy algorithms with local decisions. Section~\ref{subsec:local} turns such algorithms into feasible linearizations. Section~\ref{subsec:reserves} sharpens the linearization of \citet{niazadeh2023greedy} for reserve prices, and Section~\ref{subsec:reserve-lower} gives a matching logarithmic lower bound with Bernoulli revenue feedback, for a fixed number of bidders and a fixed target $\beta<\alpha_b$. Section~\ref{subsec:dr-box} keeps their linearization for boxes and estimates each coordinate of its field from one feasible value.

\subsection{Greedy algorithms with local decisions}
\label{subsec:local}

Both applications use greedy algorithms whose analysis splits into local decisions, as in the bandit reduction of \citet{niazadeh2023greedy}. This subsection turns such an analysis into a feasible linearization. Greedy and double-greedy algorithms build their output in $L$ stages, and their analysis uses the following objects.
\begin{itemize}
\item At stage $i$ the algorithm has a prefix $h_{i-1}$, which records the earlier decisions, and it chooses a local decision $z_i$.
\item Each comparator $O$ has a fixed coordinate $a_i(O)\in[d_i]$ at stage $i$, for instance the value that $O$ takes in coordinate $i$.
\item The analysis attaches to stage $i$ a vector $r_i(z_i,h_{i-1},f)\in\R^{d_i}$ of local errors and a weight $w_i\ge0$.
\end{itemize}
The analysis then shows that the output $A$ of the $L$ stages satisfies
\begin{equation}
 \alpha f(O)-\E f(A)\le\sum_{i=1}^Lw_i\E\, r_{i,a_i(O)}(z_i,h_{i-1},f)
 \label{eq:local-comparison}
\end{equation}
for all permitted local decisions and every $O\in\calX$. The decisions are computed from distributions $q_i\in\Delta_{d_i}$ by a response rule, where $\Delta_s$ denotes the probability simplex on $s$ elements, and the response must satisfy
\begin{equation}
 \ip{q_i}{r_i(z_i,h_{i-1},f)}\le0\quad\text{for every reward }f\text{ and prefix }h_{i-1} .
 \label{eq:response}
\end{equation}
This is the condition used by \citet{niazadeh2023greedy} for Blackwell approachability, imposed here at every prefix. If the response rule uses additional randomness, we require~\eqref{eq:response} after averaging over that randomness, with the prefix and $q_i$ fixed, and the expectations below include it.

\begin{proposition}[Local linearizations]
\label{prop:local}
Assume~\eqref{eq:local-comparison} and~\eqref{eq:response}, that the responses and prefixes can be sampled without the reward, and that the output of the $L$ stages is feasible. Suppose that for every stage $i$, coordinate $j$, prefix $h$ and realized local decision $z$, there is a joint law of a feasible action $P$ and a coefficient $|a|\le C$, not depending on the reward, with
\[
 \E\bigl[af(P)\bigm|h_{i-1}=h,\ z_i=z\bigr]=w_ir_{i,j}(z,h,f)\qquad\text{for every reward }f .
\] Then $\calK=\Delta_{d_1}\times\cdots\times\Delta_{d_L}$ with the action that runs the responses to $x=(q_1,\ldots,q_L)$ is a feasible linearization with factor $\alpha$ and parameters $(C,\sum_id_i,L)$. Consequently $\reg_\alpha(T)\le7(C^2L^2\sum_id_i)^{1/3}T^{2/3}+3CLC_T$.
\end{proposition}

The proof is in Appendix~\ref{app:local}. It takes the field to be the weighted local errors of the stage, so that the response condition~\eqref{eq:response} makes the pairing with the current point nonpositive.

\subsection{Personalized reserve prices}
\label{subsec:reserves}

An eager second-price auction has $b\ge1$ bidders with bids $v\in[0,1]^b$. Reserves $\rho\in[0,1]^b$ make bidder $i$ eligible if $v_i\ge\rho_i$. The highest eligible bidder wins, with ties settled by a fixed priority order, and pays the larger of its reserve and the next eligible bid. A missing second bid counts as zero, and the revenue is zero when no bidder is eligible. Write $R_t(\rho)$ for the revenue on round $t$. The observation satisfies~\eqref{eq:noise} for the revenue of the posted reserves.

Let $\mathcal G\subseteq[0,1]$ be a grid of $m\ge2$ prices that contains zero, and put $u=\max\mathcal G$. \citet[Appendix~H.2]{niazadeh2023greedy} obtain the factor $1/2$ by mixing the zero vector with reserves drawn independently from distributions on $\mathcal G$. We modify this mixture by fixing the reserve of one bidder $j$ in both of its parts. In the linearization for bidder $j$, fixing the comparator's price $O_j$ in both auctions retains the excess $(O_j-R_0)_+\ind\{v_j\ge O_j\}$, where $R_0$ is the revenue with zero reserves. The learner itself samples the price of $j$ from its own distribution and has no access to $O_j$. Averaging over $j$ raises the factor to
\[
 \alpha_b=\frac{b+1}{2b+1}>\frac12 .
\]

Fix a round and drop the index $t$. The construction uses the following revenues, all of reserve vectors in $\mathcal G^b$.
\begin{itemize}
\item For a bidder $j$, a price $a\in\mathcal G$ and reserves $s=(s_i)_{i\ne j}$ of the other bidders, $R_{j,a}(s)$ is the revenue when $j$ has reserve $a$ and each $i\ne j$ has reserve $s_i$.
\item $R^0_{j,a}$ is the same revenue with all other reserves equal to zero.
\item For distinct bidders $i,j$ and $z\in\mathcal G$, $Q^{-j}_i(z)$ is the revenue when $j$ has reserve $u$ and all other bidders have reserve $z$, minus the revenue of the same reserves except that $i$ has reserve zero. It measures how much the reserve $z$ of bidder $i$ adds when $j$ is held at the top price.
\end{itemize}

The learner's parameter is $p=(p_1,\ldots,p_b)\in(\Delta_m)^b$, one distribution on $\mathcal G$ for each bidder. We write $s_i$ for an independent draw from $p_i$. For a bidder $j$ and $z\in\mathcal G$ put
\begin{equation}
 H_{j,z}(p)=\tfrac12R^0_{j,z}+\tfrac12\E R_{j,z}(s) ,
 \label{eq:reserve-H}
\end{equation}
where $s=(s_i)_{i\ne j}$. The action first draws a component. It chooses bidder $j$ with probability $2/(2b+1)$ for each $j$, and the zero vector with the remaining probability $1/(2b+1)$. In component $j$ it draws the reserve of $j$ from $p_j$. It then sets the other reserves to zero with probability $1/2$, and to independent draws from their distributions otherwise. The expected revenue of component $j$ is therefore $\sum_zp_j(z)H_{j,z}(p)$.

The field has one coordinate for each bidder $i$ and price $z$,
\begin{equation}
 V_{i,z}(p)=\frac2{2b+1}\Bigl[H_{i,z}(p)+\frac12\sum_{j\ne i}Q^{-j}_i(z)\Bigr] .
 \label{eq:reserve-field}
\end{equation}
A comparator $O\in\mathcal G^b$ is represented by the point $e(O)\in(\Delta_m)^b$ whose block $i$ is the unit vector of the price $O_i$. The next lemma shows that these objects form a feasible linearization.

\begin{lemma}[Conditioned reserve linearization]
\label{lem:reserve-comparison}
Let $H(p)$ be the expected revenue of the action. For every $p\in(\Delta_m)^b$ and $O\in\mathcal G^b$,
\[
 \alpha_bR(O)\le H(p)+\ip{e(O)-p}{V(p)} .
\]
Each coordinate $V_{i,z}(p)$ equals $\E[aR(P)]$ for a coefficient $|a|\le1$ and a reserve vector $P\in\mathcal G^b$ whose joint law does not depend on the bids. The action, the field and the representatives therefore form a feasible linearization with factor $\alpha_b$ and parameters $(1,bm,b)$.
\end{lemma}

The proof is in Appendix~\ref{app:price}. It first shows that $Q^{-j}_i(z)=z$ when $i$ is the only bidder other than $j$ whose bid reaches $z$ and the bid of $j$ is below $u$, and that $Q^{-j}_i(z)=0$ otherwise. Two inequalities then compare the conditioned auctions with $R(O)$. The factor $\alpha_b$ appears after averaging over the components, because the comparator's revenue is at most the larger of its winner's reserve and the revenue with zero reserves.

On a grid, Lemma~\ref{lem:reserve-comparison} and Theorem~\ref{thm:main} give a bound of order $T^{2/3}$ at the factor $\alpha_b$. For continuous reserves the comparator is rounded down to a grid. For a target $\beta<\alpha_b$, Corollary~\ref{cor:slack} bounds the regret independently of $T$ on a fixed grid, and a geometric grid with $O(\log T)$ prices leaves a multiplicative loss above its smallest positive price and an additive loss of at most $1/T$ below it. The additive part is needed near zero. On an $m$-price grid the complexity term is $A_{\rm c}=b^3m$. Rounding the comparator down to a geometric grid with ratio $1-\delta$ gives $R_t(O')\ge(1-\delta)R_t(O)-1/T$. The learner can therefore compete at the factor $\kappa=\beta/(1-\delta)<\alpha_b$ on the grid and lose at most $\kappa\le1$ in total revenue. With $\delta=(\alpha_b-\beta)/2$, the grid has $O(\log(eT)/(\alpha_b-\beta))$ prices and the relative gap at $\kappa$ is at least $(\alpha_b-\beta)/2$. Substituting these values into Corollary~\ref{cor:slack} gives the logarithm in part~3 of the next theorem.

\begin{theorem}[Reserve prices]
\label{thm:reserves}
Run Algorithm~1 with the linearization of Lemma~\ref{lem:reserve-comparison}.
\begin{enumerate}
\item On the grid, $\reg_{\alpha_b}(T;\mathcal G^b)\le7bm^{1/3}T^{2/3}+3bC_T$.
\item For reserves in $[0,1]^b$ and $T\ge b^3$, the grid $\{0,1/s,\ldots,1\}$ with $s=\lceil(T/b^3)^{1/4}\rceil$ gives $\reg_{\alpha_b}(T)\le12b^{3/4}T^{3/4}+3bC_T$.
\item For reserves in $[0,1]^b$ and a target $0<\beta<\alpha_b$, put $\Delta=\alpha_b-\beta$ and $\delta=\Delta/2$. The grid consisting of zero and the powers $(1-\delta)^h$ for $0\le h\le\lceil\log T/(-\log(1-\delta))\rceil$ gives
\[
 \reg_\beta(T)\le\frac{528\,b^3\log(eT)}{\Delta^3}+3bC_T+1 .
\]
In particular, $\reg_{1/2}(T)\le1.2\cdot10^5\,b^6\log(eT)+3bC_T+1$.
\item For reserves in $[0,1]^b$ and a target $0<\beta<\alpha_b$ fixed before play, put $\Delta=\alpha_b-\beta$ and $D=b^3/\Delta^3$. A policy that restarts Algorithm~1 on epochs of growing length, with finer geometric grids, does not use the horizon and satisfies, for every $T\ge1$,
\[
 \reg_\beta(T)\le4500\,D\log\Bigl(1+\frac TD\Bigr)+3bC_T .
\]
In particular, $\reg_{1/2}(T)\le10^6\,b^6\log(1+T/b^6)+3bC_T$.
\end{enumerate}
\end{theorem}

The proof is in Appendix~\ref{app:price}. The grid in part~3 depends on $T$ and $\beta$, so this part requires both in advance, and the algorithm on the chosen grid is the same as in part~1. On an $m$-price grid, \citet[Theorem~6 and Corollary~2]{niazadeh2023greedy} obtain $O(bm^{2/3}(\log m)^{1/3}T^{2/3})$ at the factor $1/2$. Part~1 raises the factor to $(b+1)/(2b+1)$ and reduces the dependence on $m$ to $m^{1/3}$, with the same dependence on $T$. For continuous reserves they obtain $\softO(b^{3/5}T^{4/5})$ at $1/2$, and part~2 improves the exponent of $T$ to $3/4$. With exact revenue observations and a single item, \citet[Theorem~3 of the main paper]{nguyen2020} reports $O(\sqrt{bT\log T})$ at one half. When $C_T=0$, part~3 depends on $T$ only through $\log T$, and it allows noisy observations, at the cost of a polynomial in $b$.

Part~3 chooses its grid with the horizon in hand. Part~4 removes this requirement for a fixed target. Its policy restarts Algorithm~1 at the start of each epoch and uses the prefix guarantee of Corollary~\ref{cor:slack} within each epoch. The policy is calibrated to the chosen $\beta$. Since regret decreases with the target, it also bounds the regret at every $\beta'\le\beta$ with the constant calibrated to $\beta$. On a fixed grid, Corollary~\ref{cor:slack} instead gives a separate bound for each target from one run. For a fixed number of bidders one can instead treat the grid vectors as arms. This gives a bound of order $\log^bT$ through a finite-armed bandit argument, which is weaker in $T$ for every $b\ge2$.

\subsection{A lower bound for reserve prices}
\label{subsec:reserve-lower}

For a fixed number of bidders and a fixed target $\beta<\alpha_b$, the logarithmic dependence on $T$ cannot be improved under Bernoulli revenue feedback, even with one bidder. At the endpoint $\beta=\alpha_b$ the upper bound of part~2 and this lower bound do not match. Neither bound determines the optimal dependence on $b$. In the next proposition the learner observes on each round only a Bernoulli variable whose mean is the revenue, and it receives no separate information about the sale.

\begin{proposition}[Lower bound for reserve prices]
\label{prop:auction-lower}
Fix $b\ge1$ and $0<\beta\le1$. There are an absolute constant $c>0$ and a number $T_0(\beta)$ such that, for every $T\ge T_0(\beta)$ and every learner, some oblivious sequence of bids with Bernoulli observations of the revenue gives expected $\beta$-regret at least $c\beta^2\log T$.
\end{proposition}

The proof in Appendix~\ref{app:price} hides the bids at one of about $\frac12\log_2T$ geometric scales. Before its first observation equal to one, the learner follows the prices it would choose after a sequence of zeros, and for each such price the probabilities of a positive observation, summed over the hidden scales, are small. Together with parts~3 and~4 of Theorem~\ref{thm:reserves}, the minimax dependence on $T$ is of order $\log T$ for every fixed $b$ and $0<\beta<\alpha_b$ in this observation model.

\subsection{Boxes with diminishing returns}
\label{subsec:dr-box}

Consider rewards $f:[0,1]^n\to[0,1]$ with weak diminishing returns.
This means that $f(x+he_i)-f(x)\ge f(z+he_i)-f(z)$ for $x\le z$,
$x_i=z_i$ and $h\ge0$ whenever both increments stay in the box.
We give a coordinate estimate for the linearization of \citet{niazadeh2023greedy}.

Take a grid $\mathcal G=\{0=\rho_1<\cdots<\rho_m=1\}$.
The bi-greedy algorithm of \citet{niazadeh2020continuous} in its
discretized form starts with lower vector $\mathbf0$ and upper vector
$\one$. At stage $i$, it draws $s$ with probabilities $p_i$ and
sets coordinate $i$ of both vectors to $\rho_s$. After the last
stage the two vectors coincide. At a given stage write $x,z$ for the
current lower and upper vectors, $u_j=f(\rho_j,x_{-i})$ and
$v_j=f(\rho_j,z_{-i})$, with the displayed grid value inserted in
coordinate $i$. The local error for comparator index $j$ is
\begin{equation}
 r_j(p)=\sum_{s<j}p_s(u_j-u_s)+\sum_{s>j}p_s(v_j-v_s)
         -\frac12\sum_sp_s(u_s-u_1+v_s-v_m).
 \label{eq:dr-local}
\end{equation}
For a comparator $O_i=\rho_{j_i}$, the linearization of
\citet[Equation~(18) and equations~(20)--(22)]{niazadeh2023greedy} is
\begin{equation}
 \tfrac12 f(O)-\E f(\mathrm{out})
          \le\tfrac12\sum_{i=1}^n\E\,r_{j_i}(p_i).
 \label{eq:dr-comparison}
\end{equation}
For the distribution $q\in\Delta_m$ on comparator indices in a
given row, use the response
\begin{equation}
 p=\tfrac12q+\tfrac14 e_1+\tfrac14 e_m .
 \label{eq:dr-response}
\end{equation}
Computing this distribution and generating a prefix require no values
of $f$. The following bound uses one value of a point on the grid.

\begin{theorem}[Boxes with diminishing returns]
\label{thm:dr-box}
For rewards with weak diminishing returns, the response~\eqref{eq:dr-response}
satisfies Proposition~\ref{prop:local} at factor $1/2$ with dimension
$nm$, mass $n$ and coefficient bound two. In particular,
\[
 \reg_{1/2}(T;\mathcal G^n)\le12nm^{1/3}T^{2/3}+6nC_T .
\]
If each $f_t$ is $\Lambda$-Lipschitz in each coordinate, let
$\bar\Lambda=\max\{1,\Lambda\}$. A uniform grid with
$m=1+\lceil\bar\Lambda^{3/4}T^{1/4}\rceil$ gives
$\reg_{1/2}(T)\le18n\bar\Lambda^{1/4}T^{3/4}+6nC_T$.
\end{theorem}

Appendix~\ref{app:dr-box} proves the response identity
\[
 \ip q{r(p)}=-\frac12\sum_{h=1}^{m-1}
 (d_{h+1}-d_h)(Q_h-\tfrac12)^2\le0,\qquad
 d=u-v,\qquad Q_h=\sum_{j\le h}q_j,
\]
and verifies both rates. Weak diminishing returns makes $d$
nondecreasing. For coordinatewise Lipschitz rewards,
\citet[Theorem~8 and Corollary~4]{niazadeh2023greedy} give
$O(nm^{2/3}(\log m)^{1/3}T^{2/3})$ on the grid and
$O(n\bar\Lambda^{2/5}T^{4/5}(\log(e\bar\Lambda T))^{1/3})$
on the full box.

\section{Conclusion}
\label{sec:conclusion}

For combinatorial bandits with nonlinear rewards, an approximation proof supports learning from one feasible value per round once the linear term in the proof has a sampling law over feasible actions with bounded coefficients. The reward earned while estimating this term pays for the second-order cost of the estimate. For a fixed linearization with summable errors, one algorithm then attains expected regret $O(T^{2/3})$ at the factor of the proof and an upper bound independent of $T$ at every smaller factor. In Sections~\ref{sec:sets}--\ref{sec:applications} the sampling laws come from exchange processes on matroids, random feasible supports, moments of independent sets, and conditioning on the reserve of one bidder.

\medskip
\noindent\textit{AI disclosure.} ChatGPT and Claude assisted with literature
synthesis, manuscript revision and
proof verification.

\clearpage
\phantomsection\addcontentsline{toc}{section}{References}
\begingroup
\small
\raggedright
\bibliography{references}
\endgroup
\clearpage
\appendix

\section{\texorpdfstring{Proof of Proposition~\ref{prop:observability}}{Proof of the characterization of estimable coordinates}}
\label{app:observability}

\begin{proof}[Proof of Proposition~\ref{prop:observability}]
We prove that the representation is necessary, then that it is sufficient, and finally the formula for the smallest bound.

\emph{Necessity.} Suppose that an estimate $Z$ is unbiased for every $f\in\calF$ and every admissible observation law. The learner may randomize, so we collect all of its internal randomness in a seed $\omega$ that is drawn independently of the reward. The seed determines the action $P=P(\omega)$ that is played. The learner then sees one observation $Y\in[0,1]$ and returns $Z=z(\omega,Y)$ for some function $z$.

Since $Z$ is unbiased under every admissible law, it suffices to test it on one law. When the action $P$ is played, let $Y$ equal one with probability $f(P)$ and zero otherwise. This law takes values in $[0,1]$ and has conditional mean $f(P)$, so it is admissible. Under this law the return takes one of the two values
\begin{equation}
 Z_0(\omega)=z(\omega,0),\qquad Z_1(\omega)=z(\omega,1) .
 \label{eq:observability-returns}
\end{equation}
Both are functions of the seed alone, so they do not depend on $f$.

Fix the seed. With probability $1-f(P)$ the observation is zero and the return is $Z_0$, and with probability $f(P)$ it is one and the return is $Z_1$. Hence the conditional mean of the return is
\begin{equation}
 \E[Z\mid\omega]=(1-f(P))Z_0+f(P)Z_1=Z_0+(Z_1-Z_0)f(P) .
 \label{eq:observability-conditional}
\end{equation}
The products $Z_0$ and $Z_1f(P)$ are integrable. Under the zero reward the return is $Z_0$, and the estimate is integrable, so $\E|Z_0|<\infty$. Under $f$ the return equals $Z_1$ with conditional probability $f(P)$, so $\E[|Z_1|f(P)]\le\E|Z|<\infty$. Taking the expectation over the seed in~\eqref{eq:observability-conditional} and using $\E Z=L(f)$ therefore gives
\begin{equation}
 L(f)=\E Z_0+\E\bigl[(Z_1-Z_0)f(P)\bigr]\qquad(f\in\calF) .
 \label{eq:observability-mean}
\end{equation}

We next remove the term $\E Z_0$. Evaluating~\eqref{eq:observability-mean} at the zero function, which belongs to $\calF$, and using $L(0)=0$ gives $\E Z_0=0$. Thus~\eqref{eq:observability-mean} becomes
\begin{equation}
 L(f)=\E\bigl[(Z_1-Z_0)f(P)\bigr]\qquad(f\in\calF) .
 \label{eq:observability-reduced}
\end{equation}

We now split~\eqref{eq:observability-reduced} according to the played action. For each action $S$ define
\begin{equation}
 c_S=\E\bigl[(Z_1-Z_0)\ind\{P=S\}\bigr] .
 \label{eq:observability-coefficients}
\end{equation}
Before using~\eqref{eq:observability-coefficients} we make sure that every $c_S$ is finite. Let $\mathcal N$ be the set of actions $S$ with $f(S)=0$ for every $f\in\calF$. Under the test law, an action in $\mathcal N$ always yields the observation zero, so the value $Z_1$ is never returned on the event $\{P\in\mathcal N\}$. We may therefore redefine $Z_1=Z_0$ on this event. This changes neither the estimate nor~\eqref{eq:observability-reduced}, because $f(P)=0$ there, and it gives $c_S=0$ for $S\in\mathcal N$. For an action $S\notin\mathcal N$ choose $f\in\calF$ with $f(S)>0$. The bound $\E[|Z_1|f(P)]\le\E|Z|$ from above gives
\[
 f(S)\,\E\bigl[|Z_1|\ind\{P=S\}\bigr]\le\E\bigl[|Z_1|f(P)\bigr]<\infty .
\]
Dividing by $f(S)>0$ shows that $Z_1\ind\{P=S\}$ is integrable. Since $Z_0$ is integrable, $c_S$ in~\eqref{eq:observability-coefficients} is finite.

The family $\calX$ is finite and $f(P)=\sum_{S\in\calX}f(S)\ind\{P=S\}$. Substituting this sum into~\eqref{eq:observability-reduced} and exchanging the finite sum with the expectation gives
\[
 L(f)=\sum_{S\in\calX}f(S)\,\E\bigl[(Z_1-Z_0)\ind\{P=S\}\bigr]=\sum_{S\in\calX}c_Sf(S)\qquad(f\in\calF) .
\]
The coefficients~\eqref{eq:observability-coefficients} are built from $Z_0$, $Z_1$ and $P$, which depend only on the estimator. This is the required representation.

\emph{Sufficiency.} Suppose that $L(f)=\sum_Sc_Sf(S)$ on $\calF$ with coefficients independent of $f$, and put $A=\sum_S|c_S|$. If $A=0$, then $L$ vanishes on $\calF$, and the estimate that always returns zero is unbiased. Otherwise, draw an action $S$ with probability $|c_S|/A$, play it, observe $Y$, and return $A\operatorname{sign}(c_S)Y$. Given $S$, the observation has mean $f(S)$, so the return has conditional mean $A\operatorname{sign}(c_S)f(S)$. Averaging over the draw of $S$ gives
\[
 \sum_S\frac{|c_S|}A\cdot A\operatorname{sign}(c_S)f(S)=\sum_S|c_S|\operatorname{sign}(c_S)f(S)=\sum_Sc_Sf(S)=L(f) .
\]
The estimate is therefore unbiased for every admissible law. In the notation of~\eqref{eq:representation} it is a representation $L(f)=\E[af(P)]$ with $P=S$ and $a=A\operatorname{sign}(c_S)$, so $|a|\le A$.

\emph{Smallest bound.} Let $C_{\min}$ be the smallest $C$ for which a representation $L(f)=\E[af(P)]$ with $|a|\le C$ exists, and let $A_{\min}$ be the minimum of $\sum_S|c_S|$ over coefficient vectors that represent $L$. We show $C_{\min}=A_{\min}$.

First, every representation gives a coefficient vector of no larger norm. Let $L(f)=\E[af(P)]$ with $|a|\le C$, and put $c_S=\E[a\ind\{P=S\}]$, so that splitting the expectation according to the value of $P$ gives $L(f)=\sum_Sc_Sf(S)$. Moreover,
\[
 \sum_S|c_S|\le\sum_S\E\bigl[|a|\ind\{P=S\}\bigr]=\E|a|\le C .
\]
Hence $A_{\min}\le C$ for every admissible $C$, so $A_{\min}\le C_{\min}$.

Second, every coefficient vector gives a representation with bound equal to its norm. This is the construction in the sufficiency part. Hence $C_{\min}\le\sum_S|c_S|$ for every representing vector, so $C_{\min}\le A_{\min}$ once the minimum $A_{\min}$ is attained.

Third, the minimum is attained. The coefficient vectors that represent $L$ on $\calF$ form an affine subspace of $\R^{\calX}$, because the conditions $L(f)=\sum_Sc_Sf(S)$ are linear in $c$. This subspace is closed. Fix one representing vector $c^0$, and intersect the subspace with the $\ell_1$ ball of radius $\|c^0\|_1$. The intersection contains $c^0$ and is compact. The $\ell_1$ norm is continuous, so it attains its minimum on this set, and this minimum is $A_{\min}$. Combining the three steps gives $C_{\min}=A_{\min}$.
\end{proof}

\section{\texorpdfstring{Proof of Theorem~\ref{thm:main}}{Proof of the main theorem}}
\label{app:main}

The proof rests on an inequality for the mirror update whose quadratic coefficient is kept explicit. This lets us compare the cost of each update with the reward earned on a probe round. Theorem~\ref{thm:vector} uses the same inequality with zero shift.

\subsection{An inequality for the square-root regularizer}
\label{app:mirror}

Let $\chi\ge0$ and write $z_j=x_j+\chi$. The next lemma bounds one step of the mirror update with the regularizer $\Psi(x)=-2\sum_j\sqrt{x_j+\chi}$.

\begin{lemma}
\label{lem:mirror}
Let $x\in\calK$ with $z_j>0$ for all $j$, let $\eta>0$ and $w\in\R^d$ satisfy $\eta\sqrt{z_j}w_j<1$ for all $j$, and let $x^+$ minimize $D_\Psi(y,x)-\eta\ip wy$ over $y\in\calK$. Then every $u\in\calK$ satisfies
\begin{equation}
 \ip{u-x}{w}\le\frac{D_\Psi(u,x)-D_\Psi(u,x^+)}{\eta}
       +\eta\sum_j\frac{z_j^{3/2}w_j^2}{1-\eta\sqrt{z_j}w_j}.
 \label{eq:mirror}
\end{equation}
For $\chi=m/d$ the divergence between any two points of $\calK$ is at most $(6/5)\sqrt{md}$.
\end{lemma}

\begin{proof}
\emph{Differentiability at $x^+$.} The inequality~\eqref{eq:mirror} uses the gradient of $\Psi$ at $x^+$, so we first check that it exists. Each summand $-2\sqrt{y_j+\chi}$ is differentiable wherever $y_j+\chi>0$, which holds at every point of $\calK$ when $\chi>0$. For $\chi=0$ we must show that $x^+$ has no zero coordinate. Suppose, to the contrary, that $x^+_j=0$ for some $j$. For $0<\delta<1$ consider the point $y_\delta=(1-\delta)x^++\delta x$, which lies in $\calK$ by convexity.

We compare the summands of $\Psi$ at $y_\delta$ and at $x^+$ one coordinate at a time. Since $z_j=x_j>0$, coordinate $j$ of $y_\delta$ equals $\delta x_j$, so the summand for $j$ falls from $0$ to $-2\sqrt{\delta x_j}$. Every other coordinate $k$ with $x^+_k=0$ has $y_{\delta,k}=\delta x_k\ge0$, so its summand does not increase. For a coordinate with $x^+_k>0$ we have $y_{\delta,k}\ge(1-\delta)x^+_k$, and $\sqrt{1-\delta}\ge1-\delta$ gives $\sqrt{y_{\delta,k}}\ge\sqrt{x^+_k}-\delta\sqrt{x^+_k}$. Adding the three cases,
\[
 \Psi(y_\delta)-\Psi(x^+)\le-2\sqrt{\delta x_j}+2\delta\sum_k\sqrt{x^+_k}\le-2\sqrt{\delta x_j}+2\delta\sqrt d .
\]
The rest of the objective $D_\Psi(y,x)-\eta\ip wy$ equals $-\ip{\nabla\Psi(x)+\eta w}{y}$ plus a constant. It is linear in $y$, so it changes by $\delta\ip{\nabla\Psi(x)+\eta w}{x^+-x}$, which is at most a constant $c$ times $\delta$. The objective therefore drops by at least $2\sqrt{\delta x_j}-(2\sqrt d+c)\delta$. This is positive for small $\delta$, so $y_\delta$ has a smaller objective than $x^+$. This contradicts the optimality of $x^+$.

\emph{A one-step inequality.} The objective $y\mapsto D_\Psi(y,x)-\eta\ip wy$ is convex, and its gradient at $x^+$ is $\nabla\Psi(x^+)-\nabla\Psi(x)-\eta w$. Since $x^+$ minimizes it over the convex set $\calK$, the first-order optimality condition gives
\begin{equation}
 \eta\ip{w}{u-x^+}\le\ip{\nabla\Psi(x^+)-\nabla\Psi(x)}{u-x^+}\qquad(u\in\calK) .
 \label{eq:mirror-optimality}
\end{equation}
Next we rewrite the right side of~\eqref{eq:mirror-optimality} with divergences. By definition $D_\Psi(y,x)=\Psi(y)-\Psi(x)-\ip{\nabla\Psi(x)}{y-x}$. Writing out $D_\Psi(u,x)$, $D_\Psi(u,x^+)$ and $D_\Psi(x^+,x)$ in this way, the values of $\Psi$ cancel and the gradient terms combine to
\begin{equation}
 D_\Psi(u,x)-D_\Psi(u,x^+)-D_\Psi(x^+,x)=\ip{\nabla\Psi(x^+)-\nabla\Psi(x)}{u-x^+} .
 \label{eq:three-point}
\end{equation}
Substituting~\eqref{eq:three-point} into~\eqref{eq:mirror-optimality} and adding $\eta\ip{w}{x^+-x}$ to both sides gives
\begin{equation}
 \eta\ip{w}{u-x}\le D_\Psi(u,x)-D_\Psi(u,x^+)+
       \Bigl[\eta\ip{w}{x^+-x}-D_\Psi(x^+,x)\Bigr].
 \label{eq:mirror-step}
\end{equation}

\emph{The bracket in~\eqref{eq:mirror-step}.} The bracket splits into a sum over coordinates, and we bound each summand. Fix $j$ and write $a=\sqrt{y_j+\chi}$ and $c=\sqrt{x_j+\chi}$, so that $\partial_j\Psi(x)=-1/c$ and $y_j-x_j=a^2-c^2$. The $j$th summand of $D_\Psi(y,x)$ is therefore
\begin{equation}
 -2a+2c+\frac{a^2-c^2}c=\frac{a^2-2ac+c^2}c=\frac{(a-c)^2}c .
 \label{eq:sqrt-divergence}
\end{equation}
Now take $y=x^+$ and put $\sigma=a-c$, so that $x_j^+-x_j=a^2-c^2=(c+\sigma)^2-c^2=2c\sigma+\sigma^2$. By~\eqref{eq:sqrt-divergence}, coordinate $j$ contributes to the bracket
\[
 \eta w_j(2c\sigma+\sigma^2)-\frac{\sigma^2}c=2\eta w_jc\,\sigma-\frac{1-\eta w_jc}{c}\sigma^2 .
\]
By assumption $\eta w_jc<1$, so the coefficient of $\sigma^2$ is negative and this is a concave quadratic in $\sigma$. A quadratic $\lambda\sigma-\kappa\sigma^2$ with $\kappa>0$ attains its maximum $\lambda^2/(4\kappa)$ at $\sigma=\lambda/(2\kappa)$. With $\lambda=2\eta w_jc$ and $\kappa=(1-\eta w_jc)/c$, the contribution of coordinate $j$ is at most
\[
 \frac{4\eta^2w_j^2c^2}{4(1-\eta w_jc)/c}=\frac{\eta^2w_j^2c^3}{1-\eta w_jc} ,
\]
and $c^3=z_j^{3/2}$, $c=\sqrt{z_j}$. Summing over $j$, inserting the result into~\eqref{eq:mirror-step} and dividing by $\eta$ proves~\eqref{eq:mirror}.

\emph{The divergence bound for $\chi=m/d$.} Fix $x,y\in\calK$. By~\eqref{eq:sqrt-divergence}, $D_\Psi(y,x)$ is the sum over $j$ of $(a-c)^2/c$, where $a,c\ge\sqrt\chi$ because all coordinates are nonnegative. We bound each summand by a multiple of $|y_j-x_j|$. If $y_j\ge x_j$, then $a\ge c$ and
\[
 \frac{(a-c)^2}c\le\frac{(a-c)(a+c)}c=\frac{y_j-x_j}c\le\frac{y_j-x_j}{\sqrt\chi} .
\]
Suppose next that $y_j<x_j$, so that $c>a$, and put $v=c/\sqrt\chi\ge1$. Using $(c-a)^2=(c-a)(c^2-a^2)/(c+a)=(c-a)(x_j-y_j)/(c+a)$ and $a\ge\sqrt\chi$, we get
\[
 \frac{(c-a)^2}c=(x_j-y_j)\frac{c-a}{c(c+a)}\le(x_j-y_j)\frac{c-\sqrt\chi}{c(c+\sqrt\chi)}=\frac{x_j-y_j}{\sqrt\chi}\cdot\frac{v-1}{v(v+1)} .
\]
The inequality uses that $(c-a)/(c+a)$ decreases in $a$. The last factor satisfies $(v-1)/(v(v+1))\le1/5$, because $v(v+1)-5(v-1)=v^2-4v+5=(v-2)^2+1>0$. Hence the summand is at most $(x_j-y_j)/(5\sqrt\chi)$.

Adding the two cases, the coordinates with $y_j\ge x_j$ contribute at most $\sum_jy_j/\sqrt\chi\le m/\sqrt\chi$, since $\|y\|_1\le m$. The coordinates with $y_j<x_j$ contribute at most $\sum_jx_j/(5\sqrt\chi)\le m/(5\sqrt\chi)$, since $\|x\|_1\le m$. With $\chi=m/d$, this gives
\[
 D_\Psi(y,x)\le\frac{6m}{5\sqrt{m/d}}=\frac65\sqrt{md} .\qedhere
\]
\end{proof}

\subsection{\texorpdfstring{Proof of Theorem~\ref{thm:main}}{Proof of the main theorem}}
\label{app:main-proof}

The proof first bounds the cumulative pairing of the estimates with the comparator, for any exploration probabilities that are predictable and nonincreasing. The schedule~\eqref{eq:reward-schedule} enters only at the end.

\begin{proof}[Proof of Theorem~\ref{thm:main}]
Write $\E_t$ for the expectation conditional on the past and on the current reward, before the learner randomizes on round $t$. Under $\E_t$ the point $x_t$ and the probability $\gamma_t$ are fixed. Let $H_t$ and $Q_t$ be the expected rewards of the branch without a probe and of the probe branch, and let $H_t^Y$ and $Q_t^Y$ be the corresponding expected observations. By~\eqref{eq:noise},
\begin{equation}
 |H_t^Y-H_t|\le b_t,\qquad|Q_t^Y-Q_t|\le b_t .
 \label{eq:main-branch-bias}
\end{equation}
Put $v_t=v_{f_t}(x_t)$, $\mu_t=\E_tg_t$ and $A=A_{\rm c}$.

We first bound the bias of the estimate. On the branch without a probe $g_t=0$. On the probe branch, which has probability $\gamma_t$, the learner draws $(a,P)$, plays $P$ and sets $g_t=aY_t/\gamma_t$. The factor $\gamma_t$ cancels, so
\[
 \mu_t=\E_tg_t=\E\bigl[a\,\E[Y_t\mid\mathscr G_t]\bigr],
\]
where the outer expectation is over the probe draw. The representation of the field gives $v_t=\E[af_t(P)]$. Subtracting the two expressions and pairing with $u-x_t$, for a representative $u=u(O)$, gives
\begin{equation}
 |\ip{u-x_t}{\mu_t-v_t}|=\Bigl|\E\Bigl[\ip{a}{u-x_t}\bigl(\E[Y_t\mid\mathscr G_t]-f_t(P)\bigr)\Bigr]\Bigr|\le b_t\,\E|\ip{a}{u-x_t}| .
 \label{eq:main-bias}
\end{equation}
The inequality uses~\eqref{eq:noise}, which bounds the difference inside the expectation by $b_t$. It remains to show $\E|\ip{a}{u-x_t}|\le\Lambda-1$. For a joint draw this is the directional bound in~\eqref{eq:joint-estimate}, with $\Lambda=L+1$. For a coordinate draw, the sampler picks a coordinate $J$ with probability $p_J$ and returns $a=a_J\mathbf e_J/p_J$, where $|a_J|\le C$. Hence
\[
 \E|\ip{a}{u-x_t}|=\sum_jp_j\cdot\frac{\E|a_j|\,|u_j-x_{t,j}|}{p_j}\le C\sum_j|u_j-x_{t,j}|\le C\bigl(\|u\|_1+\|x_t\|_1\bigr)\le2Cm .
\]
Since $Cm\ge1$, we have $2Cm\le3Cm-1=\Lambda-1$. In both cases~\eqref{eq:main-bias} is at most $(\Lambda-1)b_t$.

We next show that, for both samplers,
\begin{equation}
 \E\sup_{u\in\mathcal U}\sum_{t=1}^T\ip{u-x_t}{\mu_t}
 \le\frac{24}{5}A\,\E[\gamma_T^{-2}]+\E\sum_{t=1}^T\gamma_tQ_t^Y ,
 \label{eq:main-mirror-expected}
\end{equation}
where $\mathcal U$ consists of one fixed representative for the coordinate sampler and of all representatives for the joint sampler. The step sizes decrease, and the divergence terms still telescope. Indeed, if $0\le D_t\le D_{\max}$ and $\eta_t$ is nonincreasing, then
\begin{equation}
 \sum_{t=1}^T\frac{D_t-D_{t+1}}{\eta_t}
 \le\frac{D_1}{\eta_1}+\sum_{t=2}^TD_t\Bigl(\frac1{\eta_t}-\frac1{\eta_{t-1}}\Bigr)
 \le\frac{D_{\max}}{\eta_1}+D_{\max}\sum_{t=2}^T\Bigl(\frac1{\eta_t}-\frac1{\eta_{t-1}}\Bigr)
 =\frac{D_{\max}}{\eta_T}.
 \label{eq:weighted-telescoping}
\end{equation}

For the coordinate sampler, put $M=m^{3/2}\sqrt d$, $z_j=x_{t,j}+m/d$ and $p_j=p_j(x_t)$. The bounds $p_j\ge\pi_j(x_t)$ and $z_j\ge m/d$ give, by the definition~\eqref{eq:coordinate-law},
\begin{equation}
 \frac{z_j^{3/2}}{p_j^2}\le\frac{z_j^{3/2}}{\pi_j^2}=(2m)^{3/2}\sqrt d=2^{3/2}M,
 \qquad
 \frac{\sqrt{z_j}}{p_j}\le\frac{(2m)^{3/4}d^{1/4}}{z_j^{1/4}}\le2^{3/4}\sqrt{md} .
 \label{eq:main-ratios}
\end{equation}
We now check the condition of Lemma~\ref{lem:mirror} with $w=g_t$ and $\eta_t=\gamma_t^2/(4C^2M)$. On the branch without a probe $g_t=0$, and the condition holds trivially. On a probe of coordinate $j$, only coordinate $j$ of $g_t$ is nonzero, and $|g_{t,j}|=|a_j|Y_t/(\gamma_tp_j)\le C/(\gamma_tp_j)$. With the second ratio in~\eqref{eq:main-ratios},
\[
 \eta_t\sqrt{z_j}|g_{t,j}|\le\frac{\gamma_t^2}{4C^2M}\cdot\frac C{\gamma_t}\cdot\frac{\sqrt{z_j}}{p_j}\le\frac{\gamma_t}{4CM}\cdot2^{3/4}\sqrt{md}=\frac{2^{3/4}\gamma_t}{4Cm} .
\]
The last step uses $\sqrt{md}/M=1/m$, and the right side is less than $1/4$ because $\gamma_t\le1/2$, $2^{3/4}<2$ and $Cm\ge1$. Lemma~\ref{lem:mirror} therefore applies, and every denominator $1-\eta_t\sqrt{z_j}g_{t,j}$ in~\eqref{eq:mirror} is at least $3/4$. The second term of~\eqref{eq:mirror} is then at most $\frac43\eta_t\sum_iz_i^{3/2}g_{t,i}^2$.

Next we bound this second-order term by the reward of the probe. On a probe of coordinate $j$, using $a_j^2\le C^2$, $Y_t^2\le Y_t$ and the first ratio in~\eqref{eq:main-ratios},
\[
 \sum_iz_i^{3/2}g_{t,i}^2=\frac{z_j^{3/2}a_j^2Y_t^2}{\gamma_t^2p_j^2}\le\frac{C^2Y_t}{\gamma_t^2}\cdot\frac{z_j^{3/2}}{p_j^2}\le\frac{2^{3/2}C^2M}{\gamma_t^2}Y_t .
\]
On the branch without a probe the sum is zero, and the probe branch has probability $\gamma_t$ and mean observation $Q_t^Y$. Taking $\E_t$ therefore gives
\begin{equation}
 \frac43\eta_t\E_t\sum_iz_i^{3/2}g_{t,i}^2\le\frac43\cdot\frac{\gamma_t^2}{4C^2M}\cdot\gamma_t\cdot\frac{2^{3/2}C^2M}{\gamma_t^2}Q_t^Y=\frac{2^{3/2}}3\gamma_tQ_t^Y\le\gamma_tQ_t^Y ,
 \label{eq:main-second}
\end{equation}
since $2^{3/2}<3$. This is the cancellation described after Theorem~\ref{thm:main}. The second-order cost of the update is at most the probability of a probe times the mean observation of the probe.

We now sum~\eqref{eq:mirror} over $t=1,\ldots,T$ with $w=g_t$, $\eta=\eta_t$ and a fixed $u$. Write $D_t=D_\Psi(u,x_t)$, which satisfies $0\le D_t\le(6/5)\sqrt{md}$ by Lemma~\ref{lem:mirror}. The step sizes $\eta_t$ are nonincreasing because $\gamma_t$ is. Hence~\eqref{eq:weighted-telescoping} bounds the sum of the divergence terms by
\[
 \frac65\sqrt{md}\cdot\frac1{\eta_T}=\frac65\sqrt{md}\cdot\frac{4C^2M}{\gamma_T^2}=\frac{24}5\cdot\frac{C^2dm^2}{\gamma_T^2}=\frac{24}5\cdot\frac A{\gamma_T^2} ,
\]
where we used $\sqrt{md}\,M=m^2d$. For a fixed $u$, the pairing $\ip{u-x_t}{g_t}$ has conditional expectation $\ip{u-x_t}{\mu_t}$, because $x_t$ is fixed under $\E_t$. Taking expectations in the summed inequality and using~\eqref{eq:main-second} for the second-order terms proves~\eqref{eq:main-mirror-expected} for the coordinate sampler.

Consider the joint sampler, with $\Psi(x)=\|x\|_2^2/2$ and $\eta_t=\gamma_t^2/B^2$. For this regularizer $D_\Psi(y,x)=\|y-x\|_2^2/2$. The derivation of~\eqref{eq:mirror-step} used only that $\Psi$ is convex and differentiable, so it applies with $w=g_t$ and $\eta=\eta_t$. Its bracket equals $\eta_t\ip{g_t}{\sigma}-\|\sigma\|_2^2/2$ with $\sigma=x_{t+1}-x_t$, and the maximum of this concave quadratic over $\sigma\in\R^d$ is $\eta_t^2\|g_t\|_2^2/2$, attained at $\sigma=\eta_tg_t$. Dividing~\eqref{eq:mirror-step} by $\eta_t$ gives
\begin{equation}
 \ip{u-x_t}{g_t}\le
 \frac{\|u-x_t\|_2^2-\|u-x_{t+1}\|_2^2}{2\eta_t}
 +\frac{\eta_t}2\|g_t\|_2^2 \qquad(u\in\calK) .
 \label{eq:euclid-mirror}
\end{equation}

For the joint sampler we bound the expectation of the supremum over comparators, which requires a further argument because $u$ may then depend on the whole run. We use the auxiliary learner of \citet{pedramfar2026journal}. For the proof only, define a second sequence $y_t\in\calK$ by $y_1=x_1$ and
\[
 y_{t+1}\in\argmin_{y\in\calK}\Bigl\{\frac12\|y-y_t\|_2^2-\eta_t\ip{\mu_t-g_t}{y}\Bigr\} .
\]
This is the same Euclidean update applied to the vectors $\mu_t-g_t$, so~\eqref{eq:euclid-mirror} holds for it with $y_t$ in place of $x_t$ and $\mu_t-g_t$ in place of $g_t$. For every $u\in\calK$ we split the pairing with the mean estimate into three parts,
\begin{equation}
 \ip{u-x_t}{\mu_t}
 =\ip{u-x_t}{g_t}+\ip{u-y_t}{\mu_t-g_t}+\ip{y_t-x_t}{\mu_t-g_t} .
 \label{eq:main-aux-split}
\end{equation}
The last part does not depend on $u$. Under $\E_t$ the points $x_t$ and $y_t$ are fixed and $\E_tg_t=\mu_t$, so the last part has conditional mean zero. We sum~\eqref{eq:main-aux-split} over $t$ and apply~\eqref{eq:euclid-mirror} to the first two parts. The squared distances between points of $\calK$ are at most $D^2$, so~\eqref{eq:weighted-telescoping} bounds the telescoping terms of each sequence by $D^2/(2\eta_T)$, uniformly in $u$. Together they contribute at most
\[
 \frac{D^2}{\eta_T}=\frac{B^2D^2}{\gamma_T^2}=\frac A{\gamma_T^2} .
\]
The quadratic terms are $\frac{\eta_t}2\bigl(\|g_t\|_2^2+\|\mu_t-g_t\|_2^2\bigr)$. Since $\mu_t=\E_tg_t$, the conditional variance identity gives $\E_t\|\mu_t-g_t\|_2^2=\E_t\|g_t\|_2^2-\|\mu_t\|_2^2\le\E_t\|g_t\|_2^2$. On the probe branch $g_t=aY_t/\gamma_t$ with $\|a\|_2\le B$ and $Y_t^2\le Y_t$, and this branch has probability $\gamma_t$ and mean observation $Q_t^Y$. Hence
\[
 \frac{\eta_t}2\E_t\bigl[\|g_t\|_2^2+\|\mu_t-g_t\|_2^2\bigr]
 \le\eta_t\E_t\|g_t\|_2^2
 \le\eta_t\cdot\gamma_t\cdot\frac{B^2}{\gamma_t^2}Q_t^Y
 =\gamma_tQ_t^Y .
\]
The bounds on the telescoping terms hold for every $u$, so we may take the supremum over $u$ before the expectation. Taking expectations then proves~\eqref{eq:main-mirror-expected} for the joint sampler, with $1$ in place of $24/5$.

We now compare the reward of the play with the comparator. Fix a comparator $O$ and write $u=u(O)$. On round $t$ the learner plays the action $A(x_t)$ with probability $1-\gamma_t$ and a probe with probability $\gamma_t$, so the conditional mean reward of the play is
\begin{equation}
 r_t=(1-\gamma_t)H_t+\gamma_tQ_t .
 \label{eq:main-rt}
\end{equation}
Adding and subtracting $H_t$ splits the gap to the comparator into two parts,
\begin{equation}
 \alpha f_t(O)-r_t=\bigl(\alpha f_t(O)-H_t\bigr)+\gamma_t\bigl(H_t-Q_t\bigr) .
 \label{eq:main-split}
\end{equation}
The linearization~\eqref{eq:comparison} with error $e_t$ bounds the first part by $\ip{u-x_t}{v_t}+e_t$, and~\eqref{eq:main-bias} replaces $v_t$ by the mean estimate $\mu_t$ at a cost of $(\Lambda-1)b_t$. Hence
\begin{equation}
 \alpha f_t(O)-H_t\le\ip{u-x_t}{\mu_t}+(\Lambda-1)b_t+e_t .
 \label{eq:main-first-part}
\end{equation}
For the second part we pass from rewards to observations. By~\eqref{eq:main-branch-bias}, the difference $H_t-Q_t$ differs from $H_t^Y-Q_t^Y$ by at most $2b_t$. Since $\gamma_t\le1/2$,
\[
 \gamma_t(H_t-Q_t)\le\gamma_t(H_t^Y-Q_t^Y)+b_t .
\]
The mean observation of round $t$ is $\E_tY_t=(1-\gamma_t)H_t^Y+\gamma_tQ_t^Y$. Subtracting $Q_t^Y$ from both sides gives $\E_tY_t-Q_t^Y=(1-\gamma_t)(H_t^Y-Q_t^Y)$. With $s_t=\gamma_t/(1-\gamma_t)$ this reads
\begin{equation}
 \gamma_t(H_t^Y-Q_t^Y)=s_t\E_tY_t-s_tQ_t^Y .
 \label{eq:main-second-part}
\end{equation}
Inserting~\eqref{eq:main-first-part} and~\eqref{eq:main-second-part} into~\eqref{eq:main-split} gives, for every round,
\begin{equation}
 \alpha f_t(O)-r_t\le\ip{u-x_t}{\mu_t}+s_t\E_tY_t-s_tQ_t^Y+\Lambda b_t+e_t .
 \label{eq:main-round}
\end{equation}

We sum~\eqref{eq:main-round} over $t$ and take expectations. The expected sum of $r_t$ is the learner's expected reward $R_T$. For the coordinate sampler the comparator is fixed before play, and~\eqref{eq:main-mirror-expected} bounds the expected sum of the pairings. For the joint sampler~\eqref{eq:main-mirror-expected} holds with the supremum over comparators inside the expectation. In both cases the pairings contribute at most
\[
 \frac{24}5A\,\E[\gamma_T^{-2}]+\E\sum_{t=1}^T\gamma_tQ_t^Y .
\]
Since $1-\gamma_t\le1$, we have $s_t\ge\gamma_t$, and $Q_t^Y\ge0$. The term $\gamma_tQ_t^Y$ above is therefore cancelled by the term $-s_tQ_t^Y$ of~\eqref{eq:main-round}. The number $s_t$ is fixed before the randomness of round $t$, so $\E[s_t\E_tY_t]=\E[s_tY_t]$. The terms $\Lambda b_t$ and $e_t$ add up to $\Lambda C_T+E_T$. Maximizing over $O$ gives
\begin{equation}
 \reg_\alpha(T)\le\frac{24}5A\,\E[\gamma_T^{-2}]
      +\E\sum_{t=1}^Ts_tY_t+\Lambda C_T+E_T .
 \label{eq:main-sum}
\end{equation}

We next evaluate the two exploration terms of~\eqref{eq:main-sum} under the schedule~\eqref{eq:reward-schedule}. Since $\gamma_t\le1/2$, we have $1-\gamma_t\ge1/2$, and therefore
\[
 s_t\le2\gamma_t\le3A^{1/3}(1+U_{t-1})^{-1/3} .
\]
The observation $Y_t$ is the length of the interval $[U_{t-1},U_t]$, and every $v$ in this interval satisfies $v\le U_t\le1+U_{t-1}$, so $v^{-1/3}\ge(1+U_{t-1})^{-1/3}$. Bounding $(1+U_{t-1})^{-1/3}Y_t$ by the integral of $v^{-1/3}$ over the interval gives
\begin{equation}
 \sum_{t=1}^Ts_tY_t\le3A^{1/3}\sum_{t=1}^T\int_{U_{t-1}}^{U_t}v^{-1/3}\dd v
 =3A^{1/3}\int_0^{U_T}v^{-1/3}\dd v=\frac92A^{1/3}U_T^{2/3} .
 \label{eq:main-explore}
\end{equation}
For the first term, the schedule gives
\[
 \gamma_T^{-2}=\max\Bigl\{4,\ \frac49A^{-2/3}(1+U_{T-1})^{2/3}\Bigr\} ,
\]
and multiplying by $\frac{24}5A$,
\begin{equation}
 \frac{24}5A\gamma_T^{-2}
 =\max\left\{\frac{96}5A,\ \frac{32}{15}A^{1/3}(1+U_{T-1})^{2/3}\right\}
 \le20A+\frac{32}{15}A^{1/3}U_T^{2/3} .
 \label{eq:main-div-final}
\end{equation}
The last inequality uses $(1+u)^{2/3}\le1+u^{2/3}$, the bound $A^{1/3}\le A$ that holds because $A\ge1$, the inequalities $\frac{32}{15}<\frac{96}5\le20$, and $U_{T-1}\le U_T$.

We now prove~\eqref{eq:main-reward}. Inserting~\eqref{eq:main-explore} and~\eqref{eq:main-div-final} into~\eqref{eq:main-sum} gives
\[
 \reg_\alpha(T)\le20A+\Bigl(\frac{32}{15}+\frac92\Bigr)A^{1/3}\E U_T^{2/3}+\Lambda C_T+E_T .
\]
The function $v\mapsto v^{2/3}$ is concave, so Jensen's inequality gives $\E U_T^{2/3}\le(\E U_T)^{2/3}$. By~\eqref{eq:noise}, the expected sum of the observations is at most the expected sum of the rewards plus the total bias, so $\E U_T\le R_T+C_T$. Since $\frac{32}{15}+\frac92<\frac{20}3$, this proves~\eqref{eq:main-reward}.

We next prove~\eqref{eq:main-endpoint}. If $T\ge27A$, then $T^{2/3}\ge9A^{2/3}$, which is equivalent to $\frac{96}5A\le\frac{32}{15}A^{1/3}T^{2/3}$. Since also $1+U_{T-1}\le T$, both entries of the maximum in~\eqref{eq:main-div-final} are at most $\frac{32}{15}A^{1/3}T^{2/3}$. Since $U_T\le T$, the right side of~\eqref{eq:main-explore} is at most $\frac92A^{1/3}T^{2/3}$. Inserting these two bounds into~\eqref{eq:main-sum} gives the coefficient $\frac{32}{15}+\frac92<7$. Suppose next that $T<27A$. Then $T^{1/3}<3A^{1/3}$, and the trivial bound gives $\reg_\alpha(T)\le T=T^{1/3}T^{2/3}<3A^{1/3}T^{2/3}$.

Finally suppose that $\gamma_t=\gamma$ for every round and that $\beta\le(1-\gamma)\alpha$. Since $f_t(O)\ge0$, we then have $\beta f_t(O)\le(1-\gamma)\alpha f_t(O)$. Together with~\eqref{eq:main-rt} and~\eqref{eq:main-first-part}, this gives
\[
 \beta f_t(O)-r_t\le(1-\gamma)\bigl(\alpha f_t(O)-H_t\bigr)-\gamma Q_t\le(1-\gamma)\bigl(\ip{u-x_t}{\mu_t}+(\Lambda-1)b_t+e_t\bigr)-\gamma Q_t .
\]
By~\eqref{eq:main-branch-bias}, $-\gamma Q_t\le-\gamma Q_t^Y+\gamma b_t$. We sum over $t$, take expectations and apply~\eqref{eq:main-mirror-expected} with $\gamma_T=\gamma$. The quadratic terms contribute at most $(1-\gamma)\gamma Q_t^Y\le\gamma Q_t^Y$ per round, and the term $-\gamma Q_t^Y$ cancels them. The divergence terms contribute at most $(1-\gamma)\frac{24}5A/\gamma^2\le5A/\gamma^2$. The bias terms contribute at most $\bigl((1-\gamma)(\Lambda-1)+\gamma\bigr)b_t\le\Lambda b_t$ per round, and the errors at most $e_t$. This proves~\eqref{eq:main-strict}. For~\eqref{eq:main-endpoint-gamma}, take $\beta=(1-\gamma)\alpha$. The definition~\eqref{eq:regret} gives $\reg_\alpha(T)=\reg_\beta(T)+\gamma\alpha\max_O\sum_tf_t(O)$, and the last term is at most $\gamma T$ because $\alpha\le1$ and $f_t(O)\le1$.
\end{proof}

\section{\texorpdfstring{Proof of Theorem~\ref{thm:vector}}{Proof for joint estimates with weighted moments}}
\label{app:vector}

The proof uses the coordinate bound of Lemma~\ref{lem:mirror} with zero shift. The cumulative update~\eqref{eq:vector-ftrl} lets us charge the range of the regularizer instead of a divergence, which can be unbounded near the boundary of $\calK$.

\begin{proof}[Proof of Theorem~\ref{thm:vector}]
\emph{The decisions are positive.} The update~\eqref{eq:vector-ftrl} divides by the coordinates of the decision through the gradient of $R$, so we first show that every decision is positive. The objective in~\eqref{eq:vector-ftrl} is continuous and strictly concave on the compact convex set $\calK$, so its maximizer exists and is unique. Fix a positive point $x^\circ$ of $\calK$, and let $x$ be a point of $\calK$ with $x_j=0$ for some $j$. For $0<\delta<1$ the point $(1-\delta)x+\delta x^\circ$ lies in $\calK$, and its coordinate $j$ equals $\delta x^\circ_j>0$.

Write $y_\delta$ for this point. The comparison of the square roots is the one in the proof of Lemma~\ref{lem:mirror}, with $x$ in place of $x^+$ and $x^\circ$ in place of the old decision. Coordinate $j$ contributes $\sqrt{\delta x^\circ_j}$, the other zero coordinates of $x$ do not decrease, and each positive coordinate loses at most $\delta\sqrt{x_k}$. Hence
\[
 \sum_k\sqrt{y_{\delta,k}}-\sum_k\sqrt{x_k}\ge\sqrt{\delta x^\circ_j}-\delta\sqrt d .
\]
The linear term of the objective changes by a constant times $\delta$. For small $\delta$ the gain of order $\sqrt\delta$ is larger, so the objective at $y_\delta$ exceeds its value at $x$, and $x$ is not a maximizer. Hence every maximizer is positive. This includes the first decision, which minimizes $R$. Each estimate $g_s$ with $s<t$ is finite because it is computed at a positive decision, so the argument applies on every round.

\emph{Properties of the reweighted law.} Fix a positive $x$. Since $\E_{\mathbb Q_x}W_x(a)=U(x)$, the density $(1+W_x(a)/U(x))/2$ in~\eqref{eq:vector-tilt} has mean one under $\mathbb Q_x$, so $\mathbb Q'_x$ is a probability law. When $U(x)>0$, multiplying the two formulas in~\eqref{eq:vector-tilt} cancels the factor $1+W_x(a)/U(x)$, so $a'\dd\mathbb Q'_x=a\dd\mathbb Q_x$. Every expectation that is linear in $a'$ is therefore the same under the new law as the corresponding expectation in $a$ under the reference law. In particular,
\begin{equation}
 \E_{\mathbb Q'_x}[a'f(P)]=v_f(x),\qquad
 \E_{\mathbb Q'_x}|\ip{a'}{u(O)-x}|=\E_{\mathbb Q_x}|\ip{a}{u(O)-x}|\le L .
 \label{eq:vector-law}
\end{equation}
When $U(x)=0$ both sides of each statement are zero, because then $a=0$ and $a'=0$ almost surely.

\emph{Pointwise bounds on a probe.} The bound $W_x(a')\le U(x)\le V$, shown after Theorem~\ref{thm:vector}, holds on every draw. Since both terms of $W_x$ are nonnegative, it gives two consequences:
\[
 \sum_jx_j^{3/2}(a'_j)^2\le V,\qquad\tau x_j(a'_j)^2\le V\quad\text{for every }j .
\]
The second gives $\sqrt{x_j}|a'_j|\le\sqrt{V/\tau}\le V$, because $\tau V\ge1$. On a probe $g_t=a'Y_t/\gamma_t$ with $0\le Y_t\le1$, so with $\eta_t=\gamma_t^2/(2V)$ and $Y_t^2\le Y_t$ these bounds give
\begin{equation}
 \sum_jx_{t,j}^{3/2}g_{t,j}^2\le\frac{V}{\gamma_t^2}Y_t,\qquad
 \eta_t\sqrt{x_{t,j}}|g_{t,j}|\le\frac{\gamma_t^2}{2V}\cdot\frac V{\gamma_t}=\frac{\gamma_t}2\le\frac14 .
 \label{eq:vector-pointwise}
\end{equation}
On rounds without a probe $g_t=0$, and both bounds hold trivially.

\emph{A potential for the cumulative update.} Put $z_t=\sum_{s\le t}g_s$ with $z_0=0$, and define
\[
 F_t(z)=\max_{x\in\calK}\Bigl\{\ip{z}{x}-\frac{R(x)}{\eta_t}\Bigr\} .
\]
By~\eqref{eq:vector-ftrl}, the decision $x_t$ attains $F_t(z_{t-1})$, and two further properties of $F_t$ are used below. First, $F_1(0)=0$, because $R\ge0$ with minimum zero. Second, $F_{t+1}(z)\le F_t(z)$ for every $z$, because $R\ge0$ and $\eta_{t+1}\le\eta_t$.

\emph{One round.} Fix $t$, and let $y$ attain $F_t(z_t)$. Since $z_t=z_{t-1}+g_t$,
\[
 F_t(z_t)-F_t(z_{t-1})-\ip{g_t}{x_t}=\ip{g_t}{y-x_t}+\ip{z_{t-1}}{y-x_t}-\frac{R(y)-R(x_t)}{\eta_t} .
\]
The decision $x_t$ maximizes the concave function $x\mapsto\ip{z_{t-1}}{x}-R(x)/\eta_t$ over $\calK$, so the first-order optimality condition gives $\ip{z_{t-1}}{y-x_t}\le\ip{\nabla R(x_t)}{y-x_t}/\eta_t$. Substituting this bound, the last two terms are at most
\[
 \frac{\ip{\nabla R(x_t)}{y-x_t}-R(y)+R(x_t)}{\eta_t}=-\frac{D_R(y,x_t)}{\eta_t} .
\]
The regularizer $R$ differs from $\Psi$ with $\chi=0$ by a constant, so it has the same divergence. The bound on the bracket in the proof of Lemma~\ref{lem:mirror} holds for every $y$, so it applies with $w=g_t$. By~\eqref{eq:vector-pointwise}, every denominator in that bound is at least $3/4$. Hence
\begin{equation}
 F_t(z_t)-F_t(z_{t-1})-\ip{g_t}{x_t}\le\ip{g_t}{y-x_t}-\frac{D_R(y,x_t)}{\eta_t}\le\frac43\eta_t\sum_jx_{t,j}^{3/2}g_{t,j}^2\le2\eta_t\sum_jx_{t,j}^{3/2}g_{t,j}^2 .
 \label{eq:vector-round}
\end{equation}

\emph{Summing over the rounds.} The increments of $F$ telescope up to a correction from the change of step size:
\[
 \sum_{t=1}^T\bigl[F_t(z_t)-F_t(z_{t-1})\bigr]=F_T(z_T)-F_1(z_0)+\sum_{t=1}^{T-1}\bigl[F_t(z_t)-F_{t+1}(z_t)\bigr] .
\]
Each bracket in the last sum is nonnegative and $F_1(z_0)=0$, so the left side is at least $F_T(z_T)$. Summing~\eqref{eq:vector-round} over $t$ gives
\[
 F_T(z_T)\le\sum_{t=1}^T\ip{g_t}{x_t}+2\sum_{t=1}^T\eta_t\sum_jx_{t,j}^{3/2}g_{t,j}^2 .
\]
Evaluating the maximum that defines $F_T(z_T)$ at $u=u(O)$ gives $F_T(z_T)\ge\ip{z_T}{u}-R(u)/\eta_T\ge\ip{z_T}{u}-\mathcal R/\eta_T$. Since $\ip{z_T}{u}=\sum_t\ip{g_t}{u}$ and $\mathcal R/\eta_T=2\mathcal RV/\gamma_T^2\le2A_{\rm c}/\gamma_T^2$, rearranging gives
\begin{equation}
 \sum_t\ip{u-x_t}{g_t}
 \le\frac{2A_{\rm c}}{\gamma_T^2}
       +2\sum_t\eta_t\sum_jx_{t,j}^{3/2}g_{t,j}^2 .
 \label{eq:vector-ftrl-proof}
\end{equation}

\emph{Connection with Theorem~\ref{thm:main}.} We finally connect~\eqref{eq:vector-ftrl-proof} with the proof of Theorem~\ref{thm:main}. Use the notation of Appendix~\ref{app:main-proof}. For a fixed $u$, the directional bound and $Y_t\le1$ show that the pairing of $g_t$ with $u-x_t$ is integrable, and its conditional mean differs from $\ip{u-x_t}{v_t}$ by at most $Lb_t$. This is~\eqref{eq:main-bias} with $\Lambda=L+1$. The probe branch has probability $\gamma_t$ and mean observation $Q_t^Y$, so the first bound in~\eqref{eq:vector-pointwise} gives
\[
 2\eta_t\E_t\sum_jx_{t,j}^{3/2}g_{t,j}^2\le2\cdot\frac{\gamma_t^2}{2V}\cdot\gamma_t\cdot\frac V{\gamma_t^2}Q_t^Y=\gamma_tQ_t^Y .
\]
Taking expectations in~\eqref{eq:vector-ftrl-proof} therefore proves~\eqref{eq:main-mirror-expected} for this comparator, with $2$ in place of $24/5$. The proof of Theorem~\ref{thm:main} uses only~\eqref{eq:main-bias} and~\eqref{eq:main-mirror-expected} after this point, so its conclusions hold with the same constants. The same holds with a benchmark $B_t(O)\in[0,1]$ in place of $\alpha f_t(O)$, because the comparator reward appears only on the left of the linearization.
\end{proof}

\section{\texorpdfstring{Proofs of Lemma~\ref{lem:half-joint} and Theorem~\ref{thm:unconstrained}}{Proofs for unconstrained and downward-closed families}}
\label{app:unconstrained}

The linearization is proved along the two paths in the field~\eqref{eq:half-field}, and the estimator reweights one random set so that its coefficients stay bounded. The corollary for downward-closed families restricts both constructions to a random feasible support.

\begin{proof}[Proof of Lemma~\ref{lem:half-joint}]
\emph{The linearization.} We first prove the linearization~\eqref{eq:half-residual}. Write $u=\one_O$ and define, for $s\in[0,1]$,
\[
 L_s=sp,\qquad U_s=\one-s(\one-p),\qquad H_s=sp+(1-s)u .
\]
The path $H_s$ runs from $H_0=u$ to $H_1=p$, and its derivative is $p-u$. The fundamental theorem of calculus therefore gives
\begin{equation}
 f(O)-F(p)=F(H_0)-F(H_1)=\int_0^1\ip{u-p}{\nabla F(H_s)}\dd s .
 \label{eq:half-path}
\end{equation}
Each coordinate satisfies $sp_i\le sp_i+(1-s)u_i\le sp_i+(1-s)=1-s(1-p_i)$, so $L_s\le H_s\le U_s$. The derivative $\partial_iF$ does not depend on coordinate $i$, and by submodularity it is nonincreasing in every other coordinate. With $a_i=\partial_iF(L_s)$ and $c_i=\partial_iF(U_s)$ this gives
\[
 c_i\le\partial_iF(H_s)\le a_i .
\]
We bound the integrand of~\eqref{eq:half-path} coordinate by coordinate. The contribution of item $i$ is $(1-p_i)\partial_iF(H_s)\le(1-p_i)a_i$ if $u_i=1$, and $-p_i\partial_iF(H_s)\le-p_ic_i$ if $u_i=0$. Hence
\begin{equation}
 \ip{u-p}{\nabla F(H_s)}\le\sum_i\bigl[u_i(1-p_i)a_i-(1-u_i)p_ic_i\bigr] .
 \label{eq:half-integrand}
\end{equation}
Next we compute $F(p)$ along the two outer paths. Along $L_s$ the derivative of $F(L_s)$ is $\sum_ip_ia_i$, and $L_0=\mathbf0$, $L_1=p$. Along $U_s$ the derivative of $F(U_s)$ is $-\sum_i(1-p_i)c_i$, and $U_0=\one$, $U_1=p$. Integrating and adding the two identities,
\begin{equation}
 2F(p)-f(\varnothing)-f(E)=\int_0^1\sum_i\bigl[p_ia_i-(1-p_i)c_i\bigr]\dd s .
 \label{eq:half-outer}
\end{equation}
Subtract one half of~\eqref{eq:half-outer} from~\eqref{eq:half-path} and use~\eqref{eq:half-integrand}. The contribution of item $i$ to the resulting integrand is
\[
 u_i(1-p_i)a_i-(1-u_i)p_ic_i-\tfrac12p_ia_i+\tfrac12(1-p_i)c_i .
\]
We claim that it equals
\begin{equation}
 (u_i-x_i)\bigl[(1-p_i)a_i+p_ic_i\bigr]-\tfrac12\bigl(x_i-\tfrac12\bigr)^2(a_i-c_i) .
 \label{eq:half-identity}
\end{equation}
Both expressions are linear in $a_i$ and $c_i$, so it suffices to compare coefficients, using $x_i=2p_i-\frac12$.

Suppose $u_i=1$. The coefficient of $a_i$ in~\eqref{eq:half-identity} is $(\frac32-2p_i)(1-p_i)-\frac12(2p_i-1)^2=1-\frac32p_i$, and the coefficient of $c_i$ is $(\frac32-2p_i)p_i+\frac12(2p_i-1)^2=\frac12(1-p_i)$. These match the first expression.

Suppose $u_i=0$. The coefficient of $a_i$ in~\eqref{eq:half-identity} is $-(2p_i-\frac12)(1-p_i)-\frac12(2p_i-1)^2=-\frac12p_i$, and the coefficient of $c_i$ is $-(2p_i-\frac12)p_i+\frac12(2p_i-1)^2=\frac12-\frac32p_i$. These also match.

Since $a_i\ge c_i$, the last term of~\eqref{eq:half-identity} is nonpositive. Dropping it and integrating gives
\[
 f(O)-2F(p)+\frac{f(\varnothing)+f(E)}2\le\int_0^1\sum_i(u_i-x_i)\bigl[(1-p_i)a_i+p_ic_i\bigr]\dd s=2\ip{u-x}{v(x)} ,
\]
where the last equality is the definition~\eqref{eq:half-field}. Dividing by two and adding $F(p)$ to both sides proves~\eqref{eq:half-residual}.

We now construct the estimate. If $E$ is empty, take the empty set and the empty vector. Otherwise we first build a reference law at a fixed point of the path and then change its probabilities.

\emph{A reference law at a fixed point.} By~\eqref{eq:multilinear-derivative}, the derivative $\partial_iF(z)$ is the expected difference between the values of a product set with and without $i$. A single product sample with probabilities $z$ estimates all these derivatives at once, as follows. Draw $s\in(0,1)$ with density $q(s)=1/(2\sqrt s)$, which can be done by squaring a uniform draw. Then choose one of the two paths with probability $1/2$ each. On the lower path put $z=sp$ and $h_i=1-p_i$. On the upper path put $z=\one-s(\one-p)$ and $h_i=p_i$. Given $s$ and the path, let $P$ be the product law with inclusion probabilities $z$, and define for $S\subseteq E$
\begin{equation}
 b_i(S)=\frac{h_i}{q(s)}\cdot\frac{\ind\{i\in S\}-z_i}{z_i(1-z_i)} .
 \label{eq:half-b}
\end{equation}
The last fraction equals $1/z_i$ when $i\in S$ and $-1/(1-z_i)$ when $i\notin S$.

\emph{Moments of the reference law.} Condition on whether $i\in S$. In both cases the other items are included independently with the same probabilities, so the conditional mean of $f(S)$ is $f$ averaged over the same law of $S\setminus\{i\}$, with or without $i$. Weighting the two cases by $z_i$ and $1-z_i$ gives
\[
 \E_P[b_i(S)f(S)]=\frac{h_i}{q(s)}\,\partial_iF(z),\qquad\E_P|b_i(S)|=\frac{2h_i}{q(s)},\qquad m_i:=\E_Pb_i(S)^2=\frac{h_i^2}{q(s)^2z_i(1-z_i)} .
\]
For instance, the second moment is $z_i\cdot h_i^2/(q^2z_i^2)+(1-z_i)\cdot h_i^2/(q^2(1-z_i)^2)$, which simplifies to the stated value.

\emph{Averaging over the path.} The draw of $s$ has density $q(s)$, and each path has probability $1/2$. Averaging the first moment over $s$ and the path therefore cancels the factor $1/q(s)$ and gives
\[
 \frac12\int_0^1\bigl[(1-p_i)\partial_iF(sp)+p_i\partial_iF(\one-s(\one-p))\bigr]\dd s=v_i(x) ,
\]
which is the field~\eqref{eq:half-field}. Averaging the absolute moment in the same way gives $(1-p_i)+p_i=1$. To bound $m_i$ we use $q(s)^2=1/(4s)$ and $1/4\le p_i\le3/4$. On the lower path $z_i(1-z_i)=sp_i(1-sp_i)$ and $1-sp_i\ge1-p_i$, so
\[
 m_i=\frac{4s(1-p_i)^2}{sp_i(1-sp_i)}\le\frac{4(1-p_i)}{p_i}\le12 .
\]
On the upper path $z_i(1-z_i)=s(1-p_i)(1-s(1-p_i))$ and $1-s(1-p_i)\ge p_i$, so
\[
 m_i=\frac{4sp_i^2}{s(1-p_i)(1-s(1-p_i))}\le\frac{4p_i}{1-p_i}\le12 .
\]
Hence $M=\sum_im_i\le12|E|$ for every $s$ and path.

\emph{The change of probabilities.} The vector $b(S)$ can be large on rare sets, so we reweight as in~\eqref{eq:count-tilt}, with $W(b)=\|b\|_2^2$:
\[
 P'(S)=P(S)\,\frac{1+\|b(S)\|_2^2/M}{2},\qquad
 b'(S)=\frac{2b(S)}{1+\|b(S)\|_2^2/M} .
\]
The law $P'$ has total mass one, because $\E_P\|b(S)\|_2^2=M$. The identity $P'(S)b'(S)=P(S)b(S)$ holds for every $S$, so $P'$ and $b'$ have the same mean against $f$ and the same absolute first moments as $P$ and $b$. For the norm, put $v=\|b(S)\|_2/\sqrt M$. Then $\|b'(S)\|_2=2\sqrt Mv/(1+v^2)\le\sqrt M$, because $2v\le1+v^2$. Hence $\|b'(S)\|_2\le\sqrt{12|E|}$.

\emph{Sampling from $P'$.} The law $P'$ is the average of $P$ and the law proportional to $P(S)\|b(S)\|_2^2/M=\sum_iP(S)b_i(S)^2/M$. To draw from it, use $P$ with probability $1/2$. Otherwise choose an item $i$ with probability $m_i/M$, and then draw $S$ from the law $P(S)b_i(S)^2/m_i$. This last law keeps the independence of the items and the inclusion probabilities of all items other than $i$, because $b_i(S)^2$ depends only on whether $i\in S$. Its probability of including $i$ is
\[
 \frac{z_i}{m_i}\cdot\Bigl(\frac{h_i}{q(s)z_i}\Bigr)^2=\frac{z_i}{z_i^2}\cdot z_i(1-z_i)=1-z_i .
\]
The second branch therefore samples from $P$ with $z_i$ replaced by $1-z_i$, and mixing the two branches with probability $1/2$ each gives $P'$.
\end{proof}

\begin{proof}[Proof of Theorem~\ref{thm:unconstrained}]
We check the hypotheses of the joint form of Theorem~\ref{thm:main}. The domain $\calK=[0,1]^n$ is compact and convex, its points have mass at most $n$, and its Euclidean diameter is $D=\sqrt n$. Represent $O$ by $u(O)=\one_O$. The action at $x$ is the product set with probabilities $p=\one/4+x/2$, so Lemma~\ref{lem:half-joint} with $E=V$ gives~\eqref{eq:comparison} with the benchmark $B^{\rm free}_f(O)$ in place of $\alpha f(O)$ and field $v(x)$. The same lemma gives a joint law of a set $S\subseteq V$ and a vector $a=b'$ with $\E[af(S)]=v(x)$ and $\|a\|_2\le\sqrt{12n}=B$. Every set is feasible, and for the directional bound in~\eqref{eq:joint-estimate}, the bound $\E|b'_i|\le1$ gives
\[
 \E|\ip{a}{u(O)-x}|\le\sum_i|u_i(O)-x_i|\,\E|b'_i|\le\|u(O)-x\|_1\le n ,
\]
so $L=n$. The table~\eqref{eq:main-parameters} gives $A_{\rm c}=B^2D^2=12n^2$ and $\Lambda=L+1=n+1$. The bound~\eqref{eq:main-endpoint}, applied with the benchmark $B^{\rm free}$ as described after Theorem~\ref{thm:main}, gives the first claim with the constant $7(12n^2)^{1/3}$, and $7\cdot12^{1/3}<17$. The second claim follows because $B^{\rm free}_f(O)\ge\frac12f(O)$.
\end{proof}

\section{\texorpdfstring{Proofs of Lemmas~\ref{lem:card-comparison} and~\ref{lem:card-estimator} and Theorem~\ref{thm:cardinality}}{Proofs for cardinality constraints}}
\label{app:cardinality}

The linearization compares, for each sequence length, two directional derivatives of the expected reward. The estimator is analyzed by splitting the squared count of an item into single occurrences and ordered pairs of occurrences, and the theorem then follows by checking the hypotheses of Theorem~\ref{thm:vector}.

\subsection{\texorpdfstring{Proof of Lemma~\ref{lem:card-comparison}}{Proof of the cardinality linearization}}

The proof compares, for each length $m$, the gradient of $F_m$ in the direction of the comparator with its gradient in the direction of $p$. It uses the derivative identity of \citet[Lemma~1]{nikolaou2026},
\begin{equation}
 \frac1m\partial_jF_m(p)=\E f(B_{m-1}+j) ,
 \label{eq:card-gradient}
\end{equation}
which follows from the product form of $F_m$: differentiating $\prod_ip_{j_i}$ in $p_j$ fixes one of the $m$ draws to $j$, and the other $m-1$ draws remain independent draws from $p$.

\begin{proof}[Proof of Lemma~\ref{lem:card-comparison}]
Fix $m\in[r]$ and write $B=B_{m-1}$. We first compute the two pairings of $\nabla F_m(p)$. Since $u_O=\one_O/r$, the identity~\eqref{eq:card-gradient} gives
\[
 \frac1m\ip{u_O}{\nabla F_m(p)}=\frac1r\sum_{j\in O}\E f(B+j) .
\]
The polynomial $F_m$ is homogeneous of degree $m$ in $p$, so Euler's identity gives $\frac1m\ip{p}{\nabla F_m(p)}=F_m(p)$.

We next bound the first pairing from below. Fix a realization of $B$. Adding the members of $O$ to $B$ one at a time, each marginal is at most the marginal of the same element at $B$, by submodularity. Summing over the members of $O$ gives $\sum_{j\in O}(f(B+j)-f(B))\ge f(B\cup O)-f(B)$. Members of $O$ that already lie in $B$, and dummy elements, contribute zero on both sides. Dividing by $r=|O|$ and rearranging,
\begin{equation}
 \frac1r\sum_{j\in O}f(B+j)\ge\Bigl(1-\frac1r\Bigr)f(B)+\frac1rf(B\cup O)=\rho f(B)+\frac1rf(B\cup O) .
 \label{eq:card-marginal}
\end{equation}

We then bound $\E f(B\cup O)$. Each of the $m-1$ independent draws selects a given item with probability at most $1/r$, because $p\in\mathcal P_r$. Every item therefore belongs to $B$ with probability at most $1-\rho^{m-1}$. The function $h(S)=f(S\cup O)-L_f(O)$ is nonnegative by the definition~\eqref{eq:set-floor}, and it is submodular because $S\mapsto f(S\cup O)$ is submodular. Lemma~\ref{lem:random-set} applied to $h$, with the empty comparator, $p=1$ and $q=1-\rho^{m-1}$, gives $\E h(B)\ge\rho^{m-1}h(\varnothing)$. Since $h(\varnothing)=f(O)-L_f(O)$,
\begin{equation}
 \E f(B\cup O)\ge L_f(O)+\rho^{m-1}\bigl(f(O)-L_f(O)\bigr) .
 \label{eq:card-union}
\end{equation}
Taking expectations in~\eqref{eq:card-marginal}, using $\E f(B)=F_{m-1}(p)$ and~\eqref{eq:card-union}, and subtracting $F_m(p)=\frac1m\ip{p}{\nabla F_m(p)}$ gives
\begin{equation}
 \frac1m\ip{u_O-p}{\nabla F_m(p)}\ge\rho F_{m-1}(p)-F_m(p)+\frac1r\Bigl[L_f(O)+\rho^{m-1}\bigl(f(O)-L_f(O)\bigr)\Bigr] .
 \label{eq:card-local}
\end{equation}

Finally we sum over the lengths. Multiply~\eqref{eq:card-local} by $\rho^{r-m}$ and sum over $m=1,\ldots,r$. By the definition~\eqref{eq:card-potential}, the left side becomes $\ip{u_O-p}{\nabla G_f(p)}$. In the terms involving $F$, shifting the index of the first sum gives
\[
 \sum_{m=1}^r\rho^{r-m+1}F_{m-1}(p)-\sum_{m=1}^r\rho^{r-m}F_m(p)=\sum_{k=0}^{r-1}\rho^{r-k}F_k(p)-\sum_{m=1}^r\rho^{r-m}F_m(p)=\rho^rF_0(p)-F_r(p) ,
\]
and $F_0(p)=f(\varnothing)$. For the remaining terms we use the two sums
\[
 \frac1r\sum_{m=1}^r\rho^{r-m}=\frac{1-\rho^r}{r(1-\rho)}=1-\rho^r=a_r^+,\qquad
 \frac1r\sum_{m=1}^r\rho^{r-m}\rho^{m-1}=\rho^{r-1}=a_r ,
\]
where $r(1-\rho)=1$. Collecting the three parts,
\[
 \ip{u_O-p}{\nabla G_f(p)}\ge\rho^rf(\varnothing)-F_r(p)+a_r^+L_f(O)+a_r\bigl(f(O)-L_f(O)\bigr)=B_f(O)-F_r(p) ,
\]
which is~\eqref{eq:card-comparison}.
\end{proof}

\subsection{\texorpdfstring{Statement and proof of Lemma~\ref{lem:card-estimator}}{The count estimator}}

The main text uses the following properties of the reweighted sequence law~\eqref{eq:count-tilt}. The identity $P'a'=Pa$ holds for each sequence, so the law keeps the mean. The lemma also controls the size of the vector after the change of probabilities.

\begin{lemma}[Count estimator]
\label{lem:card-estimator}
The law~\eqref{eq:count-tilt} can be sampled by fixing at most two positions in a sequence and drawing all remaining positions independently. It satisfies
\[
 \E_{P'}[a'f(B_m)]=\nabla G_f(p),\qquad
 \E_{P'}|a'_j|\le r,\qquad W(a')\le U(p)\le16r\sqrt N .
\]
\end{lemma}

The square of an occurrence count splits into single occurrences and ordered pairs of occurrences. This splitting computes the second moment and also gives the sampler of the reweighted law.

\begin{proof}[Proof of Lemma~\ref{lem:card-estimator}]
We first compute the mean under the reference law $P$. Condition on the length $m$. Write $C_j=\sum_{i=1}^m\ind\{\text{position }i\text{ equals }j\}$. Each position equals $j$ with probability $p_j$, and given this event the other $m-1$ positions are independent draws from $p$, so $B_m$ has the law of $B_{m-1}+j$. Summing over the $m$ positions and using~\eqref{eq:card-gradient},
\[
 \E_P[C_jf(B_m)\mid m]=mp_j\E f(B_{m-1}+j)=p_j\partial_jF_m(p) .
\]
The length equals $m$ with probability $q_m$, so the definition~\eqref{eq:card-estimator} gives
\[
 \E_P[a_jf(B_m)]=\sum_{m=1}^rq_m\frac{\rho^{r-m}}{mq_mp_j}p_j\partial_jF_m(p)=\sum_{m=1}^r\frac{\rho^{r-m}}m\partial_jF_m(p)=\partial_jG_f(p) .
\]
The same computation with $f\equiv1$ and $\E_P[C_j\mid m]=mp_j$ gives $\E_P|a_j|=\sum_{m=1}^r\rho^{r-m}\le r$. The reweighted pair satisfies $P'(\cdot)a'(\cdot)=P(\cdot)a(\cdot)$ on every sequence, because the factor $(1+W(a)/U(p))/2$ cancels. Hence $\E_{P'}[a'f(B_m)]=\E_P[af(B_m)]$ and $\E_{P'}|a'_j|=\E_P|a_j|$.

We next bound $U(p)=\E_PW(a)$. Given the length $m$, the count $C_j$ is binomial with $m$ trials and success probability $p_j$, so
\[
 \E_P[C_j^2\mid m]=mp_j+m(m-1)p_j^2=mp_j\bigl(1+(m-1)p_j\bigr) .
\]
The two terms count single occurrences and ordered pairs of distinct positions. Substituting into the definition of $W$,
\begin{align*}
 \E_P[W(a)\mid m]&=\sum_j\Bigl(p_j^{3/2}+\frac{p_j}{\sqrt N}\Bigr)\frac{\rho^{2(r-m)}}{m^2q_m^2p_j^2}\,mp_j\bigl(1+(m-1)p_j\bigr)\\
 &=\frac{\rho^{2(r-m)}}{mq_m^2}\sum_j\Bigl(\sqrt{p_j}+\frac1{\sqrt N}\Bigr)\bigl(1+(m-1)p_j\bigr) .
\end{align*}
The cap $p_j\le1/r$ and $m\le r$ give $1+(m-1)p_j\le2$, and the Cauchy--Schwarz inequality gives $\sum_j\sqrt{p_j}\le\sqrt N$, and $\sum_j1/\sqrt N=\sqrt N$. With $\rho\le1$, the conditional moment is at most $4\sqrt N/(mq_m^2)$. Put $Z_r=\sum_{\ell=1}^r\ell^{-1/2}$, so that $q_m=m^{-1/2}/Z_r$ and $1/(mq_m)=Z_r/\sqrt m$. Averaging over $m$,
\[
 U(p)\le4\sqrt N\sum_{m=1}^r\frac1{mq_m}=4\sqrt N\,Z_r\sum_{m=1}^r\frac1{\sqrt m}=4\sqrt N\,Z_r^2\le16r\sqrt N ,
\]
because $Z_r\le\int_0^rt^{-1/2}\dd t=2\sqrt r$. Every sequence has at least one positive count, so $W(a)>0$ and $U(p)>0$. For every sequence put $v=W(a)/U(p)$. Since $W$ is quadratic in $a$,
\[
 W(a')=\frac{4W(a)}{(1+v)^2}=\frac{4U(p)v}{(1+v)^2}\le U(p) ,
\]
where the last inequality is $(1+v)^2\ge4v$.

Finally we describe the sampler. The law $P'$ is the equal mixture of $P$ and the law $PW(a)/U(p)$, so it suffices to sample the latter. For a length $m$ and an item $j$ put
\[
 d_{mj}=\Bigl(p_j^{3/2}+\frac{p_j}{\sqrt N}\Bigr)\Bigl(\frac{\rho^{r-m}}{mq_mp_j}\Bigr)^2 ,
\]
so that $W(a)=\sum_jd_{mj}C_j^2$ on a sequence of length $m$. Write $N_1(j)=C_j$ and $N_2(j)=C_j(C_j-1)$, the numbers of positions and of ordered pairs of distinct positions equal to $j$, so that $C_j^2=N_1(j)+N_2(j)$. Choose a triple $(m,j,k)$ with $k\in\{1,\ldots,\min\{2,m\}\}$ with probability
\[
 \frac{q_md_{mj}}{U(p)}\times\begin{cases}mp_j,&k=1,\\ m(m-1)p_j^2,&k=2 .\end{cases}
\]
The branch $k=2$ is omitted when $m=1$, where its probability would be zero. By the computation of $U(p)$ above, these probabilities add up to one. Given the triple, choose $k$ ordered distinct positions uniformly among the $m$ or $m(m-1)$ possibilities, set them equal to $j$, and draw the other positions independently from $p$. Fix a sequence $s$ of length $m$. It is produced by exactly $N_k(j)$ choices of the forced positions, and each such choice produces $s$ with probability $P(s\mid m)/p_j^k$. The probability that the branch $(m,j,k)$ produces $s$ is therefore
\[
 \frac{q_md_{mj}}{U(p)}\cdot\frac{\E_P[N_k(j)\mid m]}{\#\text{position choices}}\cdot\frac{N_k(j)P(s\mid m)}{p_j^k}=\frac{P(s)\,d_{mj}N_k(j)}{U(p)} ,
\]
because $\E_P[N_k(j)\mid m]$ divided by the number of position choices equals $p_j^k$. Summing over $k$ and $j$ gives $P(s)W(a(s))/U(p)$. The sampler fixes at most two positions and draws the sequence before any observation.
\end{proof}

\subsection{\texorpdfstring{Proof of Theorem~\ref{thm:cardinality}, part~1}{Proof of the cardinality theorem}}

\begin{proof}[Proof of Theorem~\ref{thm:cardinality}, part~1]
We verify the hypotheses of Theorem~\ref{thm:vector} on the domain $\mathcal P_r$, which is compact, convex and contains the positive point $\one/N$.

We first check the linearization. The padded comparator $O$ has size $r$, and its representative $u_O=\one_O/r$ lies in $\mathcal P_r$. For $N=n+r$, padding with dummy items changes neither $f(O)$ nor $L_f(O)$, because the reward ignores dummies. For monotone rewards with $N=n$, extending $O$ to a fixed $r$-set can only increase $f(O)$, and for monotone rewards $L_f=f$. In both cases Lemma~\ref{lem:card-comparison} gives~\eqref{eq:comparison} with the benchmark $B_f(O)$ of the original comparator in place of $\alpha f(O)$. The action $B_r$ has expected reward $F_r(p)$, and the field is $\nabla G_f(p)$. As noted after Theorem~\ref{thm:main}, a benchmark in $[0,1]$ may replace $\alpha f(O)$.

We next compute the range of the regularizer $R$ in~\eqref{eq:count-ftrl}. The Cauchy--Schwarz inequality gives $\sum_j\sqrt{p_j}\le\sqrt N$, with equality at $\one/N$, so $R\ge0$ with minimum zero. Since $0\le p_j\le1/r$, we have $rp_j^2\le p_j$, and taking square roots gives $\sqrt r\,p_j\le\sqrt{p_j}$, also when $p_j=0$, and summing over $j$ gives $\sum_j\sqrt{p_j}\ge\sqrt r$. Hence the range of $R$ on $\mathcal P_r$ is at most $\mathcal R=2(\sqrt N-\sqrt r)$.

For the moment parameters, Lemma~\ref{lem:card-estimator} gives~\eqref{eq:vector-moment} with $\tau=1/\sqrt N$ and $V=16r\sqrt N$, and $\tau V=16r\ge1$. For the directional bound, $\E_P|a_j|\le r$ and $\|u_O-p\|_1\le2$ give
\[
 \E_P|\ip{a}{u_O-p}|\le\sum_j|u_{O,j}-p_j|\,\E_P|a_j|\le2r ,
\]
so $L=2r$. The product of the range and the moment bound is
\[
 \mathcal RV=32r\sqrt N(\sqrt N-\sqrt r)=32r(N-r)\frac{\sqrt N}{\sqrt N+\sqrt r}\le32r(N-r)=32A .
\]
Theorem~\ref{thm:vector} therefore applies with $A_{\rm c}=32A$ and $\Lambda=2r+1$, and its step size $\eta_t=\gamma_t^2/(2V)$ is the one in~\eqref{eq:count-ftrl}. The bound~\eqref{eq:main-endpoint} gives the claim at $g=0$. For $0<g<1$, Corollary~\ref{cor:slack}, applied with the benchmark $B_f(O)$ in place of $\alpha f(O)$, gives the bound $O(A/g^2+rC_T)$ at the benchmark $(1-g)M_T$. Together these give~\eqref{eq:card-endpoint}.
\end{proof}

The update~\eqref{eq:count-ftrl} can be computed as follows. to compute the update explicitly, write $l_j=\sum_{s<t}g_{s,j}$ and use the multiplier $\nu$ for $\sum_jp_j=1$. At any interior coordinate the derivative of the objective in~\eqref{eq:count-ftrl} is $l_j+1/(\eta_t\sqrt{p_j})$. It equals $\nu$ unless $p_j$ is capped, when the derivative is at least $\nu$. Thus
\[
 p_{t,j}=\frac1{\max\{\sqrt r,\eta_t(\nu-l_j)\}^2}.
\]
As a function of $\nu$, the sum of the displayed coordinates is continuous and nonincreasing. It equals $N/r>1$ for sufficiently small $\nu$ and tends to zero as $\nu$ tends to infinity. Scalar bisection computes the optimizer to any desired accuracy. The regret analysis uses the exact optimizer.

\subsection{\texorpdfstring{Proof of Theorem~\ref{thm:cardinality}, part~2}{Proof of the classical cardinality factors}}
\label{app:cardinality-classical}

\begin{proof}[Proof of Theorem~\ref{thm:cardinality}, part~2]
We first show that the finite-budget factors exceed the classical ones by a margin of order $1/r$:
\begin{equation}
 a_r-\frac1e\ge\frac1{2er},\qquad
 a_r^+-\Bigl(1-\frac1e\Bigr)\ge\frac1{4er}.
 \label{eq:card-margins}
\end{equation}
For the first margin we expand $\log(1-1/r)=-\sum_{k\ge1}1/(kr^k)$ and multiply by $r-1$. Collecting the powers of $1/r$ gives
\begin{equation}
 \log a_r=(r-1)\log\Bigl(1-\frac1r\Bigr)=-1+\sum_{j\ge1}\frac1{j(j+1)r^j} .
 \label{eq:card-log}
\end{equation}
Every term of the last sum is positive, so keeping only the term $j=1$ gives $\log a_r\ge-1+1/(2r)$. The inequality $e^y\ge1+y$ then gives $a_r\ge e^{-1}(1+1/(2r))$, which is the first margin in~\eqref{eq:card-margins}. Every term of the sum in~\eqref{eq:card-log} also decreases in $r$, so $a_r\le a_2=1/2$. We use this bound below.

For the second margin we use $\log(1-y)\le-y-y^2/2$ at $y=1/r$. Multiplying by $r$ gives $\log\rho^r\le-1-1/(2r)$, so $\rho^r\le e^{-1}e^{-1/(2r)}$. Since $a_r^+=1-\rho^r$, we obtain
\[
 a_r^+-\Bigl(1-\frac1e\Bigr)=\frac1e-\rho^r\ge\frac1e\bigl(1-e^{-1/(2r)}\bigr)\ge\frac1e\cdot\frac1{4r} .
\]
The last step uses $1-e^{-y}\ge y/2$ for $y\in[0,1]$, which holds because the concave function $1-e^{-y}$ lies above its chord from $(0,0)$ to $(1,1-e^{-1})$, and $1-e^{-1}\ge1/2$. This proves~\eqref{eq:card-margins}.

We next show that the benchmark with slack $g=1/(4er)$ dominates the classical target, first for general rewards. The benchmark~\eqref{eq:card-potential} satisfies $B_f(O)\ge a_rf(O)$, because $a_r^+\ge a_r$ and $L_f(O)\ge0$ and $f(\varnothing)\ge0$. Using $a_r\le1/2$ and the first margin,
\[
 (1-g)a_r=a_r-ga_r\ge a_r-\frac1{8er}\ge\frac1e+\frac1{2er}-\frac1{8er}\ge\frac1e .
\]
Hence $(1-g)B_f(O)\ge f(O)/e$. For monotone rewards $L_f=f$, so $B_f(O)\ge a_r^+f(O)$. Using $a_r^+\le1$ and the second margin,
\[
 (1-g)a_r^+\ge a_r^+-\frac1{4er}\ge1-\frac1e .
\]
Hence $(1-g)B_f(O)\ge(1-1/e)f(O)$. In both cases $(1-g)M_T$ is at least the classical target times the best comparator value, so the left side of~\eqref{eq:card-endpoint} is at least the regret at the classical factor.

Finally we evaluate the right side of~\eqref{eq:card-endpoint} at $g=1/(4er)$, where the second term of the minimum is
\[
 \frac A{g^2}=16e^2r^2\cdot r(N-r)=16e^2r^3(N-r) .
\]
For general rewards $N=n+r$, so $A=rn$ and $A/g^2=16e^2nr^3$, while for monotone rewards $N=n$, so $A=r(n-r)$ and $A/g^2=16e^2(n-r)r^3$. Substituting these values into part~1 gives the two bounds of part~2. When $r=n$ and the rewards are monotone, playing $V$ has nonpositive regret, so the second bound also holds in this case.
\end{proof}

\section{\texorpdfstring{Proofs of Lemma~\ref{lem:matroid-comparison} and Theorem~\ref{thm:matroid}}{Proofs for matroid exchanges}}
\label{app:matroid}

The proof adapts the exchange calculation of \citet{wan2026exchange} to a continuous-time process with diagonal deletions. We track both the expected multilinear value and the probability that a specified item survives thinning. Fix $f$, a point $x\in P$ with possibly zero coordinates, and a padded comparator base $O$. Put $u=\one_O$, $h_s(A)=F(s\one_A)$ and $\Phi(s)=\E h_s(A_s)$. Here $F$ is the multilinear extension of the padded function, which ignores dummy elements, so derivatives in dummy coordinates vanish.

The process $(A_s)$ is a Markov jump process on the finite set of padded bases, with rates bounded by $r/\eps$ on $[\eps,1]$. Let $\lambda_s(A,A')$ be the rate of a jump from $A$ to $A'$ at time $s$. The law $\Prb(A_s=\cdot)$ is absolutely continuous in $s$ and satisfies the forward equation. Differentiating $\Phi(s)=\sum_A\Prb(A_s=A)h_s(A)$ therefore gives, for almost every $s$,
\begin{equation}
 \Phi'(s)=\E\Bigl[\partial_sh_s(A_s)+\sum_{A'}\lambda_s(A_s,A')\bigl(h_s(A')-h_s(A_s)\bigr)\Bigr] .
 \label{eq:dynkin}
\end{equation}
The same formula holds for each continuously differentiable family $h_s$ on this finite state space.

\begin{proof}[Proof of Lemma~\ref{lem:matroid-comparison}]
\emph{The derivative of $\Phi$.} We compute $\Phi'$ with~\eqref{eq:dynkin}. For a fixed base $A$, the chain rule gives $\partial_sh_s(A)=\sum_{i\in A}\partial_iF(s\one_A)$. We now compute the expected jump of $h_s$ caused by one event, first for an off-diagonal pair. Consider an event at time $s$ with an admissible pair $(i,j)$ and $i\ne j$. Then $j\notin A$, because $A-i+j$ is a base. Let $R$ retain each member of $A-i$ independently with probability $s$, so that $\E f(R)=F(s\one_{A-i})$. The extension is affine in each coordinate, and its derivative in a coordinate does not depend on that coordinate. Hence
\[
 \begin{aligned}
 h_s(A)&=F(s\one_{A-i})+s\,\partial_iF(s\one_A),\\
 h_s(A-i+j)&=F(s\one_{A-i})+s\,\partial_jF(s\one_{A-i})=F(s\one_{A-i})+s\,I_{ij}(s,A) .
 \end{aligned}
\]
The jump of $h_s$ is therefore $s(I_{ij}(s,A)-\partial_iF(s\one_A))$, and $c_j(s,A)=1$ in this case.

Consider next a diagonal pair $(i,i)$ with a real element $i$. A drop occurs with probability $s$ and changes $h_s$ by $F(s\one_{A-i})-F(s\one_A)=-s\,\partial_iF(s\one_A)$, so the expected jump is $-s^2\partial_iF(s\one_A)$. Since $I_{ii}(s,A)=\partial_iF(s\one_{A-i})=\partial_iF(s\one_A)$ and $c_i(s,A)=1-s$, this equals $s((1-s)I_{ii}(s,A)-\partial_iF(s\one_A))$. A diagonal pair at a dummy element changes nothing, and the same formula gives zero because both $I_{ii}$ and $\partial_iF$ vanish. In every case the expected jump is $s(c_j(s,A)I_{ij}(s,A)-\partial_iF(s\one_A))$.

Events occur at rate $r/s$, and the pair $(i,j)$ has probability $Q_A^x(i,j)/r$. Substituting into~\eqref{eq:dynkin},
\[
 \Phi'(s)=\E\Bigl[\sum_{i\in A_s}\partial_iF(s\one_{A_s})+\sum_{i\in A_s}\sum_jQ_{A_s}^x(i,j)\bigl(c_jI_{ij}-\partial_iF(s\one_{A_s})\bigr)\Bigr] .
\]
The row sums of $Q$ are one, so $\sum_jQ_{A_s}^x(i,j)\partial_iF=\partial_iF$, and the removal terms cancel the first sum. By~\eqref{eq:matroid-column} and~\eqref{eq:matroid-loss}, the insertion terms give
\begin{equation}
 \Phi'(s)=\E\sum_jc_j\sum_{i\in A_s}Q_{A_s}^x(i,j)I_{ij}=\E\ip{x}{v(s,A_s,x)} .
 \label{eq:matroid-derivative}
\end{equation}

\emph{Pairing with the comparator.} Write $a\vee b$ for the coordinatewise maximum and $e_j$ for the $j$th unit vector. We next bound the pairing of $v$ with $u$ at fixed $s$ and $A$. If $j\notin A$, then $c_j=1$, and diminishing returns gives
\[
 I_{ij}(s,A)=\partial_jF(s\one_{A-i})\ge\partial_jF(s\one_A)=F(s\one_A\vee e_j)-F(s\one_A) .
\]
The weights $\pi_A^x(i\mid j)$ sum to one over $i$, so averaging gives $v_j\ge F(s\one_A\vee e_j)-F(s\one_A)$. If instead $j\in A$, then row $j$ is the only admissible choice, including when $x_j=0$, so $v_j=(1-s)I_{jj}=(1-s)\partial_jF(s\one_A)=F(s\one_A\vee e_j)-F(s\one_A)$. Now raise the coordinates of $O$ to one, one at a time, starting from $s\one_A$. By diminishing returns, each increase is at most the increase of the same coordinate at the starting point. Summing over $j\in O$,
\[
 \ip{u}{v(s,A,x)}=\sum_{j\in O}v_j\ge\sum_{j\in O}\bigl(F(s\one_A\vee e_j)-F(s\one_A)\bigr)\ge F(s\one_A\vee u)-F(s\one_A) .
\]
Write $\ip{x}{v}=\ip{u}{v}+\ip{x-u}{v}$ in~\eqref{eq:matroid-derivative}, apply the last display with $A=A_s$, and use $\E F(s\one_{A_s})=\Phi(s)$. This gives
\begin{equation}
 \Phi'(s)+\Phi(s)\ge\E F(s\one_{A_s}\vee u)+\E\ip{x-u}{v(s,A_s,x)} .
 \label{eq:matroid-differential}
\end{equation}

\emph{Occupancy of an element.} We then bound how often an element outside $O$ is present. Fix a real element $j$ and write $p_j(s)=\Prb(j\in A_s)$. When $j$ is absent, a pair inserts $j$ with probability $\sum_iQ_A^x(i,j)/r=x_j/r$, so $j$ enters at rate $x_j/s$ whatever the base is. When $j$ is present, its column has only the diagonal entry, and its row has total mass one. Off-diagonal pairs in row $j$ remove $j$ at rate $(1-x_j)/s$, and the diagonal pair removes it at rate $(x_j/s)\cdot s=x_j$. Since these rates do not depend on the rest of the base,
\[
 p_j'(s)=\frac{x_j}s(1-p_j(s))-\Bigl(\frac{1-x_j}s+x_j\Bigr)p_j(s)=\frac{x_j}s-\Bigl(\frac1s+x_j\Bigr)p_j(s) .
\]
The function $\zeta_j(s)=sp_j(s)$ then satisfies $\zeta_j'=p_j+sp_j'=x_j-sx_jp_j=x_j(1-\zeta_j)$, and $\zeta_j(\eps)=0$ because the process starts at the all-dummy base. The solution of this linear equation is $1-\zeta_j(s)=e^{-x_j(s-\eps)}$. Since $x_j\le1$,
\begin{equation}
 s\Prb(j\in A_s)=1-e^{-x_j(s-\eps)}\le1-e^{-(s-\eps)} .
 \label{eq:occupancy}
\end{equation}

\emph{Integration.} To integrate~\eqref{eq:matroid-differential}, let $D_s$ be obtained by independently keeping each real element of $A_s$ with probability $s$. Then $\E f(D_s\cup O)=\E F(s\one_{A_s}\vee u)$ because dummy coordinates have zero effect. By~\eqref{eq:occupancy}, every real element belongs to $D_s$ with probability at most $1-e^{-(s-\eps)}$. As in the proof of Lemma~\ref{lem:card-comparison}, apply Lemma~\ref{lem:random-set} to the nonnegative submodular function $S\mapsto f(S\cup O)-L_f(O)$ with comparator $\varnothing$. We obtain
\[
 \E F(s\one_{A_s}\vee u)\ge
 L_f(O)+e^{-(s-\eps)}\bigl(f(O)-L_f(O)\bigr).
\]
We multiply~\eqref{eq:matroid-differential} by $e^{s-1}$, so that the left side becomes the derivative of $e^{s-1}\Phi(s)$, and integrate over $[\eps,1]$:
\begin{align*}
 \Phi(1)-e^{\eps-1}\Phi(\eps)
 &\ge L_f(O)\int_\eps^1 e^{s-1}\dd s
       +\bigl(f(O)-L_f(O)\bigr)\int_\eps^1 e^{\eps-1}\dd s\\
 &\qquad+\ip{x-u}{V_f(x)}.
\end{align*}
The first integral is $a_\eps^+$ and the second is $a_\eps$. Since $\Phi(\eps)=f(\varnothing)$ and $\Phi(1)=\E f(A_1)$, moving the linear term to the left proves~\eqref{eq:matroid-comparison}.
\end{proof}

\begin{proof}[Proof of Theorem~\ref{thm:matroid}]
\emph{Limits of the coefficients.} We first replace the coefficients of Lemma~\ref{lem:matroid-comparison} by their limits. Since $e^{\eps-1}\ge e^{-1}$, we have $a_\eps\ge(1-\eps)/e\ge1/e-\eps$, and since $e^\eps-1\le\eps e^\eps$, we have $e^{\eps-1}-e^{-1}\le\eps e^{\eps-1}\le\eps$, and therefore $a_\eps^+\ge1-1/e-\eps$. The terms of~\eqref{eq:matroid-comparison} that involve $O$ can be written as
\[
 a_\eps\bigl(f(O)-L_f(O)\bigr)+a_\eps^+L_f(O) .
\]
The two weights $f(O)-L_f(O)$ and $L_f(O)$ are nonnegative and add up to $f(O)\le1$. Replacing $a_\eps$ by $1/e$ and $a_\eps^+$ by $1-1/e$ increases both coefficients, since $a_\eps\le1/e$ and $a_\eps^+\le1-1/e$, and by the two lower bounds just proved each coefficient increases by at most $\eps$. The expression therefore increases by at most $\eps(f(O)-L_f(O))+\eps L_f(O)=\eps f(O)\le\eps$. Replacing $e^{\eps-1}f(\varnothing)$ by $e^{-1}f(\varnothing)$ can only decrease the remaining term. Since $e^{-1}(f(O)-L_f(O))+(1-e^{-1})L_f(O)$ equals $e^{-1}f(O)+(1-2/e)L_f(O)$, Lemma~\ref{lem:matroid-comparison} gives, for every $x\in P$ and every padded base $O$,
\[
 B^{\rm mat}_f(O)-\E f(A_1)\le\ip{\one_O-x}{V_f(x)}+\eps .
\]
Now let $O$ be an independent set of the original matroid, and apply this inequality to its padded base $\widehat O$. The reward ignores dummies, so $f(\widehat O)=f(O)$ and $L_f(\widehat O)=L_f(O)$, and hence $B^{\rm mat}_f(\widehat O)=B^{\rm mat}_f(O)$. This gives
\begin{equation}
 B^{\rm mat}_f(O)-\E f(A_1)\le\ip{\one_{\widehat O}-x}{V_f(x)}+\eps .
 \label{eq:matroid-padded}
\end{equation}

\emph{Parameters.} The inequality~\eqref{eq:matroid-padded} is~\eqref{eq:comparison} with $B^{\rm mat}_f(O)$ in place of $\alpha f(O)$ and the error $\eps$. As noted after Theorem~\ref{thm:main}, the theorem holds with any benchmark in $[0,1]$ in place of $\alpha f(O)$, and $0\le B^{\rm mat}_f(O)\le1$ because its three coefficients are nonnegative and add up to at most one. The domain is the base polytope $P\subseteq[0,1]^N$, on which every point has mass $r$, and the representative of $O$ is $\one_{\widehat O}\in P$.

The sampler described before the theorem uses the coefficient $\pm2a_\eps^+c_j$, which has absolute value at most two, and it plays $R$ or $R+j$, which are independent. The parameters are therefore $C=2$, $d=N$ and $m=r$, with $e_t=\eps_t$. The errors add up to $\sum_t(t+1)^{-2}\le\int_1^\infty u^{-2}\dd u=1$. The bound~\eqref{eq:main-endpoint} with $A_{\rm c}=4Nr^2$ and $\Lambda=3\cdot2\cdot r$ gives the claimed regret bound.

\emph{Classical factors and cost.} The two other bounds follow from $B^{\rm mat}_f(O)\ge e^{-1}f(O)$, which holds because $L_f(O)\ge0$ and $1-2/e>0$, and from $B^{\rm mat}_f(O)\ge(1-1/e)f(O)$ for monotone rewards, which holds because then $L_f(O)=f(O)$. On round $t$ a complete run of the process has events at rate $r/s$ on $[\eps_t,1]$, so it has $\int_{\eps_t}^1r/s\,\dd s=2r\log(t+1)$ events in expectation. This also bounds the number of events simulated for a probe, which stops the process at its sampling time. Every exchange is admissible, so the action and both possible probes are independent sets.
\end{proof}

\section{\texorpdfstring{Proofs of Lemma~\ref{lem:delayed} and Theorem~\ref{thm:delayed}}{Proofs for delayed exchanges}}
\label{app:delayed}

The proof bounds three quantities of the random base $X$ and of the delayed trajectory, and then combines the bounds with the weights of the mixture~\eqref{eq:delayed-mixture}. Fix $x\in P$ and a padded comparator base $O$ with $u=\one_O$.
The reward ignores dummies. For a base $A$, write
$\pi_A(i\mid j)=\pi_A^x(i\mid j)$ for its exchange law conditional on column $j$,
using the convention of Section~\ref{subsec:matroid} at $x_j=0$.
In particular, for $j\in A$ this law has all its mass at $i=j$.
Write $\Delta_jf(S)=f(S+j)-f(S)$ when $j\notin S$.
The proof combines two inequalities on the discrete chain with
one on the delayed process. A scalar bound then controls the
probability of including an element outside $O$.

\subsection{Auxiliary lemmas for Lemma~\ref{lem:delayed}: the random base}

The first lemma concerns the random base $X=A_J$ of the discrete chain. Put $d_j=\Pr(j\in X)$, $C_X=\E f(X)$, and
\[
 w_j=\E_X\E_{i\sim\pi_X(\cdot\mid j)}\Delta_jf(X-i) .
\]

\begin{lemma}
\label{lem:delayed-exchange}
For every element $j$, $|d_j-x_j|\le r/L$. Moreover
\begin{equation}
 I+U\le2C_X+\ip{u-x}{w}+\frac rL\E f(A_L) .
 \label{eq:delayed-sum}
\end{equation}
\end{lemma}

\begin{proof}
\emph{One element.} We first track one element. Fix $j$ and write $P_k=\Pr(j\in A_k)$. Suppose $j\in A$. A step removes $j$ exactly when the pair has row $j$ and a column other than $j$. This has probability $\sum_{j'\ne j}Q_A^x(j,j')/r=(1-x_j)/r$, because row $j$ sums to one and $Q_A^x(j,j)=x_j$. Suppose $j\notin A$. A step inserts $j$ exactly when the pair has column $j$, which has probability $\sum_iQ_A^x(i,j)/r=x_j/r$. Since neither probability depends on the rest of $A$,
\[
 P_{k+1}=P_k\Bigl(1-\frac{1-x_j}r\Bigr)+(1-P_k)\frac{x_j}r=P_k\Bigl(1-\frac1r\Bigr)+\frac{x_j}r .
\]
Hence $P_{k+1}-P_k=(x_j-P_k)/r$, and summing over $0\le k<L$ and using $d_j=L^{-1}\sum_{k<L}P_k$ gives
\[
 P_L-P_0=\frac1r\sum_{k=0}^{L-1}(x_j-P_k)=\frac Lr(x_j-d_j) .
\]
Both $P_0$ and $P_L$ lie in $[0,1]$, so $|x_j-d_j|=(r/L)|P_L-P_0|\le r/L$.

\emph{Pairing with $u$.} We next bound the pairing with $u$ at a fixed base $A$. Write $w_j(A)=\E_{i\sim\pi_A(\cdot\mid j)}\Delta_jf(A-i)$ and $D(A)=\sum_{i\in A}\Delta_if(A-i)$. We split $\ip{u}{w(A)}=\sum_{j\in O}w_j(A)$ into the parts $O\setminus A$ and $O\cap A$. For $j\in O\setminus A$, every $A-i$ is a subset of $A$, so diminishing returns gives $w_j(A)\ge\Delta_jf(A)$. Inserting the elements of $O\setminus A$ into $A$ one at a time and using diminishing returns again gives
\[
 \sum_{j\in O\setminus A}w_j(A)\ge\sum_{j\in O\setminus A}\Delta_jf(A)\ge f(O\cup A)-f(A) .
\]
For $j\in O\cap A$, the law $\pi_A(\cdot\mid j)$ is the point mass at $j$, so $w_j(A)=\Delta_jf(A-j)$. To bound their sum, remove the elements of $A\setminus O$ from $A$ one at a time, in any order $i_1,\ldots,i_k$. The removal of $i_t$ lowers the value by $\Delta_{i_t}f(S_t-i_t)$, where $S_t=A-\{i_1,\ldots,i_{t-1}\}\subseteq A$. Diminishing returns gives $\Delta_{i_t}f(S_t-i_t)\ge\Delta_{i_t}f(A-i_t)$. Summing over $t$,
\[
 f(A)-f(A\cap O)\ge\sum_{i\in A\setminus O}\Delta_if(A-i) .
\]
Since $D(A)$ is the sum of $\Delta_if(A-i)$ over $A\cap O$ and over $A\setminus O$, this gives
\[
 \sum_{j\in O\cap A}w_j(A)=D(A)-\sum_{i\in A\setminus O}\Delta_if(A-i)\ge D(A)-f(A)+f(O\cap A) .
\]
Adding the two parts,
\begin{equation}
 \ip{u}{w(A)}\ge f(O\cup A)+f(O\cap A)-2f(A)+D(A) .
 \label{eq:delayed-u}
\end{equation}

\emph{Pairing with $x$.} We then compute the pairing with $x$ through the drift of the chain. A step with pair $(i,j)$, $i\ne j$, changes the value by
\[
 f(A-i+j)-f(A)=\bigl[f(A-i+j)-f(A-i)\bigr]-\bigl[f(A)-f(A-i)\bigr]=\Delta_jf(A-i)-\Delta_if(A-i) .
\]
A diagonal pair changes nothing, and the same formula gives zero. Each pair has probability $Q_A^x(i,j)/r$. The row sums of $Q$ are one and the column sums are $x_j$, so
\begin{align*}
 r\,\E\bigl[f(A_{k+1})-f(A_k)\bigm|A_k=A\bigr]&=\sum_jx_j\sum_i\pi_A(i\mid j)\Delta_jf(A-i)-\sum_{i\in A}\Delta_if(A-i)\\
 &=\ip{x}{w(A)}-D(A) .
\end{align*}
Columns with $x_j=0$ contribute zero to both sides. Since $X=A_J$ with $J$ uniform on $\{0,\ldots,L-1\}$, averaging this identity over $X$ gives the telescoping identity
\[
 \E\bigl[\ip{x}{w(X)}-D(X)\bigr]=\frac rL\sum_{k=0}^{L-1}\E\bigl[f(A_{k+1})-f(A_k)\bigr]=\frac rL\bigl(\E f(A_L)-f(A_0)\bigr) .
\]
Average~\eqref{eq:delayed-u} over $X$ and subtract the last identity. The terms in $D(X)$ cancel, and we obtain
\[
 \ip{u-x}{w}\ge I+U-2C_X-\frac rL\E f(A_L)+\frac rLf(A_0) .
\]
Since $f(A_0)=f(\varnothing)\ge0$, rearranging proves~\eqref{eq:delayed-sum}.
\end{proof}

The second lemma adapts the coordinate chains of \citet{aggarwallu2026feasible,aggarwallu2026diagonal} to deletions from $X$. It bounds the intersection $I$ through random subsets of $X$. For a base $X$, let $T_X$ retain each real member $j$ of $X$ independently with probability $1/(2-x_j)$, and put $H_X=\E f(T_X)$, averaged also over $X$.

\begin{lemma}
\label{lem:delayed-box}
There is a vector $h$ such that
\begin{equation}
 I+C_X\le\tfrac94H_X+\ip{u-x}{h} ,
 \label{eq:delayed-box}
\end{equation}
and each real coordinate has the form $h_j=\E[\ind\{j\in X\}\Delta_jf(S)]$ for a random set $S\subseteq X-j$ whose law, given $X$ and $j$, is independent of $f$. Dummy coordinates are zero.
\end{lemma}

\begin{proof}
\emph{Reduction to a function of deletions.} We condition on $X$ throughout and average over $X$ at the end. Index the real elements of $X$ by $1,\ldots,k$. If $k=0$, take $h=0$ on this realization. Then the real parts of $O\cap X$, $X$ and $T_X$ are empty, so both terms on the left of~\eqref{eq:delayed-box} equal $f(\varnothing)$, and the right side equals $\tfrac94f(\varnothing)$, which is at least $2f(\varnothing)$. Assume from now on that $k\ge1$. For $S\subseteq[k]$ put
\[
 g(S)=f(X\setminus S),
\]
so that $S$ is the set of deleted elements. The function $g$ is submodular. Indeed, the marginal of deleting an element is the negative of the marginal of adding it to the complement, and complementation reverses inclusion, so the marginals of $g$ are nonincreasing. Let $G$ be the multilinear extension of $g$ on $[0,1]^k$. We use three properties of $G$. It is nonnegative because $f\ge0$, and it is affine in each coordinate when the others are fixed. Moreover, its partial derivative $\partial_iG$ does not depend on coordinate $i$ and is nonincreasing in every other coordinate, because $g$ is submodular.

\emph{Three chains of points.} For each element $i$ put
\begin{equation}
 y_i=1-x_i,\qquad o_i=1-u_i,\qquad a_i=\frac{y_i}{1+y_i},\qquad c_i=y_i(1-y_i) .
 \label{eq:delayed-box-constants}
\end{equation}
Here $o$ is the deletion vector of the comparator, and $a_i$ will be the deletion probability of element $i$ in $T_X$. Each $c_i$ lies in $[0,1/4]$, because $y_i\in[0,1]$. Order the elements so that $c_1\le\cdots\le c_k$. We define three chains of points in $[0,1]^k$. They start at
\[
 L_0=\mathbf0,\qquad D_0=o,\qquad U_0=\one ,
\]
and for $i=1,\ldots,k$ the points $L_i$, $D_i$ and $U_i$ are obtained from $L_{i-1}$, $D_{i-1}$ and $U_{i-1}$ by setting coordinate $i$ to $a_i$. After $k$ steps all three chains end at the point $a$. Before step $i$, the first $i-1$ coordinates of $L_{i-1}$, $D_{i-1}$ and $U_{i-1}$ all equal $a_1,\ldots,a_{i-1}$. Their remaining coordinates are $0$, $o$ and $1$, respectively, so $L_{i-1}\le D_{i-1}\le U_{i-1}$ coordinatewise. Put
\[
 d_i^-=\partial_iG(L_{i-1}),\qquad d_i^+=\partial_iG(U_{i-1}) .
\]
Since $\partial_iG$ is nonincreasing in the coordinates other than $i$,
\begin{equation}
 d_i^-\ge\partial_iG(D_{i-1})\ge d_i^+ .
 \label{eq:delayed-box-order}
\end{equation}

\emph{One step of the middle chain.} The points $D_{i-1}$ and $D_i$ differ only in coordinate $i$, which changes from $o_i$ to $a_i$. Since $G$ is affine in coordinate $i$,
\[
 G(D_{i-1})-G(D_i)=(o_i-a_i)\,\partial_iG(D_{i-1}) .
\]
The comparator coordinate $o_i$ is either one or zero. If $o_i=1$, the factor $1-a_i$ is nonnegative, and the first inequality in~\eqref{eq:delayed-box-order} gives $G(D_{i-1})-G(D_i)\le(1-a_i)d_i^-$. If $o_i=0$, the factor $-a_i$ is nonpositive, and the second inequality gives $G(D_{i-1})-G(D_i)\le-a_id_i^+$. Both cases are covered by
\begin{equation}
 G(D_{i-1})-G(D_i)\le o_i(1-a_i)d_i^--(1-o_i)a_id_i^+ .
 \label{eq:delayed-box-middle}
\end{equation}

\emph{Rewriting the step.} We now express the right side of~\eqref{eq:delayed-box-middle} through the outer chains. Put $g_i=(1-a_i)d_i^-+a_id_i^+$. Adding and subtracting $y_ig_i$ shows that the right side of~\eqref{eq:delayed-box-middle} equals
\begin{equation}
 (o_i-y_i)g_i+y_i(1-a_i)d_i^--(1-y_i)a_id_i^+ .
 \label{eq:delayed-box-expand}
\end{equation}
From $a_i=y_i/(1+y_i)$ we get $1-a_i=1/(1+y_i)$, hence $y_i(1-a_i)=a_i$ and $(1-y_i)a_i=y_i(1-y_i)/(1+y_i)=c_i(1-a_i)$. Moreover, since $G$ is affine in coordinate $i$,
\[
 a_id_i^-=G(L_i)-G(L_{i-1}),\qquad -(1-a_i)d_i^+=G(U_i)-G(U_{i-1}) ,
\]
because the lower chain moves coordinate $i$ from $0$ to $a_i$ and the upper chain moves it from $1$ to $a_i$. Substituting these identities into~\eqref{eq:delayed-box-expand} gives
\begin{equation}
 G(D_{i-1})-G(D_i)\le(o_i-y_i)g_i+\bigl[G(L_i)-G(L_{i-1})\bigr]+c_i\bigl[G(U_i)-G(U_{i-1})\bigr] .
 \label{eq:delayed-box-step}
\end{equation}

\emph{Summing over $i$.} The left side of~\eqref{eq:delayed-box-step} telescopes to $G(o)-G(a)$, and the lower chain telescopes to $G(a)-G(\mathbf0)$. For the upper chain the weights $c_i$ vary with $i$, so we sum by parts:
\[
 \sum_{i=1}^kc_i\bigl[G(U_i)-G(U_{i-1})\bigr]=c_kG(U_k)-c_1G(U_0)-\sum_{i=1}^{k-1}(c_{i+1}-c_i)G(U_i) .
\]
Every subtracted term is nonnegative, because $c_{i+1}\ge c_i$ and $G\ge0$. Since $U_k=a$ and $c_k\le1/4$, the sum is at most $\tfrac14G(a)$. Collecting the three sums gives $G(o)-G(a)\le\ip{o-y}{g}+G(a)-G(\mathbf0)+\tfrac14G(a)$, that is,
\begin{equation}
 G(o)+G(\mathbf0)\le\tfrac94G(a)+\ip{o-y}{g} .
 \label{eq:delayed-box-summed}
\end{equation}

\emph{Identifying the terms.} We now read each term of~\eqref{eq:delayed-box-summed} in terms of $f$. At the point $o$, element $i$ is deleted exactly when $o_i=1$, that is, when it lies outside $O$. Hence $G(o)=f(O\cap X)$. At $\mathbf0$ nothing is deleted, so $G(\mathbf0)=f(X)$. At $a$ each element $i$ is deleted independently with probability $a_i$ and survives with probability $1-a_i=1/(1+y_i)=1/(2-x_i)$. This is the retention law of $T_X$, so $G(a)=\E[f(T_X)\mid X]$. Finally $o_i-y_i=x_i-u_i$, so if we define $h_j=-g_j$ for real $j\in X$ and $h_j=0$ for the other coordinates, then $\ip{o-y}{g}=\ip{u-x}{h}$ given $X$. With these identifications,~\eqref{eq:delayed-box-summed} is~\eqref{eq:delayed-box} conditional on $X$. Averaging over $X$ gives~\eqref{eq:delayed-box}, with $h$ replaced by its average over $X$.

\emph{The form of $h_j$.} Let $j$ be the $i$th real element of $X$ in the order above, and let $z\in[0,1]^k$. By the derivative formula~\eqref{eq:multilinear-derivative}, $-\partial_iG(z)$ is the expected gain from keeping $j$ rather than deleting it. Thus $-\partial_iG(z)=\E[\Delta_jf(S)]$, where $S$ contains each other real element $k'$ of $X$ independently with probability $1-z_{k'}$ and does not contain $j$. Now draw $z=L_{i-1}$ with probability $1-a_i$ and $z=U_{i-1}$ with probability $a_i$. The mean of $\Delta_jf(S)$ is then $-(1-a_i)d_i^--a_id_i^+=-g_i=h_j$. The set $S$ is a subset of $X-j$, and its law depends only on $X$, $j$ and $x$. Averaging over $X$ gives the stated form of $h_j$.
\end{proof}

\subsection{Auxiliary lemmas for Lemma~\ref{lem:delayed}: the delayed trajectory}

The next lemma tracks the accumulated cost of excluded insertions. Conditional on $X$, run the process of Section~\ref{subsec:matroid} from the all-dummy base at time $\eps$, with the following change. Before time $s$, a pair $(i,j)$ whose column $j$ is a real element of $X$ removes $i$ and inserts an unused dummy instead of $j$. Write $B_t$ for its base, $R_t$ for the set that retains each member of $B_t$ with probability $t$, and $H_B=\E f(B_1)$. Let $\kappa_j(t,X)=0$ if $j$ is a real member of $X$ and $t<s$, and $\kappa_j(t,X)=1$ otherwise. Define
\[
 v_j(t,B,X)=\kappa_j(t,X)c_j(t,B)\sum_{i\in B}\pi_B(i\mid j)I_{ij}(t,B),\qquad
 \bar q=\int_\eps^1e^{t-1}\E v(t,B_t,X)\dd t .
\]

\begin{lemma}
\label{lem:delayed-trajectory}
Let $0<\eps<s$. Then
\begin{equation}
 H_B+\ip{u-x}{\bar q}\ge\int_\eps^1e^{t-1}\E f(O\cup R_t)\dd t-\mu I + e^{s-1}f(\varnothing) .
 \label{eq:delayed-trajectory}
\end{equation}
Moreover, conditional on $X$, a real element $j$ is absent from $R_t$ with probability $e^{-x_j(t-\eps)}$ if $j\notin X$ and $e^{-x_j(t-s)_+}$ if $j\in X$.
\end{lemma}

\begin{proof}
\emph{The derivative of $\Phi_X$.} Condition on $X$ and put $\Phi_X(t)=\E[F(t\one_{B_t})\mid X]$ and $D_i(t,B)=\partial_iF(t\one_B)$. We first compute $\Phi_X'$ with the formula~\eqref{eq:dynkin}, which adds the drift of $F(t\one_B)$ at a fixed base to the expected jump caused by an event. We compute the jump of a pair $(i,j)$ at a base $B$ in two cases.

A pair with $\kappa_j=1$ behaves as in the undelayed process. The computation in the proof of Lemma~\ref{lem:matroid-comparison} shows that its expected jump is $t(c_jI_{ij}-D_i)$. A pair with $\kappa_j=0$ has a real column $j\in X$ at a time $t<s$. Such a $j$ is not in $B_t$, because no real element of $X$ is inserted before time $s$. Hence $i\ne j$, and the pair removes $i$ and inserts a dummy, whose marginal is zero. Its jump is $F(t\one_{B-i})-F(t\one_B)=-tD_i$. Both cases are covered by the expression
\[
 t\bigl(\kappa_jc_jI_{ij}-D_i\bigr) .
\]

Events occur at rate $r/t$, and each pair has probability $Q_B^x(i,j)/r$. Multiplying the jump by the rate and the probability and summing over pairs gives
\[
 \sum_{i,j}Q_B^x(i,j)\bigl(\kappa_jc_jI_{ij}-D_i\bigr) .
\]
The row sums of $Q_B^x$ equal one, so the terms $-D_i$ add up to $-\sum_{i\in B}D_i=-\partial_tF(t\one_B)$. This cancels the drift. The column sums give $Q_B^x(i,j)=x_j\pi_B(i\mid j)$ by~\eqref{eq:matroid-column}, so the remaining terms add up to $\sum_jx_jv_j(t,B,X)$. Hence
\begin{equation}
 \Phi_X'(t)=\E\bigl[\ip{x}{v(t,B_t,X)}\bigm|X\bigr]
 \label{eq:delayed-generator}
\end{equation}
for almost every $t\in[\eps,1]$. The rates are bounded by $r/\eps$ and the state space is finite, so $\Phi_X$ is absolutely continuous on $[\eps,1]$, including at the switching time $s$.

\emph{A comparator that grows at the switching time.} We next bound $\ip{u}{v}$ from below by a gain in reward. Before time $s$ the process cannot insert the real elements of $X$, so we compare it with the smaller set
\[
 O_t=O\setminus X\quad(t<s),\qquad O_t=O\quad(t\ge s) .
\]
Fix $t$ and a base $B$. We bound each coordinate $v_j=v_j(t,B,X)$ for $j\in O$, in three cases.
\begin{enumerate}[label=(\roman*)]
\item Let $j\in O_t\setminus B$. Then $\kappa_j=1$ and $c_j=1$. By diminishing returns, every $I_{ij}(t,B)=\partial_jF(t\one_{B-i})$ is at least $\partial_jF(t\one_B)$. Since $v_j$ averages these values with weights that sum to one, $v_j\ge\partial_jF(t\one_B)$. Because $F$ is affine in coordinate $j$ and coordinate $j$ of $t\one_B$ is zero, this equals $F(t\one_B\vee e_j)-F(t\one_B)$.
\item Let $j\in O_t\cap B$. Then $\pi_B(\cdot\mid j)$ is the point mass at $j$, and $v_j=(1-t)\partial_jF(t\one_B)$. Coordinate $j$ of $t\one_B$ equals $t$, so raising it to one changes $F$ by exactly this amount. Again $v_j=F(t\one_B\vee e_j)-F(t\one_B)$.
\item Let $j\in O\setminus O_t$. Then $t<s$ and $j\in X$. A real such $j$ has $\kappa_j=0$, and a dummy has zero marginal. In either case $v_j=0$.
\end{enumerate}
By cases (i) and (ii), every $j\in O_t$ has $v_j$ at least the gain from raising coordinate $j$ of $t\one_B$ to one. Raise the coordinates of $O_t$ to one, one at a time, starting from $t\one_B$. By diminishing returns, each gain along the way is at most the gain at $t\one_B$. Adding the gains and using case (iii) for the remaining coordinates of $u=\one_O$ gives
\[
 \ip{u}{v(t,B,X)}=\sum_{j\in O_t}v_j\ge F(t\one_B\vee\one_{O_t})-F(t\one_B) .
\]
Now take $B=B_t$ and average given $X$. The point $t\one_{B_t}\vee\one_{O_t}$ includes $O_t$ surely and every other member of $B_t$ with probability $t$, so its value of $F$ averages to $f(O_t\cup R_t)$. The second term averages to $\Phi_X(t)$. Hence
\begin{equation}
 \E\bigl[\ip{u}{v(t,B_t,X)}\bigm|X\bigr]\ge\E\bigl[f(O_t\cup R_t)\bigm|X\bigr]-\Phi_X(t) .
 \label{eq:delayed-trajectory-u}
\end{equation}

\emph{Paying for the omitted elements.} Before time $s$ the comparator $O_t$ omits $O\cap X$, and we now pay for this omission. The process starts at the all-dummy base and inserts no real element of $X$ before time $s$. Hence, for $t<s$, the sets $B_t$ and $R_t$ contain no real element of $X$. The sets $(O\setminus X)\cup R_t$ and $O\cap X$ therefore have no real element in common, and their union is $O\cup R_t$. Submodularity applied to these two sets gives, for $t<s$,
\begin{equation}
 f(O_t\cup R_t)+f(O\cap X)\ge f(O\cup R_t)+f(\varnothing) .
 \label{eq:delayed-trajectory-sub}
\end{equation}
For $t\ge s$ we have $O_t=O$, so $f(O_t\cup R_t)=f(O\cup R_t)$ without correction.

\emph{A differential inequality.} We combine the previous steps. We write $\ip{x}{v}=\ip{u}{v}+\ip{x-u}{v}$ in~\eqref{eq:delayed-generator}, bound the first part by~\eqref{eq:delayed-trajectory-u}, and replace $f(O_t\cup R_t)$ by means of~\eqref{eq:delayed-trajectory-sub} when $t<s$. Averaging over $X$, with $\Phi=\E_X\Phi_X$ and $I=\E f(O\cap X)$, gives
\begin{equation}
 \Phi'(t)+\Phi(t)\ge\E f(O\cup R_t)-\ind\{t<s\}\bigl(I-f(\varnothing)\bigr)+\E\ip{x-u}{v(t,B_t,X)} .
 \label{eq:delayed-trajectory-ode}
\end{equation}

\emph{Integration.} The left side of~\eqref{eq:delayed-trajectory-ode} is $e^{1-t}\frac{\dd}{\dd t}\bigl(e^{t-1}\Phi(t)\bigr)$. We multiply~\eqref{eq:delayed-trajectory-ode} by $e^{t-1}$ and integrate over $[\eps,1]$, term by term.
\begin{itemize}
\item The left side becomes $\Phi(1)-e^{\eps-1}\Phi(\eps)$. Here $\Phi(1)=H_B$, and $\Phi(\eps)=f(\varnothing)$ because the process starts at the all-dummy base.
\item The first term on the right becomes $\int_\eps^1e^{t-1}\E f(O\cup R_t)\dd t$.
\item The term $-I$ has weight $\int_\eps^se^{t-1}\dd t=e^{s-1}-e^{\eps-1}$, which is at most $\mu=e^{s-1}-e^{-1}$. Since $I\ge0$, this term is at least $-\mu I$.
\item The term $+f(\varnothing)$ from~\eqref{eq:delayed-trajectory-sub} contributes $(e^{s-1}-e^{\eps-1})f(\varnothing)$.
\item The last term becomes $\ip{x-u}{\bar q}$, by the definition of $\bar q$.
\end{itemize}
Moving $e^{\eps-1}f(\varnothing)$ to the right side and adding it to the contribution of $f(\varnothing)$ gives exactly $e^{s-1}f(\varnothing)$. Moving $\ip{x-u}{\bar q}$ to the left side gives $H_B+\ip{u-x}{\bar q}$. This proves~\eqref{eq:delayed-trajectory}.

\emph{Inclusion probabilities.} Fix a real element $j$, and let $t_0=\eps$ if $j\notin X$ and $t_0=s$ if $j\in X$. Before time $t_0$ the element $j$ cannot enter the base. From time $t_0$ on it enters at rate $x_j/t$ while absent and leaves at rate $(1-x_j)/t+x_j$ while present, exactly as in the proof of Lemma~\ref{lem:matroid-comparison}. A pair whose column is delayed still removes its row, so the removal rates are unchanged by the delay. Put $\zeta_j(t)=t\Pr(j\in B_t\mid X)$. The two rates give, for $t\ge t_0$,
\[
 \zeta_j'(t)=x_j\bigl(1-\zeta_j(t)\bigr),\qquad\zeta_j(t_0)=0 ,
\]
whose solution is $1-\zeta_j(t)=e^{-x_j(t-t_0)}$. For $t<t_0$ we have $\zeta_j(t)=0$. The element $j$ is absent from $R_t$ with probability $1-t\Pr(j\in B_t\mid X)=1-\zeta_j(t)=e^{-x_j(t-t_0)_+}$, which is the claim.
\end{proof}

The fourth lemma is the numerical inequality that produces $\theta$. It bounds the average probability that an element outside $O$ is omitted.

\begin{lemma}
\label{lem:delayed-marginal}
For every $z\in[0,1]$,
\[
 \int_0^1e^{t-1}\bigl\{(1-z)e^{-tz}+ze^{-(t-s)_+z}\bigr\}\dd t+\ell(1-z)\ge\theta .
\]
\end{lemma}

\begin{proof}
Put $v=1-z\in[0,1]$ and, for $\tau\in[0,1]$, $P_\tau(v)=\int_0^\tau e^{-\tau+wv}\dd w$. In the first part of the integral, $e^{t-1}e^{-tz}=e^{-1+tv}$, so it equals $vP_1(v)$. In the second part, the interval $[0,s]$ contributes $\int_0^se^{t-1}\dd t=e^{s-1}-e^{-1}=\mu$. On $[s,1]$, the substitution $t=s+w$ gives $e^{t-1}e^{-(t-s)z}=e^{s-1+wv}$, so this interval contributes $\int_0^{1-s}e^{s-1+wv}\dd w=P_{1-s}(v)$. The left side of the lemma therefore equals
\begin{equation}
 vP_1(v)+(1-v)\bigl(\mu+P_{1-s}(v)\bigr)+\ell v=\mu+P_{1-s}(v)+v\bigl(P_1(v)-P_{1-s}(v)\bigr)+v(\ell-\mu) .
 \label{eq:delayed-series}
\end{equation}

We expand~\eqref{eq:delayed-series} as a power series in $v$. Expanding $e^{wv}$ and integrating term by term gives
\[
 P_\tau(v)=e^{-\tau}\sum_{j\ge0}\frac{\tau^{j+1}}{(j+1)!}v^j .
\]
The derivative of $\tau\mapsto e^{-\tau}\tau^{j+1}$ equals $e^{-\tau}\tau^j(j+1-\tau)$, which is nonnegative on $[0,1]$. Hence every coefficient of $P_1-P_{1-s}$ is nonnegative, and we can read off the coefficients of~\eqref{eq:delayed-series}. For $j\ge2$, the coefficient of $v^j$ is the sum of the coefficient of $v^j$ in $P_{1-s}$ and the coefficient of $v^{j-1}$ in $P_1-P_{1-s}$, which are both nonnegative. The constant coefficient is
\[
 \mu+(1-s)e^{s-1}=(2-s)e^{s-1}-e^{-1}=\theta .
\]
The coefficient of $v$ collects $(1-s)^2e^{s-1}/2$ from $P_{1-s}$, the constant $e^{-1}-(1-s)e^{s-1}$ of $P_1-P_{1-s}$, and $\ell-\mu=-\frac23\mu$. Using $\mu=e^{s-1}-e^{-1}$, it equals
\[
 \frac{(1-s)^2}2e^{s-1}+e^{-1}-(1-s)e^{s-1}-\frac23\mu=e^{s-1}\Bigl(\frac53e^{-s}-\frac23-(1-s)+\frac12(1-s)^2\Bigr) .
\]
The bracket simplifies to $D(s)=\frac53e^{-s}-\frac76+\frac12s^2$, whose derivative $s-\frac53e^{-s}$ is negative on $[0.39,0.44]$. At the right endpoint, $e^{-0.44}\ge1-0.44+0.44^2/2-0.44^3/6+0.44^4/24-0.44^5/120$ by Taylor's theorem, so $D(0.44)>0.003$. Thus the coefficient is positive throughout the interval. A power series in $v\in[0,1]$ whose coefficients other than the constant one are nonnegative is at least its constant term. Hence the left side of the lemma is at least $\theta$.
\end{proof}

\subsection{\texorpdfstring{Proof of Lemma~\ref{lem:delayed}}{Proof of the delayed linearization}}

The following combination uses the same $X$ to bound both the
comparator intersection and the presence of outside elements.

\begin{proof}[Proof of Lemma~\ref{lem:delayed}]
We first combine the three bounds. Multiply~\eqref{eq:delayed-sum} by $\ell$ and~\eqref{eq:delayed-box} by $b=2\ell$, and add. The right side contains $2\ell C_X$ from the first bound, and the left side contains $bC_X=2\ell C_X$ from the second, so these terms cancel. Since the constants~\eqref{eq:delayed-constants} give $\ell+b=\mu$ and $\frac94b=\frac32\mu$, we obtain
\begin{equation}
 \mu I+\ell U\le\tfrac32\mu H_X+\ell\frac rL\E f(A_L)+\ip{u-x}{\ell w+bh} .
 \label{eq:delayed-two}
\end{equation}
In~\eqref{eq:delayed-trajectory}, move $\mu I$ to the left and use~\eqref{eq:delayed-two} to bound it from above. Moving the remaining union term to the other side yields
\begin{equation}
 \begin{aligned}
 &\int_\eps^1e^{t-1}\E f(O\cup R_t)\dd t+\ell\,\E f(O\cup X)+e^{s-1}f(\varnothing)\\
 &\quad\le H_B+\tfrac32\mu H_X+\ell\frac rL\E f(A_L)+\ip{u-x}{\bar q+\ell w+bh} .
 \end{aligned}
 \label{eq:delayed-three}
\end{equation}

We next bound the left side of~\eqref{eq:delayed-three} from below by multiples of $f(O)$ and $L_f(O)$. The first two terms on the left are averages of $f$ over random supersets of $O$, and we treat them together.

\emph{A measure on supersets of $O$.} Consider the measure $\nu$ that puts mass $e^{t-1}\dd t$ on the random set $O\cup R_t$ for $t\in[\eps,1]$ and mass $\ell$ on the random set $O\cup X$. The sum of the first two terms on the left of~\eqref{eq:delayed-three} is the integral of $f$ against $\nu$. The total mass of $\nu$ is
\[
 \bar W=\int_\eps^1e^{t-1}\dd t+\ell=1-e^{\eps-1}+\ell .
\]

\emph{Mass of sets omitting an outside element.} Fix a real element $j\notin O$, and recall that $d_j=\Pr(j\in X)$. The set $O\cup X$ omits $j$ with probability $1-d_j$. By Lemma~\ref{lem:delayed-trajectory}, averaged over whether $j\in X$, the set $O\cup R_t$ omits $j$ with probability $(1-d_j)e^{-x_j(t-\eps)}+d_je^{-x_j(t-s)_+}$. The $\nu$-mass of sets that omit $j$ is therefore
\[
 \int_\eps^1e^{t-1}\bigl[(1-d_j)e^{-x_j(t-\eps)}+d_je^{-x_j(t-s)_+}\bigr]\dd t+\ell(1-d_j) .
\]
We bound this from below. First, replacing $e^{-x_j(t-\eps)}$ by the smaller $e^{-x_jt}$ decreases the expression. Second, extending the integral to $[0,1]$ increases it by at most $\int_0^\eps e^{t-1}\dd t\le\eps$, because the bracket is at most one. Hence the omitted mass is at least $\Omega(d_j)-\eps$, where
\[
 \Omega(d)=\int_0^1e^{t-1}\bigl[(1-d)e^{-x_jt}+de^{-x_j(t-s)_+}\bigr]\dd t+\ell(1-d) .
\]
Third, we replace $d_j$ by $x_j$. The function $\Omega$ is affine in $d$, and its slope has absolute value at most $\int_0^1e^{t-1}\dd t+\ell\le2$. Lemma~\ref{lem:delayed-exchange} gives $|d_j-x_j|\le r/L$, so $\Omega(d_j)\ge\Omega(x_j)-2r/L$. Lemma~\ref{lem:delayed-marginal} with $z=x_j$ gives $\Omega(x_j)\ge\theta$. Altogether, the $\nu$-mass of sets omitting $j$ is at least
\[
 m_0=\theta-\eps-\frac{2r}L .
\]

\emph{Comparing $m_0$ with the total mass.} We need $0<m_0\le\bar W$. Positivity is the assumption on $\eps$ and $L$ in Lemma~\ref{lem:delayed}, and for the upper bound we recall $M_0=1-e^{-1}+\ell$ from~\eqref{eq:delayed-constants}. Since $e^{\eps-1}-e^{-1}\le\eps$, we have $\bar W\ge M_0-\eps$. Evaluating the left side of Lemma~\ref{lem:delayed-marginal} at $z=0$ gives exactly $M_0$, so $M_0\ge\theta$. Hence $m_0\le\theta-\eps\le M_0-\eps\le\bar W$.

\emph{Applying Lemma~\ref{lem:random-set}.} Write $O_{\rm real}$ for the set of real elements of the padded base $O$. Normalize $\nu$ by $\bar W$, and let $D$ be the real part of a random set with this normalized law. Every set charged by $\nu$ contains $O$, so $D$ contains $O_{\rm real}$ surely. A real element lies outside $O_{\rm real}$ exactly when it lies outside $O$, so by the previous two steps each such element belongs to $D$ with probability at most $1-m_0/\bar W$. The reward ignores dummies, so $f(O)=f(O_{\rm real})$, $L_f(O)=L_f(O_{\rm real})$, and $\bar W\,\E f(D)$ equals the integral of $f$ against $\nu$. The function $D'\mapsto f(O_{\rm real}\cup D')-L_f(O_{\rm real})$ on real sets is submodular, and it is nonnegative by the definition of $L_f$. Lemma~\ref{lem:random-set}, applied to this function with comparator $O_{\rm real}$, $p=1$ and $q=1-m_0/\bar W$, gives
\[
 \E f(D)-L_f(O)\ge\frac{m_0}{\bar W}\bigl(f(O)-L_f(O)\bigr) ,
\]
where we used $O_{\rm real}\cup D=D$. Multiplying by $\bar W$ and adding $\bar WL_f(O)$ gives
\[
 \begin{aligned}
 \int_\eps^1e^{t-1}\E f(O\cup R_t)\dd t+\ell\,\E f(O\cup X)&\ge m_0\bigl(f(O)-L_f(O)\bigr)+\bar WL_f(O)\\
 &=m_0f(O)+(\bar W-m_0)L_f(O) .
 \end{aligned}
\]
Finally, $\bar W-m_0\ge(M_0-\eps)-(\theta-\eps)=M_0-\theta$ and $L_f(O)\ge0$, so
\begin{equation}
 \begin{aligned}
 &\int_\eps^1e^{t-1}\E f(O\cup R_t)\dd t+\ell\,\E f(O\cup X)\\
 &\qquad\ge\Bigl(\theta-\eps-\frac{2r}L\Bigr)f(O)+(M_0-\theta)L_f(O) .
 \end{aligned}
 \label{eq:delayed-lower}
\end{equation}

We can now state the linearization. The action plays the final base of the delayed trajectory, a random subset $T_X$, or the end point $A_L$ of the chain, with probabilities $1/Z$, $\frac32\mu/Z$ and $\ell r/(LZ)$. These probabilities sum to one by the definition of $Z$. The expected reward of the action is
\[
 H=\frac{H_B+\frac32\mu H_X+\ell(r/L)\E f(A_L)}Z .
\]
Substituting~\eqref{eq:delayed-lower} into the left side of~\eqref{eq:delayed-three} and dividing by $Z$ gives~\eqref{eq:delayed-retained} with $v=(\bar q+\ell w+bh)/Z$. The domain is the base polytope $P\subseteq[0,1]^N$, on which $\|x\|_1=r$, and the representative is $\one_O\in P$.

We next represent each coordinate $v_j$. The continuous part of $\nu$ has mass
\[
 W=\int_\eps^1e^{t-1}\dd t=1-e^{\eps-1},
\]
so that $\bar W=W+\ell$. Dummy coordinates are zero. For a real $j$ the three parts are
\[
 \begin{aligned}
 \bar q_j&=W\,\E_{t}\E\bigl[v_j(t,B_t,X)\bigr],\\
 w_j&=\E_X\E_{i\sim\pi_X(\cdot\mid j)}\Delta_jf(X-i),\qquad
 h_j=\E\bigl[\ind\{j\in X\}\Delta_jf(S)\bigr],
 \end{aligned}
\]
where $t$ has density $e^{t-1}/W$ on $[\eps,1]$ and $S$ is the set of Lemma~\ref{lem:delayed-box}. Each part is the mean of a multiplier in $[0,1]$ times a marginal value $\Delta_jf$ of a random set. The probe first chooses one of the three parts, with probabilities proportional to $W$, $\ell$ and $b$, and then draws a random set $S$ and a multiplier $c\in[0,1]$ as follows.

In the first part, draw $t$ and $X$ independently, run the delayed process to time $t$, draw $i\sim\pi_{B_t}(\cdot\mid j)$, and let $S$ retain each member of $B_t-i$ with probability $t$. The multiplier is $c=\kappa_j(t,X)c_j(t,B_t)$. Given $t$, $X$, $B_t$ and $i$, the conditional mean of $\Delta_jf(S)$ is $I_{ij}(t,B_t)$, so the mean of $c\,\Delta_jf(S)$ in this part is $\bar q_j/W$.

In the second part, draw $X$ and $i\sim\pi_X(\cdot\mid j)$, and put $S=X-i$ with multiplier $c=1$. The mean of $c\,\Delta_jf(S)$ is $w_j$.

In the third part, draw $X$. If $j$ is a real member of $X$, draw $S$ as in Lemma~\ref{lem:delayed-box} and put $c=1$. Otherwise set $S=\varnothing$ and $c=0$. The mean of $c\,\Delta_jf(S)$ is $h_j$.

When $c=0$, the probe plays the empty set with coefficient zero. When $c>0$, it plays $S+j$ or $S$ with probability $1/2$ each, with the coefficient
\[
 \frac{2\sigma c(W+\ell+b)}Z ,\qquad \sigma=1\text{ for }S+j,\quad\sigma=-1\text{ for }S .
\]
Condition on all draws made before this last fair coin, including the part, the multiplier $c$ and the set $S$. The conditional mean over the coin of the coefficient times the reward is
\[
 \frac12\cdot\frac{2c(W+\ell+b)}Z\bigl(f(S+j)-f(S)\bigr)=\frac{c(W+\ell+b)\Delta_jf(S)}Z .
\]
Averaging over the three parts, chosen with probabilities $W$, $\ell$ and $b$ divided by $W+\ell+b$, gives
\[
 \frac{W\cdot\bar q_j/W+\ell w_j+bh_j}Z=\frac{\bar q_j+\ell w_j+bh_j}Z=v_j .
\]
The probe chooses its parts with probabilities $(W,\ell,b)/(W+\ell+b)$, which differ from the probabilities~\eqref{eq:delayed-mixture} of the action. The factor $W+\ell+b$ in the coefficient undoes this choice, and the division by $Z$ is the normalization of the field. All played sets are independent. In the first part $S+j\subseteq B_t-i+j$, which is a base because the pair $(i,j)$ is admissible. In the second part $S+j=X-i+j$, which is a base for the same reason. In the third part $S+j\subseteq X$ whenever $c>0$. For the coefficient bound, $W\le1$, $\ell+b=\mu$ and $Z\ge1+\frac32\mu$, so every coefficient has absolute value at most
\[
 \frac{2(1+\mu)}{1+\frac32\mu}\le2 .
\]
This gives the parameters $(2,N,r)$.

Finally we compare the factor with $\alpha(s)=\theta/Z_0$. Since $Z-Z_0=\ell r/L$,
\[
 \frac\theta{Z_0}-\frac{\theta-\eps-2r/L}Z=\frac{\theta(Z-Z_0)}{Z_0Z}+\frac{\eps+2r/L}Z=\frac{\alpha(s)\ell r/L+\eps+2r/L}Z .
\]
Since $Z\ge1$, $\alpha(s)\le1$ and $\ell<1$, the right side is at most $\eps+3r/L$.
\end{proof}

\subsection{\texorpdfstring{Proof of Theorem~\ref{thm:delayed}, part~1}{Proof of the delayed-exchange regret bound}}

\begin{proof}[Proof of Theorem~\ref{thm:delayed}, part~1]
Take $s=s_*$ and, on round $t$, the precision parameters
\begin{equation}
 \delta_t=\frac1{4t(1+\log t)^2},\qquad
 \eps=\frac{\delta_t}2,\qquad L=\Bigl\lceil\frac{6r}{\delta_t}\Bigr\rceil .
 \label{eq:delay-precision}
\end{equation}
\emph{Hypotheses of Lemma~\ref{lem:delayed}.} Since $\delta_t\le1/4$, we have $\eps\le1/8<s_*$. The choice of $L$ gives $r/L\le\delta_t/6$, so $\eps+2r/L\le\frac56\delta_t\le\frac5{24}<\frac12<\theta$, because $\theta=(2-s_*)e^{s_*-1}-e^{-1}>0.509$ at $s=s_*$.

\emph{A linearization with the benchmark $B^{\rm del}$.} We next convert~\eqref{eq:delayed-retained} into a linearization with an additive error. For an independent set $O$ of the original matroid we apply Lemma~\ref{lem:delayed} to its padded base $\widehat O$ of Section~\ref{subsec:matroid}, with $u=\one_{\widehat O}$. The reward ignores dummies, so $f(\widehat O)=f(O)$, $L_f(\widehat O)=L_f(O)$, and we write $O$ for both below. By the definition~\eqref{eq:delayed-benchmark}, the right side of~\eqref{eq:delayed-retained} equals $Z_0B^{\rm del}_f(O)-(\eps+2r/L)f(O)$. We divide by $Z$ and use $Z_0/Z=1-(\ell r/L)/Z$:
\[
 H_f(x)+\ip{u-x}{v_f(x)}\ge B^{\rm del}_f(O)-\frac{(\ell r/L)B^{\rm del}_f(O)+(\eps+2r/L)f(O)}Z .
\]
The numerator of the last fraction is at most $\ell r/L+\eps+2r/L\le\eps+3r/L$, because $B^{\rm del}_f(O)\le1$, $f(O)\le1$ and $\ell<1$. Since $Z\ge1$ and $\eps+3r/L\le\delta_t/2+\delta_t/2$,
\begin{equation}
 H_f(x)+\ip{u-x}{v_f(x)}\ge B^{\rm del}_f(O)-\delta_t .
 \label{eq:delayed-benchmark-comparison}
\end{equation}
This is~\eqref{eq:comparison} with the benchmark $B^{\rm del}_f(O)\in[0,1]$ in place of $\alpha f(O)$ and the error $e_t=\delta_t$. Since $B^{\rm del}_f(O)\ge\alpha_*f(O)$, it is also~\eqref{eq:comparison} with factor $\alpha_*$ and the same error. The domain, the representatives and the parameters $(2,N,r)$ do not depend on $t$.

\emph{The errors.} The function $z\mapsto[4z(1+\log z)^2]^{-1}$ is decreasing on $[1,\infty)$, so $\delta_t$ is at most its integral over $[t-1,t]$ for $t\ge2$. Hence
\[
 E_T\le\delta_1+\int_1^\infty\frac{\dd z}{4z(1+\log z)^2}=\frac14+\frac14\Bigl[-\frac1{1+\log z}\Bigr]_1^\infty=\frac12 .
\]
The bound~\eqref{eq:main-endpoint} with $A_{\rm c}=2^2Nr^2$ and $\Lambda=3\cdot2\cdot r$, applied with the benchmark $B^{\rm del}$ as described after Theorem~\ref{thm:main}, gives the claimed regret. The bound for $\reg_{\alpha_*}(T)$ follows because $B^{\rm del}_f(O)\ge\alpha_*f(O)$.

\emph{Feasibility and cost.} Every action and every probe of Lemma~\ref{lem:delayed} is an independent set. Each of them uses at most $L$ steps of the discrete chain. A complete run of the continuous process has events at intensity $r/u$ at process time $u\in[\eps,1]$, which gives $\int_\eps^1r\,\dd u/u=r\log(1/\eps)$ events in expectation, and this also bounds the number of events simulated for a probe.
\end{proof}

\subsection{\texorpdfstring{Proof of Theorem~\ref{thm:delayed}, part~2}{Proof of the delayed-exchange bounds below the factor}}

\begin{proof}[Proof of Theorem~\ref{thm:delayed}, part~2]
The proof of part~1 gives a linearization with factor $\alpha_*$, errors with $E_T\le1/2$, and the values $A_{\rm c}=4Nr^2$ and $\Lambda=6r$ in Theorem~\ref{thm:main}. Algorithm~1 uses the schedule~\eqref{eq:reward-schedule}, so Corollary~\ref{cor:slack} applies with the same values. It gives~\eqref{eq:slack-min}, which reads
\[
 \reg_\beta(T)\le\frac\beta{\alpha_*}\min\Bigl\{7(4Nr^2)^{1/3}T^{2/3},\ \frac{44\cdot4Nr^2}{g^2}\Bigr\}+6rC_T+\tfrac12 .
\]
Since $\beta/\alpha_*\le1$ and $44\cdot4=176$, this implies~\eqref{eq:delayed-slack}.

For $\beta=1/e$ we have $g=1-1/(e\alpha_*)>0.083$, because $\alpha_*>0.4013$ and $1/e<0.3679$. The padded dimension satisfies $N=n+r\le2n$, so $4Nr^2\le8nr^2$ and
\[
 \frac{176Nr^2}{g^2}\le\frac{352nr^2}{0.083^2}<5.2\cdot10^4\,nr^2 .
\]
Substituting both bounds into~\eqref{eq:delayed-slack} gives the bound at $1/e$.
\end{proof}

\subsection{\texorpdfstring{Proof of Theorem~\ref{thm:delayed}, part~3}{Proof of the coarse-precision bounds}}

\begin{proof}[Proof of Theorem~\ref{thm:delayed}, part~3]
On round $t$ we use~\eqref{eq:delay-precision} with $\delta_t=t^{-1/3}/4$ in place of the summable precision. Then $L=\lceil6r/\delta_t\rceil=\lceil24rt^{1/3}\rceil$, which is the number of discrete exchanges. The exploration schedule~\eqref{eq:reward-schedule} with $A_{\rm c}=4Nr^2$ is unchanged.

\emph{The linearization before relaxation.} The hypotheses check in the proof of part~1 uses only $\delta_t\le1/4$, so it applies. We drop the nonnegative terms $(M_0-\theta)L_f(O)$ and $e^{s_*-1}f(\varnothing)$ on the right of~\eqref{eq:delayed-retained} and divide by $Z$. The last inequality of Lemma~\ref{lem:delayed} then gives, for every $x\in P$ and every comparator $O$,
\begin{equation}
 H_f(x)+\ip{u-x}{v_f(x)}\ge\bigl(\alpha_*-\eps-3r/L\bigr)f(O)\ge(\alpha_*-\delta_t)f(O) .
 \label{eq:delayed-coarse}
\end{equation}

\emph{The factor $\alpha_*$.} Since $f(O)\le1$, the inequality~\eqref{eq:delayed-coarse} is~\eqref{eq:comparison} with factor $\alpha_*$ and error $e_t=\delta_t$. The function $u\mapsto u^{-1/3}$ is decreasing, so $t^{-1/3}\le\int_{t-1}^tu^{-1/3}\dd u$ and
\[
 E_T=\frac14\sum_{t=1}^Tt^{-1/3}\le\frac14\int_0^Tu^{-1/3}\dd u=\frac38T^{2/3} .
\]
The bound~\eqref{eq:main-endpoint} with $A_{\rm c}=4Nr^2$ and $\Lambda=6r$ gives the first claim.

\emph{A smaller target.} Fix $0<\beta<\alpha_*$, and put $h=(\alpha_*-\beta)/2$ and $\alpha'=\alpha_*-h$, which are used only in the analysis. Since $0\le f(O)\le1$, the right side of~\eqref{eq:delayed-coarse} satisfies
\[
 (\alpha_*-\delta_t)f(O)=\alpha'f(O)-(\delta_t-h)f(O)\ge\alpha'f(O)-(\delta_t-h)_+ .
\]
Thus the same run has a linearization with factor $\alpha'$ and errors $e'_t=(\delta_t-h)_+$. Neither the samplers nor the schedule~\eqref{eq:reward-schedule} depend on the factor or on the errors. Corollary~\ref{cor:slack} therefore applies to this run at the factor $\alpha'$, with relative gap
\[
 g'=1-\frac\beta{\alpha'}=\frac{\alpha'-\beta}{\alpha'}=\frac{\alpha_*-\beta}{\alpha_*+\beta}=\frac g{2-g}\ge\frac g2 .
\]
Since $\beta/\alpha'\le1$, its second term gives $\reg_\beta(T)\le44A_{\rm c}/g'^2+6rC_T+E'_T\le176A_{\rm c}/g^2+6rC_T+E'_T$, where $E'_T=\sum_{t\le T}e'_t$.

\emph{The errors at the smaller target.} The term $\delta_t-h$ is positive only for $t<(4h)^{-3}$. On each such round, $\delta_t-h\le\int_{t-1}^t(\frac14u^{-1/3}-h)\dd u$, and the integrand is positive on $(0,(4h)^{-3})$. Hence
\[
 E'_T\le\int_0^{(4h)^{-3}}\Bigl(\frac14u^{-1/3}-h\Bigr)\dd u=\frac38(4h)^{-2}-h(4h)^{-3}=\frac1{128h^2} .
\]
Since $h=\alpha_*g/2$, this equals $1/(32\alpha_*^2g^2)$. With $176A_{\rm c}=704Nr^2$ this gives the second term of the minimum.

\emph{The first term of the minimum.} Since $\beta f_t(O)\le\alpha_*f_t(O)$, we have $\reg_\beta(T)\le\reg_{\alpha_*}(T)$, and the first claim bounds the right side.

\emph{Cost.} Each round uses $L=\lceil24rt^{1/3}\rceil$ discrete exchanges. The continuous process has $r\log(1/\eps)=r\log(8t^{1/3})$ events in expectation, by the calculation at the end of the proof of part~1.
\end{proof}

\subsection{\texorpdfstring{Proof of Corollary~\ref{cor:card-switch}}{Proof of the switched cardinality bound}}
\label{app:card-switch}

\begin{proof}[Proof of Corollary~\ref{cor:card-switch}]
Put $T_{\rm c}=\lceil nr^{5/2}\rceil$. On rounds $t\le T_{\rm c}$ the algorithm runs the padded algorithm of Theorem~\ref{thm:cardinality}. On rounds $t>T_{\rm c}$ it runs a fresh copy of the algorithm of Theorem~\ref{thm:delayed}, part~2, on the uniform matroid of rank $r$ on $V$. The independent sets of this matroid are the sets of size at most $r$, so every play is feasible. Its padded dimension is $N=n+r\le2n$.

\emph{Short horizons.} Suppose $T\le T_{\rm c}$. Only the first algorithm has run, and Theorem~\ref{thm:cardinality}, part~2, gives $\reg_{1/e}(T)=O((nr)^{1/3}T^{2/3}+rC_T)$. Since $T\le T_{\rm c}$ and $T_{\rm c}\le2nr^{5/2}$, we have $(nr)^{1/3}T^{2/3}\le2^{2/3}(nr)^{1/3}(nr^{5/2})^{2/3}=2^{2/3}nr^2$. Hence $(nr)^{1/3}T^{2/3}$ is at most a constant times the minimum in the claim.

\emph{Long horizons.} Suppose $T>T_{\rm c}$, and fix a comparator $O$ with $|O|\le r$. Split its regret at $T_{\rm c}$:
\[
 \sum_{t=1}^T\Bigl(\tfrac1ef_t(O)-\E f_t(S_t)\Bigr)=\sum_{t\le T_{\rm c}}\Bigl(\tfrac1ef_t(O)-\E f_t(S_t)\Bigr)+\sum_{t>T_{\rm c}}\Bigl(\tfrac1ef_t(O)-\E f_t(S_t)\Bigr).
\]
The first sum is at most the regret of the first algorithm over $T_{\rm c}$ rounds. By the previous case it is $O(nr^2+rC_{T_{\rm c}})$. The rewards are fixed in advance, so the second sum is the regret of the second algorithm on the reward sequence $f_{T_{\rm c}+1},\ldots,f_T$. Theorem~\ref{thm:delayed}, part~2, at $\beta=1/e$ bounds it by $5.2\cdot10^4\,nr^2+6r(C_T-C_{T_{\rm c}})+\frac12$. Adding the two bounds and maximizing over $O$ gives $\reg_{1/e}(T)=O(nr^2+rC_T)$, since $nr^2\ge1$. For $T>T_{\rm c}$ we have $nr^2\le(nr)^{1/3}T^{2/3}$, so $nr^2$ is the minimum in the claim.
\end{proof}

\section{\texorpdfstring{Proofs of Proposition~\ref{prop:restriction} and Corollary~\ref{cor:downward}}{Proofs for random feasible supports}}
\label{app:restriction}

\begin{proof}[Proof of Proposition~\ref{prop:restriction}]
\emph{An averaged reward.} Fix a nonnegative submodular reward $f$ bounded by one on $\calI$. We transfer it to the cube through the averaged function
\[
 \bar f(S)=\E_{R\sim\mu}f(S\cap R)\qquad(S\subseteq[n]) .
\]
We first show that $\bar f$ satisfies the hypothesis of the proposition. Fix $R$ and consider $S\mapsto f(S\cap R)$. For an element $e\notin S$, its marginal at $S$ is zero if $e\notin R$, and equals $f((S\cap R)+e)-f(S\cap R)$ if $e\in R$. In both cases the marginal is nonincreasing in $S$, because $S\cap R$ grows with $S$ and $f$ is submodular. Hence $S\mapsto f(S\cap R)$ is submodular. An average of submodular functions is submodular, so $\bar f$ is submodular. Every set $S\cap R$ is a subset of $R\in\calI$ and belongs to $\calI$ by downward closure. Hence $0\le f(S\cap R)\le1$ and $0\le\bar f\le1$.

\emph{Transfer of the linearization.} The hypothesis applied to $\bar f$ gives, for every $x\in[0,1]^n$ and every $O\subseteq[n]$,
\begin{equation}
 \alpha\bar f(O)-\E\bar f(A(x))\le\ip{\one_O-x}{v_{\bar f}(x)},\qquad v_{\bar f,j}(x)=\E\bigl[a_j\bar f(P_j)\bigr] .
 \label{eq:restriction-cube}
\end{equation}
We now read each term of~\eqref{eq:restriction-cube} in terms of $f$. The set $R$ is drawn independently of $A(x)$, so $\E\bar f(A(x))=\E f(A(x)\cap R)$, which is the expected reward of the new action. In the same way $\E[a_j\bar f(P_j)]=\E[a_jf(P_j\cap R)]$, which is the representation~\eqref{eq:representation} of the new probe with the same coefficient bound $C$. The sets $A(x)\cap R$ and $P_j\cap R$ belong to $\calI$, so the output and the probes are feasible.

\emph{The factor $\zeta$.} It remains to compare $\bar f(O)$ with $f(O)$ for $O\in\calI$. The random set $O\cap R$ contains each element of $O$ with probability at least $\zeta$ by~\eqref{eq:support-law}, and it contains no element outside $O$. Lemma~\ref{lem:random-set} with $p=\zeta$ and $q=0$ gives $\bar f(O)=\E f(O\cap R)\ge\zeta f(O)$. Since $\alpha\ge0$, inserting this into~\eqref{eq:restriction-cube} gives
\[
 \zeta\alpha f(O)-\E f(A(x)\cap R)\le\ip{\one_O-x}{v_{\bar f}(x)} .
\]
This is~\eqref{eq:comparison} for the new linearization. Finally, the representative $\one_O$ lies in $\calK_r$ because $|O|\le r$, and every point of $\calK_r$ has mass at most $r$. The parameters are therefore $(C,n,r)$.
\end{proof}

\begin{proof}[Proof of Corollary~\ref{cor:downward}]
The proof follows the argument of Proposition~\ref{prop:restriction}, applied to each support separately so that the probe involves only the items of the support.

\emph{The linearization.} Fix $x\in\calK_r$ and a set $R$ in the support of $\mu$. The reward restricted to subsets of $R$ is nonnegative and submodular, and it is bounded by one because every subset of $R$ belongs to $\calI$. Let $x^R$ be the restriction of $x$ to $R$, let $F_R$ be the multilinear extension on $R$, and let $v^R$ be the field~\eqref{eq:half-field} on $E=R$. Lemma~\ref{lem:half-joint} with the comparator $O\cap R$, after dropping the nonnegative terms $\frac14f(\varnothing)+\frac14f(R)$, gives
\[
 \tfrac12f(O\cap R)\le F_R(\one/4+x^R/2)+\ip{\one_{O\cap R}-x^R}{v^R} .
\]
Extend $v^R$ by zero to a vector $\widetilde v^R\in\R^n$. On the coordinates of $R$, the vector $\one_O-x$ agrees with $\one_{O\cap R}-x^R$, so the last pairing equals $\ip{\one_O-x}{\widetilde v^R}$. Average over $R\sim\mu$, and write $H(x)=\E F_R(\one/4+x^R/2)$ for the expected reward of the action and $v(x)=\E\widetilde v^R$. This gives
\[
 \tfrac12\E f(O\cap R)\le H(x)+\ip{\one_O-x}{v(x)} .
\]
The random set $O\cap R$ contains each element of $O$ with probability at least $\zeta$ and no element outside $O$. Lemma~\ref{lem:random-set} with $p=\zeta$ and $q=0$ gives $\E f(O\cap R)\ge\zeta f(O)$. Therefore $\frac\zeta2f(O)-H(x)\le\ip{\one_O-x}{v(x)}$, which is~\eqref{eq:comparison} with factor $\zeta/2$. The representative $\one_O$ lies in $\calK_r$ because $|O|\le r$.

\emph{The joint sampler.} Draw $R\sim\mu$ and then the pair $(S,b')$ of Lemma~\ref{lem:half-joint} on $E=R$ at $x^R$. Extend $b'$ by zero to a vector $a\in\R^n$. Given $R$, the mean of $af(S)$ is $\widetilde v^R$, so averaging over $R$ gives $\E[af(S)]=v(x)$. The set $S$ is a subset of $R$, so it is feasible. The lemma gives $\|a\|_2\le\sqrt{12|R|}\le\sqrt{12r}=B$ and $\E[|a_i|\mid R]\le1$ for $i\in R$, while $a_i=0$ for $i\notin R$. 

\emph{Diameter and directional bound.} For $x,y\in\calK_r$ the coordinates are nonnegative, so $\ip xy\ge0$ and $\|x-y\|_2^2\le\|x\|_2^2+\|y\|_2^2$. Moreover $\|x\|_2^2\le\|x\|_1\le r$, because the coordinates lie in $[0,1]$, and hence $\|x-y\|_2\le\sqrt{2r}=D$. For the directional bound we condition on $R$. Since $|u_i(O)-x_i|\le1$ and $|R|\le r$,
\[
 \E\bigl[|\ip{a}{u(O)-x}|\bigm|R\bigr]\le\sum_{i\in R}|u_i(O)-x_i|\,\E[|a_i|\mid R]\le|R|\le r ,
\]
so $L=r$. The table~\eqref{eq:main-parameters} gives $A_{\rm c}=B^2D^2=24r^2$ and $\Lambda=r+1$. The bound~\eqref{eq:main-endpoint} gives $\reg_{\zeta/2}(T)\le7(24r^2)^{1/3}T^{2/3}+(r+1)C_T$, and $7\cdot24^{1/3}<21$.
\end{proof}

\section{\texorpdfstring{Proofs of Proposition~\ref{prop:union}, Theorem~\ref{thm:knapsack} and Lemma~\ref{lem:knapsack-cover}}{Proofs for matroid covers and knapsacks}}
\label{app:knapsack-proofs}

\subsection{\texorpdfstring{Proof of Proposition~\ref{prop:union}}{Proof for conditional linearizations}}
\label{app:union}

The combined domain stores a probability for each component together with a scaled copy of that component's point. A block of $m$ extra coordinates per component records the probability. These coordinates keep the total mass at most $2m$ for every number of components, and they carry the part of the field that makes the linearization exact.

\begin{proof}[Proof of Proposition~\ref{prop:union}]
\emph{The combined domain.} Write $\one_m$ for the vector of $m$ ones. For a probability vector $p$ on $[J]$ and points $x_j\in\calK_j$, define the point with blocks
\[
 (z_j,y_j)=(p_jx_j,\ p_j\one_m)\in\R^{d}\times\R^m,\qquad j\in[J] .
\]
Let $\calK$ be the set of all such points. For each $j$ let $E_j$ be the set of points with $(x_j,\one_m)$ in block $j$, with $x_j\in\calK_j$, and zeros in the other blocks. Each $E_j$ is compact and convex. A point of $\calK$ with weights $p$ equals $\sum_jp_je_j$ with $e_j\in E_j$, so $\calK$ is contained in the convex hull of $E_1\cup\cdots\cup E_J$.

Conversely, a convex combination of points of these sets can be grouped by the active block. Within block $j$ the combined weight is some $p_j$, and the weighted average of the $x_j$ parts lies in the convex set $\calK_j$. The combination therefore belongs to $\calK$. Hence $\calK$ is the convex hull of finitely many compact convex sets, so it is compact and convex. Every coordinate lies in $[0,1]$, the dimension is $J(d+m)$, and the mass is
\[
 \sum_jp_j\bigl(\|x_j\|_1+m\bigr)\le\sum_jp_j(m+m)=2m .
\]
A point of $\calK$ determines $p_j$ from $y_j$, and it determines $x_j=z_j/p_j$ when $p_j>0$. When $p_j=0$ we use a fixed $x_j\in\calK_j$.

\emph{Action and field.} The action selects $j$ with probability $p_j$ and plays the action of component $j$ at $x_j$. Its expected reward is $\sum_jp_jH_j(x_j)$. Give block $j$ the field
\[
 \Bigl(v_j(x_j),\ \frac{H_j(x_j)-\ip{x_j}{v_j(x_j)}}m\one_m\Bigr).
\]
The pairing of this block with block $j$ of the current point is
\[
 p_j\ip{x_j}{v_j}+p_jm\cdot\frac{H_j-\ip{x_j}{v_j}}m=p_jH_j .
\]
Summing over $j$, the pairing of the field with the current point equals the expected reward of the action.

\emph{Representatives.} Represent $O$ by the point whose block $j$ is $(\pi_j(O)u_j(O),\pi_j(O)\one_m)$ when $\pi_j(O)>0$ and zero otherwise. It belongs to $\calK$, with weights $\pi(O)$ and points $u_j(O)\in\calK_j$. Its pairing with block $j$ of the field is
\[
 \pi_j(O)\ip{u_j(O)}{v_j}+\pi_j(O)\bigl(H_j-\ip{x_j}{v_j}\bigr)=\pi_j(O)\Bigl[H_j(x_j)+\ip{u_j(O)-x_j}{v_j(x_j)}\Bigr] .
\]
Summing over $j$ gives the left side of~\eqref{eq:union-premise}, which is at least $\alpha f(O)$. Subtracting the pairing of the current point, which is the expected reward of the action, gives~\eqref{eq:comparison} for the combined linearization.

\emph{Representation of the field.} It remains to represent each coordinate of the field. A coordinate of the $z_j$ part is a coordinate of $v_j(x_j)$, and the sampler of component $j$ represents it with bound $C$.

A coordinate of the $y_j$ part equals $(H_j-\ip{x_j}{v_j})/m$. To represent it, toss a fair coin. On heads, play the action of component $j$ at $x_j$ with coefficient $2/m$. On tails, select a coordinate $h$ of component $j$ with probability $x_{j,h}/m$, draw $(a,P)$ from the sampler of component $j$ for coordinate $h$, play $P$, and use the coefficient $-2a$. These probabilities add up to $\|x_j\|_1/m\le1$, and with the remaining probability the probe plays any feasible action with coefficient zero. The heads branch contributes $\frac12\cdot\frac2mH_j=H_j/m$ to the mean. The tails branch contributes
\[
 \frac12\sum_h\frac{x_{j,h}}m\E[-2af(P)]=-\frac1m\sum_hx_{j,h}v_{j,h}=-\frac{\ip{x_j}{v_j}}m .
\]
The total mean is $(H_j-\ip{x_j}{v_j})/m$, as required.

\emph{Parameters.} The coefficients are bounded by $\max\{2/m,2C\}=2C$, because $C\ge1$ and $m\ge1$. Every played action is the action or a probe of some component, so it is feasible. The combined linearization therefore has parameters $(2C,J(d+m),2m)$. Theorem~\ref{thm:main} with $A_{\rm c}=(2C)^2\cdot J(d+m)\cdot(2m)^2=16JC^2(d+m)m^2$ and $3\cdot2C\cdot2m\,C_T=12CmC_T$ gives the regret bound. If the aggregate linearization is lower by $e_t$, subtracting the learner's pairing preserves exactly this error. Theorem~\ref{thm:main} then adds $E_T$ to the regret bound.
\end{proof}

The theorem combines the matroid linearizations through Proposition~\ref{prop:union}. The lemma constructs the transversal matroids and bounds their number.

\subsection{\texorpdfstring{Proof of Theorem~\ref{thm:knapsack}, part~1}{Proof of the cover theorem}}
\label{app:knapsack}

\begin{proof}[Proof of Theorem~\ref{thm:knapsack}, part~1]
\emph{One component per matroid.} We first set up one component for each covering matroid. Let $r_k\le r$ be the rank of matroid $k$ after loops are removed. If $r_k>0$, add $r_k$ dummy elements, truncate to rank $r_k$ as in Section~\ref{subsec:matroid}, and pad the coordinates with zeros to dimension $n+r$. The domain $\calK_k$ is the padded base polytope, with mass $r_k\le r$. An independent set $S$ of matroid $k$ has a fixed padded representative $u_k(S)$, obtained by adding dummy elements in a fixed order until the size is $r_k$.
\emph{The linearization of each component.} For general rewards, use on round $t$ the action and field of Lemma~\ref{lem:delayed} with the parameters~\eqref{eq:delay-precision}, with $r_k$ in place of $r$. The proof of Theorem~\ref{thm:delayed} shows that every independent $S$ of matroid $k$ then satisfies
\begin{equation}
 H_k(x_k)+\ip{u_k(S)-x_k}{v_k(x_k)}\ge\alpha_*f(S)-\delta_t .
 \label{eq:knapsack-component}
\end{equation}
For monotone rewards, use the exchange action of Section~\ref{subsec:matroid} with $\eps=\eps_t=(t+1)^{-2}$. In that case $L_f(S)=f(S)$, and the proof of Theorem~\ref{thm:matroid} gives~\eqref{eq:knapsack-component} with $1-1/e$ in place of $\alpha_*$ and $\eps_t$ in place of $\delta_t$. In both cases the coefficient bound is two. For a component with $r_k=0$, the only independent set is $\varnothing$. Take the singleton domain $\{0\}$, play $\varnothing$, and use the zero field and the representative $0$. The left side of~\eqref{eq:knapsack-component} is then $f(\varnothing)$, which is at least $af(\varnothing)-e_t$ for every linearization factor $a\le1$ and error $e_t\ge0$.

\emph{The premise of Proposition~\ref{prop:union}.} We then verify the premise~\eqref{eq:union-premise}. Let $O\in\calI$ and take its covering distribution over pairs $(k,S)$. Let $\pi_k(O)$ be the probability of matroid $k$, and let $\bar u_k(O)$ be the conditional mean of $u_k(S)$ given $k$. If $\pi_k(O)=0$, let $\bar u_k(O)$ be any point of $\calK_k$, since its contribution is multiplied by zero. This point lies in the convex set $\calK_k$. The left side of~\eqref{eq:knapsack-component} is affine in $u_k(S)$. Averaging~\eqref{eq:knapsack-component} over the covering distribution therefore gives
\[
 \sum_k\pi_k(O)\Bigl[H_k(x_k)+\ip{\bar u_k(O)-x_k}{v_k(x_k)}\Bigr]\ge\alpha_*\E f(S)-\delta_t .
\]
The random set $S\subseteq O$ contains each element of $O$ with probability at least $\xi$ and no element outside $O$. Lemma~\ref{lem:random-set} with $p=\xi$ and $q=0$ gives $\E f(S)\ge\xi f(O)$. Since $\alpha_*>0$, the right side is at least $\xi\alpha_*f(O)-\delta_t$, which is~\eqref{eq:union-premise} with factor $\xi\alpha_*$ and error $\delta_t$. The monotone case is identical with $1-1/e$ and $\eps_t$.

\emph{The regret bound.} Finally we apply Proposition~\ref{prop:union}. The components have dimension $d=n+r$, mass at most $m=r$ and coefficient bound $C=2$, and their domains and representatives do not depend on $t$. The theorem gives
\[
 \reg_{\xi\alpha_*}(T)\le7\bigl(16J\cdot2^2(n+r+r)r^2\bigr)^{1/3}T^{2/3}+12\cdot2r\,C_T+E_T .
\]
The errors add up to $E_T\le1/2$ for general rewards, as in the proof of Theorem~\ref{thm:delayed}, and to $E_T\le1$ for monotone rewards. Every action and every probe of component $k$ is independent in matroid $k$, hence feasible.
\end{proof}

\subsection{\texorpdfstring{Proof of Theorem~\ref{thm:knapsack}, part~2}{Proof of the knapsack bounds}}

\begin{proof}[Proof of Theorem~\ref{thm:knapsack}, part~2]
The bound of part~1 is the bound~\eqref{eq:main-endpoint} of Theorem~\ref{thm:main} for Algorithm~1 at the factor $\xi_l\alpha_*$, with $A_{\rm c}=64J_l(n+2r)r^2$, $\Lambda=24r$ and $E_T\le1$. Corollary~\ref{cor:slack} therefore applies at every target below $\xi_l\alpha_*$.

For $l=5$ the target $(1-1/e)/2$ has the relative gap
\[
 g=1-\frac{(1-1/e)/2}{\xi_5\alpha_*}>1-\frac{0.3161}{0.321}>0.015 .
\]
For $l=13$ the target $1/e$ has the relative gap
\[
 g=1-\frac{1/e}{\xi_{13}\alpha_*}>1-\frac{0.36788}{0.3704}>0.006 .
\]
Corollary~\ref{cor:slack} gives~\eqref{eq:slack-min} with these values. Its first term is at most the bound of part~1, because the factor $\beta/\alpha$ in~\eqref{eq:slack-min} is at most one. Its second term is at most $44A_{\rm c}/g^2$, which for $l=5$ is at most $44\cdot64J_5(n+2r)r^2/0.015^2$, and $44\cdot64/0.015^2<1.3\cdot10^7$, while for $l=13$ it is at most $44\cdot64J_{13}(n+2r)r^2/0.006^2$, and $44\cdot64/0.006^2<7.9\cdot10^7$.
\end{proof}

\subsection{\texorpdfstring{Statement and proof of Lemma~\ref{lem:knapsack-cover}}{The knapsack cover lemma}}
\label{app:knapsack-cover}

The main text uses covers of a knapsack by transversal matroids, with retention $\xi_l=1-1/l$. The following lemma constructs them.

\begin{lemma}[Knapsack covers]
\label{lem:knapsack-cover}
Let $l\ge2$ be an integer and $\xi_l=1-1/l$. Let $s_0\ge1$ be an integer and $b>1$, and put $\lambda=b^{s_0}$ and $R_0=b(\lambda-1)/(s_0(b-1))$. If $\xi_lR_0^2<1$, there is an explicit family of $J_l$ transversal matroids that covers the knapsack with retention $\xi_l$, where
\[
 J_l\le(q+1)^{l-1}\Bigl(1+s_0^2\,2^{2+2\lceil\log_\lambda r\rceil+\lceil\log_\lambda(1/c_0)\rceil}\Bigr)
\]
for a constant $c_0\in(0,1)$ with $\xi_lR_0^2(1+c_0)\le1$. For fixed $l$, $b$ and $s_0$ this is $O((q+1)^{l-1}r^{\log4/\log\lambda})$.
\end{lemma}

The proof follows the discussion of its parameters. The leading
exponent of $r$ in this construction can be read from a scalar
equation. Let $x_l>0$ solve
\[
 \frac{e^{x_l}-1}{x_l}=\xi_l^{-1/2}.
\]
The left side equals $\int_0^1e^{x_l t}\dd t$, so it is strictly
increasing from $1$ to infinity. For any $0<x<x_l$ take
$b=e^{x/s_0}$. Then $\lambda=e^x$ and
\[
 R_0=\frac{e^x-1}{s_0(1-e^{-x/s_0})}
       \longrightarrow \frac{e^x-1}{x}\qquad(s_0\to\infty).
\]
Thus a sufficiently large fixed $s_0$ makes the lemma applicable,
and every exponent strictly above $\log(4)/x_l$ is available.
The strict inequalities also allow rational choices of $b$.

For example, take $s_0=1000$ and $c_0=10^{-4}$. For $l=5$ and $b=1.0002185$, direct substitution gives $\xi_l R_0^2<0.99953$ and $\log(4)/\log\lambda<6.35$, and for $l=13$ and $b=1.0000793$ it gives $\xi_{13}R_0^2<0.99986$ and $\log(4)/\log\lambda<17.49$.
These give $J_5=O((q+1)^4 r^{6.35})$ and
$J_{13}=O((q+1)^{12}r^{17.49})$. Since
$\xi_5\alpha_*>0.321>(1-1/e)/2$ and
$\xi_{13}\alpha_*>0.3704>1/e$, both benchmarks are
strictly below the corresponding linearization factors. Part~2 of Theorem~\ref{thm:knapsack} uses these two covers.

The construction lists price ceilings for slots. A set is independent if its elements can be matched to distinct slots whose ceilings are at least their costs. This is a transversal matroid \citep{edmonds1965transversals}. Its independence test is a bipartite matching problem. The proof first characterizes independence by thresholds, then defines the lists, counts them, and shows that they cover every affordable set with retention $\xi_l$.

\begin{proof}[Proof of Lemma~\ref{lem:knapsack-cover}]
Write $p_0=l-1$ and $\xi=\xi_l=1-1/l$.

\emph{Independence by thresholds.} We first characterize independence. Fix a list of ceilings and a set $S$. We claim that $S$ is independent if and only if, for every threshold $w>0$, the number of elements of $S$ of cost at least $w$ is at most the number of slots with ceiling at least $w$.

The condition is necessary, because the elements of cost at least $w$ must be matched to distinct slots of ceiling at least $w$.

For sufficiency, sort $S$ by decreasing cost and the slots by decreasing ceiling, and match the $k$th element to the $k$th slot. Let $w$ be the cost of the $k$th element. At least $k$ elements cost at least $w$, so by the condition at least $k$ slots have ceiling at least $w$, and the $k$th ceiling is at least $w$. The matching is therefore valid.

A matched element costs at most its slot's ceiling, so every independent set costs at most the sum of the ceilings. A list whose ceilings add up to at most $B_0$ therefore gives a matroid whose independent sets are affordable.

\emph{The lists.} We next define the lists. First list every nonincreasing sequence of at most $p_0$ of the $q$ costs whose sum is at most $B_0$. Each of the $p_0$ positions holds one of the $q$ costs or is empty, so there are at most $(q+1)^{p_0}$ such initial lists.

Consider an initial list of length exactly $p_0$, and let $D_0=B_0-(\text{its sum})$ be its residual budget. If $D_0=0$, we add nothing. Otherwise put $\tau=c_0D_0/r$. For $u\ge1$ and an offset $a\in\{0,\ldots,s_0-1\}$, let $G_a(u)$ be the least number of the form $b^{a+s_0j}$, with $j\ge0$ an integer, that is at least $u$, and set $G_a(0)=0$. Fix $u\ge1$ and put $v=\lceil\log_bu\rceil\ge0$, so that $b^{v-1}<u\le b^v$. For offset $a$, the exponent of $G_a(u)$ is the least integer that is at least $v$ and congruent to $a$ modulo $s_0$. As $a$ ranges over the $s_0$ offsets, these exponents are exactly $v,v+1,\ldots,v+s_0-1$. Hence a uniformly random offset satisfies
\begin{equation}
 \E_aG_a(u)=\frac1{s_0}\sum_{i=0}^{s_0-1}b^{v+i}=\frac{b^v(b^{s_0}-1)}{s_0(b-1)}\le\frac{bu(\lambda-1)}{s_0(b-1)}=R_0u ,
 \label{eq:shift-mean}
\end{equation}
using $b^v<bu$. The bound also holds at $u=0$.

Fix two offsets $a,a'$. Define the price levels $d_j=\tau b^a\lambda^{j-1}$ for $1\le j\le L_0$, where $d_{L_0}$ is the first level that is at least $D_0$. Define also the set of counts
\[
 \mathcal D_{a'}=\{0\}\cup\bigl\{\min\{r,\lfloor\xi b^{a'}\lambda^j\rfloor\}:0\le j\le\lceil\log_\lambda r\rceil\bigr\} .
\]
For every nonincreasing sequence $k_1\ge\cdots\ge k_{L_0}$ with values in $\mathcal D_{a'}$, put $k_{L_0+1}=0$ and add $k_j-k_{j+1}$ slots of ceiling $d_j$ to the $p_0$ initial slots. Then exactly $k_j$ added slots have ceiling at least $d_j$. With $d_0=0$, summation by parts gives the total added price
\begin{equation}
 \sum_{j=1}^{L_0}(k_j-k_{j+1})d_j=\sum_{j=1}^{L_0}k_j(d_j-d_{j-1}) .
 \label{eq:knapsack-price}
\end{equation}
We keep the list if this price is at most $D_0$, so every kept list has ceilings adding up to at most $B_0$.

\emph{Counting the lists.} Since $d_j\ge\tau\lambda^{j-1}$, the level $d_j$ is at least $D_0$ once $\lambda^{j-1}\ge D_0/\tau=r/c_0$. Hence $L_0\le1+\lceil\log_\lambda(r/c_0)\rceil\le1+\lceil\log_\lambda r\rceil+\lceil\log_\lambda(1/c_0)\rceil$. Also $|\mathcal D_{a'}|\le2+\lceil\log_\lambda r\rceil$.

A nonincreasing sequence of length $L_0$ with values in a set of size $H$ is determined by how many times each value occurs. There are $\binom{L_0+H-1}{H-1}\le2^{L_0+H-1}$ such sequences, and $L_0+H-1\le2+2\lceil\log_\lambda r\rceil+\lceil\log_\lambda(1/c_0)\rceil$. There are $s_0^2$ pairs of offsets. Each initial list contributes itself and at most $s_0^2\,2^{2+2\lceil\log_\lambda r\rceil+\lceil\log_\lambda(1/c_0)\rceil}$ extended lists. The total number of lists is at most the bound on $J_l$ in the statement. For fixed $l$, $b$ and $s_0$, the factor $2^{2\lceil\log_\lambda r\rceil}$ is at most $4\cdot4^{\log_\lambda r}=4r^{\log4/\log\lambda}$, which gives the order $O((q+1)^{l-1}r^{\log4/\log\lambda})$.

\emph{A list for a given affordable set.} We next show that some list accommodates a large part of a given affordable set. Let $O$ be affordable. If $|O|\le p_0$, the initial list of its own costs has sum at most $B_0$, and $O$ is independent for it. We take $S=O$, which has retention one.

Suppose $|O|>p_0$. Take the initial list of the $p_0$ largest costs of $O$, and call the other elements of $O$ residual. The residual elements have positive costs that add up to at most $D_0$, so $D_0>0$.

Fix offsets $a$ and $a'$. Round the cost of each residual element $e$ up to
\[
 \widetilde c_e=\tau G_a\bigl(\max\{1,c_e/\tau\}\bigr) .
\]
This is the least level $d_j$ that is at least $\max\{c_e,\tau\}$, and it exists because $d_{L_0}\ge D_0\ge c_e$ and $d_{L_0}\ge d_1\ge\tau$.

Let $h_j$ be the number of residual elements with $\widetilde c_e\ge d_j$. Then $h_1\ge h_2\ge\cdots$ and $h_j\le|O|\le r$, and we set $k_j=\min\{r,\lfloor\xi G_{a'}(h_j)\rfloor\}$. The sequence $(k_j)$ is nonincreasing because $G_{a'}$ is nondecreasing, and it takes values in $\mathcal D_{a'}$. Indeed, if $h_j\ge1$ and $G_{a'}(h_j)=b^{a'}\lambda^i$ with $i\ge1$, then $b^{a'}\lambda^{i-1}<h_j\le r$, so $i\le\lceil\log_\lambda r\rceil$. Since $G_{a'}(h)\ge h$ and $\xi h_j\le r$, we also have $k_j\ge\lfloor\xi h_j\rfloor$.

\emph{Averaging the price over the offsets.} By~\eqref{eq:knapsack-price}, $k_j\le\xi G_{a'}(h_j)$ and~\eqref{eq:shift-mean} applied to $a'$,
\[
 \E_{a'}\sum_jk_j(d_j-d_{j-1})\le\xi R_0\sum_jh_j(d_j-d_{j-1})=\xi R_0\sum_e\widetilde c_e .
\]
The last equality holds because each residual element $e$ is counted in $h_j$ exactly for the levels $d_j\le\widetilde c_e$, and these increments add up to $\widetilde c_e$. Applying~\eqref{eq:shift-mean} to $a$ gives $\E_a\widetilde c_e\le R_0\max\{c_e,\tau\}$. There are at most $r$ residual elements, so
\[
 \E_{a,a'}\sum_jk_j(d_j-d_{j-1})\le\xi R_0^2\sum_e\max\{c_e,\tau\}\le\xi R_0^2(D_0+r\tau)=\xi R_0^2(1+c_0)D_0\le D_0 .
\]
Some pair of offsets therefore gives a price of at most $D_0$, and the corresponding list is kept. We fix this pair.

\emph{The random subset.} Finally we construct the random subset and check its independence. Sort the elements of $O$ by decreasing cost, with ties broken in a fixed order. Choose a residue class modulo $l$ uniformly and remove the elements whose positions lie in that class. Each element survives with probability $1-1/l=\xi$.

We check the threshold condition for the surviving set and a threshold $w>0$. If $w$ exceeds every residual cost, the surviving elements of cost at least $w$ are initial elements, and the initial slots have exactly the costs of the initial elements, so the condition holds.

Suppose instead that $w$ is at most some residual cost. Every initial element costs at least every residual cost, so all $p_0$ initial ceilings are at least $w$. Let $h$ be the number of residual elements of cost at least $w$. The elements of $O$ of cost at least $w$ form the first $p_0+h$ positions. Among any $p_0+h$ consecutive positions, at least $\lfloor(p_0+h)/l\rfloor$ are removed, so at most
\[
 p_0+h-\Bigl\lfloor\frac{l-1+h}l\Bigr\rfloor=p_0+h-\Bigl\lceil\frac hl\Bigr\rceil=p_0+\lfloor\xi h\rfloor
\]
surviving elements cost at least $w$.

Now let $j$ be the smallest index with $d_j\ge w$, which exists because $w\le D_0\le d_{L_0}$. Each of the $h$ residual elements of cost at least $w$ has $\widetilde c_e\ge c_e\ge w$, and $\widetilde c_e$ is a level, so $\widetilde c_e\ge d_j$. Hence $h_j\ge h$, and exactly $k_j\ge\lfloor\xi h_j\rfloor\ge\lfloor\xi h\rfloor$ added slots have ceiling at least $d_j\ge w$. Together with the $p_0$ initial slots, at least $p_0+\lfloor\xi h\rfloor$ slots have ceiling at least $w$. The threshold condition holds for every $w$, so the surviving set is independent for every removed class. The covering distribution puts all its mass on the fixed list and on this random surviving set.
\end{proof}

\section{\texorpdfstring{Proofs of Theorems~\ref{thm:assign-unconstrained} and~\ref{thm:assign-matroid}}{Proofs for assignment rewards}}
\label{app:assign}

The linearizations in Section~\ref{sec:assignments} involve categorical derivatives. We specify the distributions of the corresponding feasible actions and verify the identities used in the analysis. In the matroid argument only the visible derivative $B$ is sampled. The derivative $D$ can depend on assignments whose supports violate the constraint.

\subsection{\texorpdfstring{Proof of the linearization~\eqref{eq:assign-empty} in Theorem~\ref{thm:assign-unconstrained}}{Proof of the unrestricted linearization}}
\label{app:assign-unconstrained}

For a label indicator $u(O)$ we have $F(u(O))=f(O)$. The domain $\mathcal D$ is compact and convex, has $nk$ coordinates and permits total mass at most $n$. We verify~\eqref{eq:assign-empty} on this whole domain, including rows of mass zero.

\begin{proof}[Proof for general rewards]
\emph{The linearization.} Use the action with independent row probabilities $\phi(x)$ from Lemma~\ref{lem:geometry-field}. Its expected reward is $F(\phi(x))$, and Lemma~\ref{lem:geometry-field} with $y=u(O)$ and $F(u(O))=f(O)$ gives
\[
 f(O)+cf(\varnothing)\le(1+c)F(\phi(x))+\ip{g_f(x)}{u(O)-x} .
\]
Dividing by $1+c$ and writing $b=b_k=1/(1+c)$, so that $c/(1+c)=1-b$, gives $bf(O)+(1-b)f(\varnothing)\le F(\phi(x))+\ip{u(O)-x}{bg_f(x)}$, which is~\eqref{eq:assign-empty} with the field $v_f(x)=bg_f(x)$.

\emph{The coordinate sampler.} To estimate entry $(e,j)$ draw $i\in[k]$ with probability $|M_{e,j,i}|/2$. These probabilities sum to at most one. On the unused probability, play the empty assignment with coefficient zero. For a selected $i$, draw the categorical prefix $R_e$ and a fair sign $\sigma$. Play $R_e+_i e$ for $\sigma=1$ and $R_e$ for $\sigma=-1$, with coefficient
$4b\sigma\operatorname{sign}(M_{e,j,i})$. Conditional on $i$ and $R_e$, the average of the signed values equals
$2b\operatorname{sign}(M_{e,j,i})\Delta_{e,i}f(R_e)$, so the mean over $i$ and $R_e$ is
\[
 b\sum_i M_{e,j,i}\E[\Delta_{e,i}f(R_e)]
 =v_{f,e,j}(x).
\]
The coefficient has magnitude at most four, so the representation has parameters $(4,nk,n)$. The coordinate update in Theorem~\ref{thm:main} thus has complexity parameter $16n^3k$.
\end{proof}

The monotone linearization below keeps the contribution of the empty assignment in the usual hybrid argument of \citet{iwata2016}. It treats an unassigned comparator element explicitly so the indicator remains sparse.

\begin{proof}[Proof for monotone rewards]
\emph{The response is a distribution.} The response~\eqref{eq:assign-response} is feasible because $t\mapsto t/(c_0+t)$ is increasing and concave. Jensen's inequality gives
\[
 \frac1k\sum_j\frac{q_j}{q_j+c_0}
 \le\frac{1/k}{1/k+c_0}=\frac1k .
\]
The common correction is nonnegative, and the probabilities sum to one. In particular $q_j(1-p_j)\le c_0 p_j$ for every $j$.

\emph{The hybrid at one element.} Process the elements in a fixed order, drawing a label from~\eqref{eq:assign-response} at each row. Immediately before element $e$ is processed let $S$ be the sampled prefix and let $H$ agree with $S$ on the processed elements and with $O$ elsewhere. Write $H^-$ for $H$ with $e$ unassigned. At this prefix put
\[
 a_j=\Delta_{e,j}f(H^-),\qquad y_j=\Delta_{e,j}f(S).
\]
Since $S\preceq H^-$, diminishing marginals and monotonicity give $0\le a_j\le y_j$. We now replace the comparator's label of $e$ in $H$ by the label sampled from the response, and bound the expected decrease of the reward. If the comparator assigns label $\ell$ to $e$, the expected decrease is $a_\ell-\sum_jp_ja_j$. Since all $a_j\ge0$, the sum is at least $p_\ell a_\ell$, and so
\[
 a_\ell-\sum_jp_ja_j\le (1-p_\ell)a_\ell\le(1-p_\ell)y_\ell ,
\]
where the last step uses $a_\ell\le y_\ell$.
If the comparator leaves $e$ unassigned, the expected decrease is $-\sum_jp_ja_j\le0$. In both cases the expected decrease is at most $\sum_ju(O)_{e,j}(1-p_j)y_j$, because the row $u(O)_e$ is either a unit vector or zero.

\emph{Splitting the bound.} Write $q=x_e$ for the learner's row, and split
\[
 \sum_ju(O)_{e,j}(1-p_j)y_j=\sum_j\bigl(u(O)_{e,j}-q_j\bigr)(1-p_j)y_j+\sum_jq_j(1-p_j)y_j .
\]
The response gives $q_j(1-p_j)\le c_0p_j$ and $y_j\ge0$, so the last sum is at most $c_0\sum_jp_jy_j$. This is $c_0$ times the expected increase of the prefix reward at this element. Combining these inequalities, the conditional decrease of the hybrid at element $e$ is at most
\begin{equation}
 \sum_j(u(O)_{e,j}-x_{e,j})(1-p_j)y_j+c_0\sum_jp_jy_j .
 \label{eq:assign-hybrid-step}
\end{equation}
\emph{Summing over the elements.} Let $H^{(e)}$ and $S^{(e)}$ be the hybrid and the prefix immediately before element $e$ is processed, and let $H^{(n+1)}$ and $S^{(n+1)}$ be their values after the last element. The hybrid starts at $H^{(1)}=O$, the prefix starts at $S^{(1)}=\varnothing$, and both end at the sampled action, so $H^{(n+1)}=S^{(n+1)}$. Telescoping gives
\[
 f(O)-H_f(x)=\sum_e\E\bigl[f(H^{(e)})-f(H^{(e+1)})\bigr],\qquad
 H_f(x)-f(\varnothing)=\sum_e\E\bigl[f(S^{(e+1)})-f(S^{(e)})\bigr] .
\]
The increase of the prefix at element $e$ has conditional mean $\sum_jp_jy_j$. The first sum in~\eqref{eq:assign-hybrid-step} has mean $(1+c_0)$ times the pairing of row $e$ of $u(O)-x$ with row $e$ of the field stated after~\eqref{eq:assign-response}. Taking expectations of~\eqref{eq:assign-hybrid-step} and summing over $e$ therefore gives
\[
 f(O)-H_f(x)\le(1+c_0)\ip{u(O)-x}{v_f(x)}
                 +c_0\bigl(H_f(x)-f(\varnothing)\bigr) .
\]
Rearranging gives $f(O)+c_0f(\varnothing)\le(1+c_0)H_f(x)+(1+c_0)\ip{u(O)-x}{v_f(x)}$. Dividing by $1+c_0$, and using $b=1/(1+c_0)=k/(2k-1)$ and $c_0/(1+c_0)=1-b$, proves~\eqref{eq:assign-empty}.

To estimate a coordinate $(e,j)$, draw the prefix and play either $S+_je$ or $S$ with equal probability. Their respective coefficients are $2(1-p_j)/(1+c_0)$ and its negative, so the mean is $v_{f,e,j}(x)$ and both coefficients have magnitude at most two.
\end{proof}

\subsection{\texorpdfstring{Proof of the regret bound~\eqref{eq:assign-joint} in Theorem~\ref{thm:assign-unconstrained}}{Proof of the joint regret bound}}
\label{app:assign-joint}

The proof shifts the coefficients of each row by a common amount, which does not change the pairing with a difference of decisions. Testing the linearization on a reward that depends on a single label shows that the shifted coefficients are nonnegative and bounded. A random order of the rows then lets one product sample estimate all rows at once.

\begin{proof}[Proof of~\eqref{eq:assign-joint}]
\emph{Complete comparators.} We may work on the product of $n$ label simplices. An incomplete comparator is completed by assigning independent uniform labels to its unassigned elements. Pairwise monotonicity implies that the sum of the $k$ label marginals at an unassigned element is nonnegative, so a uniform label does not decrease the expected reward. The completed comparator therefore has at least the original reward in expectation, and its mean indicator is a fixed point of the product of simplices. We use this point as the representative.

\emph{Coefficients that do not depend on the order.} Choose a uniform random order of the rows. Both constructions above use probabilities and matrices that do not depend on the order. For Lemma~\ref{lem:geometry-field} this is the last statement of the lemma, which follows from the row formulas in \citet[Lemmas~3--4]{aggarwal2026geometry}. We apply~\eqref{eq:assign-empty} conditional on the order, with the same row maps. When we average over the order, each coefficient stays fixed, and only the law of the prefix changes. Fix a row $e$ and suppress its index. Let $q$ be the current row and $p$ the corresponding action probabilities of the real labels. Let $M$ be the matrix of coefficients of the marginals, including the factor $b$, so that the field in this row is
\begin{equation}
 v_j=\sum_{i=1}^kM_{ji}\E\bigl[\Delta_{e,i}f(R)\bigr]
 \label{eq:assign-row-field}
\end{equation}
for the random prefix $R$ of the construction. For monotone rewards $M_{ji}=b(1-p_j)\ind\{i=j\}$. In both constructions $\sum_i|M_{ji}|\le2$.

\emph{Testing the linearization on a single label.} The coefficients $M_{ji}$ may be negative. We now show that, after a shift that does not change the pairing, they become nonnegative and bounded. Fix a label $i$, and let $g$ pay one when row $e$ has label $i$ and zero otherwise. This reward is nonnegative, monotone and $k$-submodular. Its only nonzero marginal is that of label $i$ in row $e$, which equals one. By~\eqref{eq:assign-row-field}, the field of $g$ has the entry $M_{\ell i}$ at label $\ell$ of row $e$ and zero in all other rows. The action has expected value $H_g(x)=p_i$. Take a comparator that assigns label $j$ to row $e$, so that $g(O)=\ind\{j=i\}$, and note that $g(\varnothing)=0$. The linearization~\eqref{eq:assign-empty} for $g$ reads
\[
 b\,\ind\{j=i\}\le p_i+M_{ji}-\sum_\ell q_\ell M_{\ell i} .
\]
We define $N_{ji}$ as the right side and record three of its properties:
\begin{equation}
 N_{ji}:=p_i+M_{ji}-\sum_\ell q_\ell M_{\ell i}
 \ \ge\ b\ind\{j=i\},\qquad
 \sum_jq_j N_{ji}=p_i,\qquad L_j:=\sum_i N_{ji}\le5 .
 \label{eq:assign-normalized}
\end{equation}
The first is the inequality just proved, and it shows $N_{ji}\ge0$. For the second, we multiply the definition by $q_j$ and sum over $j$, and since $\sum_jq_j=1$ the last two terms cancel while the first gives $p_i$. For the third, sum the definition over $i$. The first terms give $\sum_ip_i\le1$, the second give $\sum_iM_{ji}\le2$, and the third give at most $\sum_\ell q_\ell\sum_i|M_{\ell i}|\le2$.

\emph{The shift leaves the pairing unchanged.} Replacing $M$ by $N$ in~\eqref{eq:assign-row-field} adds to $v_j$ the amount $\sum_i(p_i-\sum_\ell q_\ell M_{\ell i})\E[\Delta_{e,i}f(R)]$. This amount does not depend on the label $j$, so the change is a constant vector in this row. The current row and the completed comparator row both sum to one. Their difference is therefore orthogonal to every constant vector, and the pairing in~\eqref{eq:comparison} is unchanged. From now on the field of row $e$ is $v_j=\sum_iN_{ji}\E[\Delta_{e,i}f(R)]$.

\emph{A random order through random times.} Generate the order by independent uniform times, one per row. Given the time $s$ of row $e$, each other row precedes it independently with probability $s$. The prefix $R$ at row $e$ therefore assigns each other row, independently, a label drawn from its action law with probability $s$, and leaves it unassigned otherwise.

\emph{The joint estimate.} We estimate all rows from one draw, as follows. Draw $s\in(0,1)$ with the arcsine density $1/\sigma(s)$, where $\sigma(s)=\pi\sqrt{s(1-s)}$. Activate each row independently with probability $s$. Each active row draws a label from its action law, which may leave it unassigned. Inactive rows are unassigned. Play the resulting assignment, and for label $j$ of row $e$ use the coefficient
\begin{equation}
 a_j=\sigma(s)
 \begin{cases}
 N_{ji}/(sp_i),&\text{row }e\text{ active with label }i>0,\\
 0,&\text{row }e\text{ active and unassigned},\\
 -L_j/(1-s),&\text{row }e\text{ inactive}.
 \end{cases}
 \label{eq:assign-joint-coefficient}
\end{equation}
For a positive current row $q$, every $p_i$ is positive by~\eqref{eq:assign-normalized}, so the coefficients are finite.

\emph{The mean of the estimate.} Fix $s$ and the draws of the other rows, and let $R$ be the resulting assignment of the other rows. Row $e$ has label $i$ with probability $sp_i$, is active and unassigned with probability $s(1-\sum_ip_i)$, and is inactive with probability $1-s$. Averaging over these three cases,
\[
 \E[a_jf]=\sigma(s)\Bigl[\sum_isp_i\cdot\frac{N_{ji}}{sp_i}f(R+_ie)-(1-s)\cdot\frac{L_j}{1-s}f(R)\Bigr]=\sigma(s)\Bigl[\sum_iN_{ji}f(R+_ie)-L_jf(R)\Bigr] .
\]
Since $L_j=\sum_iN_{ji}$, the bracket equals $\sum_iN_{ji}\Delta_{e,i}f(R)$. Now average over the draws of the other rows and over $s$. The density $1/\sigma(s)$ cancels the factor $\sigma(s)$, so the mean becomes
\[
 \int_0^1\sum_iN_{ji}\E\bigl[\Delta_{e,i}f(R_s)\bigr]\dd s ,
\]
where $R_s$ is the prefix of the previous step at time $s$. This is the field of row $e$, averaged over the uniform time $s$ and hence over the random order.

\emph{First and second moments.} The same three-case average applied to $|a_j|$ gives $\sigma(s)\bigl[\sum_iN_{ji}+L_j\bigr]=2\sigma(s)L_j$, because $N_{ji}\ge0$. After averaging over $s$, $\E|a_j|=2L_j\le10$. Applied to $a_j^2$, it gives
\[
 \E[a_j^2\mid s]=\sigma(s)^2\Bigl[\sum_isp_i\frac{N_{ji}^2}{s^2p_i^2}+(1-s)\frac{L_j^2}{(1-s)^2}\Bigr]=\sigma(s)^2\Bigl[\sum_i\frac{N_{ji}^2}{sp_i}+\frac{L_j^2}{1-s}\Bigr] .
\]
Averaging with the density $1/\sigma(s)$ leaves the integrals of $\sigma(s)/s$ and $\sigma(s)/(1-s)$ over $[0,1]$, and both equal $\pi^2/2$. Therefore
\begin{equation}
 \E a_j^2=\frac{\pi^2}2\Bigl(\sum_i\frac{N_{ji}^2}{p_i}+L_j^2\Bigr).
 \label{eq:assign-second-moment}
\end{equation}

\emph{The weighted moment.} Take $\tau=1/\sqrt k$ in~\eqref{eq:vector-moment}, so that label $j$ has weight $\omega_j=q_j^{3/2}+q_j/\sqrt k$. We bound the two parts of~\eqref{eq:assign-second-moment} after weighting, starting with the first part. In it, $N_{ji}\le L_j\le5$ and $q_jN_{ji}\le p_i$ give $q_jN_{ji}^2\le5p_i$, that is, $\sqrt{q_j}N_{ji}\le\sqrt{5p_i}$. Hence
\[
 \omega_jN_{ji}^2=\sqrt{q_j}N_{ji}\cdot q_jN_{ji}+\frac{N_{ji}}{\sqrt k}\cdot q_jN_{ji}\le\Bigl(\sqrt{5p_i}+\frac5{\sqrt k}\Bigr)q_jN_{ji} .
\]
Summing over $j$ and using $\sum_jq_jN_{ji}=p_i$ gives
\[
 \sum_j\omega_j\frac{N_{ji}^2}{p_i}\le\sqrt{5p_i}+\frac5{\sqrt k} .
\]
Summing over the $k$ labels $i$ and using $\sum_i\sqrt{p_i}\le\sqrt k$ gives at most $(\sqrt5+5)\sqrt k$. For the second part, $L_j\le5$ and $\sum_j\omega_j\le1+1/\sqrt k\le2$ give $\sum_j\omega_jL_j^2\le50$. With $\pi^2/2<5$, each row contributes at most $5\bigl((\sqrt5+5)\sqrt k+50\bigr)\le300\sqrt k$ to $\E W_x(a)$, since $k\ge1$. Summing over the $n$ rows gives $\E W_x(a)\le V:=300n\sqrt k$.

\emph{Sampling the reweighted law.} The law~\eqref{eq:vector-tilt} mixes the joint draw above with a draw weighted by $W_x(a)=\sum_{e,j}\omega_{e,j}a_{e,j}^2$. To sample the weighted draw, first choose a pair $(e,j)$ with probability proportional to $\omega_{e,j}\E a_{e,j}^2$. Then choose an event for row $e$: an active real label $i$ with weight $N_{ji}^2/p_i$, or inactivity with weight $L_j^2$. Given the event, the original density of $s$ times the probability of the event times $a_j^2$ is proportional to $\sigma(s)/s$ for a real label and to $\sigma(s)/(1-s)$ for inactivity. Both densities can be sampled by drawing $s=\sin^2(\pi U/2)$ for a uniform $U\in[0,1]$, which has the arcsine law, and accepting with probability $1-s$ or $s$, respectively. Both acceptance probabilities average to $1/2$, so the expected number of attempts is two. The remaining rows are then drawn as before at the accepted time.

\emph{Parameters.} On the product of simplices the regularizer in~\eqref{eq:vector-ftrl} has range at most $2n\sqrt k$, because each row contributes $\sum_j\sqrt{x_j}\in[1,\sqrt k]$ by Cauchy--Schwarz. The expected absolute pairing with a comparator difference is at most $\sum_e\sum_j|u_{e,j}-x_{e,j}|\E|a_{e,j}|\le10\cdot2n=20n$. Since $\tau V=300n\ge1$, Theorem~\ref{thm:vector} applies with $A_{\rm c}=2n\sqrt k\cdot300n\sqrt k=600n^2k$ and $\Lambda=20n+1$. The bound~\eqref{eq:main-endpoint} gives~\eqref{eq:assign-joint}, since $7\cdot600^{1/3}<60$.
\end{proof}

\subsection{\texorpdfstring{Proof of Theorem~\ref{thm:assign-matroid}, linearization and part~1}{Proof for labeled matroids}}
\label{app:assign-matroid}

The first proof establishes the linearization~\eqref{eq:assign-matroid-comparison}. The second gives the sampler for its field and the regret bound.

\begin{proof}[Proof of~\eqref{eq:assign-matroid-comparison}]
\emph{Insertion masses for monotone rewards.} We first specify the insertion masses $p_{e,j}$ for the real labels. Write $x=(x_1,\ldots,x_k)$ temporarily for a single row of mass $z$. For monotone rewards put $p_j=x_j/(c+x_j)$. The function $t\mapsto t/(c+t)$ is concave, so Jensen's inequality over the $k$ labels gives
\[
 y=\sum_jp_j\le k\cdot\frac{z/k}{c+z/k}=\frac{z}{c+z/k} .
\]
The right side is concave in $z$, and at $z=\zeta$ it equals $\zeta/(c+\zeta/k)=\zeta$, because $c+\zeta/k=1$, and its derivative there is $c/(c+\zeta/k)^2=c$. A concave function lies below its tangent, so $y\le\zeta+c(z-\zeta)=cz+(1-c)\zeta$, which we record as $y\le\lambda z+(1-\lambda)\zeta$ with $\lambda=c\in[0,1]$.

\emph{Insertion masses for general rewards.} For general rewards, relabel the row so that $x_1$ is a largest entry, breaking ties by a fixed order. Put
\[
 d=\frac{(2x_1-z)_+}{1+c},\qquad
 q_1=0,\qquad q_j=\frac{x_j}{z-x_1}\quad(j\ne1).
\]
Here $w_+=\max\{w,0\}$, and if $z=x_1$ we use the uniform distribution on the other labels for $q$. Define
\begin{equation}
 cp_1=x_1(1-d),\qquad cp_j=x_j+d(1-x_1)q_j\quad(j\ne1).
 \label{eq:assign-aggregate}
\end{equation}
These masses are nonnegative, and summing~\eqref{eq:assign-aggregate} over the labels gives $cy=x_1(1-d)+\sum_{j\ne1}x_j+d(1-x_1)=z+d(1-2x_1)$. When $d>0$ we have $1-2x_1=1-z-v$, so the total $y$ satisfies
\[
 cy=z+d(1-2x_1)=z+\frac{v(1-z-v)}{1+c},\qquad v=(2x_1-z)_+\in[0,z].
\]
We bound the quadratic $v(1-z-v)$ over $v\in[0,z]$. Its unconstrained maximizer is $v=(1-z)/2$. If $z\le1/3$, this maximizer is at least $z$, so the maximum over $[0,z]$ is attained at $v=z$ and equals $z-2z^2$. The line in~\eqref{eq:assign-envelope} is tangent to this concave quadratic in $z$ at $a_*<1/3$, so $R(z)$ upper bounds the maximum. For $z\ge1/3$ the maximum is $(1-z)^2/4\le (1-z)/6\le R(z)$. Therefore
\[
 y\le G(z):=\frac1c\left(z+\frac{R(z)}{1+c}\right).
\]
By the choice~\eqref{eq:assign-matroid-constants}, $c^2\zeta=\zeta+R(\zeta)$, so $R(\zeta)/(1+c)=(c-1)\zeta$ and
\[
 G(\zeta)=\frac1c\bigl(\zeta+(c-1)\zeta\bigr)=\zeta .
\]
The function $R$ is concave, and its derivative is at least $-(3-2\sqrt2)>-(1+c)$, so $G$ is concave and nondecreasing. Let $\lambda\ge0$ be the derivative of $G$ at $\zeta$, using the left derivative if $\zeta=1$. Since $G$ is concave with $G(0)=0$, its slope at $\zeta$ is at most the slope of the chord from $0$, so $\lambda\le G(\zeta)/\zeta=1$. The tangent bound gives $y\le G(z)\le\zeta+\lambda(z-\zeta)=\lambda z+(1-\lambda)\zeta$.

\emph{The support marginals lie in $P$.} In both cases there is a common $\lambda\in[0,1]$ such that every row satisfies $y_e=\sum_jp_{e,j}\le\lambda z_e+(1-\lambda)\zeta$. The vector $\lambda z+(1-\lambda)\zeta\one$ lies in $P$ because $z\in P$, $\zeta\one\in P$ and $P$ is convex. Since $P$ is downward closed, $y\in P$. Pad the support vector $y$ to a fractional base by assigning each of $r$ dummies the same share of the unused mass. Indeed, decompose $y$ into independent sets and pad each set to size $r$ using a uniform subset of dummies. This gives precisely those marginals.

\emph{The labeled exchange process.} Start at the all-dummy base at time $\eps$ and run events at rate $r/s$ until time one. At the current base $A$, apply Lemma~\ref{lem:balanced} to the padded $y$ and draw the removal and insertion pair $(i,e)$ with probability $Q_A^y(i,e)/r$. Remove $i$. For a real insertion $e$ with $y_e>0$, draw label $j$ with probability $p_{e,j}/y_e$. If $y_e=0$, the insertion column of $e$ has zero mass, so this insertion never occurs. A diagonal event at a real element thus redraws its label. An inserted dummy has no label. Write $A_s$ for the resulting labeled state and use its real assignment at time one as the action. The matrix uses only the support of the state.

\emph{Two potentials.} Let $\one_A$ denote the indicator of the real labels in a state and $u=u(O)$ the comparator indicator. Put
\[
 w=s\one_A,\quad h=w+(1-s)u,\qquad
 \Phi(s)=\E F(s\one_{A_s}),\quad
 \Psi(s)=\E F(s\one_{A_s}+(1-s)u).
\]
Both arguments are in $\mathcal D$ by convexity. At a fixed state and time let $D_{e,j}=\partial_{e,j}F(h)$ and let $B_{e,j}$ average $\partial_{e,j}F(s\one_{A-i})$ over the conditional removal given $e$. For $y_e=0$ fix any legal removal, as in Section~\ref{subsec:matroid}. In either case the removal distribution is common to all $k$ labels. Lemma~\ref{lem:categorical} gives
\begin{equation}
 D_{e,j}\le B_{e,j},\qquad D_{e,j}+D_{e,\ell}\ge0\quad(j\ne\ell).
 \label{eq:assign-DB}
\end{equation}
The first relation holds because $h\ge s\one_{A-i}$ coordinatewise for each removal.

\emph{Derivatives of the potentials.} We next compute the derivatives of the two potentials with the formula~\eqref{eq:dynkin}. At a current state $A$, let $a_i$ denote the indicator of the current label of the removed element $i$, or the zero vector for a dummy. Write $b_{e,j}$ for the indicator of the new label, also interpreted as zero for a dummy. For $W=w$ or $W=h$, the argument of $F$ at a jump changes from $W$ to $W-sa_i+sb_{e,j}$. Both points and the intermediate point $W-sa_i$ lie in $\mathcal D$. By affinity in a row,
\[
 F(W-sa_i+sb_{e,j})-F(W)
   =s\ip{b_{e,j}}{\nabla F(W-sa_i)}-s\ip{a_i}{\nabla F(W)}.
\]
This equality uses two changes to a single row when $i=e$, including the case in which the label stays unchanged.

The event intensity is $r/s$. Conditional on an event, the pair $(i,e)$ has probability $Q_A^y(i,e)/r$. By the unit row sums, the total removal contribution per unit time is therefore
\[
 -\sum_{i\in A}\sum_e Q_A^y(i,e)\ip{a_i}{\nabla F(W)}
   =-\ip{\one_A}{\nabla F(W)}.
\]
At fixed $A$, differentiating $F(w)$ contributes $\ip{\one_A}{\nabla F(w)}$. Differentiating $F(h)$ contributes $\ip{\one_A-u}{\nabla F(h)}$. Thus the removal cancels the entire first contribution and leaves $-\ip{u}{D}$ in the second.

Write $\pi_A^y(i\mid e)=Q_A^y(i,e)/y_e$ for $y_e>0$. If $y_e=0$, use any deterministic legal removal for $e$. Such a removal exists since $e$ is a nonloop. For $e\in A$ choose $i=e$, and otherwise remove a member of the fundamental circuit in $A+e$ distinct from $e$. Thus for every coordinate we can define
\[
 B_{e,j}(W)=\sum_{i\in A}\pi_A^y(i\mid e)\partial_{e,j}F(W-sa_i).
\]
In particular $B_{e,j}(w)=B_{e,j}$. For a positive column the insertion contribution per unit time at $(e,j)$ is
\[
 \sum_{i\in A} Q_A^y(i,e)\frac{p_{e,j}}{y_e}
                   \partial_{e,j}F(W-sa_i)
 =p_{e,j}B_{e,j}(W).
\]
It vanishes for zero columns and dummy insertions. Since $h-sa_i\le h$, Lemma~\ref{lem:categorical} gives $B_{e,j}(h)\ge D_{e,j}$.

Combining the insertion and removal terms in~\eqref{eq:dynkin} and averaging over the current state, we obtain, for almost every $s\in[\eps,1]$,
\begin{equation}
 \Phi'(s)=\E\ip{p}{B},\qquad
 \Psi'(s)\ge\E\ip{p-u}{D}.
 \label{eq:assign-potentials}
\end{equation}

\emph{A row inequality.} We now prove a row inequality that eliminates $D$ from the linearization. Suppress the row index and let $u$ be either zero or a label indicator $e_j$, the $j$th unit vector of $\R^k$. We seek a vector $V$ linear in $B$ such that
\begin{equation}
 c\ip{p}{B}+\ip{p-u}{D}\ge\ip{x-u}{V}.
 \label{eq:assign-local-ineq}
\end{equation}
In the monotone case let $V_j=(1-p_j)B_j$. Since $cp_j=x_j(1-p_j)$, the difference of the two sides is $\sum_j[p_jD_j+u_j((1-p_j)B_j-D_j)]$. For $u_j=0$ the summand is nonnegative by monotonicity, and for $u_j=1$ it equals $(1-p_j)(B_j-D_j)\ge0$.

In the general case set $M=\ip{q}{B}$ and
\[
 V_1=(1-d)B_1-dM,\qquad V_j=B_j\quad(j\ne1).
\]
We prove~\eqref{eq:assign-local-ineq} from three properties of the vector $\tilde p=p-de_1$, of $D$ and of $M$. We first show that $\tilde p$ is a nonnegative vector none of whose entries exceeds half of its total mass. If $d=0$, then $cp=x$ by~\eqref{eq:assign-aggregate}, and $d=0$ means $2x_1\le z$. So the largest entry $x_1$ of $x$ is at most half of its mass $z$, and the same holds for $\tilde p=p=x/c$. If $d>0$, subtracting the sum over $j\ne1$ of the second equation in~\eqref{eq:assign-aggregate} from the first gives $p_1-\sum_{j\ne1}p_j=d$. Hence $\tilde p_1=\sum_{j\ne1}\tilde p_j$, so entry $1$ is exactly half of the total mass, and every other entry is at most $\sum_{j\ne1}\tilde p_j$, which is also half.

Next we show $\ip{p}{D}\ge dD_1$. By~\eqref{eq:assign-DB}, if some entry $D_j$ is negative, then every other entry is at least $-D_j>0$. So $D$ has at most one negative entry. If it has none, $\ip{\tilde p}{D}\ge0$. If $D_j<0$, then
\[
 \ip{\tilde p}{D}\ge\tilde p_jD_j+\Bigl(\sum_{\ell\ne j}\tilde p_\ell\Bigr)(-D_j)=\Bigl(\sum_{\ell\ne j}\tilde p_\ell-\tilde p_j\Bigr)(-D_j)\ge0 ,
\]
because $\tilde p_j$ is at most half of the total mass. In both cases $\ip{p}{D}=\ip{\tilde p}{D}+dD_1\ge dD_1$.

The third property is $D_1+M\ge0$. Since $q_1=0$ and $\sum_jq_j=1$, and $B_j\ge D_j$ by~\eqref{eq:assign-DB},
\[
 D_1+M\ge D_1+\sum_{j\ne1}q_jD_j=\sum_{j\ne1}q_j(D_1+D_j)\ge0 .
\]

We now compare the two sides of~\eqref{eq:assign-local-ineq}. Substituting~\eqref{eq:assign-aggregate} and the definition of $V$,
\[
 c\ip{p}{B}-\ip{x}{V}=x_1(1-d)B_1+\sum_{j\ne1}\bigl(x_j+d(1-x_1)q_j\bigr)B_j-x_1\bigl((1-d)B_1-dM\bigr)-\sum_{j\ne1}x_jB_j=dM .
\]
Therefore the left side of~\eqref{eq:assign-local-ineq} minus the right side equals $dM+\ip{p}{D}-\ip{u}{D}+\ip{u}{V}$, and by the second step it is at least
\[
 d(M+D_1)+\ip{u}{V-D} .
\]
The first term is nonnegative by the third step. The second term vanishes for $u=0$, and it equals $B_j-D_j\ge0$ for $u=e_j$ with $j\ne1$. For $u=e_1$ the whole expression equals $dM+dD_1+(1-d)B_1-dM-D_1=(1-d)(B_1-D_1)\ge0$. This proves~\eqref{eq:assign-local-ineq} for every possible comparator row.

\emph{Integration.} Summing~\eqref{eq:assign-local-ineq} over rows and using~\eqref{eq:assign-potentials} yields $c\Phi'+\Psi'\ge \E\ip{x-u}{V}$. At time one both potentials equal $H_f(x)$, while $\Phi(\eps)=f(\varnothing)$. Along the comparator ray $t\mapsto F(tu)$ the second derivative is nonpositive by Lemma~\ref{lem:categorical}. Hence
$\Psi(\eps)=F((1-\eps)u)\ge(1-\eps)f(O)+\eps f(\varnothing)$.
Integration and division by $1+c$ prove~\eqref{eq:assign-matroid-comparison} with
\[
 v_f(x)=\alpha\int_\eps^1\E V(s,A_s)\dd s.
\]
Here the truncation loss is at most $\alpha\eps f(O)\le\eps$.
\end{proof}

The coordinate law uses the same conditional removal even when the coefficient of a different label enters the estimate. In this way no inverse insertion probability appears in the observed scalar.

\begin{proof}[Proof of the representation and the regret bounds]
Fix a coordinate $(e,j)$ and write its field as a linear combination $V_{e,j}=\sum_\ell m_\ell B_{e,\ell}$. In the monotone case the only coefficient is $1-p_{e,j}$. In the general case a nondominant coordinate has a single coefficient one. The distinguished coordinate has coefficient $1-d$ for label one and coefficients $-dq_\ell$ for other labels, after the row permutation in~\eqref{eq:assign-aggregate}. In all cases $\sum_\ell |m_\ell|\le1$.

The probe for $(e,j)$ draws, in order, a time, a removal, a label, a retained set and a sign. We describe the draws and then compute the mean of the coefficient times the reward by averaging over them in reverse order.
\begin{enumerate}[label=(\alph*)]
\item Draw a time $U$ uniformly on $[\eps,1]$ and simulate the labeled process up to time $U$.
\item Choose a removal $i$ from $\pi_{A_U}^y(\cdot\mid e)$.
\item Draw a label $\ell$ with probability $|m_\ell|$. With the remaining probability $1-\sum_\ell|m_\ell|$, play the empty assignment with coefficient zero and stop.
\item Retain each real member of $A_U-i$ independently with probability $U$, keeping its current label, and call the resulting assignment $S$. The element $e$ is unassigned in $S$.
\item Draw a fair sign $\sigma\in\{1,-1\}$. Play $S+_\ell e$ if $\sigma=1$ and $S$ if $\sigma=-1$, with the coefficient $2\alpha(1-\eps)\sigma\operatorname{sign}(m_\ell)$.
\end{enumerate}
Both $S$ and $S+_\ell e$ have supports contained in $A_U-i+e$, which is independent because the pair $(i,e)$ is admissible. Every play is therefore feasible.

\emph{Averaging over the sign.} Given the earlier draws, the two signs have probability $1/2$ each, so the mean of the coefficient times the reward is
\[
 \frac12\cdot2\alpha(1-\eps)\operatorname{sign}(m_\ell)\bigl(f(S+_\ell e)-f(S)\bigr)=\alpha(1-\eps)\operatorname{sign}(m_\ell)\Delta_{e,\ell}f(S) .
\]

\emph{Averaging over the retained set.} Given $U$, $A_U$ and $i$, the assignment $S$ keeps each labeled member of $A_U-i$ with probability $U$. The multilinear extension is affine in each row, so the mean of $\Delta_{e,\ell}f(S)$ is the partial derivative $\partial_{e,\ell}F(U\one_{A_U-i})$.

\emph{Averaging over the removal and the label.} By its definition in the proof of~\eqref{eq:assign-matroid-comparison}, averaging $\partial_{e,\ell}F(U\one_{A_U-i})$ over the removal $i\sim\pi_{A_U}^y(\cdot\mid e)$ gives $B_{e,\ell}$ at time $U$ and state $A_U$. The label $\ell$ has probability $|m_\ell|$, and $|m_\ell|\operatorname{sign}(m_\ell)=m_\ell$. Averaging over the label therefore gives
\[
 \alpha(1-\eps)\sum_\ell m_\ell B_{e,\ell}=\alpha(1-\eps)V_{e,j}(U,A_U) .
\]

\emph{Averaging over the time.} The time $U$ has density $1/(1-\eps)$ on $[\eps,1]$, which cancels the factor $1-\eps$. The mean of the coefficient times the reward is therefore $\alpha\int_\eps^1\E V_{e,j}(s,A_s)\dd s$, which is the coordinate $v_{f,e,j}(x)$ of the field defined in the proof of~\eqref{eq:assign-matroid-comparison}. Finally, the coefficient has magnitude $2\alpha(1-\eps)\le2$ for every $\eps$.

The decision set $\calK$ is compact and convex, and the label indicator of any independent assignment belongs to it. Its mass bound is $r$ because $z\in P$. Thus~\eqref{eq:assign-matroid-comparison} gives the linearization with parameters $(2,nk,r)$ and error $\eps_t$. The sum of $(t+1)^{-2}$ over $t\ge1$ is at most one by comparison with the integral of $s^{-2}$ on $[1,\infty)$. The bound~\eqref{eq:main-endpoint} with $A_{\rm c}=4nkr^2$, $\Lambda=3\cdot2\cdot r$ and $E_T\le1$ gives the stated bound. Each action or probe uses at most $r\log(1/\eps_t)=2r\log(t+1)$ simulated events in expectation, by integration of the intensity $r/s$.
\end{proof}

\subsection{\texorpdfstring{Proof of Theorem~\ref{thm:assign-matroid}, part~2}{Proof of the assignment bounds below the factor}}

\begin{proof}[Proof of Theorem~\ref{thm:assign-matroid}, part~2]
The bound of part~1 is the bound~\eqref{eq:main-endpoint} of Theorem~\ref{thm:main} for Algorithm~1 with $A_{\rm c}=4nkr^2$, $\Lambda=6r$ and $E_T\le1$. Corollary~\ref{cor:slack} with these values gives~\eqref{eq:slack-min}. Since $\beta/\alpha\le1$ and $44\cdot4=176$, it implies~\eqref{eq:assign-slack}.

For monotone rewards, $\alpha=1/(2-\zeta/k)$ by~\eqref{eq:assign-matroid-constants}. The target $1/2$ therefore has the relative gap
\[
 g=1-\frac{1/2}\alpha=1-\frac{2-\zeta/k}2=\frac\zeta{2k},
\]
and the second term of~\eqref{eq:assign-slack} becomes $176nkr^2\cdot4k^2/\zeta^2=704nk^3r^2/\zeta^2$.

For general rewards, $\alpha\ge\sqrt2-1$. The target $1/3$ therefore has the relative gap
\[
 g=1-\frac{1/3}\alpha\ge1-\frac1{3(\sqrt2-1)}>0.19 ,
\]
and the second term of~\eqref{eq:assign-slack} is at most $176nkr^2/0.19^2<4900\,nkr^2$.
\end{proof}

\section{\texorpdfstring{Proof of Corollary~\ref{cor:assign-dense}}{Proof for assignments on downward-closed families}}
\label{app:assign-dense}

\begin{proof}[Proof of Corollary~\ref{cor:assign-dense}]
\emph{Restricted rewards.} For a set $R\in\calI$ put $f_R(S)=f(S|R)$ for every assignment $S$. We check that $f_R$ satisfies the hypotheses of Theorem~\ref{thm:assign-unconstrained}. For an element $e$ unassigned in $S$ and a label $j$, restriction gives
\[
 \Delta_{e,j}f_R(S)=\ind\{e\in R\}\,\Delta_{e,j}f(S|R) .
\]
If $e\notin R$, the assignments $S+_je$ and $S$ have the same restriction, so the marginal is zero. If $e\in R$, assigning label $j$ to $e$ commutes with restriction to $R$. Moreover $S\preceq S'$ implies $S|R\preceq S'|R$. Diminishing marginals of $f$ along $\preceq$ therefore carry over to $f_R$, and so does pairwise monotonicity, by the same identity. Hence $f_R$ is $k$-submodular, and it is monotone when $f$ is. Every $S|R$ has support in $R\in\calI$, so $0\le f_R\le1$.

\emph{Domain and representatives.} The learner uses $\calK=(\Delta_k)^n$ for every support. As in Appendix~\ref{app:assign-joint}, complete each comparator $O$ once by independent uniform labels on its unassigned elements, and let $u(O)$ be the mean indicator of the completion $O^{\rm c}$. This vector does not depend on the support or on the round.

\emph{A linearization on one support.} Fix a positive $x\in\calK$ and a set $R$ in the support of the given law. Apply the construction of Appendix~\ref{app:assign-joint} to the elements of $R$ alone, with the rows $x_e$ for $e\in R$ and the reward $f_R$. Let $H_R(x)$ be the expected reward of its action and let $v^R(x)$ be its shifted field, extended by zero outside $R$. Restricting $O^{\rm c}$ to $R$ gives an assignment with the same law as the completion of $O|R$ inside $R$, because both keep the labels of $O$ on $\supp(O)\cap R$ and draw independent uniform labels on the other elements of $R$. Its mean indicator is the block of $u(O)$ on $R$. The linearization~\eqref{eq:assign-empty} holds for every realization of this completion, and both sides are affine in the comparator's indicator. Averaging over the completion and dropping the nonnegative term $(1-b)f_R(\varnothing)$ gives
\[
 b\,\E f(O^{\rm c}|R)\le H_R(x)+\ip{u(O)-x}{v^R(x)} .
\]
The row shift in Appendix~\ref{app:assign-joint} leaves this pairing unchanged because the rows of $u(O)$ and of $x$ both have mass one. Coordinates outside $R$ do not contribute, since $v^R$ vanishes there. Pairwise monotonicity makes the expected marginal of a uniform label nonnegative, so $\E f(O^{\rm c}|R)\ge f(O|R)$, and therefore
\begin{equation}
 b\,f(O|R)\le H_R(x)+\ip{u(O)-x}{v^R(x)} .
 \label{eq:assign-dense-support}
\end{equation}

\emph{Averaging over the support.} The action draws $R$ independently of everything else and plays the action of the construction on $R$, so its expected reward is $H(x)=\E_RH_R(x)$. Put $v(x)=\E_Rv^R(x)$. Averaging~\eqref{eq:assign-dense-support} over $R$ gives
\begin{equation}
 b\,\E_Rf(O|R)\le H(x)+\ip{u(O)-x}{v(x)} .
 \label{eq:assign-dense-cube}
\end{equation}
It remains to compare $\E_Rf(O|R)$ with $f(O)$. On subsets $D$ of $\supp(O)$, consider the set function $D\mapsto f(O|D)$. It is nonnegative. It is submodular, because $O|D\preceq O|D'$ for $D\subseteq D'$ and the marginals of $f$ are nonincreasing along $\preceq$. The random set $R\cap\supp(O)$ contains each element of $\supp(O)$ with probability at least $\zeta$ and contains no other element. Lemma~\ref{lem:random-set} with $p=\zeta$ and $q=0$ gives $\E_Rf(O|R)\ge\zeta f(O)$. Substituting this bound into~\eqref{eq:assign-dense-cube} gives~\eqref{eq:comparison} with factor $\zeta b$.

\emph{The probe.} A probe draws $R$ first. Conditional on $R$, Appendix~\ref{app:assign-joint} applied to the $|R|\le r$ rows of $R$ gives a reference law with $\tau=1/\sqrt k$, mean $v^R(x)$, expected absolute pairing at most $20|R|\le20r$, and $U_R=\E[W_x(a)\mid R]\le300|R|\sqrt k$. Here $W_x$ is computed on all rows, but $a$ vanishes outside $R$. The probe then draws from the law~\eqref{eq:vector-tilt} with $U_R$ in place of $U(x)$. If $U_R=0$, it plays the empty assignment with coefficient zero. Every played assignment has support in $R$, so it is feasible.

The probe law is a mixture over $R$ of laws of the form~\eqref{eq:vector-tilt}. By the properties shown after Theorem~\ref{thm:vector}, each component keeps the mean $v^R(x)$ and the expected absolute pairing, and satisfies $W_x(a')\le U_R\le300r\sqrt k$ on every draw. Averaging over $R$, the mixture has mean $v(x)$, expected absolute pairing at most $L=20r$, and $W_x(a')\le V:=300r\sqrt k$ on every draw. As noted after Theorem~\ref{thm:vector}, these three properties are all that its proof uses, and $\tau V=300r\ge1$.

\emph{Parameters.} On $(\Delta_k)^n$ the regularizer in~\eqref{eq:vector-ftrl} has range at most $2n\sqrt k$, as in Appendix~\ref{app:assign-joint}. Theorem~\ref{thm:vector} therefore applies with $A_{\rm c}=2n\sqrt k\cdot300r\sqrt k=600nkr$ and $\Lambda=20r+1$. The bound~\eqref{eq:main-endpoint} gives the claim, since $7\cdot600^{1/3}<60$.
\end{proof}

\section{\texorpdfstring{Proof of inequality~\eqref{eq:poly-moment-bound} and Theorem~\ref{thm:polynomial}}{Proofs for quadratic and cubic rewards}}
\label{app:polynomial}

The proof uses a decomposition of low-degree submodular polynomials and scalar actions from \citet{aggarwallu2026diagonal}. We state them first.

\begin{lemma}[{\citet[Theorem~4.4, Appendix~B.1 and Lemmas~B.1, B.3, B.4, B.8, B.9]{aggarwallu2026diagonal}}]
\label{lem:poly-source}
Let $F$ be the multilinear extension of a nonnegative submodular function of multilinear degree at most $m\in\{2,3\}$. Then $F$ is a nonnegative linear combination of constants, the unary terms $z_i$ and $1-z_i$, and the terms $\phi$ in the following table, in which the indices of each term are distinct. Quadratic rewards use only the first row. The second column gives a concave function $C_\phi\ge\phi$ on $[0,1]^n$. For constants and unary terms put $C_\phi=\phi$.
\[
\begin{array}{ll}
 \toprule
 \phi(z) & C_\phi(z)\\
 \midrule
 z_i(1-z_j) & \min\{z_i,1-z_j\}\\
 (1-z_i)(z_j+z_k-z_jz_k) & \min\{1-z_i,z_j+z_k\}\\
 z_i(1-z_jz_k) & \min\{z_i,2-z_j-z_k\}\\
 \bottomrule
\end{array}
\]
The scalar map $\tau$ specified in Section~\ref{subsec:poly-moments}, applied to all coordinates with one common draw, satisfies $\tau(x)\in K$ for $x\in K$ and $\E\,\phi(\tau(x))\ge\alpha_mC_\phi(x)$ for every term $\phi$ and every $x\in[0,1]^n$.
\end{lemma}

To prove~\eqref{eq:poly-moment-bound}, we use the fact that the
constraints in~\eqref{eq:moment-domain} define a probability law
separately on every group of at most $m$ coordinates. These laws
suffice because each term of the cited decomposition uses at most
$m$ coordinates.

\begin{proof}[Proof of~\eqref{eq:poly-moment-bound}]
\emph{A local expectation.} We first construct the local expectation. Fix $y\in\mathcal Y$. Define a linear functional $\mathcal L_y$ on multilinear polynomials of degree at most $m$ by $\mathcal L_y(\prod_{i\in S}z_i)=y_S$ for $|S|\le m$, with the conventions $y_\varnothing=1$ and $y_S=0$ for dependent $S$. Fix a set $U$ of at most $m$ coordinates. For $A\subseteq U$, the indicator of the pattern that equals one exactly on $A$ is the polynomial
\[
 \chi_A(z)=\prod_{a\in A}z_a\prod_{a\in U\setminus A}(1-z_a)=\sum_{D\subseteq U\setminus A}(-1)^{|D|}\prod_{i\in A\cup D}z_i .
\]
Applying $\mathcal L_y$ gives $\pi_A:=\mathcal L_y(\chi_A)=\sum_{D\subseteq U\setminus A}(-1)^{|D|}y_{A\cup D}$. The sets $A$ and $B=U\setminus A$ are disjoint with $|A|+|B|\le m$, so~\eqref{eq:moment-domain} gives $\pi_A\ge0$. The pattern indicators add up to the constant polynomial one, because $\sum_{A\subseteq U}\chi_A=\prod_{a\in U}(z_a+1-z_a)$, and hence $\sum_A\pi_A=\mathcal L_y(1)=y_\varnothing=1$. Let $\Pi_U$ be the probability law on $\{0,1\}^U$ that gives mass $\pi_A$ to the indicator vector of $A$. A monomial on $S\subseteq U$ satisfies the polynomial identity
\[
 \prod_{i\in S}z_i=\prod_{i\in S}z_i\prod_{a\in U\setminus S}(z_a+1-z_a)=\sum_{A:S\subseteq A\subseteq U}\chi_A(z) .
\]
Applying $\mathcal L_y$ gives $y_S=\sum_{A\supseteq S}\pi_A=\E_{\Pi_U}\prod_{i\in S}z_i$, and by linearity
\begin{equation}
 \mathcal L_y(\psi)=\E_{\Pi_U}\psi\qquad\text{for every multilinear $\psi$ in the variables of $U$} .
 \label{eq:local-expectation}
\end{equation}
In particular, the mean of coordinate $i$ under $\Pi_U$ is $y_{\{i\}}=x(y)_i$.

\emph{Comparison with the action.} We now compare $\mathcal L_y(F)$ with the action. Write $x=x(y)$. Each term $\phi$ of Lemma~\ref{lem:poly-source} involves a set $U$ of at most $m$ coordinates. The law $\Pi_U$ is supported on $\{0,1\}^U\subseteq[0,1]^U$, where $\phi\le C_\phi$, and $C_\phi$ is concave. Using~\eqref{eq:local-expectation}, then $\phi\le C_\phi$, then Jensen's inequality, and finally Lemma~\ref{lem:poly-source},
\[
 \mathcal L_y(\phi)=\E_{\Pi_U}\phi\le\E_{\Pi_U}C_\phi\le C_\phi(\E_{\Pi_U}z)=C_\phi(x)\le\alpha_m^{-1}\E\,\phi(\tau(x)) .
\]
For constants and unary terms the first three relations are equalities, and the last one is the guarantee of the lemma. Multiplying by the nonnegative weights of the decomposition and summing over the terms gives
\[
 \alpha_m\mathcal L_y(F)\le\E F(\tau(x)) .
\]
Swap rounding of $\tau(x)\in K$ returns an independent set whose expected reward is at least $F(\tau(x))$ \citep[Sections~2--3]{chekuri2010dependent}. Write $H_f(y)$ for the expected reward of this action, so that $\alpha_m\mathcal L_y(F)\le H_f(y)$.

\emph{The linear form.} Finally, apply $\mathcal L_y$ to~\eqref{eq:poly-mobius}.
Every dependent monomial has assigned value zero, so
\[
 \mathcal L_y(F)=c_\varnothing+\sum_{S\in\mathcal J}c_S y_S .
\]
Inserting this expression into the preceding linearization gives
\eqref{eq:poly-moment-bound}.
\end{proof}

\begin{proof}[Proof of Theorem~\ref{thm:polynomial}]
\emph{The domain.} We first check the domain $\mathcal Y_{\mathcal H}$ defined before the theorem. The set obtained by adding $\sum_{S\in\mathcal H}y_S\le L_{\mathcal H}$ to~\eqref{eq:moment-domain} is compact and convex, so its projection is compact and convex, and every point of $\mathcal Y_{\mathcal H}$ has mass at most $L_{\mathcal H}$. For an independent comparator $O$, the vector $u(O)$ satisfies the added constraint, because $O$ contains at most $L_{\mathcal H}$ members of $\mathcal H$. Its projection $u_{\mathcal H}(O)$ therefore lies in $\mathcal Y_{\mathcal H}$ and serves as the representative.

\emph{Action and linearization.} We next define the action and verify the linearization. For a point $z\in\mathcal Y_{\mathcal H}$, let $y$ be its completion in the constrained set with the smallest Euclidean norm. It exists because the set of completions is nonempty and compact, and it is unique because the squared norm is strictly convex. This choice uses no reward. The action at $z$ is the action at $y$ described before~\eqref{eq:poly-moment-bound}, with expected reward $H_f(y)$. Since $c_S=0$ for $S\in\mathcal J\setminus\mathcal H$, the inequality~\eqref{eq:poly-moment-bound} reads
\[
 H_f(y)\ge\alpha_m\Bigl(c_\varnothing+\sum_{S\in\mathcal H}c_Sz_S\Bigr) .
\]
At the representative, the expression in parentheses equals $c_\varnothing+\sum_{S\subseteq O,S\ne\varnothing}c_S$. Every subset of $O$ is independent, and the coefficients of subsets outside $\mathcal H$ vanish, so by~\eqref{eq:poly-mobius} this expression equals $F(\one_O)=f(O)$. Subtracting the two displays gives
\[
 \alpha_mf(O)-H_f(y)\le\sum_{S\in\mathcal H}\alpha_mc_S\bigl(u_S(O)-z_S\bigr)=\ip{u_{\mathcal H}(O)-z}{(\alpha_mc_S)_{S\in\mathcal H}} ,
\]
which is~\eqref{eq:comparison} with the field $(\alpha_mc_S)_{S\in\mathcal H}$.

\emph{Representation of the field.} We then represent each coordinate. For $S\in\mathcal H$, draw $D$ uniformly among the $2^{|S|}$ subsets of $S$, play $D$, and use the coefficient $\alpha_m2^{|S|}(-1)^{|S|-|D|}$. Every subset of the independent set $S$ is independent, so the play is feasible. By~\eqref{eq:poly-mobius} the mean of the coefficient times $f(D)$ is
\[
 \sum_{D\subseteq S}2^{-|S|}\alpha_m2^{|S|}(-1)^{|S|-|D|}f(D)=\alpha_mc_S .
\]
The coefficient has absolute value $\alpha_m2^{|S|}\le\alpha_m2^s\le C$. The linearization therefore has parameters $(C,N_{\mathcal H},L_{\mathcal H})$, and~\eqref{eq:main-endpoint} gives the regret bound. For $\mathcal H=\mathcal J$, every independent set $O$ has at most $L$ nonempty subsets of size at most $m$, and $\alpha_m2^3\le4$.
\end{proof}

\section{\texorpdfstring{Proofs of Lemma~\ref{lem:interpolation} and Corollary~\ref{cor:interpolated}}{Proofs for higher-degree rewards}}
\label{app:interpolation}

The proof expresses the derivative as an average of marginal values on random sets and replaces each large set by a weighted combination of its small subsets.

\begin{proof}[Proof of Lemma~\ref{lem:interpolation}]
Fix $z$ and $i$. Draw $S\subseteq[n]\setminus\{i\}$ with independent inclusion probabilities $z_j$. The multilinear extension is affine in $z_i$, with slope equal to the expected change caused by adding $i$. Hence
\begin{equation}
 \partial_iF(z)=\E\bigl[f(S+i)-f(S)\bigr] .
 \label{eq:interp-derivative}
\end{equation}
It suffices to construct, for each fixed $S$, a law of $(a,P)$ with $P\in\calI$, $|P|\le h$ and $|a|\le W$ whose mean $\E[af(P)\mid S]$ equals $f(S+i)-f(S)$. Averaging over $S$ then proves the lemma by~\eqref{eq:interp-derivative}. Fix $S$ and write $b=|S|$.

\emph{Small sets.} Suppose first that $b<h$. Both $S$ and $S+i$ have at most $h$ elements, so they belong to $\calI$. Play $S+i$ or $S$ with probability $1/2$ each, with coefficient $2$ or $-2$, respectively. The conditional mean is $f(S+i)-f(S)$, and the coefficient bound is $2\le W$.

\emph{Large sets: a polynomial in the size.} Suppose next that $b\ge h$. For $0\le j\le b$ let $U_j$ be a uniformly random $j$-subset of $S$, and define
\[
 p(j)=\E\bigl[f(U_j+i)-f(U_j)\bigm|S\bigr] .
\]
Since $U_b=S$, the quantity we need is $p(b)$. We claim that $p$ is a polynomial in $j$ of degree at most $q=m-1$. Write $f(T)=\sum_{|B|\le m}c_B\ind\{B\subseteq T\}$. A term with $i\notin B$ takes the same value at $U_j+i$ and at $U_j$, so it cancels in the difference. A term with $i\in B$ contributes $c_B\ind\{B\setminus\{i\}\subseteq U_j\}$, because $i\notin U_j$. The set $B\setminus\{i\}$ has $k\le q$ elements. If it is not contained in $S$, the indicator is zero. If it is contained in $S$, the probability that the uniform $j$-subset $U_j$ contains it is
\[
 \frac{\binom{b-k}{j-k}}{\binom bj}=\frac{\binom jk}{\binom bk}=\frac{j(j-1)\cdots(j-k+1)}{b(b-1)\cdots(b-k+1)} ,
\]
which is a polynomial of degree $k\le q$ in $j$. Summing over $B$ proves the claim. The sets $U_j$ and $U_j+i$ have at most $j+1$ elements, so they belong to $\calI$ when $j\le h-1$.

If $q=0$, then $p$ is constant and $p(b)=p(0)=f(\{i\})-f(\varnothing)$. Playing $\{i\}$ or $\varnothing$ with probability $1/2$ each, with coefficients $\pm2$, gives the required mean with bound $2\le W$.

\emph{Interpolation from small sizes.} Suppose $q\ge1$, and put $l=\lfloor(h-1)/q\rfloor$, which is at least one because $q=m-1\le h-1$. Interpolate $p$ at the nodes $j_a=al$ for $0\le a\le q$. The largest node is $ql\le h-1$. A polynomial of degree at most $q$ is determined by its values at $q+1$ distinct nodes, and Lagrange's formula gives
\[
 p(b)=\sum_{a=0}^qc_ap(j_a),\qquad c_a=\prod_{v\ne a}\frac{b-j_v}{j_a-j_v} .
\]
To bound the coefficients, note that each numerator factor satisfies $0<b-j_v\le b\le n$. The denominator factors satisfy $|j_a-j_v|=l|a-v|$, so their product has absolute value $l^q\prod_{v\ne a}|a-v|=l^qa!(q-a)!$. Hence
\[
 \sum_{a=0}^q|c_a|\le\frac{n^q}{l^q}\sum_{a=0}^q\frac1{a!(q-a)!}=\frac{n^q}{l^q}\cdot\frac{2^q}{q!}=\frac{(2n/l)^q}{q!} .
\]
The definition of $l$ gives $(h-1)/q<l+1$, so $h\le(l+1)q\le2lq$ and $1/l\le2q/h$. Together with $q!\ge(q/e)^q$,
\[
 \frac{(2n/l)^q}{q!}\le\Bigl(\frac{4nq}h\Bigr)^q\Bigl(\frac eq\Bigr)^q=\Bigl(\frac{4en}h\Bigr)^q .
\]

\emph{The estimator.} The estimator for $b\ge h$ and $q\ge1$ works as follows. Put $\Sigma=\sum_v|c_v|$. Draw $a$ with probability $|c_a|/\Sigma$ and then draw $U_{j_a}$. Play $U_{j_a}+i$ or $U_{j_a}$ with probability $1/2$ each, with coefficient $2\sigma\operatorname{sign}(c_a)\Sigma$, where $\sigma=1$ for $U_{j_a}+i$ and $\sigma=-1$ for $U_{j_a}$. Write $U=U_{j_a}$ and $P$ for the played set. Conditional on $S$, the node $a$ and the subset $U$, averaging over the fair coin gives
\[
 \E\bigl[2\sigma\operatorname{sign}(c_a)\Sigma f(P)\bigm|S,a,U\bigr]=\operatorname{sign}(c_a)\Sigma\bigl(f(U+i)-f(U)\bigr) .
\]
Averaging over $U$ replaces the difference by $p(j_a)$. Since the node $a$ is chosen with probability $|c_a|/\Sigma$, the conditional mean given $S$ is
\[
 \sum_a\frac{|c_a|}\Sigma\operatorname{sign}(c_a)\Sigma\,p(j_a)=\sum_ac_ap(j_a)=p(b)=f(S+i)-f(S) .
\]
The coefficient is at most $2\Sigma\le2(4en/h)^{m-1}=W$ in absolute value, and every played set has at most $h$ elements. This completes the construction for every $S$ and proves the lemma.
\end{proof}

\subsection{\texorpdfstring{Proof of Corollary~\ref{cor:interpolated}}{Proof for higher-degree rewards}}

\begin{proof}[Proof of Corollary~\ref{cor:interpolated}]
We first verify the linearization. Represent $O$ by $\one_O\in K$, so that $F(\one_O)=f(O)$. The action rounds $\psi(x)\in K$ by randomized swap rounding, which returns an independent set whose expected reward $H_f(x)$ is at least $F(\psi(x))$ for submodular $f$ \citep{chekuri2010dependent}. Lemma~\ref{lem:cube-prior} with $o=\one_O$ then gives
\[
 \alpha f(O)-H_f(x)\le\alpha f(O)-F(\psi(x))\le\ip{\one_O-x}{\alpha g(x)} ,
\]
which is~\eqref{eq:comparison} with the field $\alpha g(x)$. The domain $K$ is compact and convex, and every point of $K$ has mass at most $r$.

We next represent a derivative $\partial_iF(Z)$ at a point $Z\in[0,1]^n$, under either condition. Under the first condition, Lemma~\ref{lem:interpolation} gives a law of $(a,P)$ with $P$ independent, $|a|\le W$ and $\E[af(P)]=\partial_iF(Z)$. Under the second condition, differentiating~\eqref{eq:poly-mobius} in $z_i$ gives
\[
 \partial_iF(Z)=\sum_{B\in\mathcal B:\,i\in B}Z^{B\setminus\{i\}}\sum_{D\subseteq B}(-1)^{|B|-|D|}f(D) ,
\]
because only the monomials containing $i$ survive differentiation, and the support of every such monomial with a nonzero coefficient is a member of $\mathcal B$. Every $D\subseteq B$ is independent. Each product $Z^{B\setminus\{i\}}$ lies in $[0,1]$, so the absolute weights of the values $f(D)$ add up to at most $\sum_{B\ni i}2^{|B|}\le W$. Proposition~\ref{prop:observability} turns this combination into a representation with coefficient bound $W$. If all weights vanish, play the empty set with coefficient zero.

We then represent a coordinate of the field. Given $x$ and $i$, draw the pair $(w,Z)$ of Lemma~\ref{lem:cube-prior}, and then draw $(a,P)$ from the representation of $\partial_iF(Z)$ above, with fresh randomness. Play $P$ with the coefficient $\alpha wa$. The mean of this coefficient times the reward of $P$ is
\[
 \E\bigl[\alpha w\,\E[af(P)\mid w,Z]\bigr]=\alpha\E\bigl[w\,\partial_iF(Z)\bigr]=\alpha g_i(x) ,
\]
and the realized coefficient satisfies $|\alpha wa|\le\alpha\cdot\frac94\cdot W\le C$. The linearization therefore has parameters $(C,n,r)$, and~\eqref{eq:main-endpoint} with $A_{\rm c}=C^2nr^2$ and $\Lambda=3Cr$ gives the bound.
\end{proof}

\section{\texorpdfstring{Proof of Proposition~\ref{prop:local}}{Proof for greedy algorithms with local decisions}}
\label{app:local}

\begin{proof}[Proof of Proposition~\ref{prop:local}]
We check the items of Definition~\ref{def:comparison} in order. The set $\calK=\Delta_{d_1}\times\cdots\times\Delta_{d_L}$ is a compact convex subset of $[0,1]^{\sum_id_i}$. Each block of a point $x=(q_1,\ldots,q_L)\in\calK$ is a probability vector, so $\|x\|_1=L$. The action at $x$ runs the $L$ stages and computes the decision of stage $i$ from $q_i$ and the current prefix by the response rule. Its law does not depend on the reward, by assumption. Represent $O$ by the point $u(O)=(e_{a_1(O)},\ldots,e_{a_L(O)})$, which lies in $\calK$.

We now define the field and verify~\eqref{eq:comparison}. For a stage $i$ and a coordinate $j\in[d_i]$ put
\[
 v_{i,j}(x)=\E\bigl[w_ir_{i,j}(z_i,h_{i-1},f)\bigr],
\]
where the expectation is over the prefix $h_{i-1}$ and the decision $z_i$ produced by the action at $x$. The point $u(O)$ has a single one in block $i$, at the coordinate $a_i(O)$. Hence
\[
 \ip{u(O)}{v(x)}=\sum_{i=1}^Lw_i\E\,r_{i,a_i(O)}(z_i,h_{i-1},f) ,
\]
which is the right side of~\eqref{eq:local-comparison}. Therefore~\eqref{eq:local-comparison} reads $\alpha f(O)-H_f(x)\le\ip{u(O)}{v(x)}$, and it remains to show $\ip{x}{v(x)}\le0$. Fix a prefix $h_{i-1}$. The response condition~\eqref{eq:response}, averaged over any randomness of the response, and $w_i\ge0$ give $\sum_jq_{i,j}w_i\E[r_{i,j}(z_i,h_{i-1},f)\mid h_{i-1}]\le0$. Averaging over the prefix and summing over $i$ gives
\[
 \ip{x}{v(x)}=\sum_{i=1}^L\E\Bigl[\sum_{j=1}^{d_i}q_{i,j}w_ir_{i,j}(z_i,h_{i-1},f)\Bigr]\le0 .
\]
Combining the last two displays,
\[
 \alpha f(O)-H_f(x)\le\ip{u(O)}{v(x)}\le\ip{u(O)}{v(x)}-\ip{x}{v(x)}=\ip{u(O)-x}{v(x)} ,
\]
which is~\eqref{eq:comparison}.

It remains to represent the field. To estimate the coordinate $(i,j)$, run the first $i-1$ stages with the responses to obtain the prefix $H=h_{i-1}$, and then draw the local decision $Z=z_i$ by the response rule, which uses no reward value. Then draw $(a,P)$ from the law assumed for $(H,Z)$, so that by assumption
\[
 \E\bigl[af(P)\bigm|H,Z\bigr]=w_ir_{i,j}(Z,H,f) .
\]
Averaging first over the conditional law of $Z$ given $H$ gives $\E[af(P)\mid H]=w_i\E[r_{i,j}(Z,H,f)\mid H]$. Averaging then over $H$ gives $\E[af(P)]=v_{i,j}(x)$, by the definition of the field. Every draw is feasible and $|a|\le C$, which proves the first claim, with parameters $(C,\sum_id_i,L)$. Theorem~\ref{thm:main} with $A_{\rm c}=C^2(\sum_id_i)L^2$ gives the regret bound.
\end{proof}

\section{\texorpdfstring{Proofs of Lemma~\ref{lem:reserve-comparison}, Theorem~\ref{thm:reserves} and Proposition~\ref{prop:auction-lower}}{Proofs for reserve prices}}
\label{app:price}

In the single-round arguments below we fix the bids $v\in[0,1]^b$ and suppress the round index. We write $R(\rho)$ for the revenue of the reserves $\rho$. A bidder is eligible under $\rho$ if its bid is at least its reserve. Put $R_0=R(\mathbf0)$. With zero reserves every bidder is eligible, so $R_0$ is the second-highest bid when $b\ge2$, and $R_0=0$ when $b=1$. For distinct bidders $i,j$ let $M_{ij}$ be the largest bid among the bidders other than $i$ and $j$, with $M_{ij}=0$ if there is no such bidder.

\subsection{\texorpdfstring{Proof of Lemma~\ref{lem:reserve-comparison}}{Proof of the conditioned reserve linearization}}

The proof first evaluates $Q^{-j}_i$, then proves two inequalities for the conditioned auctions, and finally averages over the components of the output.

\begin{proof}[Proof of Lemma~\ref{lem:reserve-comparison}]
\emph{The closed form of $Q^{-j}_i$.} We first show that, for distinct bidders $i,j$ and every $z\in\mathcal G$,
\begin{equation}
 Q^{-j}_i(z)=z\,\ind\bigl\{v_j<u,\ v_i\ge z>M_{ij}\bigr\} .
 \label{eq:reserve-Q-closed}
\end{equation}
Let $\rho$ give $j$ the reserve $u$ and every other bidder the reserve $z$, and let $\rho'$ agree with $\rho$ except that $\rho'_i=0$. By definition $Q^{-j}_i(z)=R(\rho)-R(\rho')$. A bidder other than $i$ has the same reserve under $\rho$ and $\rho'$. In particular, a bidder $h\notin\{i,j\}$ is eligible under both exactly when $v_h\ge z$, and $j$ is eligible under both exactly when $v_j\ge u$. If $z=0$, then $\rho=\rho'$, so $Q^{-j}_i(0)=0$, and the right side of~\eqref{eq:reserve-Q-closed} also vanishes because $M_{ij}\ge0$.

\emph{Case $z>0$ and $v_i<z$.} Then $i$ is eligible under $\rho'$ but not under $\rho$. Every other eligible bidder has a bid of at least $z$, because $u\ge z$. If no other bidder is eligible, then $R(\rho)=0$, and under $\rho'$ bidder $i$ wins alone with reserve zero and pays zero. Otherwise the highest eligible bidder $w\ne i$ wins under both reserve vectors, since $v_i<z\le v_w$. Its reserve satisfies $\rho_w\ge z>v_i$. Adding the bid $v_i$ to the other eligible bids can raise the second eligible bid only to $v_i$, which is below $\rho_w$, so the payment $\max\{\rho_w,\cdot\}$ is unchanged. In both cases $Q^{-j}_i(z)=0$, in agreement with~\eqref{eq:reserve-Q-closed}.

\emph{Case $z>0$ and $v_i\ge z$.} Then $i$ is eligible under both reserve vectors, so the two eligible sets coincide and the same bidder $w$ wins under both. Let $\sigma$ be the second eligible bid, which is also the same under both. If $w\ne i$, the reserve of $w$ is the same under $\rho$ and $\rho'$, so the payments coincide and $Q^{-j}_i(z)=0$. If $w=i$, the payment is $\max\{z,\sigma\}$ under $\rho$ and $\max\{0,\sigma\}=\sigma$ under $\rho'$, so
\[
 Q^{-j}_i(z)=(z-\sigma)_+ .
\]
It remains to evaluate this when $i$ wins. If $v_j\ge u$, then $j$ is an eligible competitor of $i$, so $\sigma\ge v_j\ge u\ge z$ and $Q^{-j}_i(z)=0$. If $M_{ij}\ge z$, some bidder $h\notin\{i,j\}$ with $v_h\ge z$ is an eligible competitor of $i$, and again $\sigma\ge z$. In the remaining case $v_j<u$ and $M_{ij}<z$, so $i$ is the only eligible bidder. It wins, $\sigma=0$, and $Q^{-j}_i(z)=z$. This proves~\eqref{eq:reserve-Q-closed}.

Two consequences of~\eqref{eq:reserve-Q-closed} are used below. First, every $Q^{-j}_i(z)$ is nonnegative. Second, for a fixed $j$ and prices $z_i\in\mathcal G$, at most one bidder $i\ne j$ has $Q^{-j}_i(z_i)>0$. Indeed, such an $i$ satisfies $v_i\ge z_i>M_{ij}$, so $v_i$ exceeds the bid of every bidder other than $i$ and $j$, and two different bidders cannot both have this property.

\emph{Two inequalities for a fixed bidder.} We next prove two inequalities for a fixed bidder $j$. For $O\in\mathcal G^b$ with $a=O_j$, and for every $s\in\mathcal G^{b-1}$ indexed by the bidders other than $j$,
\begin{align}
 R^0_{j,a}+\sum_{i\ne j}Q^{-j}_i(O_i)&\ge R(O) ,\label{eq:reserve-R2a}\\
 R_{j,a}(s)-\sum_{i\ne j}Q^{-j}_i(s_i)&\ge(a-R_0)_+\,\ind\{v_j\ge a\} .\label{eq:reserve-R2b}
\end{align}

\emph{Proof of~\eqref{eq:reserve-R2a}.} If no bidder is eligible under $O$, then $R(O)=0$, and the left side is nonnegative. Otherwise let $w$ win under $O$ and let $\sigma$ be its second eligible bid. Then
\begin{equation}
 R(O)=\max\{O_w,\sigma\}\le v_w .
 \label{eq:reserve-RO}
\end{equation}
Let $\rho'$ give $j$ the reserve $a$ and every other bidder the reserve zero, so that $R(\rho')=R^0_{j,a}$. No reserve increases from $O$ to $\rho'$, so every bidder eligible under $O$ remains eligible under $\rho'$. Let $\sigma'$ be the second eligible bid under $\rho'$. Since the eligible set only grew, $\sigma'\ge\sigma$. Because the terms $Q^{-j}_i$ are nonnegative, it suffices to show that $R^0_{j,a}$, possibly together with one of these terms, is at least $R(O)$.

Suppose first that the winner under $\rho'$ is not $w$. Then $w$ is an eligible competitor of the winner, so the winner pays at least $v_w$. By~\eqref{eq:reserve-RO}, $R^0_{j,a}\ge v_w\ge R(O)$.

Suppose next that $w=j$ still wins under $\rho'$. Its reserve is $a$ under both $O$ and $\rho'$. Hence $R^0_{j,a}=\max\{a,\sigma'\}\ge\max\{a,\sigma\}=R(O)$.

Suppose finally that $w=i\ne j$ still wins under $\rho'$. Its reserve under $\rho'$ is zero, so $R^0_{j,a}=\sigma'$, and $\sigma'\ge\sigma$. We distinguish two subcases according to the size of $O_i$.

If $O_i\le\sigma'$, then $R^0_{j,a}=\sigma'\ge\max\{O_i,\sigma\}=R(O)$, and~\eqref{eq:reserve-R2a} holds.

If $O_i>\sigma'$, then also $O_i>\sigma$, and~\eqref{eq:reserve-RO} gives $R(O)=O_i$. In this subcase the revenue is recovered by the term $Q^{-j}_i(O_i)$, and we show that $Q^{-j}_i(O_i)=O_i$ by checking the three conditions in~\eqref{eq:reserve-Q-closed}.
\begin{itemize}
\item The bid of $i$ satisfies $v_i\ge O_i$, because $i$ is eligible under $O$.
\item Every bidder other than $i$ and $j$ has reserve zero under $\rho'$ and is therefore eligible, so $\sigma'\ge M_{ij}$. Hence $O_i>\sigma'\ge M_{ij}$.
\item The bid of $j$ satisfies $v_j<u$. Otherwise $v_j\ge u\ge a$ would make $j$ eligible under $\rho'$, and the second eligible bid would satisfy $\sigma'\ge v_j\ge u\ge O_i$. This contradicts $O_i>\sigma'$.
\end{itemize}
Hence $Q^{-j}_i(O_i)=O_i=R(O)$. The other terms on the left of~\eqref{eq:reserve-R2a} are nonnegative, so the left side is at least $R(O)$. This proves~\eqref{eq:reserve-R2a}.

\emph{Proof of~\eqref{eq:reserve-R2b}.} Let $\rho$ give $j$ the reserve $a$ and each $i\ne j$ the reserve $s_i$, so that $R(\rho)=R_{j,a}(s)$.

Suppose first that every term $Q^{-j}_i(s_i)$ vanishes. If $v_j<a$, the right side of~\eqref{eq:reserve-R2b} is zero, and the left side is a revenue, which is nonnegative. If $v_j\ge a$, then $j$ is eligible. Either $j$ wins and pays at least its reserve $a$, or another bidder wins and pays at least $v_j\ge a$. Hence $R(\rho)\ge a\ge(a-R_0)_+$.

Suppose next that $Q^{-j}_i(s_i)>0$ for some $i$. By the second consequence of~\eqref{eq:reserve-Q-closed} this $i$ is unique, and with $z=s_i$ the term equals $z$, while $v_i\ge z>M_{ij}$. Bidder $i$ is eligible under $\rho$, since $v_i\ge s_i$. Every bidder other than $i$ and $j$ bids at most $M_{ij}<v_i$, so only $j$ can outbid $i$. If $i$ wins, it pays at least its reserve $z$, and if $j$ wins, it pays at least $v_i\ge z$. In both cases
\begin{equation}
 R(\rho)\ge z .
 \label{eq:reserve-Rz}
\end{equation}
If $v_j<a$, the right side of~\eqref{eq:reserve-R2b} is zero, and~\eqref{eq:reserve-Rz} proves the claim. If $v_j\ge a$, both $i$ and $j$ are eligible under $\rho$. The winner among them pays at least its own reserve and at least the bid of the other, so $R(\rho)\ge\max\{a,z\}$. With zero reserves both bidders are eligible, so the second-highest bid satisfies $R_0\ge\min\{v_i,v_j\}\ge\min\{a,z\}$. If $z\le a$, then $R_0\ge z$, and
\[
 R(\rho)-z\ge a-z\ge(a-R_0)_+ .
\]
If $z>a$, then $R_0\ge a$, so $(a-R_0)_+=0\le R(\rho)-z$ by~\eqref{eq:reserve-Rz}. This proves~\eqref{eq:reserve-R2b}.

\emph{One component.} We now combine the two inequalities for one component. Fix $j$, put $H^j(p)=\sum_zp_j(z)H_{j,z}(p)$, and let $W^j(p)$ be the vector whose row $j$ has entries $H_{j,z}(p)$ and whose row $i\ne j$ has entries $\frac12Q^{-j}_i(z)$. Row $j$ of $e(O)$ is the unit vector of $O_j$, and row $i$ is the unit vector of $O_i$. Hence
\[
 H^j(p)+\ip{e(O)-p}{W^j(p)}
 =H_{j,O_j}(p)+\frac12\sum_{i\ne j}\Bigl(Q^{-j}_i(O_i)-\sum_{z\in\mathcal G}p_i(z)Q^{-j}_i(z)\Bigr) ,
\]
because the row-$j$ part of the pairing equals $H_{j,O_j}(p)-H^j(p)$. Insert the definition~\eqref{eq:reserve-H} of $H_{j,O_j}(p)$, and note that $\sum_zp_i(z)Q^{-j}_i(z)=\E Q^{-j}_i(s_i)$ for the independent draws $s_i$. The right side becomes
\[
 \frac12\Bigl[R^0_{j,a}+\sum_{i\ne j}Q^{-j}_i(O_i)\Bigr]+\frac12\E\Bigl[R_{j,a}(s)-\sum_{i\ne j}Q^{-j}_i(s_i)\Bigr]
\]
with $a=O_j$. By~\eqref{eq:reserve-R2a} and the expectation of~\eqref{eq:reserve-R2b}, it is at least
\begin{equation}
 \tfrac12R(O)+\tfrac12(O_j-R_0)_+\,\ind\{v_j\ge O_j\} .
 \label{eq:reserve-component}
\end{equation}

\emph{Averaging over the components.} We then average over the components. The action has expected revenue $H(p)=\frac2{2b+1}\sum_jH^j(p)+\frac1{2b+1}R_0$. Row $i$ of $\sum_j\frac2{2b+1}W^j(p)$ collects $H_{i,z}(p)$ from $j=i$ and $\frac12Q^{-j}_i(z)$ from each $j\ne i$, so this sum equals the field~\eqref{eq:reserve-field}. Summing~\eqref{eq:reserve-component} with weights $2/(2b+1)$ and adding $R_0/(2b+1)$ gives
\begin{equation}
 H(p)+\ip{e(O)-p}{V(p)}\ge\frac{bR(O)+\sum_{j=1}^b(O_j-R_0)_+\ind\{v_j\ge O_j\}+R_0}{2b+1} .
 \label{eq:reserve-mixed}
\end{equation}
It remains to show that the sum in the numerator plus $R_0$ is at least $R(O)$. If no bidder is eligible under $O$, then $R(O)=0$. Otherwise let $w$ win under $O$. Its second eligible bid is at most the second-highest bid among all bidders, which is $R_0$, so $R(O)\le\max\{O_w,R_0\}=R_0+(O_w-R_0)_+$. Since $v_w\ge O_w$, the term of $w$ in the sum equals $(O_w-R_0)_+$, and the other terms are nonnegative. The numerator of~\eqref{eq:reserve-mixed} is therefore at least $(b+1)R(O)$, which proves the inequality of the lemma.

\emph{Representation of the field.} Finally we represent a coordinate $(i,z)$. Draw a component as the action does. If it is bidder $i$, give $i$ the reserve $z$, give the other bidders the reserve zero or independent draws from their distributions with probability $1/2$ each, and use the coefficient one. If it is a bidder $j\ne i$, play one of the two reserve vectors in the definition of $Q^{-j}_i(z)$ with probability $1/2$ each, with coefficients $1$ and $-1$. If it is the zero component, play the zero vector with coefficient zero. The expected product of the coefficient and the revenue is
\[
 \frac2{2b+1}H_{i,z}(p)+\sum_{j\ne i}\frac2{2b+1}\cdot\frac12Q^{-j}_i(z)=V_{i,z}(p) .
\]
Every played reserve vector lies in $\mathcal G^b$, because $0,z,u\in\mathcal G$, and every coefficient has absolute value at most one. None of these laws uses the bids. The domain $(\Delta_m)^b$ is a compact convex subset of $[0,1]^{bm}$ whose points have mass $b$, and $e(O)$ lies in it. This verifies Definition~\ref{def:comparison} with factor $\alpha_b$ and parameters $(1,bm,b)$.
\end{proof}

\subsection{\texorpdfstring{Proof of Theorem~\ref{thm:reserves}, parts~1--3}{Proof of the reserve-price theorem}}

The passage from a grid to continuous reserves uses the following property of lowering reserves. Let $O\in[0,1]^b$ be a reserve vector, let $w$ be its winner, and let $O'\le O$ coordinatewise. Then
\begin{equation}
 R(O')\ge R(O)-(O_w-O'_w) ,
 \label{eq:reserve-round}
\end{equation}
where we put $O_w=O'_w=0$ if no bidder is eligible under $O$.

\begin{proof}[Proof of~\eqref{eq:reserve-round}]
If no bidder is eligible under $O$, then $R(O)=0$ and the right side is zero. Suppose $w$ wins under $O$, and let $\sigma$ be its second eligible bid, so that $R(O)=\max\{O_w,\sigma\}\le v_w$. Lowering reserves can only add eligible bidders. In particular $w$ remains eligible under $O'$, because $O'_w\le O_w\le v_w$.

Suppose first that another bidder $w'$ wins under $O'$. Then $w$ is an eligible competitor of $w'$, so $w'$ pays at least $v_w$, and $R(O')\ge v_w\ge R(O)$.

Suppose next that $w$ still wins under $O'$. Its payment is the larger of $O'_w$ and its second eligible bid $\sigma'$ under $O'$. Since the eligible set grew, $\sigma'\ge\sigma$, so if $R(O)=\sigma$, then $R(O')\ge\sigma'\ge R(O)$. Otherwise $R(O)=O_w$, and
\[
 R(O')\ge O'_w=R(O)-(O_w-O'_w) .
\]
In every case~\eqref{eq:reserve-round} holds.
\end{proof}

\begin{proof}[Proof of Theorem~\ref{thm:reserves}, parts~1--3]
\emph{Proof of part~1.} By Lemma~\ref{lem:reserve-comparison} the linearization has parameters $(C,d,m)=(1,bm,b)$. The bound~\eqref{eq:main-checklist} gives $\reg_{\alpha_b}(T;\mathcal G^b)\le7(b^3m)^{1/3}T^{2/3}+3bC_T$, and $7(b^3m)^{1/3}=7bm^{1/3}$.

\emph{Proof of part~2.} Let $O\in[0,1]^b$ be any comparator, and let $O'$ round each coordinate of $O$ down to the grid $\{0,1/s,\ldots,1\}$. Then $O'\le O$ and $O_w-O'_w\le1/s$, so~\eqref{eq:reserve-round} gives $R_t(O')\ge R_t(O)-1/s$ on every round. The $\alpha_b$-regret against $O$ therefore exceeds the $\alpha_b$-regret against the grid by at most $\alpha_bT/s$. Put $y=(T/b^3)^{1/4}$, which is at least one because $T\ge b^3$. Then $s=\lceil y\rceil\le2y$ and $m=s+1\le3y$, so part~1 gives
\[
 7bm^{1/3}T^{2/3}\le7\cdot3^{1/3}b\Bigl(\frac T{b^3}\Bigr)^{1/12}T^{2/3}=7\cdot3^{1/3}b^{3/4}T^{3/4} .
\]
Since $s\ge y$ and $\alpha_b\le2/3$, the rounding term is at most $\alpha_bT/y\le\frac23b^{3/4}T^{3/4}$. Since $7\cdot3^{1/3}+\frac23<12$, the sum of the two terms is at most $12b^{3/4}T^{3/4}$.

\emph{Proof of part~3.} Put $H=\lceil\log T/(-\log(1-\delta))\rceil$, so the grid is $\mathcal G=\{0\}\cup\{(1-\delta)^h:0\le h\le H\}$, with $u=1$. Since $-\log(1-\delta)\ge\delta$, we have $H\le\log T/\delta+1$, and the number of prices satisfies
\[
 m=H+2\le\frac{2\log T}{\Delta}+3\le\frac{3\log(eT)}{\Delta} ,
\]
where the last step uses $\Delta\le1$. Let $O\in[0,1]^b$ and let $O'$ round each coordinate down to $\mathcal G$. A coordinate $O_i=1$ lies on the grid and is not changed. A coordinate $(1-\delta)^H\le O_i<1$ lies between two consecutive powers, so $O'_i\ge(1-\delta)O_i$. A coordinate $O_i<(1-\delta)^H$ is rounded to zero, and $(1-\delta)^H\le1/T$ by the choice of $H$. Hence $O_i-O'_i\le\delta O_i+1/T$ for every $i$. If $w$ wins under $O$, its payment is at least its reserve, so $O_w\le R(O)$. By~\eqref{eq:reserve-round},
\[
 R_t(O')\ge R_t(O)-\delta O_w-\frac1T\ge(1-\delta)R_t(O)-\frac1T
\]
on every round, and the same bound holds trivially if no bidder is eligible under $O$. Put $\kappa=\beta/(1-\delta)$. Multiplying by $\kappa$ and summing over the rounds gives
\[
 \beta\sum_{t=1}^TR_t(O)\le\kappa\sum_{t=1}^TR_t(O')+\kappa ,
\]
so $\reg_\beta(T)\le\reg_\kappa(T;\mathcal G^b)+\kappa$, after taking the supremum over $O$. The target $\kappa$ is below $\alpha_b$, since
\[
 \alpha_b-\kappa=\frac{\alpha_b(1-\delta)-\beta}{1-\delta}=\frac{\Delta-\alpha_b\delta}{1-\delta}\ge\Delta-\delta=\frac\Delta2 ,
\]
where we used $\alpha_b\le1$ and $1-\delta\le1$. The relative gap of Corollary~\ref{cor:slack} is therefore $g=1-\kappa/\alpha_b\ge\Delta/(2\alpha_b)\ge\Delta/2$. The uniform term of~\eqref{eq:slack-min}, with $A_{\rm c}=b^3m$, $\Lambda=3b$ and $E_T=0$, gives
\[
 \reg_\kappa(T;\mathcal G^b)\le\frac{44b^3m}{g^2}+3bC_T\le\frac{176b^3m}{\Delta^2}+3bC_T\le\frac{528b^3\log(eT)}{\Delta^3}+3bC_T .
\]
Adding $\kappa\le1$ proves part~3. At $\beta=1/2$ we have $\Delta=\frac{b+1}{2b+1}-\frac12=\frac1{4b+2}$, and $4b+2\le6b$ gives $528(4b+2)^3\le528\cdot216\,b^3<1.2\cdot10^5\,b^3$.
\end{proof}

\subsection{\texorpdfstring{Proof of Theorem~\ref{thm:reserves}, part~4}{Proof of the reserve bound without a known horizon}}

The proof repeats part~3 of Theorem~\ref{thm:reserves} on epochs of growing length, and then adds the epoch bounds.

\begin{proof}[Proof of Theorem~\ref{thm:reserves}, part~4]
Put $\delta=\Delta/2$, $\kappa=\beta/(1-\delta)$ and $M=\lceil D\rceil$. Since $b\ge1$ and $\Delta<\alpha_b\le1$, we have $D\ge1$ and $D\le M\le2D$. Epoch $j=0,1,2,\ldots$ consists of
\begin{equation}
 L_j=M\,2^{2^j}
 \label{eq:epoch-length}
\end{equation}
consecutive rounds. At its first round the policy starts a fresh copy of Algorithm~1, with the linearization of Lemma~\ref{lem:reserve-comparison} on the grid
\[
 \mathcal G_j=\{0\}\cup\{(1-\delta)^h:0\le h\le H_j\},\qquad H_j=\Bigl\lceil\frac{\log(L_j/M)}{-\log(1-\delta)}\Bigr\rceil .
\]
The epochs and grids depend on $\beta$ and $b$ but not on $T$.

We first bound the regret of one epoch over any number $\ell\le L_j$ of its rounds. The grid $\mathcal G_j$ has $m_j=H_j+2$ prices, and as in the proof of part~3 of Theorem~\ref{thm:reserves}, $-\log(1-\delta)\ge\delta$ and $\Delta\le1$ give
\begin{equation}
 m_j\le\frac{2\log(L_j/M)}{\Delta}+3\le\frac{3\log(eL_j/M)}{\Delta} .
 \label{eq:epoch-grid}
\end{equation}
Let $O\in[0,1]^b$ and let $O'$ round each coordinate down to $\mathcal G_j$. The choice of $H_j$ gives $(1-\delta)^{H_j}\le M/L_j$. The case analysis of part~3, with $1/T$ replaced by $M/L_j$, gives $R_t(O')\ge(1-\delta)R_t(O)-M/L_j$ on every round. Multiplying by $\kappa$ and summing over the $\ell$ rounds gives
\[
 \beta\sum_tR_t(O)\le\kappa\sum_tR_t(O')+\kappa\ell\frac M{L_j}\le\kappa\sum_tR_t(O')+M ,
\]
because $\kappa\le1$ and $\ell\le L_j$. Part~3 also showed that the relative gap of $\kappa$ below $\alpha_b$ is at least $\Delta/2$. The rewards are fixed before play and the fresh copy uses fresh randomness, so Corollary~\ref{cor:slack} applies to the epoch. Its uniform term with $A_{\rm c}=b^3m_j$ and $\Lambda=3b$, together with~\eqref{eq:epoch-grid}, gives over the first $\ell$ rounds of epoch $j$
\begin{equation}
 \frac{176\,b^3m_j}{\Delta^2}+3bC^{(j)}+M\le528\,D\log\frac{eL_j}M+3bC^{(j)}+M=528\,D\bigl(1+2^j\log2\bigr)+3bC^{(j)}+M ,
 \label{eq:epoch-bound}
\end{equation}
where $C^{(j)}$ is the total bias in these rounds. The equality uses~\eqref{eq:epoch-length}.

We now add the epochs. Fix $T$ and a comparator $O$. The $\beta$-regret of the first $T$ rounds against $O$ is the sum, over the epochs that meet these rounds, of the $\beta$-regret of each such epoch against $O$. Each term is at most~\eqref{eq:epoch-bound}, and the biases add up to at most $C_T$. Let $J$ be the epoch that contains round $T$.

Suppose first that $T<D$. Then $\reg_\beta(T)\le T$, because the revenue lies in $[0,1]$. The inequality $\log(1+y)\ge y/2$ for $y\in[0,1]$ gives $T\le2D\log(1+T/D)$.

Suppose next that $D\le T\le L_0=2M$, so that $J=0$. Then~\eqref{eq:epoch-bound} gives $\reg_\beta(T)\le528D(1+\log2)+2D+3bC_T\le896D+3bC_T$. Since $T\ge D$, we have $\log(1+T/D)\ge\log2>0.69$, and $896D\le1300D\log(1+T/D)$.

Suppose finally that $T>2M$, so that $J\ge1$, and put $x=\log_2(T/M)>1$. Epoch $J-1$ ends before round $T$, so $M2^{2^{J-1}}=L_{J-1}<T$, which gives $2^{J-1}<x$. Hence $2^{J+1}<4x$ and $J+1<\log_2x+2<3x$, and summing~\eqref{eq:epoch-bound} over $j=0,\ldots,J$ and using $M\le2D$ gives
\[
 \reg_\beta(T)\le528D\bigl((J+1)+2^{J+1}\log2\bigr)+2D(J+1)+3bC_T<530D\cdot3x+528D\cdot4x\log2+3bC_T .
\]
Since $x\log2=\log(T/M)$, the right side is at most $(1590/\log2+2112)D\log(T/M)+3bC_T$, and $1590/\log2+2112<4500$. Finally $M\ge D$ gives $\log(T/M)\le\log(1+T/D)$. The three cases prove the main bound.

At $\beta=1/2$ we have $\Delta=1/(4b+2)$, so $D=b^3(4b+2)^3\le216b^6$, and the function $D\mapsto D\log(1+T/D)$ is nondecreasing, because its derivative $\log(1+y)-y/(1+y)$ at $y=T/D$ is nonnegative. Hence $4500D\log(1+T/D)\le4500\cdot216\,b^6\log(1+T/b^6)$, and $4500\cdot216<10^6$.
\end{proof}

\subsection{\texorpdfstring{Proof of Proposition~\ref{prop:auction-lower}}{Proof of the lower bound for reserve prices}}

The construction uses a single bidder with a nonzero bid, whose bid is hidden at one of several geometric scales. The learner sees only Bernoulli observations of the revenue. Before its first observation equal to one, it posts the prices it would choose after a sequence of zeros, and the proof bounds the chance of a positive observation along these prices.

\begin{proof}[Proof of Proposition~\ref{prop:auction-lower}]
\emph{The hidden scale.} Let $K=\lfloor(\log_2T)/2\rfloor$, $a=\beta K/(4T)$ and $v_l=2^{-l}$ for $0\le l<K$. Choose $l$ uniformly from $\{0,\ldots,K-1\}$ once. Conditional on $l$, the first bidder bids $v_l$ independently on each round with probability $a/v_l$, and zero otherwise. All other bidders bid zero. These are valid probabilities when $a\le v_l$, which holds for $T\ge T_0(\beta)$ because $v_l\ge2^{1-K}\ge2T^{-1/2}$ and $a\le(\log_2T)/(8T)$. The entire sequence is generated before play. On each round the learner observes a Bernoulli variable whose mean is the actual revenue, drawn with fresh coins. This law satisfies~\eqref{eq:noise} with zero bias, even conditional on the entire bid sequence.

\emph{Mean revenue at each scale.} Only the reserve $p$ of the first bidder matters, since the other bidders bid zero. If the first bidder bids $v_l$ and $p\le v_l$, it is the only bidder with a positive bid and pays $p$. Averaging over the fresh bid at scale $l$, the mean revenue of the reserve $p$ is
\[
 \mu_l(p)=ap\,\ind\{p\le v_l\}/v_l .
\]
It is at most $a$, with equality at $p=v_l$, and for every $p$
\begin{equation}
 \sum_{l=0}^{K-1}\mu_l(p)\le2a .
 \label{eq:scale-sum}
\end{equation}
At $p=0$ every summand vanishes, and for $p>0$ the nonzero summands are $ap/v_l$ for the scales with $v_l\ge p$. They form a geometric progression with ratio two whose largest term is at most $a$, so their sum is at most $2a$.

\emph{The first positive observation is unlikely.} Fix the learner's random seed, and let $p_t^0$ be the reserve it would post after $t-1$ zero observations. Let $\tau$ be the first round with an observation equal to one, with $\tau=\infty$ if there is none. Conditional on the scale $l$ and on $\tau\ge t$, the learner posts $p_t^0$ on round $t$, and the bid on that round is fresh. The observation on round $t$ equals one with conditional probability equal to the mean revenue $\mu_l(p^0_t)$. Hence
\[
 \Prb(\tau=t\mid l)=\Prb(\tau\ge t\mid l)\,\mu_l(p_t^0)\le\mu_l(p_t^0) .
\]
Summing over $t\le T$, averaging over the uniform scale $l$ and using~\eqref{eq:scale-sum},
\[
 \Prb(\tau\le T)\le\frac1K\sum_{t=1}^T\sum_{l=0}^{K-1}\mu_l(p_t^0)\le\frac{2aT}K=\frac\beta2 .
\]
The same bound holds after averaging over the seed.

\emph{The learner's reward and the regret.} By conditional unbiasedness, the expected sum of the revenues equals the expected sum of the observations. Up to and including round $\tau$, the observations sum to at most one, and this one is earned only on the event $\{\tau\le T\}$. After round $\tau$, each round has mean revenue at most $a$, whatever the learner does. The learner therefore earns at most $\Prb(\tau\le T)(1+aT)\le\beta(1+aT)/2$ in expectation. Posting $v_l$ on every round earns $aT$ in expectation, so the expected total revenue of the best fixed reserve is at least $aT$. The expected $\beta$-regret is at least
\[
 \beta aT-\frac{\beta(1+aT)}2=\frac{\beta aT}2-\frac\beta2=\frac{\beta^2K}8-\frac\beta2 .
\]
For $T\ge16$ we have $K\ge(\log_2T)/2-1\ge(\log_2T)/4$, and if also $K\ge8/\beta$, then $\beta/2\le\beta^2K/16$, and the regret is at least $\beta^2K/16\ge\beta^2\log_2T/64$. These conditions define $T_0(\beta)$, and the claim holds with $c=1/(64\log2)$. Finally, the expected regret is an average over the preselected bid sequences, so some deterministic sequence has at least this expected regret.
\end{proof}

\section{\texorpdfstring{Proof of Theorem~\ref{thm:dr-box}}{Proof for boxes with diminishing returns}}
\label{app:dr-box}

The proof verifies the response condition and the representations required by Proposition~\ref{prop:local}. The linearization~\eqref{eq:dr-comparison} is the source result, and it gives~\eqref{eq:local-comparison} with weights $w_i=1/2$ and the comparator coordinates $a_i(O)=j_i$.

\begin{proof}[Proof of Theorem~\ref{thm:dr-box}]
\emph{Monotone differences.} We begin with the response condition. Fix a stage and suppress its index. For grid indices $h<j$, apply weak diminishing returns with the increment $\rho_j-\rho_h$ in coordinate $i$, at the lower vector and at the upper vector. Both vectors have coordinate $i$ set to $\rho_h$, and the lower vector is below the upper vector. This gives $u_j-u_h\ge v_j-v_h$. Hence $d=u-v$ is nondecreasing in the grid index. Put $w_j=(u_j+v_j)/2$ and $\Delta=d_m-d_1$.

\emph{Rewriting the local error.} We rewrite the two kinds of terms in~\eqref{eq:dr-local} through $w$ and $d$, using $u=w+d/2$ and $v=w-d/2$. If $s<j$, then $d_j\ge d_s$, and $u_j-u_s=w_j-w_s+\frac12(d_j-d_s)=w_j-w_s+\frac12|d_j-d_s|$. If $s>j$, then $d_s\ge d_j$, and $v_j-v_s=w_j-w_s-\frac12(d_j-d_s)=w_j-w_s+\frac12|d_j-d_s|$. If $s=j$, the term is absent and the right side is zero. Hence
\[
 (u_j-u_s)\ind\{s<j\}+(v_j-v_s)\ind\{s>j\}=w_j-w_s+\tfrac12|d_j-d_s| .
\]
In the same way,
\[
 u_s-u_1+v_s-v_m=2w_s-w_1-w_m+\tfrac12(d_m-d_1)=2w_s-w_1-w_m+\tfrac12\Delta .
\]
\emph{Averaging over the comparator index.} Let $J\sim q$ and $S\sim p$ be independent. Substituting both identities into~\eqref{eq:dr-local} and averaging over $J$ gives
\[
 \ip q{r(p)}=\E w_J-2\E w_S+\frac{w_1+w_m}2+\frac12\E|d_J-d_S|-\frac\Delta4 .
\]
The response~\eqref{eq:dr-response} draws $S$ from $q$ with probability $1/2$ and from each endpoint with probability $1/4$, so $\E w_S=\frac12\E w_J+\frac14(w_1+w_m)$. Hence the first three terms cancel. For an independent copy $J'$ of $J$, the same response gives
\[
 \E|d_J-d_S|=\tfrac12\E|d_J-d_{J'}|+\tfrac14\E|d_J-d_1|+\tfrac14\E|d_J-d_m|=\tfrac12\E|d_J-d_{J'}|+\tfrac14\Delta ,
\]
because $d_1\le d_J\le d_m$ makes $|d_J-d_1|+|d_J-d_m|=\Delta$. Therefore $\ip q{r(p)}=\frac14\E|d_J-d_{J'}|-\frac\Delta8$.

\emph{Sign of the response term.} We evaluate the last expression through the increments of $d$. Write $\Delta_h=d_{h+1}-d_h\ge0$ and $Q_h=\sum_{j\le h}q_j$ for $1\le h<m$. Then $|d_J-d_{J'}|$ is the sum of $\Delta_h$ over the $h$ that separate $J$ and $J'$, that is, those with one index at most $h$ and the other above $h$. This event has probability $2Q_h(1-Q_h)$, so $\E|d_J-d_{J'}|=2\sum_h\Delta_hQ_h(1-Q_h)$. Together with $\Delta=\sum_h\Delta_h$,
\[
 \ip q{r(p)}=\sum_h\Delta_h\Bigl(\frac{Q_h(1-Q_h)}2-\frac18\Bigr)=-\frac12\sum_h\Delta_h\Bigl(Q_h-\frac12\Bigr)^2\le0 .
\]
This is~\eqref{eq:response}, and the response uses no reward value.

\emph{Representation of the weighted errors.} Expanding~\eqref{eq:dr-local} gives $r_j(p)=\sum_\ell c^L_{j\ell}u_\ell+\sum_\ell c^U_{j\ell}v_\ell$ with
\begin{align*}
 c^L_{j\ell}&=\Bigl(\sum_{s<j}p_s\Bigr)\ind\{\ell=j\}-p_\ell\ind\{\ell<j\}-\tfrac12p_\ell+\tfrac12\ind\{\ell=1\},\\
 c^U_{j\ell}&=\Bigl(\sum_{s>j}p_s\Bigr)\ind\{\ell=j\}-p_\ell\ind\{\ell>j\}-\tfrac12p_\ell+\tfrac12\ind\{\ell=m\} .
\end{align*}
By the triangle inequality, $\sum_\ell|c^L_{j\ell}|\le2\sum_{s<j}p_s+\frac12+\frac12$ and $\sum_\ell|c^U_{j\ell}|\le2\sum_{s>j}p_s+1$. The absolute coefficients of $r_j$ therefore add up to at most $2\sum_{s\ne j}p_s+2\le4$. The weight of every stage in~\eqref{eq:dr-comparison} is $1/2$, so the absolute coefficients of $\frac12r_j$ add up to at most two. Each value $u_\ell$ or $v_\ell$ is the reward of a point of the box. Proposition~\ref{prop:observability} turns this combination into a representation with $C=2$. The prefix is generated by the responses alone.

\emph{The regret bounds.} Proposition~\ref{prop:local} with $\sum_id_i=nm$, $L=n$ and $C=2$ gives
\[
 \reg_{1/2}(T;\mathcal G^n)\le7(4n^3m)^{1/3}T^{2/3}+6nC_T\le12nm^{1/3}T^{2/3}+6nC_T ,
\]
since $7\cdot4^{1/3}<12$. For the continuous statement, put $s=m-1=\lceil\bar\Lambda^{3/4}T^{1/4}\rceil$ and use the uniform grid with spacing $1/s$. Round each coordinate of a comparator to a grid point within $1/s$. Changing one coordinate at a time and using the Lipschitz condition changes the reward by at most $n\Lambda/s$ per round. The half-regret against the comparator therefore exceeds the half-regret against the grid by at most $n\Lambda T/(2s)$. Since $s\ge\bar\Lambda^{3/4}T^{1/4}$ and $\Lambda\le\bar\Lambda$, this is at most $\frac12n\bar\Lambda^{1/4}T^{3/4}$. Since $\bar\Lambda\ge1$ and $T\ge1$, we also have $m\le2+\bar\Lambda^{3/4}T^{1/4}\le3\bar\Lambda^{3/4}T^{1/4}$, so
\[
 12nm^{1/3}T^{2/3}\le12\cdot3^{1/3}n\bar\Lambda^{1/4}T^{3/4} .
\]
Since $12\cdot3^{1/3}+\frac12<18$, the sum is at most $18n\bar\Lambda^{1/4}T^{3/4}$.
\end{proof}

\end{document}